%% file: main.tex
\documentclass[10pt,twocolumn,letterpaper]{article}
\usepackage[T1]{fontenc}
\usepackage[pagenumbers]{cvpr}
\usepackage{times,graphicx,amsmath,amssymb,booktabs,array,multirow,tabularx}
\usepackage{algorithm,algpseudocode,microtype,xcolor}
\usepackage{longtable}
\newcolumntype{L}{>{\raggedright\arraybackslash}X}
\definecolor{cvprblue}{rgb}{0.21,0.49,0.74}
\usepackage[pagebackref,breaklinks,colorlinks,allcolors=cvprblue]{hyperref}
\hypersetup{pdftitle={Continual World Models with Historical Distribution Regularization},pdfauthor={Weizhi Nie, Weijie Wang, Hui Wang, Yuting Su}}
\graphicspath{{./}{figures/}}
\title{Continual World Models with Historical Distribution Regularization}
\author{Weizhi Nie \quad Weijie Wang \quad Hui Wang \quad Yuting Su}
\begin{document}
\maketitle
\input{abstract}
\input{introduction}
\input{related_work}
\input{method_main}
\input{experiments}

\input{discussion}
{\small\bibliographystyle{ieeenat_fullname}\bibliography{references}}
\clearpage
\appendix
\onecolumn
\raggedbottom
\input{appendix}
\end{document}

%% file: abstract.tex
\begin{abstract}
A world model trained once may need to absorb later observations without access to its original training records. Doing so can alter its latent dynamics and observation model, and with them its earlier predictions. We study this setting using a shared neural state-space model that generates observations, evolves latent states, and predicts outcomes. Continual parameter integration (CPI) maintains a distribution over the global parameters and constrains each update by the preceding distribution. Feature-wise likelihoods admit changing sets of measured variables; record-specific latent states are temporary. We evaluate four learning stages on longitudinal MIMIC-IV records and static Nomao records, alongside a known-state simulator. Across five seeds, final MIMIC-IV mortality AUROC rises from 0.5704 with sequential fine-tuning to 0.5898 with CPI. Under a Nomao schema with no field common to every batch, completion RMSE falls from 0.8774 to 0.8488. The gains do not extend to every task: specialist predictors lead on several comparisons, clinical forecasting does not improve over fine-tuning, and some historical state probes worsen. Tests at each checkpoint separate final accuracy, retention, and positive backward transfer.
\end{abstract}

%% file: introduction.tex
\section{Introduction}
\label{sec:introduction}
\begin{figure}[t]
\centering
\includegraphics[width=\linewidth]{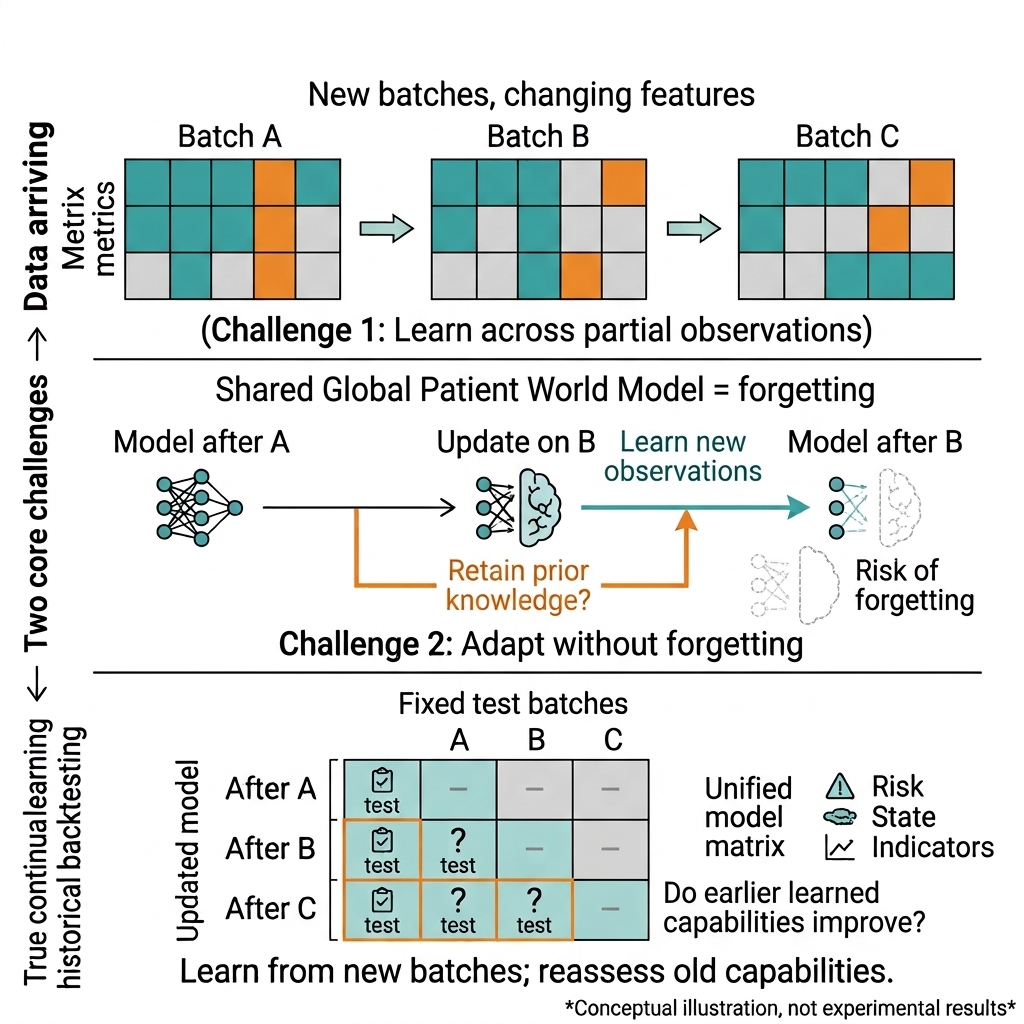}
\caption{\textbf{Continual world modeling from arriving observations.} Each batch updates one shared global model. The clinical illustration highlights changing measurement sets and the need to revisit fixed historical tests after every update. The conceptual diagram is not an experimental result; scheduled tests do not imply successful retention.}
\label{fig:motivation}
\end{figure}

A world model links latent states to their dynamics and observable consequences. Learned dynamics have been used for prediction and planning in visual control~\cite{hafner2019learning}; state-space models also handle irregularly observed sequences~\cite{rubanova2019latent,schirmer2022modeling}. In applications where data continue to arrive, the model must be updated. An update that fits new observations may change predictions under conditions seen earlier.

Patient records make this problem concrete. Cohorts can differ in what is measured, how often measurements are taken, and when they are recorded~\cite{johnson2023mimic,che2018recurrent}. Fields available in one batch may disappear in the next, while new ones appear. Separate models for each batch leave their learned information disconnected. A single model restricted to fields shared by every batch would discard measurements and may have no fields to use at all. We therefore consider sequential updates that keep the global model and preprocessing metadata but do not revisit historical training records.

Two problems are coupled. An unmeasured field must contribute no observed value to the likelihood. Yet training on the fields that are present can still move the shared latent representation. Even if the output parameters for an absent field were held fixed, its predictions could change because the states feeding that output have changed. The update must therefore account for earlier parameter estimates and their uncertainty while fitting the new batch.

CPI applies this idea to a neural state-space model with a shared observation decoder, stochastic transition, and outcome head. Each record contributes likelihood terms only for measured fields. The global parameters have a diagonal Gaussian distribution; when a new batch arrives, the preceding distribution is frozen and used in a KL penalty on the new one. This update follows variational continual learning~\cite{nguyen2018variational}. We examine what that established constraint does when observation generation, latent dynamics, and outcome prediction are learned together from batches with changing fields.

The model retains global parameters, not patient trajectories. For an individual record, latent states are inferred from its measurements and used for prediction; those states are discarded after the record is processed. Patient identities are not linked across batches. Static records use one latent state with the same observation and outcome components, without a temporal transition.

We test every checkpoint on the sources available by that stage: after B, for example, on A and B; after C, on A--C (Figure~\ref{fig:motivation}). Historical records, masks, and targets are reused only for evaluation. This reveals whether learning a new source preserves an earlier capability or improves it through positive backward transfer~\cite{lopezpaz2017gradient}. Supporting more sources is not, by itself, evidence of better predictions. Nor does a narrower parameter distribution imply calibrated uncertainty.

We make three contributions:
\begin{itemize}
\item We formulate continual world modeling as global distribution updates across independently arriving batches, with a shared latent model for observations, temporal evolution, and outcomes under partial feature availability.
\item We instantiate historical distribution regularization in this joint model, retaining record-local inference and a fixed previous-stage parameter distribution throughout each update.
\item We evaluate the resulting tradeoffs using two real datasets, four learning stages, five seeds, and fixed historical tests, complemented by known-state simulation. The results identify gains in clinical risk ranking and selected completion settings alongside weaknesses in forecasting, calibration, and state retention.
\end{itemize}

%% file: related_work.tex
\section{Related Work}
\label{sec:related-work}

\paragraph{Continual learning and historical knowledge.}
Earlier training can constrain later parameter updates in several ways. Elastic weight consolidation uses a Fisher-based estimate of parameter importance~\cite{kirkpatrick2017overcoming}; synaptic intelligence accumulates importance along the optimization path~\cite{zenke2017continual}. Variational continual learning (VCL) instead carries an approximate parameter posterior forward and uses it as the next batch's prior~\cite{nguyen2018variational}. CPI adopts this established distributional constraint for a joint model of latent states, observations, and risk. Replay methods take a different route. GEM, for example, retains earlier examples to constrain new updates~\cite{lopezpaz2017gradient}. Its access to those examples differs from our setting, but its distinction between forgetting and backward transfer remains relevant to evaluation.

We compare regularizers on the same observation model. A configuration identical to our variational objective is an equivalence check rather than an independent competitor.

\paragraph{Learning with changing features and incomplete observations.}
Changing schemas need not be reduced to a fixed intersection of columns. TransTab encodes column descriptions together with values to learn across partially overlapping tables~\cite{wang2022transtab}. Feature-evolvable learning likewise considers features that appear and disappear, including one-pass analyses of relations between feature spaces~\cite{xing2025one}. A set representation can process an unordered collection of inputs~\cite{zaheer2017deep}, but that property alone says little about retaining earlier predictions. We connect available measurements to one latent state through feature-specific likelihood factors, so a record need not contain a dense value for every registered field.

Missing-data models also distinguish a value that was measured from one that was not. MIWAE optimizes an observed-data bound on incomplete datasets~\cite{mattei2019miwae}; not-MIWAE models the observation process when missingness depends on unseen values~\cite{ipsen2021notmiwae}. Clinical masks and elapsed times can be predictive in their own right~\cite{che2018recurrent}. In CPI, the observation schedule and masks are given, and the likelihood fits measured values. This handles partial records computationally but cannot remove selection caused by clinical measurement practices. We report controlled feature masking separately from naturally occurring missingness.

\paragraph{Latent dynamics and world models.}
Variational recurrent models use latent random variables for sequence prediction~\cite{chung2015recurrent}. Learned dynamics in visual control can support both multi-step prediction and planning~\cite{hafner2019learning}. For patient records, we use latent states for forward propagation and observation generation, and add a supervised outcome head. We do not model action optimization or treatment counterfactuals.

Several models address irregular timing within a record. Latent ODE evolves states between observations~\cite{rubanova2019latent}, GRU-ODE-Bayes combines continuous evolution with observation updates~\cite{debrouwer2019gru}, and neural controlled differential equations give another continuous-time formulation~\cite{kidger2020neural}. Continuous recurrent units use stochastic dynamics with Kalman-style updates~\cite{schirmer2022modeling}. These models inform our temporal comparisons. Assimilating observations within one record, however, is a different operation from updating a shared model as new datasets arrive. We measure the latter through risk and open-loop forecasts, rather than treating trajectory reconstruction alone as evidence of learned dynamics.

\paragraph{Related applied prediction settings.}
Related clinical prediction studies have modeled temporal correlations in ICU records~\cite{nie2024icu}, continuous-time acute kidney injury risk~\cite{nie2026aki}, early sepsis~\cite{li2024cisepsis}, and diagnosis around coronary bypass surgery~\cite{zhang2025cabg}. They use supervised clinical data but do not test sequential updates of a shared observation-and-dynamics model without old records. Work on thoracic radiograph classification~\cite{li2023thoracic}, causal chest radiograph diagnosis~\cite{liu2026cxr}, and brain-tumor segmentation~\cite{li2023brain} studies medical representations in other modalities. Cross-domain fundus segmentation~\cite{li2025fundus}, class-incremental multimodal 3D recognition~\cite{li2025incremental}, and cross-domain fault-category discovery~\cite{wang2024fault} address transfer or incrementality under different inputs and evaluation protocols. None of these settings directly measures retention under changing fields in patient records.

\paragraph{Uncertainty and evaluation.}
A variational neural network gives a distribution over parameters~\cite{blundell2015weight}, but its spread need not yield calibrated predictions~\cite{guo2017calibration}. We therefore report proper scores and interval behavior as well as discrimination. Clinical latent coordinates are not uniquely identified: our probes test whether the states are useful for prediction, while direct state recovery is tested only in the known-state simulator.

%% file: method_main.tex
\section{Method}
\label{sec:method_main}

\begin{figure*}[t]
 \centering
 \includegraphics[width=\textwidth]{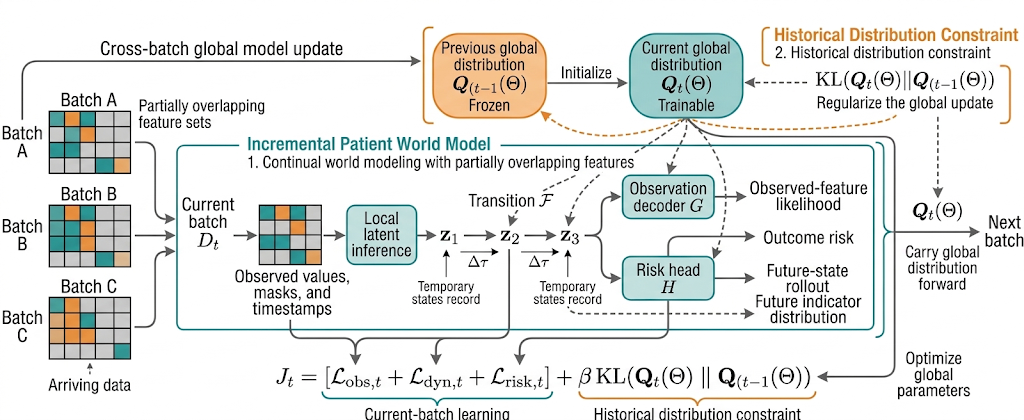}
 \caption{\textbf{Continual patient world model.} Current observations and masks support temporary latent-trajectory inference. Shared transition, decoder, and risk modules define the current-batch objective. The preceding parameter distribution remains frozen throughout the stage and constrains the trainable distribution. The dotted future branch is an open-loop forecast with no future observations. Dashed parameter and optimization connections are distinct from the solid computation flow.}
 \label{fig:framework}
\end{figure*}

The model learns observations, dynamics, and risk from batches with partially overlapping fields. Each record has a temporary latent trajectory, while a distribution over shared parameters persists across batches (Figure~\ref{fig:framework}). Its constraint follows sequential variational learning~\cite{nguyen2018variational}: it discourages departure from the earlier parameter distribution but does not guarantee that earlier predictions are retained.

\paragraph{Records and feature availability.}
Stage $t$ receives $n_t$ records in $\mathcal D_t$, with available features $S_t\subseteq\mathcal F$. The fixed dictionary $\mathcal F$ specifies names, units, and types, not future sample values. For record $i$, $O_{ik}\subseteq S_t$ identifies measurements at time $\tau_{ik}$. Batch availability and record-level missingness jointly determine this set. The grid includes time zero, observation times, the prediction cutoff, and intermediate steps of at most one hour; $O_{ik}$ is empty at unobserved grid points. Simultaneous measurements share a state. Preprocessing is fitted when a feature first appears in training and then frozen. Stages access only current training records, retained preprocessing, and the preceding global distribution; they neither replay historical records nor link local trajectories across batches.

\paragraph{Joint generative model.}
Let $Z_i=(z_{i1},\ldots,z_{iK_i})$, with $z_{ik}\in\mathbb R^r$ and $p(z_{i1})=\mathcal N(0,I)$. Parameters $\Theta=(\Theta_F,\Theta_G,\Theta_H)$ govern transitions, observations, and binary outcomes. To account for irregular elapsed time~\cite{rubanova2019latent}, an elementary transition of duration $\delta>0$ is
\begin{equation}
 \begin{aligned}
 z'\mid z,\delta&\sim\mathcal N\bigl(z+\delta f_{\Theta_F}(z),\Sigma_F(z,\delta)\bigr),\\
 \Sigma_F(z,\delta)&=\delta\operatorname{diag}\bigl(\operatorname{softplus}(g_{\Theta_F}(z))+10^{-5}\bigr).
 \end{aligned}
 \label{eq:cpi_main_transition}
\end{equation}
Long gaps compose these stochastic steps; the resulting transition need not be Gaussian. The shared decoder supplies Gaussian, Bernoulli, or categorical feature distributions according to the registered type. Only measured entries contribute:
\begin{equation}
 p_{\Theta_G}(X_i^{\mathrm{obs}}\mid Z_i)
 =\prod_k\prod_{j\in O_{ik}}p_{\Theta_G,j}(x_{ikj}\mid z_{ik}).
 \label{eq:cpi_main_observation}
\end{equation}
Observation times and masks are conditioned upon, not generated. Measurements are conditionally independent given the latent state, and generated values never become additional training observations. At the cutoff state $z_{i\star}$, a Bernoulli head predicts $p_{\Theta_H}(y_i=1\mid z_{i\star})=\sigma(H_{\Theta_H}(z_{i\star}))$. For MIMIC-IV, $y_i$ denotes subsequent in-hospital mortality. The joint density is the product of the trajectory prior, observed-data likelihood, and outcome likelihood.

\paragraph{Local inference and global learning.}
We approximate global parameters with $Q_t(\Theta)=\mathcal N(\mu_t,\operatorname{diag}(s_t^2))$, where $s_t=\operatorname{softplus}(\rho_t)+10^{-6}$, using reparameterized variational optimization~\cite{blundell2015weight}. Each current record has a Gaussian Markov distribution $r_i(Z_i)$ with full affine transition matrices and positive diagonal conditional covariances. Its negative variational bound is
\begin{equation}
 \begin{aligned}
 \ell_i={}&-\mathbb E_{Q_t r_i}\!\left[\log p_{\Theta_G}(X_i^{\mathrm{obs}}\mid Z_i)
                 +\log p_{\Theta_H}(y_i\mid z_{i\star})\right]\\
 &+\mathbb E_{Q_t}\!\left[\operatorname{KL}\bigl(r_i(Z_i)\|p_{\Theta_F}(Z_i\mid\tau_i)\bigr)\right].
 \end{aligned}
 \label{eq:cpi_main_local}
\end{equation}
Here $\tau_i$ denotes the complete time grid. The trajectory term retains both the log prior and variational entropy, including the initial state. Observation terms sum within each record and retain the Gaussian log-variance contribution. Training labels enter this local objective.

The record-averaged stage objective is
\begin{equation}
 \overline{\mathcal J}_t=\frac1{n_t}\sum_{i\in\mathcal D_t}\ell_i
       +\frac\beta{n_t}\operatorname{KL}(Q_t\|Q_{t-1}).
 \label{eq:cpi_main_stage}
\end{equation}
For $\beta=1$, this is a negative variational bound under the approximate prior $Q_{t-1}$, divided by $n_t$; other values weight the global constraint. Its Gaussian KL penalizes mean shifts in proportion to the preceding precision and also constrains variances. Thus, features absent from a batch lose their direct observation terms while the constraint still acts on their shared model parameters.

We initialize $Q_t$ from $Q_{t-1}$ and freeze the latter for the entire stage, including all epochs. The initial prior has zero mean and standard deviation $0.1$. Uniform minibatches replace the first term in Equation~\eqref{eq:cpi_main_stage} with their mean, retaining $\beta/n_t$ for the KL. Five local updates alternate with one global update, using two Monte Carlo samples. Current-stage validation selects the retained checkpoint; historical test scores do not select updates. Afterward, local variables are released. The persistent global distribution stores $2P$ scalars for $P$ model parameters, in addition to preprocessing metadata; optimizer and temporary training memory are separate. Appendix~\ref{sec:method} gives the complete derivation and Algorithm~\ref{alg:continual}.

\paragraph{Prediction and static records.}
At evaluation, $Q_t$ is fixed and a fresh local distribution is inferred from permitted observations using only the observation and trajectory terms. Outcomes, future measurements, and completion targets are excluded. Risk averages the Bernoulli probability over global and local samples. Forecasting samples a cutoff state and global parameters, then propagates forward without future observations; each global draw remains fixed along its rollout. Local inference does not update the global model or create persistent patient memory.

Nomao uses one latent state per record and no temporal transitions. Its objective retains the standard-normal state prior, observed-data likelihood, binary matching head, and global KL. Numerical completion is trained separately on continuous observation fields while retaining the supervised outcome term. Held-out numerical targets are excluded from prediction-time inference. Comparisons disclose this supervision difference.

%% file: experiments.tex
\section{Experiments}
\label{sec:experiments}

\subsection{Datasets and Sequential Protocol}
The clinical study uses MIMIC-IV v3.1~\cite{johnson2023mimic,johnson2024mimic31}. A 24-hour ICU landmark defines inputs and subsequent mortality targets. Landmark-censored infection-order evidence and organ dysfunction identify 13,321 adult ICU stays from 11,471 patients, including 2,649 subsequent in-hospital deaths. This documented-by-landmark cohort uses a specified adaptation of Sepsis-3~\cite{singer2016third,mimiccode2026}. The second dataset, Nomao~\cite{candillier2012nomao}, contains 33,999 retained entity-matching records after conflicting-pair quarantine and deduplication, with 89 numerical and 29 categorical fields. It tests static classification and numerical completion, not temporal dynamics.

Development records are set aside before each dataset is divided into four sources, each with approximately 70/10/20 train/validation/test proportions. Patients and connected entity groups stay intact across splits. Sources A--D are controlled partitions, not independent hospitals. The common-core schemas expose 16/15/10/16 fields in MIMIC and 71/71/47/70 in Nomao; an additional Nomao setting exposes 100/40/48/58 fields with no field shared by all four sources. Once a field appears in training, its preprocessing is fitted and frozen. Each source is used once as a training stage, and record-local states are not linked across stages.

MIMIC forecasts target observed indicators 6, 12, and 24 hours after the input cutoff. Nomao completion withholds 20\% of originally observed numerical cells, using a separate continuous-only fit. Local test inference excludes outcomes and withheld targets. A calibration-only ridge probe maps clinical states to current and future SOFA, measuring predictive usefulness rather than unique physiological-state recovery. A three-dimensional known-state simulator provides a complementary state-recovery test. Full cohort, mask, target, and optimization definitions are given in the appendix.

\subsection{Baselines and Main Comparison}
\label{sec:baselines}
WM denotes the neural state-space backbone implemented for this study, with an eight-dimensional state and 64-unit Tanh hidden layers. We compare current-source-only training, sequential fine-tuning (FT), L2 protection, EWC~\cite{kirkpatrick2017overcoming}, SI~\cite{zenke2017continual}, and CPI on this shared architecture. Cumulative joint training additionally accesses all earlier training records. Specialist models are GRU-D for clinical risk~\cite{che2018recurrent}, Latent ODE for forecasting~\cite{rubanova2019latent}, TransTab for static classification~\cite{wang2022transtab}, and MIWAE for numerical completion~\cite{mattei2019miwae}. All specialist models are trained sequentially on the same partitions and scored on their supported outputs. WM training includes outcome supervision, whereas Latent ODE and MIWAE retain unlabeled generative objectives.

The WM comparisons match architecture, local inference, optimizer settings, sampling budgets, and stopping rules. The epoch ceiling is 100, with current-source validation every five epochs and a minimum of 20 epochs. Protection strengths are selected on independent development data, and historical test records never enter model selection. We use five training seeds and first average metrics equally across sources within each seed, then report the mean and sample standard deviation. AUROC and AUPRC measure ranking; MAE and RMSE measure point error. Seed variation is distinct from predictive intervals and paired test-group bootstrap intervals.

\input{main_tables}

On MIMIC-IV, CPI reaches 0.5898 AUROC and 0.3143 AUPRC, versus 0.5704 and 0.3009 for FT. It also leads L2, EWC, and SI on these ranking metrics. GRU-D, however, reaches 0.7537 AUROC: CPI's advantage is within the matched world-model comparison, not over the specialist classifier. On common-core Nomao, CPI reaches 0.7314 AUROC, below EWC's 0.7657 and TransTab's 0.9432. With no field common to every source, CPI and FT are almost tied at 0.8191 and 0.8193. The classification result thus depends on the schema setting.

Clinical forecast RMSE with CPI is 0.8413, 0.9659, and 0.8365 at 6, 12, and 24 hours. These errors are below Latent ODE's but slightly above FT's at every horizon. On Nomao, completion RMSE changes from 0.9701 with FT to 0.9683 with CPI under the common-core schema, and from 0.8774 to 0.8488 without globally common fields. MIWAE still has lower error in both settings. In the latter setting CPI also has lower mean RMSE than EWC, yet its predictive NLL is much worse: 95.4706 versus 5.4878. Lower point error here does not imply better uncertainty estimates.

\subsection{Historical Retention and Learning Dynamics}
\label{sec:progressive}
Let $M_{t,s}$ be a score after learning stage $t$ on fixed test source $s$. For a higher-is-better metric, final backward transfer is $\mathrm{BWT}=\frac{1}{3}\sum_{s=1}^{3}(M_{4,s}-M_{s,s})$. Error differences reverse sign so positive BWT consistently denotes improvement. Forgetting compares final scores with the best preceding checkpoint and truncates gains at zero. Full lower-triangular matrices and adjacent-update differences accompany the final summaries.

\input{main_retention}

CPI's aggregate clinical risk BWT is 0.0291, with a paired 95\% interval of $[0.0031,0.0546]$. Nomao completion without global common fields also improves on historical tests (BWT 0.0113; interval $[0.0058,0.0173]$). Clinical forecasting and both Nomao classification intervals include zero, while the 12-hour SOFA-probe change is negative. The intervals describe test-group resampling conditional on the five trained seeds; they do not test whether CPI outperforms another method.

On fixed source A, CPI's clinical AUROC changes from 0.5080 after A to 0.6023 after D, with a small decline from B to C. FT, EWC, and SI attain higher final AUROC on this particular source. Clinical 12-hour RMSE on A decreases from 0.8124 to 0.8011, whereas the corresponding SOFA-probe MAE changes from 2.9441 to 2.9474. Nomao source-A classification decreases from 0.7682 to 0.7305 with common fields and from 0.8790 to 0.8577 without globally common fields. Thus, positive transfer for one capability or source does not imply monotonic improvement of the model as a whole.

\subsection{Ablation, State Diagnostics, and Robustness}
The ablations do not favor the full model in every setting. The risk-only comparator is a capacity-matched supervised encoder and head, not merely the variational model with one loss removed. On MIMIC-IV it reaches 0.7577 AUROC; a variant without temporal transitions reaches 0.6423. Both exceed CPI's 0.5898. Removing transitions also reduces 12-hour RMSE from 0.9659 to 0.9601. On common-core Nomao, risk-only reaches 0.9717 AUROC, and fixing global parameter scales reaches 0.7790. Joint generative learning may compete with discrimination, although these comparisons do not identify a single cause. Fixed scales instead reduce clinical AUROC to 0.5439, so their effect depends on the dataset.

In known-state simulation, CPI's aligned current-state RMSE is 0.2686, compared with 0.2609 for FT, 0.2407 for EWC, and 0.1734 for cumulative joint training. CPI's nominal 90\% intervals cover 97.39\% of state coordinates. Higher coverage alone therefore cannot establish better state estimation. The appendix reports current and future clinical probes, simulation results, and all prespecified overlap, missingness, order, and KL-weight sweeps. Common-field ablations evaluate the full and restricted models on matched targets rather than comparing errors over different field sets.

\subsection{Calibration and Computational Cost}
\input{main_diagnostics}

%% file: main_tables.tex
\begin{table*}[t]
\centering
\caption{Final-checkpoint risk and classification performance. Values are means $\pm$ sample standard deviations over five seeds after equal averaging over sources A--D. CC denotes common core and NGC no global common field. AUROC and AUPRC are higher-is-better. Specialist rows are task-specific; joint training has access to accumulated training data.}
\label{tab:comparison_classification}
\small\setlength{\tabcolsep}{3pt}
\begin{tabular}{@{}lcccccc@{}}
\toprule
& \multicolumn{2}{c}{MIMIC-IV} & \multicolumn{2}{c}{Nomao (CC)} & \multicolumn{2}{c}{Nomao (NGC)} \\
\cmidrule(lr){2-3}\cmidrule(lr){4-5}\cmidrule(lr){6-7}
Method & AUROC & AUPRC & AUROC & AUPRC & AUROC & AUPRC \\
\midrule
WM: current only & $0.5015\,\pm\,0.0106$ & $0.2204\,\pm\,0.0078$ & $0.8041\,\pm\,0.0061$ & $0.9018\,\pm\,0.0035$ & $0.6734\,\pm\,0.0060$ & $0.8036\,\pm\,0.0033$ \\
WM: FT & $0.5704\,\pm\,0.0072$ & $0.3009\,\pm\,0.0040$ & $0.7246\,\pm\,0.0087$ & $0.8375\,\pm\,0.0114$ & $0.8193\,\pm\,0.0055$ & $0.8922\,\pm\,0.0134$ \\
WM + L2 & $0.5748\,\pm\,0.0072$ & $0.3044\,\pm\,0.0048$ & $0.7283\,\pm\,0.0066$ & $0.8376\,\pm\,0.0079$ & $0.8209\,\pm\,0.0045$ & $0.8976\,\pm\,0.0038$ \\
WM + EWC & $0.5698\,\pm\,0.0070$ & $0.3002\,\pm\,0.0046$ & $0.7657\,\pm\,0.0059$ & $0.8652\,\pm\,0.0052$ & $0.8017\,\pm\,0.0073$ & $0.8875\,\pm\,0.0026$ \\
WM + SI & $0.5711\,\pm\,0.0073$ & $0.3013\,\pm\,0.0044$ & $0.7178\,\pm\,0.0047$ & $0.8337\,\pm\,0.0073$ & $0.7948\,\pm\,0.0189$ & $0.8798\,\pm\,0.0180$ \\
CPI (Ours) & $0.5898\,\pm\,0.0036$ & $0.3143\,\pm\,0.0036$ & $0.7314\,\pm\,0.0051$ & $0.8394\,\pm\,0.0060$ & $0.8191\,\pm\,0.0107$ & $0.8921\,\pm\,0.0137$ \\
\midrule
GRU-D (FT) & $0.7537\,\pm\,0.0129$ & $0.4617\,\pm\,0.0213$ & --- & --- & --- & --- \\
TransTab (FT) & --- & --- & $0.9432\,\pm\,0.0172$ & $0.9763\,\pm\,0.0085$ & $0.7961\,\pm\,0.0400$ & $0.8892\,\pm\,0.0231$ \\
\midrule
WM: joint & $0.5631\,\pm\,0.0065$ & $0.2832\,\pm\,0.0041$ & $0.7577\,\pm\,0.0188$ & $0.8672\,\pm\,0.0121$ & $0.8096\,\pm\,0.0330$ & $0.8903\,\pm\,0.0226$ \\
\bottomrule\end{tabular}\end{table*}

\begin{table*}[t]
\centering
\caption{Final-checkpoint observation prediction, reported as RMSE (lower is better), with the same source and seed aggregation as Table~\ref{tab:comparison_classification}. MIMIC-IV forecasts use observed targets at three future horizons. Nomao completion uses held-out numerical cells. Errors use training-standardized fields with equal field weights. WM training includes outcome labels; Latent ODE and MIWAE use unlabeled generative objectives.}
\label{tab:comparison_prediction}
\small\setlength{\tabcolsep}{5pt}
\begin{tabular}{@{}lccccc@{}}
\toprule
& \multicolumn{3}{c}{MIMIC-IV forecasting} & \multicolumn{2}{c}{Nomao completion} \\
\cmidrule(lr){2-4}\cmidrule(lr){5-6}
Method & 6 h & 12 h & 24 h & CC & NGC \\
\midrule
WM: current only & $0.8653\,\pm\,0.0005$ & $0.9791\,\pm\,0.0004$ & $0.8426\,\pm\,0.0003$ & $0.9758\,\pm\,0.0035$ & $0.9198\,\pm\,0.0036$ \\
WM: FT & $0.8407\,\pm\,0.0020$ & $0.9645\,\pm\,0.0021$ & $0.8360\,\pm\,0.0007$ & $0.9701\,\pm\,0.0018$ & $0.8774\,\pm\,0.0168$ \\
WM + L2 & $0.8407\,\pm\,0.0021$ & $0.9646\,\pm\,0.0021$ & $0.8360\,\pm\,0.0008$ & $0.9698\,\pm\,0.0019$ & $0.8604\,\pm\,0.0075$ \\
WM + EWC & $0.8404\,\pm\,0.0018$ & $0.9647\,\pm\,0.0022$ & $0.8361\,\pm\,0.0009$ & $0.9437\,\pm\,0.0020$ & $0.8512\,\pm\,0.0076$ \\
WM + SI & $0.8407\,\pm\,0.0020$ & $0.9647\,\pm\,0.0021$ & $0.8360\,\pm\,0.0008$ & $0.9682\,\pm\,0.0025$ & $0.8635\,\pm\,0.0051$ \\
CPI (Ours) & $0.8413\,\pm\,0.0007$ & $0.9659\,\pm\,0.0008$ & $0.8365\,\pm\,0.0008$ & $0.9683\,\pm\,0.0022$ & $0.8488\,\pm\,0.0094$ \\
\midrule
Latent ODE (FT) & $0.8624\,\pm\,0.0008$ & $0.9769\,\pm\,0.0010$ & $0.8396\,\pm\,0.0006$ & --- & --- \\
MIWAE (FT) & --- & --- & --- & $0.7684\,\pm\,0.0722$ & $0.7464\,\pm\,0.0345$ \\
\midrule
WM: joint & $0.8453\,\pm\,0.0021$ & $0.9686\,\pm\,0.0019$ & $0.8354\,\pm\,0.0014$ & $0.9627\,\pm\,0.0089$ & $0.8901\,\pm\,0.0103$ \\
\bottomrule\end{tabular}\end{table*}

%% file: main_retention.tex
\begin{table}[t]
\centering\small
\caption{CPI backward transfer on fixed historical tests. Values are mean $\pm$ seed SD. Error differences reverse sign; positive values indicate improvement.}
\label{tab:main_bwt}
\begin{tabular}{@{}lr@{}}\toprule
Capability & BWT \\\midrule
MIMIC risk AUROC & $0.0291\pm0.0072$ \\
MIMIC 12 h RMSE & $0.0011\pm0.0009$ \\
MIMIC 12 h SOFA & $-0.0265\pm0.0110$ \\
Nomao CC AUROC & $0.0005\pm0.0034$ \\
Nomao NGC AUROC & $-0.0011\pm0.0033$ \\
Nomao CC RMSE & $0.0005\pm0.0014$ \\
Nomao NGC RMSE & $0.0113\pm0.0045$ \\
\bottomrule\end{tabular}\end{table}
\begin{figure*}[t]
\centering
\includegraphics[width=\textwidth]{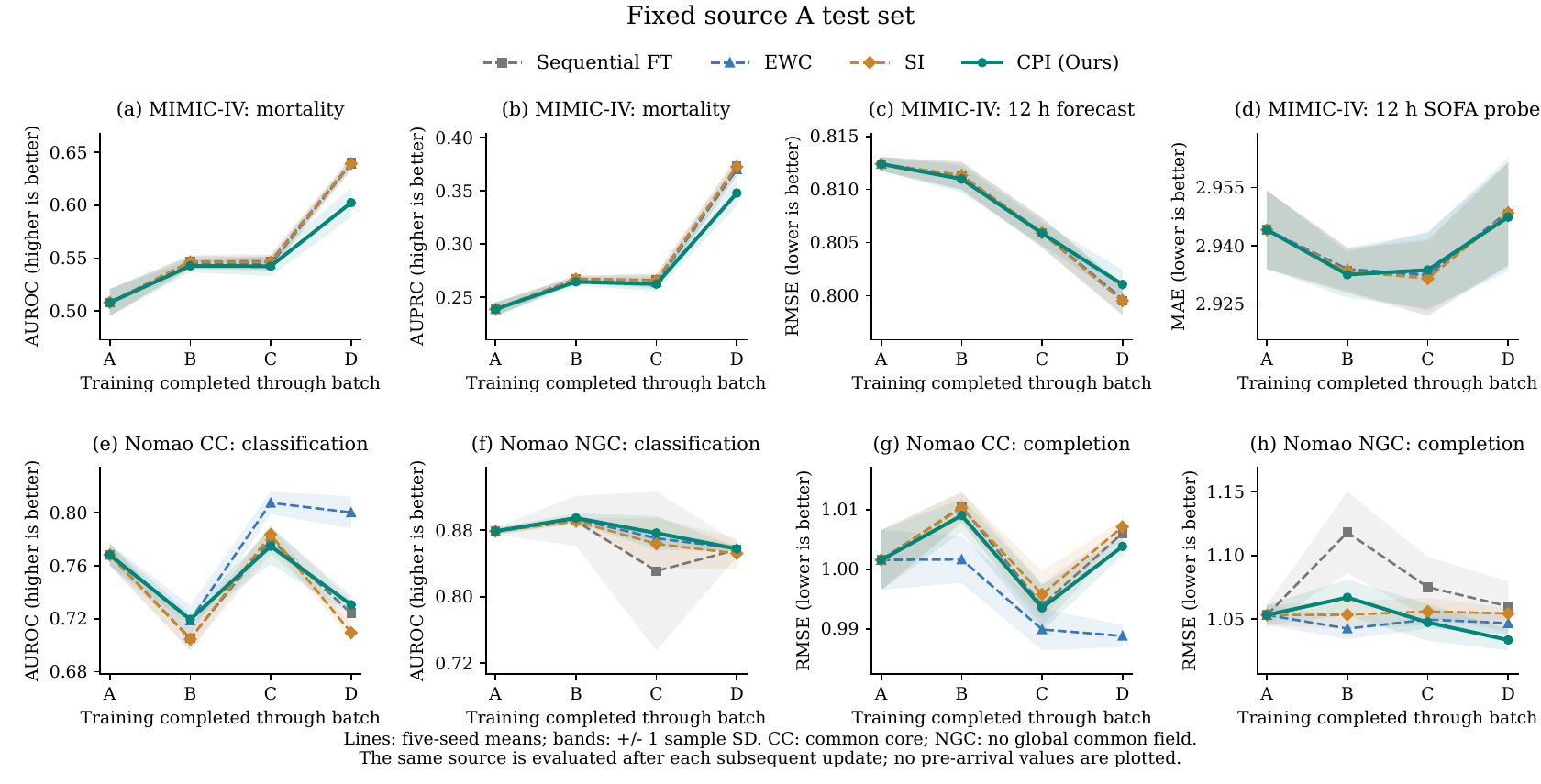}
\caption{Fixed source-A tests across learning stages. All panels compare CPI, FT, EWC, and SI on the same backbone. Lines show five-seed means and bands one sample SD. Ranking scores are higher-is-better, while forecast and SOFA-probe errors are lower-is-better. CC and NGC denote common-core and no-global-common schemas. The appendix includes other sources, all specialist comparisons, and complete checkpoint matrices.}
\label{fig:main_learning_curves}
\end{figure*}

%% file: main_diagnostics.tex
At the fixed clinical threshold of 0.5, CPI makes no positive predictions in the final seed/source evaluations. Validation-selected Nomao thresholds produce nearly constant positive predictions. Ranking metrics such as AUROC and AUPRC therefore cannot stand in for decision performance at these operating points. The appendix gives Brier score, NLL, reliability bins and counts, and predictive interval coverage and width.

We account for full-sequence training, validation, consolidation, local test inference, sampling, peak memory, checkpoint storage, and logical record reads. Cumulative joint training has additional historical-data access. Specialist inference budgets differ from the world model's local optimization, and shared-GPU wall times reflect the measured execution schedule. Detailed runtime and access-cost tables accompany the accuracy comparisons.

For MIMIC-IV, CPI's four-stage training takes 0.9762 hours on average, compared with 0.9867 for FT, 1.2560 for EWC, and 2.3866 for cumulative joint training. Its final inference cost is 192.3 ms per record, including local optimization and sampling. GRU-D uses 1.8 ms for its risk-only output. Thus, historical regularization adds little measured training cost relative to FT, while local probabilistic inference remains a substantial deployment cost.

%% file: discussion.tex
\section{Discussion and Limitations}
Constraining the parameter distribution changes how the model adapts and what it retains, but the predictive gains vary by task. Risk-only and no-transition ablations outperform the joint model in several comparisons. Local inference, loss scaling, and representation capacity may all contribute; these experiments cannot separate their effects. The historical KL comes from established sequential variational learning and cannot guarantee retention.

The scope of the experiments is narrow in several respects. The clinical sources are controlled partitions of one center, not separate hospitals; Nomao tests changing schemas in static records. The model predicts observations and outcomes, without action-conditioned control, treatment counterfactuals, visual dynamics, or planning. It conditions on clinical observation times and masks, leaving possible selection bias from nonrandom measurement practices. SOFA probes test score predictability, whereas only the simulator permits direct state-recovery assessment. Conclusions about other sites and uses need further evidence.

\section{Conclusion}
CPI updates a shared latent generative model by constraining its parameter distribution to the preceding stage. It improves on sequential fine-tuning in selected comparisons across two real datasets and a known-state simulator, but alternative regularizers, specialist models, or simpler ablations perform better elsewhere. Fixed historical tests show which earlier predictions survive an update and which improve. The remaining problem is how to balance observation fit, dynamics, outcomes, and uncertainty when one global model must serve all stages.

%% file: appendix.tex
\input{method}

\clearpage

\section{Parameter-Distribution Illustration}

\begin{figure}[!ht]
\centering\includegraphics[width=\textwidth]{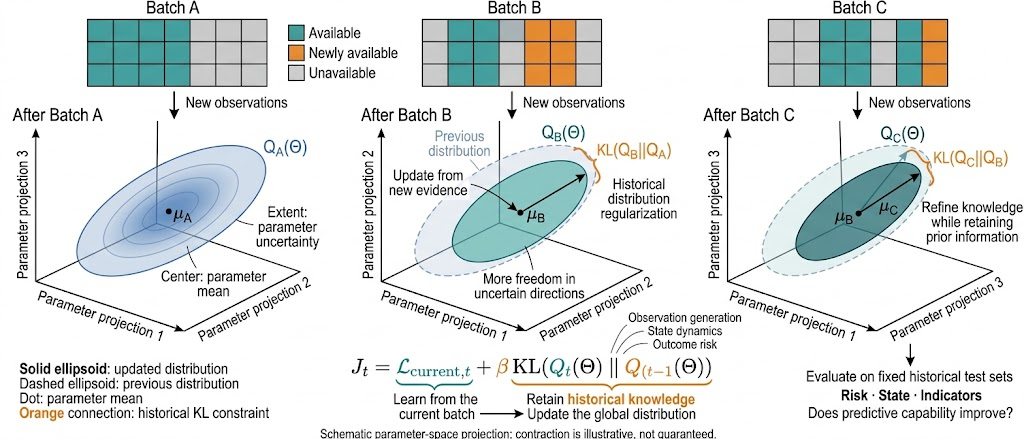}
\caption{Conceptual three-dimensional projection of the global parameter distribution. New batches can move the mean and reshape uncertainty, while the historical KL acts as a soft constraint. The drawing does not show an estimated posterior or establish predictive improvement.}
\end{figure}

\clearpage

\input{experimental_setup}

\input{implementation_details}

\input{statistical_definitions}

\clearpage

\section{Complete Experimental Tables}

\label{app:workbook}

Unless stated otherwise, cells report the mean and sample standard deviation across five training seeds, after equal source averaging within each seed. A dash denotes an inapplicable task or a source that has not yet arrived. All numerical entries derive from completed runs.

\subsection{Cohorts, Baselines, and Configuration}

\input{tables/baselines}

\clearpage

\input{tables/cohort}

\clearpage

\input{tables/configuration}

\clearpage

\input{tables/configuration_penalties}

\clearpage

\input{tables/ablation_definition}

\clearpage

\clearpage

\subsection{Final Predictive Performance}

\input{tables/risk_mimic}

\input{tables/class_nomao}

\clearpage

\input{tables/class_nomao_no_global_common}

\input{tables/forecast_mimic}

\clearpage

\input{tables/completion_nomao}

\input{tables/completion_nomao_no_global_common}

\clearpage

\input{tables/state}

\input{tables/simulation}

\clearpage

\clearpage

\subsection{Historical Retention}

Positive backward transfer denotes improvement on fixed historical tests. Paired intervals resample patient or entity groups with the five trained seeds held fixed. They are not between-method significance tests.

\input{tables/retention_summary_mimic_common_core_forecast}

\input{tables/retention_summary_mimic_common_core_risk}

\clearpage

\input{tables/retention_summary_mimic_common_core_state}

\input{tables/retention_summary_nomao_common_core_completion}

\clearpage

\input{tables/retention_summary_nomao_common_core_risk}

\input{tables/retention_summary_nomao_no_global_common_completion}

\clearpage

\input{tables/retention_summary_nomao_no_global_common_risk}

\clearpage

\subsection{Checkpoint-by-Source Matrices}

\input{tables/matrix_mimic_common_core_forecast}

\clearpage

\input{tables/matrix_mimic_common_core_risk}

\clearpage

\input{tables/matrix_mimic_common_core_state}

\clearpage

\input{tables/matrix_nomao_common_core_completion}

\clearpage

\input{tables/matrix_nomao_common_core_risk}

\clearpage

\input{tables/matrix_nomao_no_global_common_completion}

\clearpage

\input{tables/matrix_nomao_no_global_common_risk}

\clearpage

\clearpage

\subsection{Adjacent-Update Changes}

\input{tables/adjacent_summary_mimic_common_core_forecast}

\input{tables/adjacent_summary_mimic_common_core_risk}

\clearpage

\input{tables/adjacent_summary_mimic_common_core_state}

\input{tables/adjacent_summary_nomao_common_core_completion}

\clearpage

\input{tables/adjacent_summary_nomao_common_core_risk}

\input{tables/adjacent_summary_nomao_no_global_common_completion}

\clearpage

\input{tables/adjacent_summary_nomao_no_global_common_risk}

\clearpage

\subsection{Mechanism and Matched-Field Ablations}

\input{tables/ablation_mimic_common_core}

\input{tables/ablation_nomao_common_core}

\clearpage

\input{tables/ablation_nomao_no_global_common}

\input{tables/ablation_g0_risk_mimic}

\clearpage

\input{tables/ablation_g0_scores_mimic}

\input{tables/ablation_g0_contrasts_mimic}

\clearpage

\input{tables/ablation_g0_risk_nomao}

\input{tables/ablation_g0_scores_nomao}

\clearpage

\input{tables/ablation_g0_contrasts_nomao}

\clearpage

\subsection{Robustness to Schema, Missingness, Order, and KL Weight}

\input{tables/robustness_mimic_additional_missing}

\input{tables/robustness_mimic_beta}

\clearpage

\input{tables/robustness_mimic_order}

\input{tables/robustness_mimic_overlap}

\clearpage

\input{tables/robustness_nomao_additional_missing}

\input{tables/robustness_nomao_beta}

\clearpage

\input{tables/robustness_nomao_order}

\input{tables/robustness_nomao_overlap}

\clearpage

\clearpage

\subsection{Calibration and Evaluable Populations}

\input{tables/calibration_forecast_population}

\input{tables/calibration_mimic_common_core_forecast_h12}

\clearpage

\input{tables/calibration_mimic_common_core_forecast_h24}

\input{tables/calibration_mimic_common_core_forecast_h6}

\clearpage

\input{tables/calibration_mimic_common_core_risk}

\input{tables/calibration_nomao_common_core_completion_h0}

\clearpage

\input{tables/calibration_nomao_common_core_risk}

\input{tables/calibration_nomao_no_global_common_completion_h0}

\clearpage

\input{tables/calibration_nomao_no_global_common_risk}

\input{tables/calibration_state_population}

\clearpage

\input{tables/calibration_state_population_by_method}

\clearpage

\subsection{Runtime, Storage, and Data-Access Costs}

\input{tables/cost_mimic_common_core_multitask_auxiliary}

\input{tables/cost_mimic_common_core_multitask_reads}

\clearpage

\input{tables/cost_mimic_common_core_multitask_runtime}

\input{tables/cost_nomao_common_core_classification_auxiliary}

\clearpage

\input{tables/cost_nomao_common_core_classification_reads}

\input{tables/cost_nomao_common_core_classification_runtime}

\clearpage

\input{tables/cost_nomao_common_core_completion_auxiliary}

\input{tables/cost_nomao_common_core_completion_reads}

\clearpage

\input{tables/cost_nomao_common_core_completion_runtime}

\input{tables/cost_nomao_no_global_common_classification_auxiliary}

\clearpage

\input{tables/cost_nomao_no_global_common_classification_reads}

\input{tables/cost_nomao_no_global_common_classification_runtime}

\clearpage

\input{tables/cost_nomao_no_global_common_completion_auxiliary}

\input{tables/cost_nomao_no_global_common_completion_reads}

\clearpage

\input{tables/cost_nomao_no_global_common_completion_runtime}

\clearpage

\section{Additional Analysis}

\input{additional_analysis}

\clearpage

\section{Complete Statistical Figures}

The following figures include every registered statistical panel for the primary comparisons: historical curves, checkpoint matrices, backward-transfer intervals, risk reliability, KL sensitivity, and cost versus retention. Colors and markers identify the same methods throughout. Predictive errors remain lower-is-better.

\subsection{Historical Learning Curves}

\begin{figure}[!ht]\centering

\includegraphics[width=0.49\textwidth]{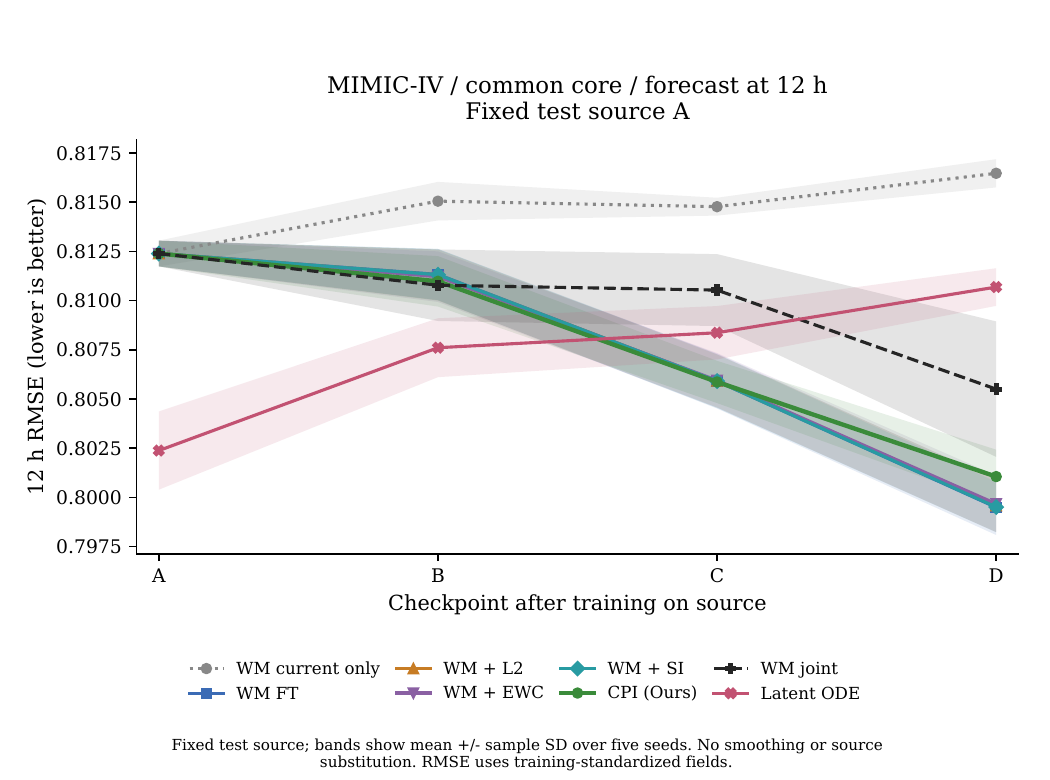}\hfill\includegraphics[width=0.49\textwidth]{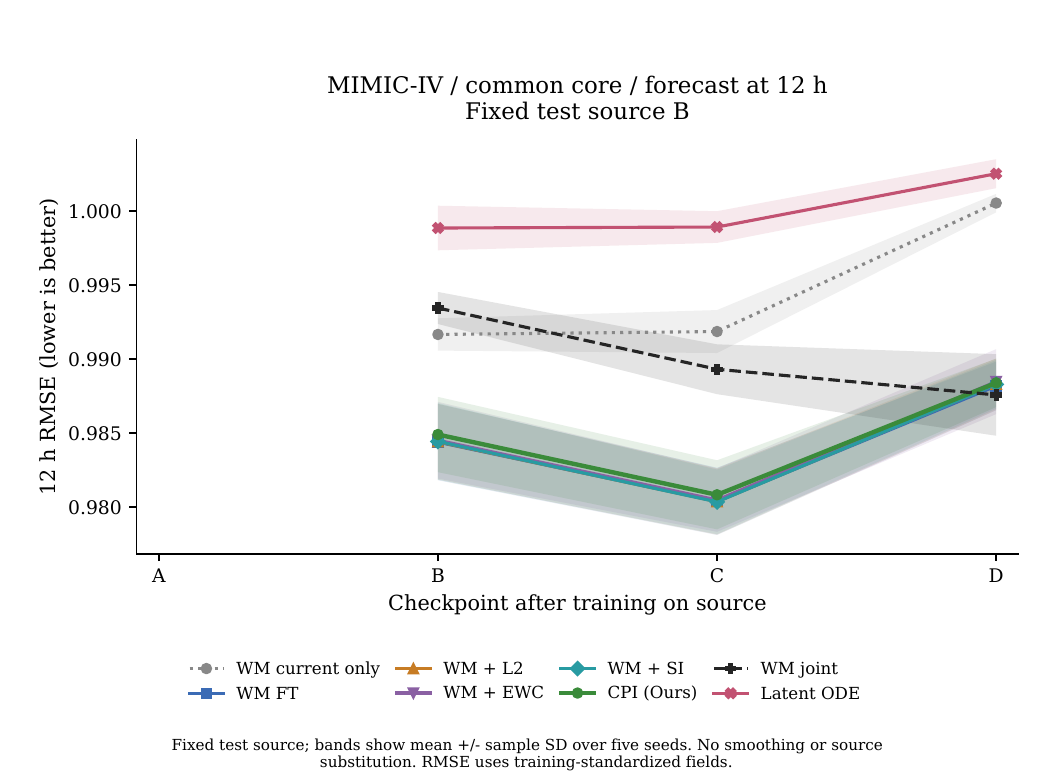}

\caption{MIMIC-IV / common core / forecast at 12 h; MIMIC-IV / common core / forecast at 12 h. Uncertainty definitions appear within each panel.}

\end{figure}

\begin{figure}[!ht]\centering

\includegraphics[width=0.49\textwidth]{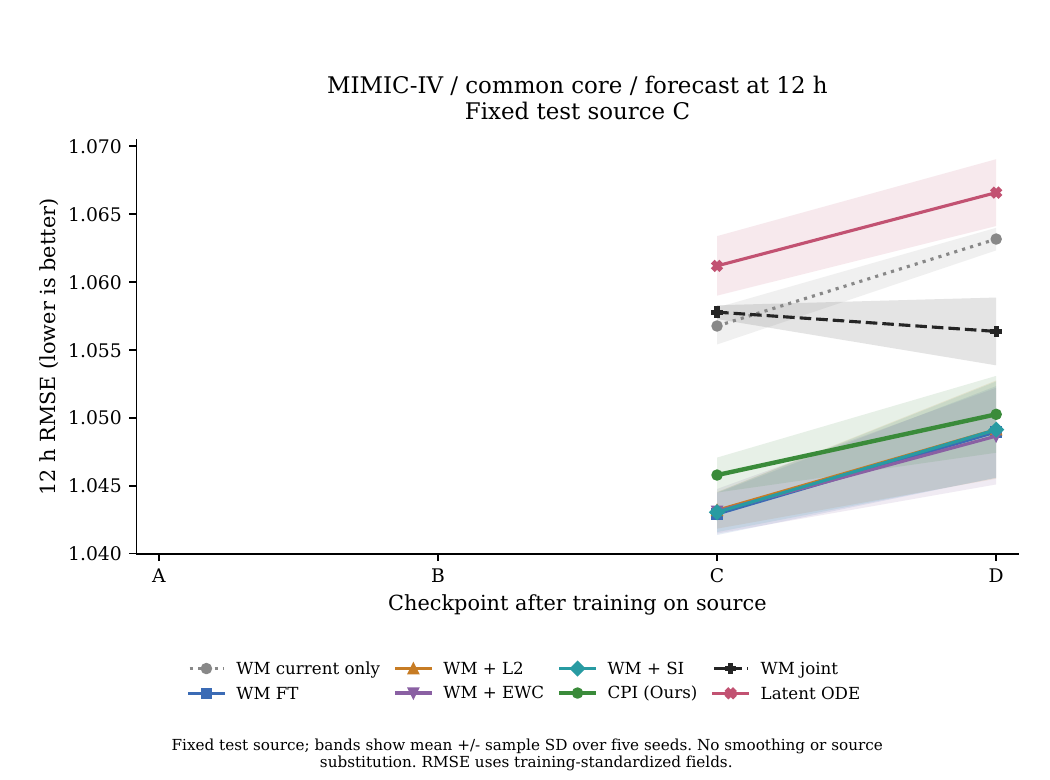}\hfill\includegraphics[width=0.49\textwidth]{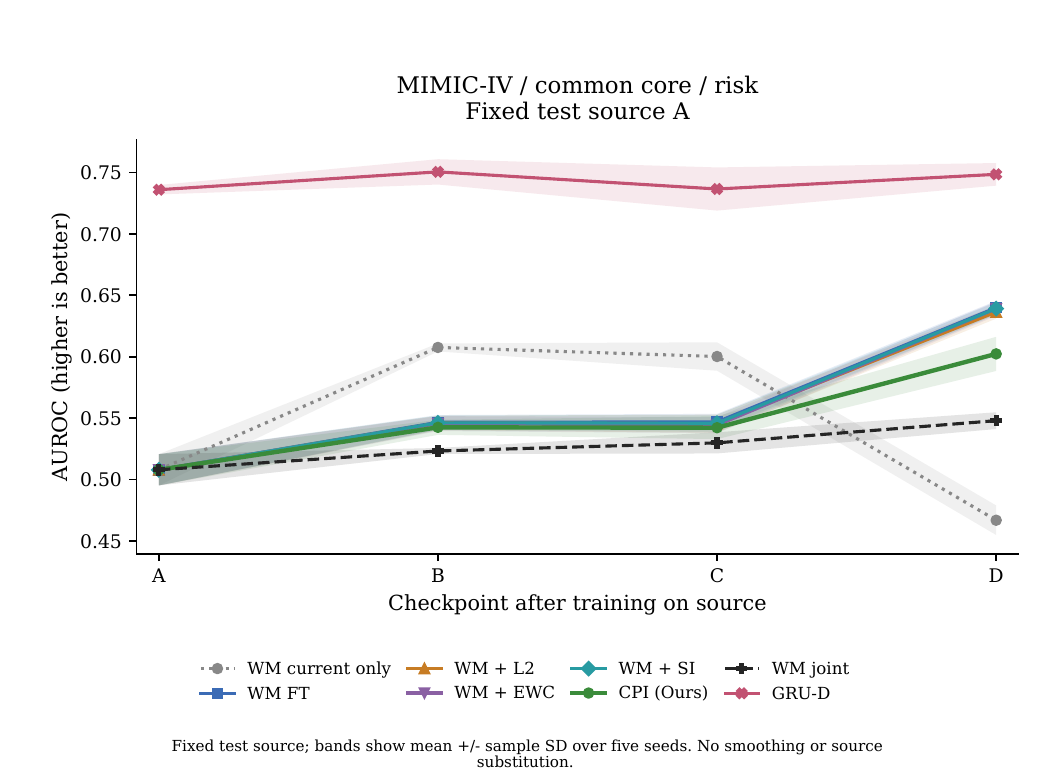}

\caption{MIMIC-IV / common core / forecast at 12 h; MIMIC-IV / common core / risk. Uncertainty definitions appear within each panel.}

\end{figure}

\clearpage

\begin{figure}[!ht]\centering

\includegraphics[width=0.49\textwidth]{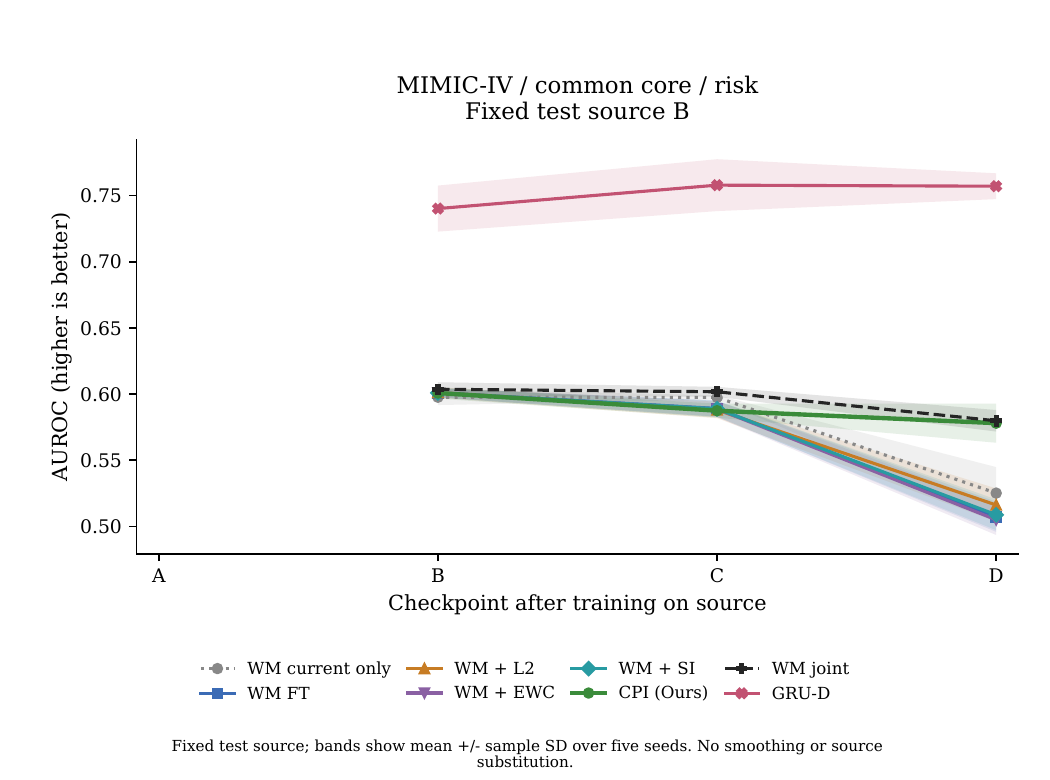}\hfill\includegraphics[width=0.49\textwidth]{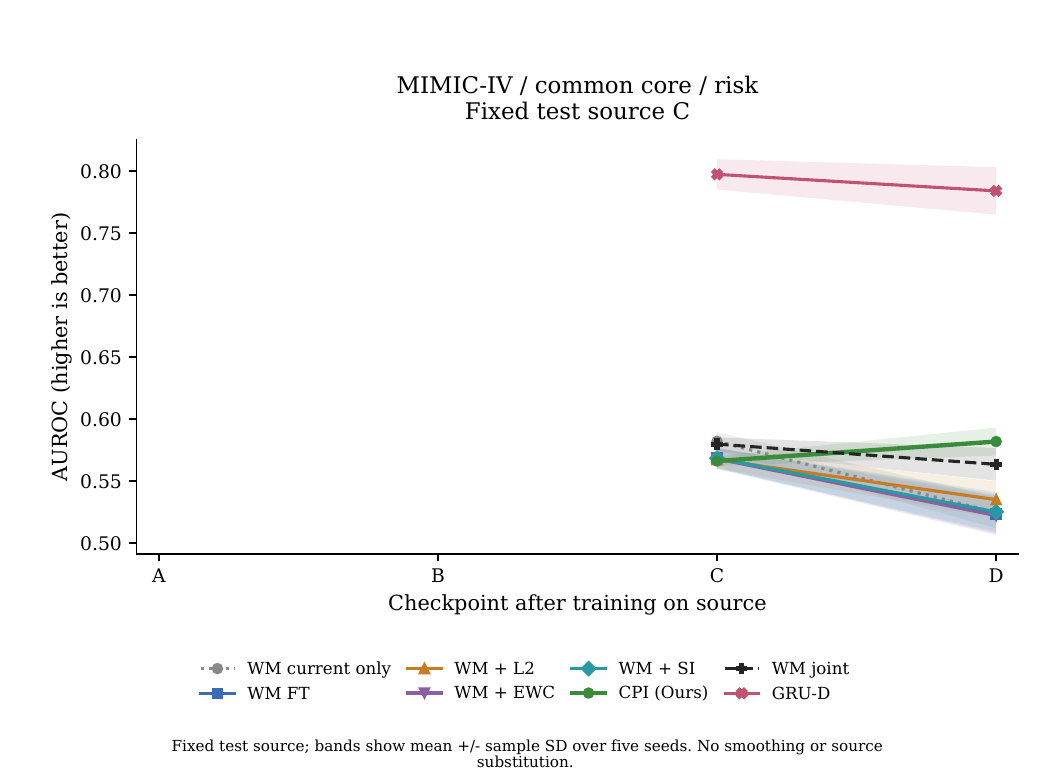}

\caption{MIMIC-IV / common core / risk; MIMIC-IV / common core / risk. Uncertainty definitions appear within each panel.}

\end{figure}

\begin{figure}[!ht]\centering

\includegraphics[width=0.49\textwidth]{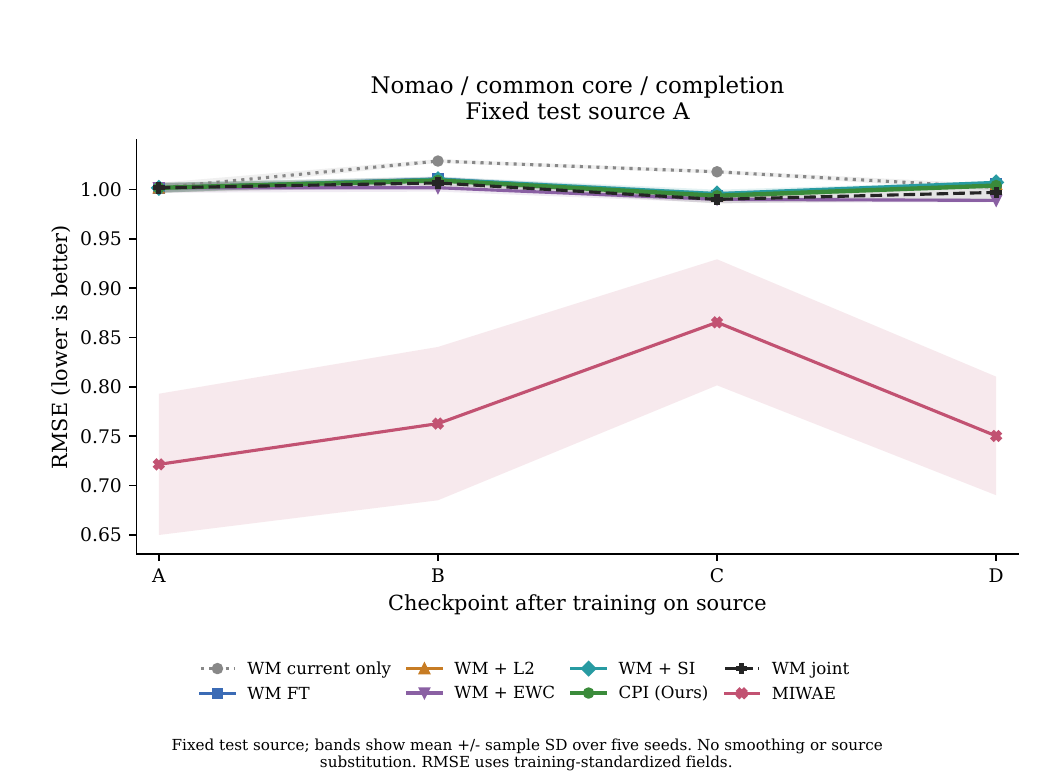}\hfill\includegraphics[width=0.49\textwidth]{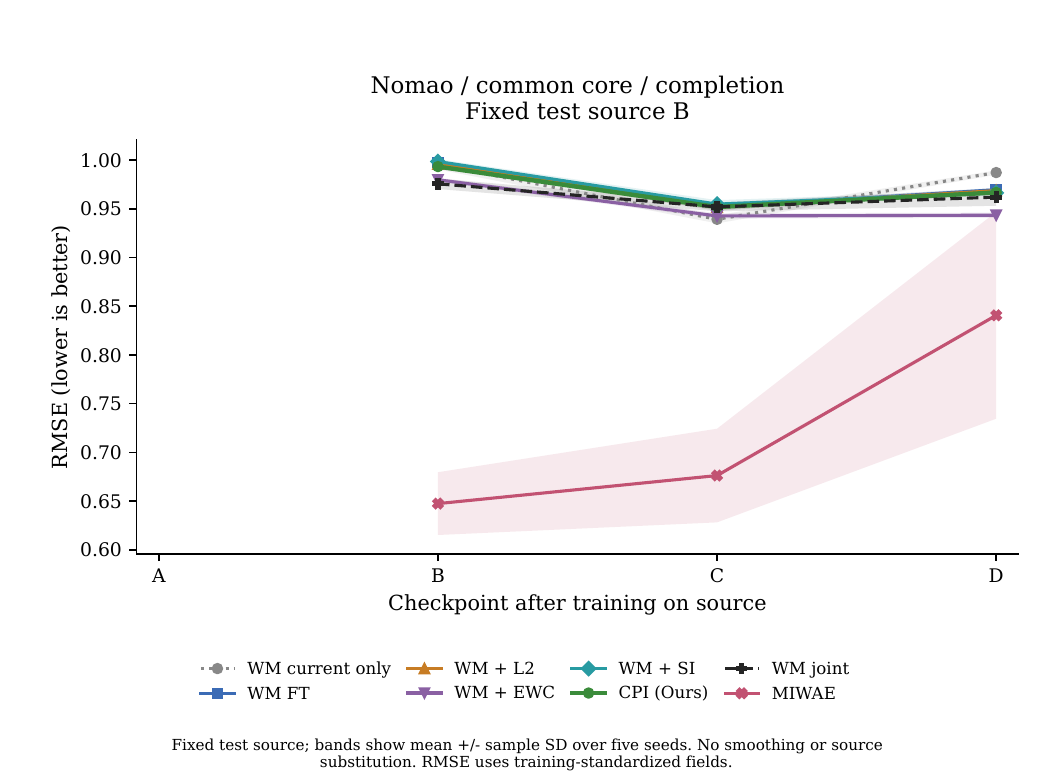}

\caption{Nomao / common core / completion; Nomao / common core / completion. Uncertainty definitions appear within each panel.}

\end{figure}

\clearpage

\begin{figure}[!ht]\centering

\includegraphics[width=0.49\textwidth]{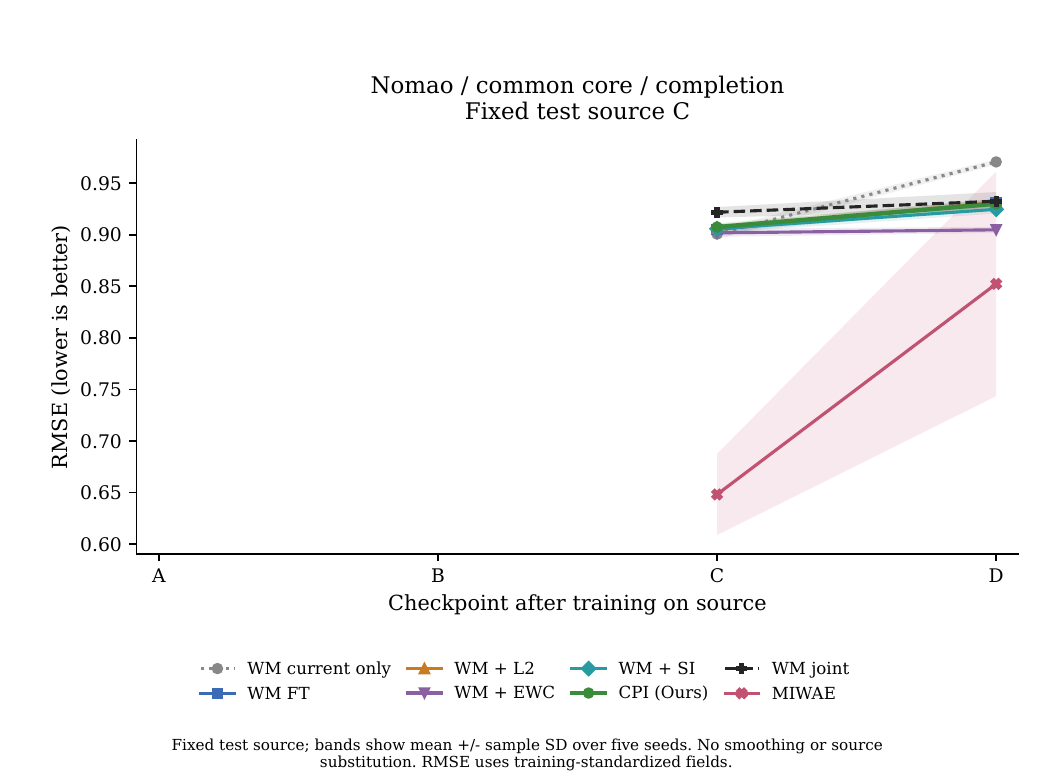}\hfill\includegraphics[width=0.49\textwidth]{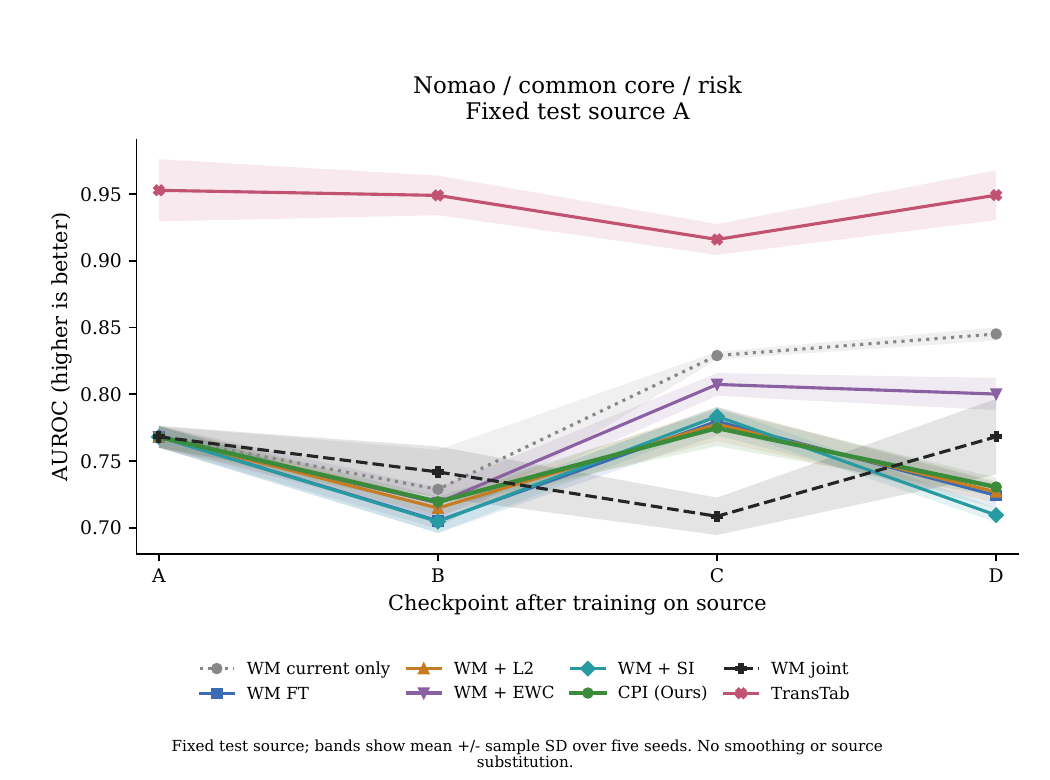}

\caption{Nomao / common core / completion; Nomao / common core / risk. Uncertainty definitions appear within each panel.}

\end{figure}

\begin{figure}[!ht]\centering

\includegraphics[width=0.49\textwidth]{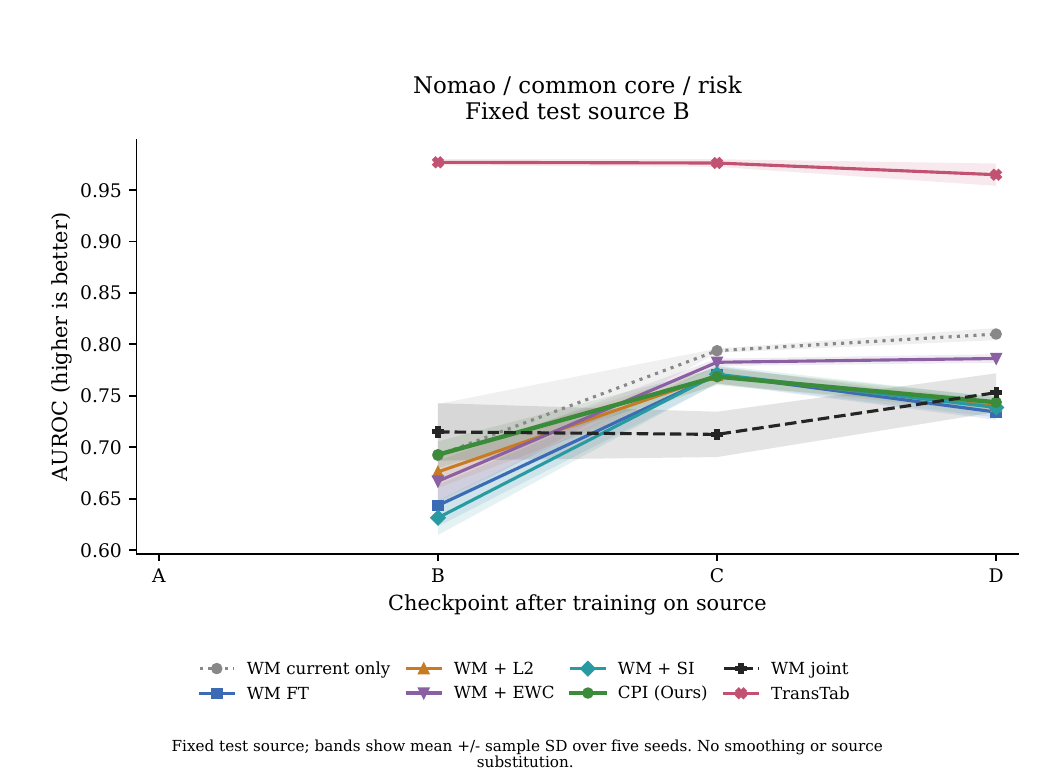}\hfill\includegraphics[width=0.49\textwidth]{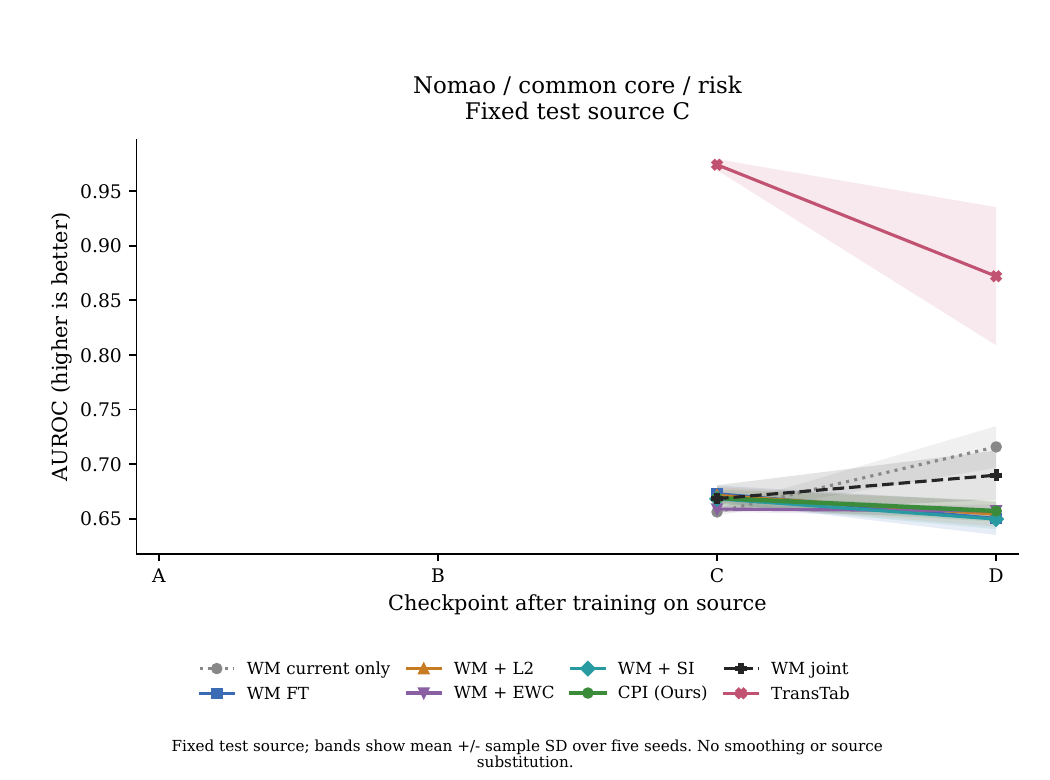}

\caption{Nomao / common core / risk; Nomao / common core / risk. Uncertainty definitions appear within each panel.}

\end{figure}

\clearpage

\begin{figure}[!ht]\centering

\includegraphics[width=0.49\textwidth]{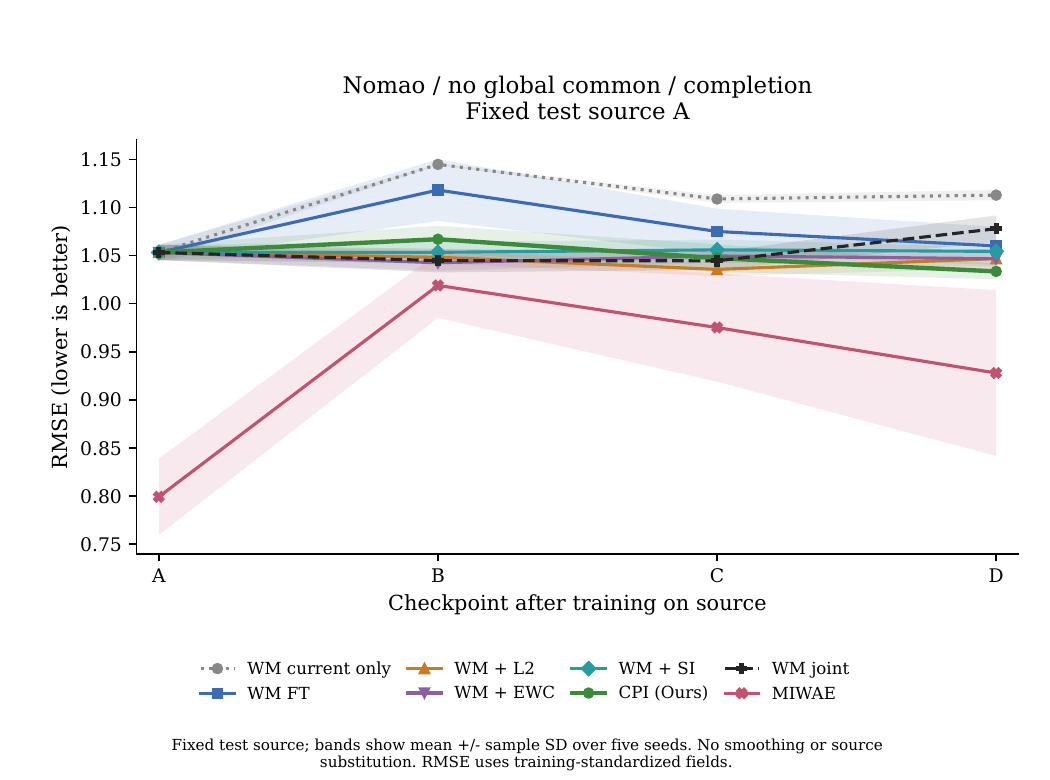}\hfill\includegraphics[width=0.49\textwidth]{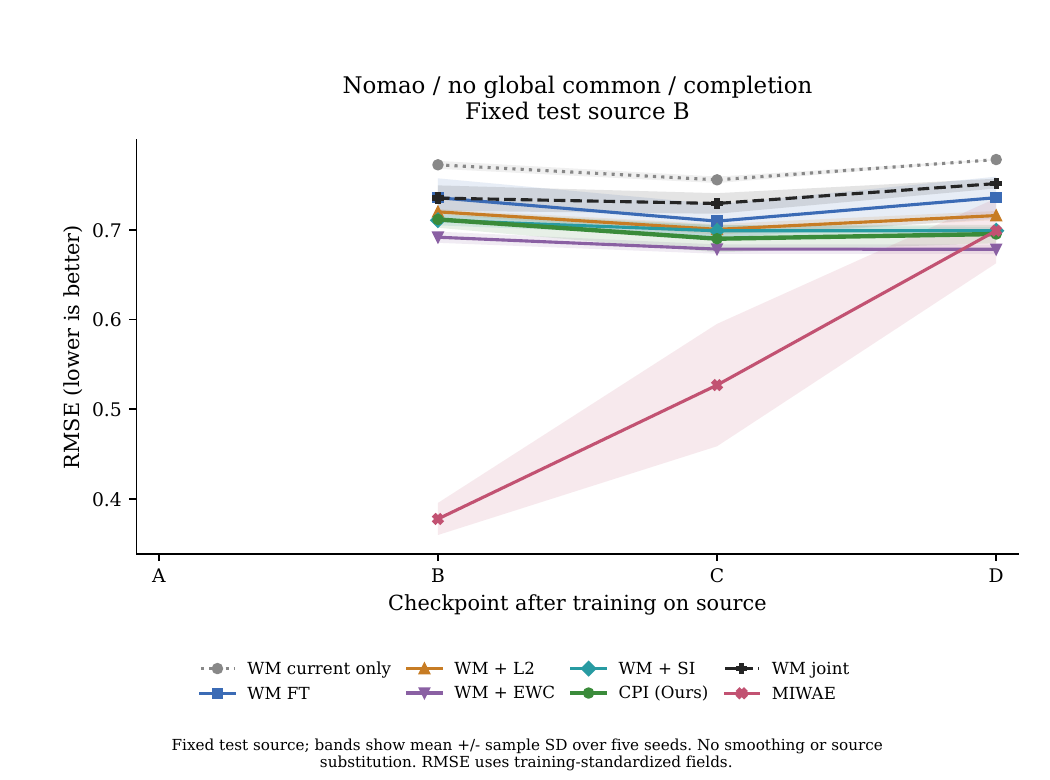}

\caption{Nomao / no global common / completion; Nomao / no global common / completion. Uncertainty definitions appear within each panel.}

\end{figure}

\begin{figure}[!ht]\centering

\includegraphics[width=0.49\textwidth]{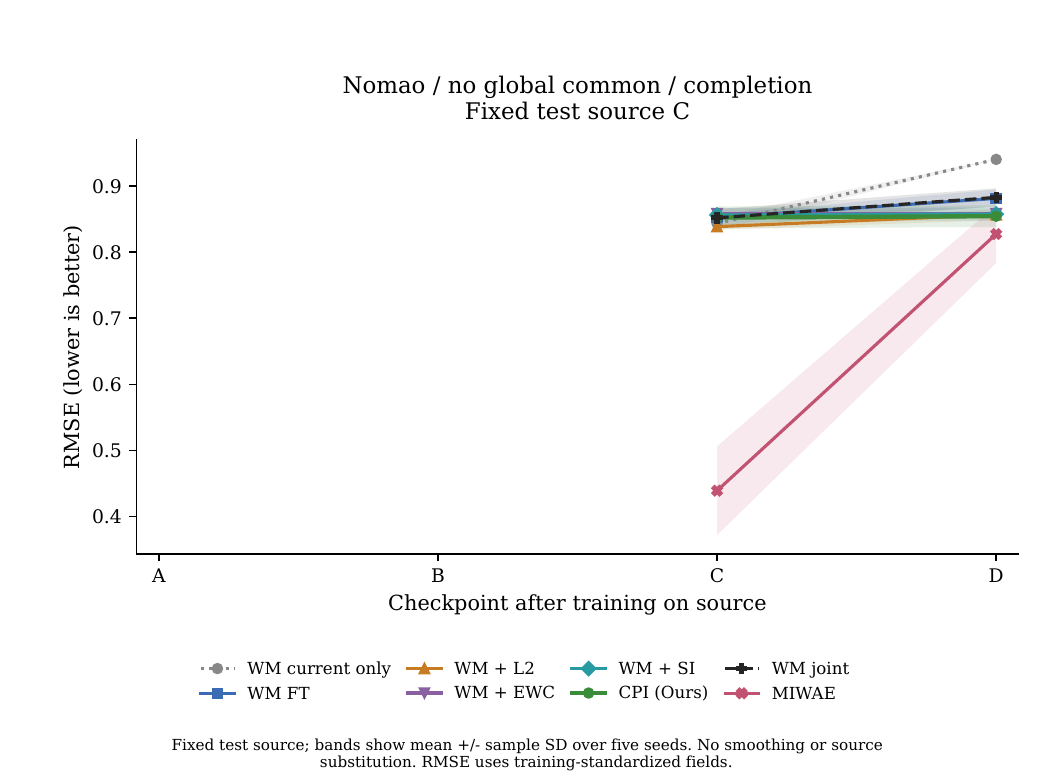}\hfill\includegraphics[width=0.49\textwidth]{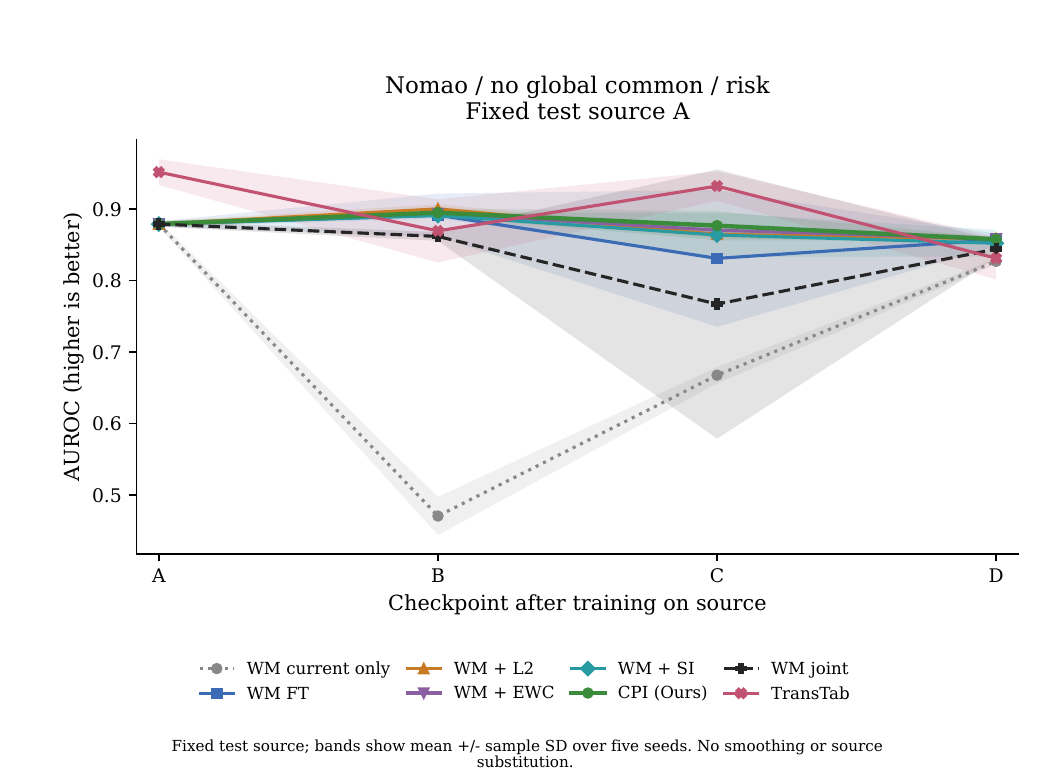}

\caption{Nomao / no global common / completion; Nomao / no global common / risk. Uncertainty definitions appear within each panel.}

\end{figure}

\clearpage

\begin{figure}[!ht]\centering

\includegraphics[width=0.49\textwidth]{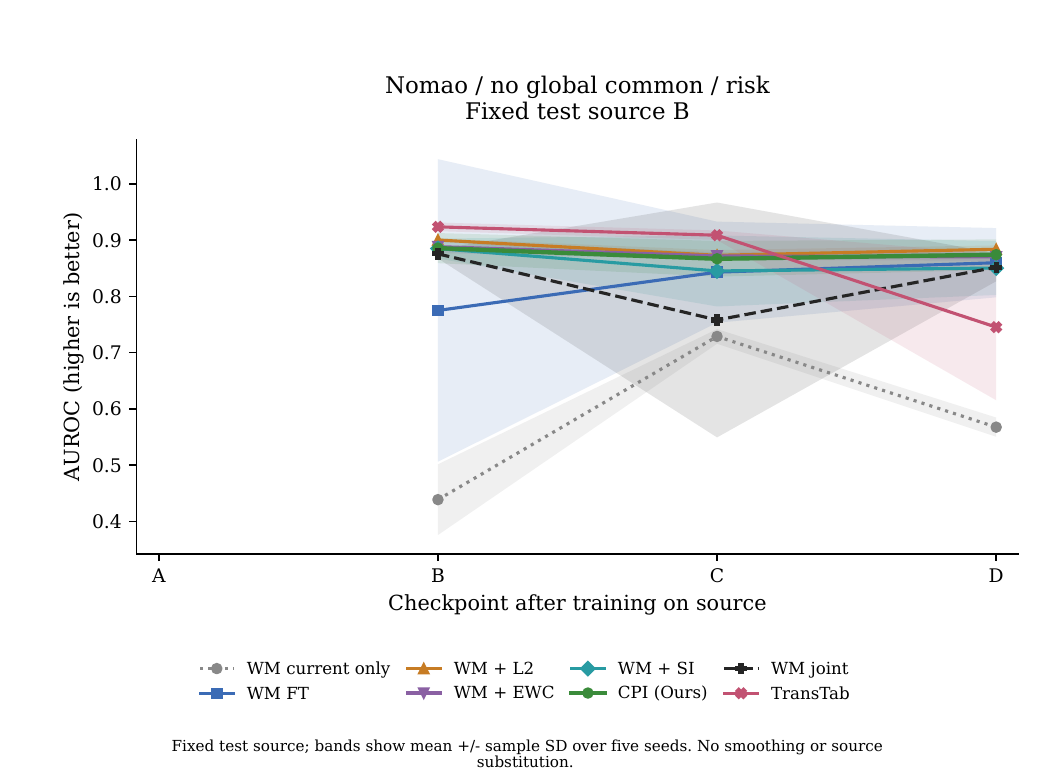}\hfill\includegraphics[width=0.49\textwidth]{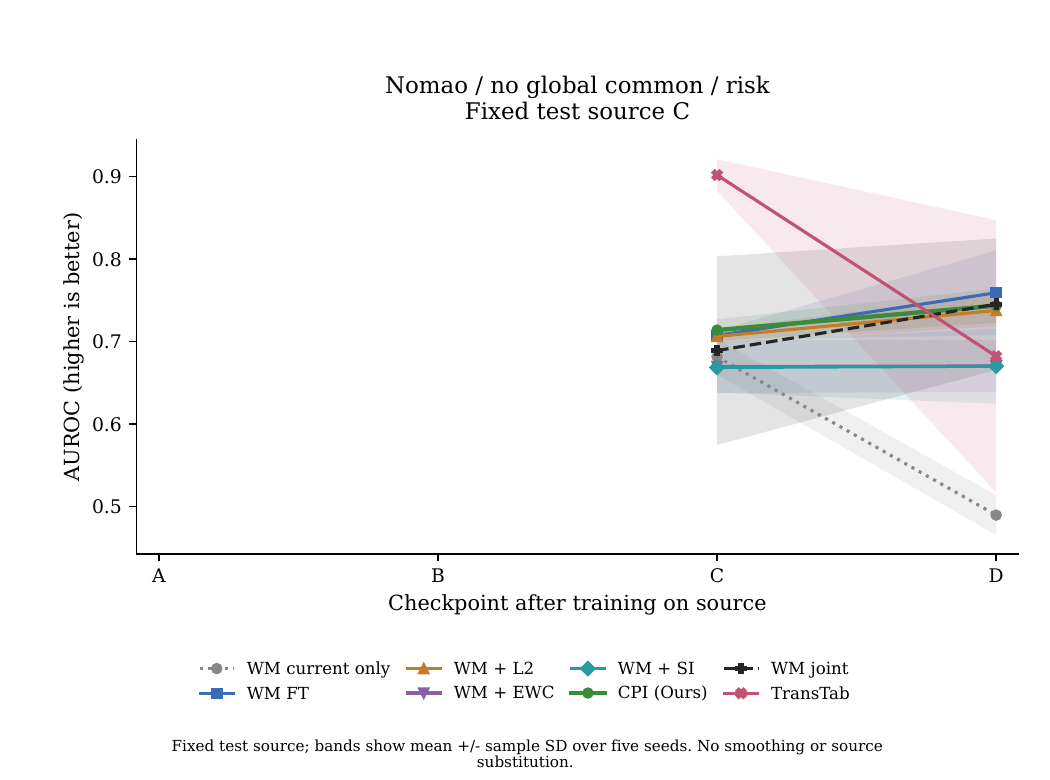}

\caption{Nomao / no global common / risk; Nomao / no global common / risk. Uncertainty definitions appear within each panel.}

\end{figure}

\clearpage

\subsection{Checkpoint Matrices}

\begin{figure}[!ht]\centering

\includegraphics[width=0.49\textwidth]{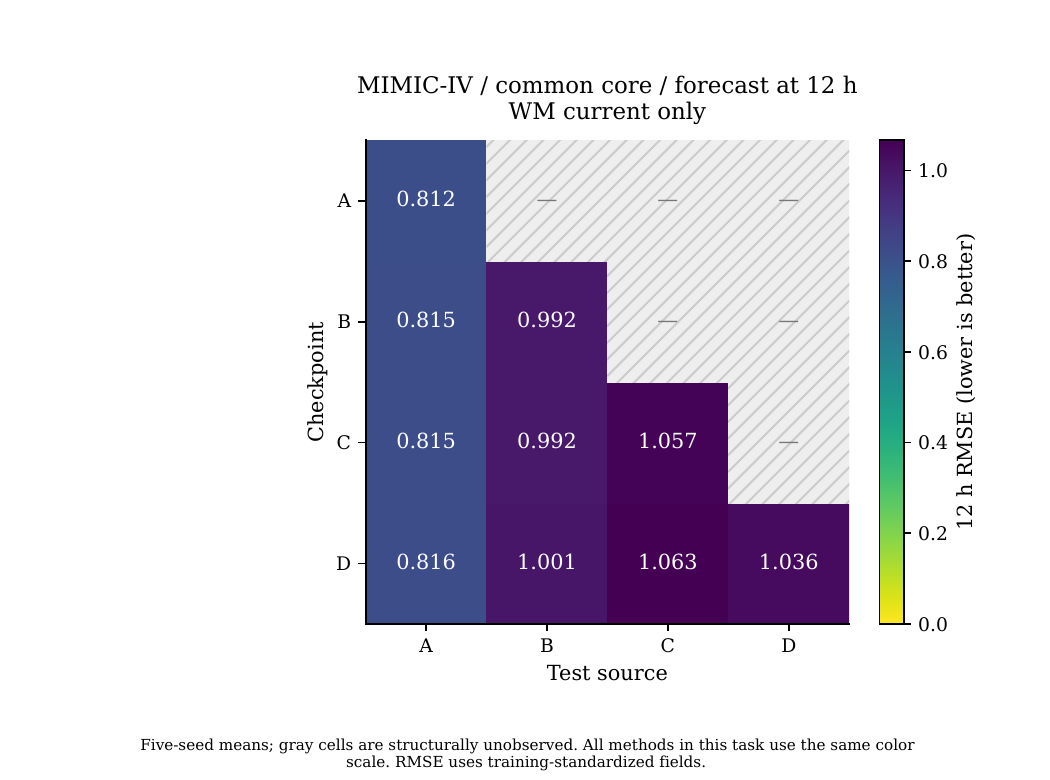}\hfill\includegraphics[width=0.49\textwidth]{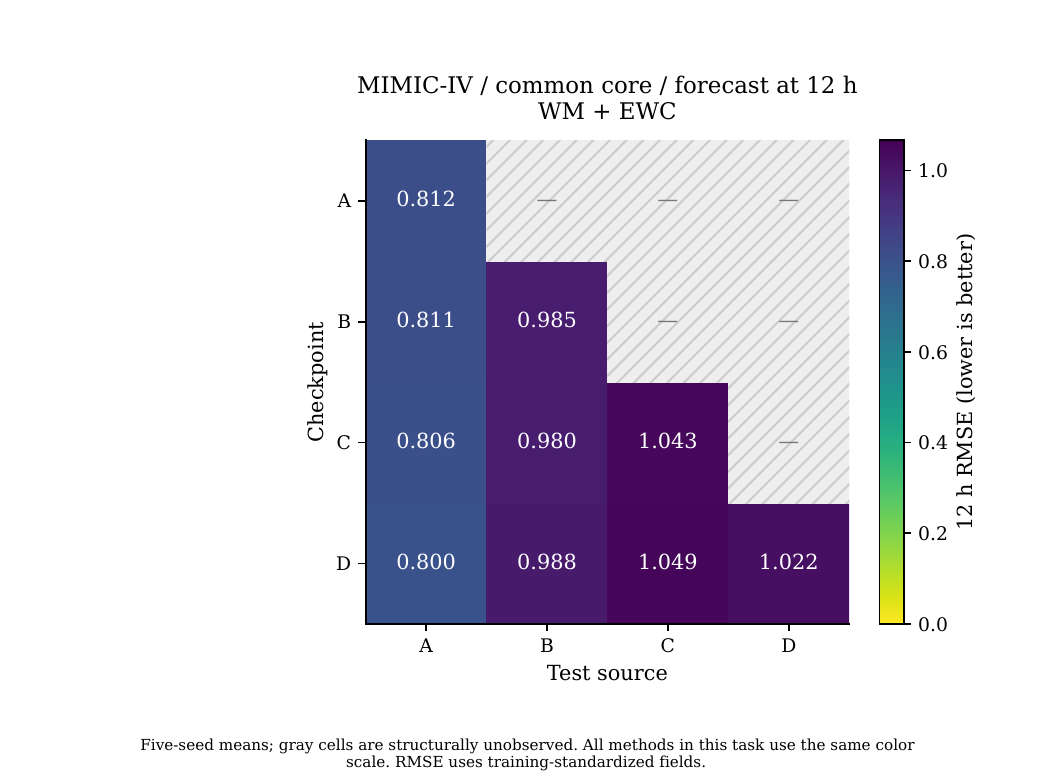}

\caption{MIMIC-IV / common core / forecast at 12 h; MIMIC-IV / common core / forecast at 12 h. Uncertainty definitions appear within each panel.}

\end{figure}

\begin{figure}[!ht]\centering

\includegraphics[width=0.49\textwidth]{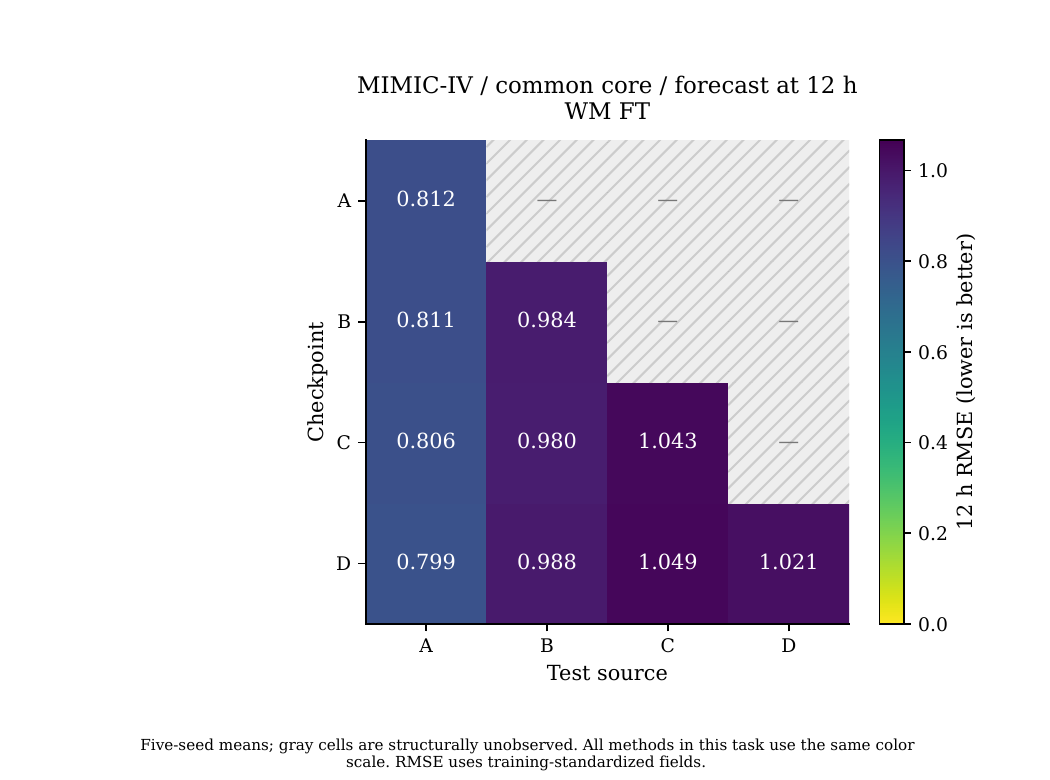}\hfill\includegraphics[width=0.49\textwidth]{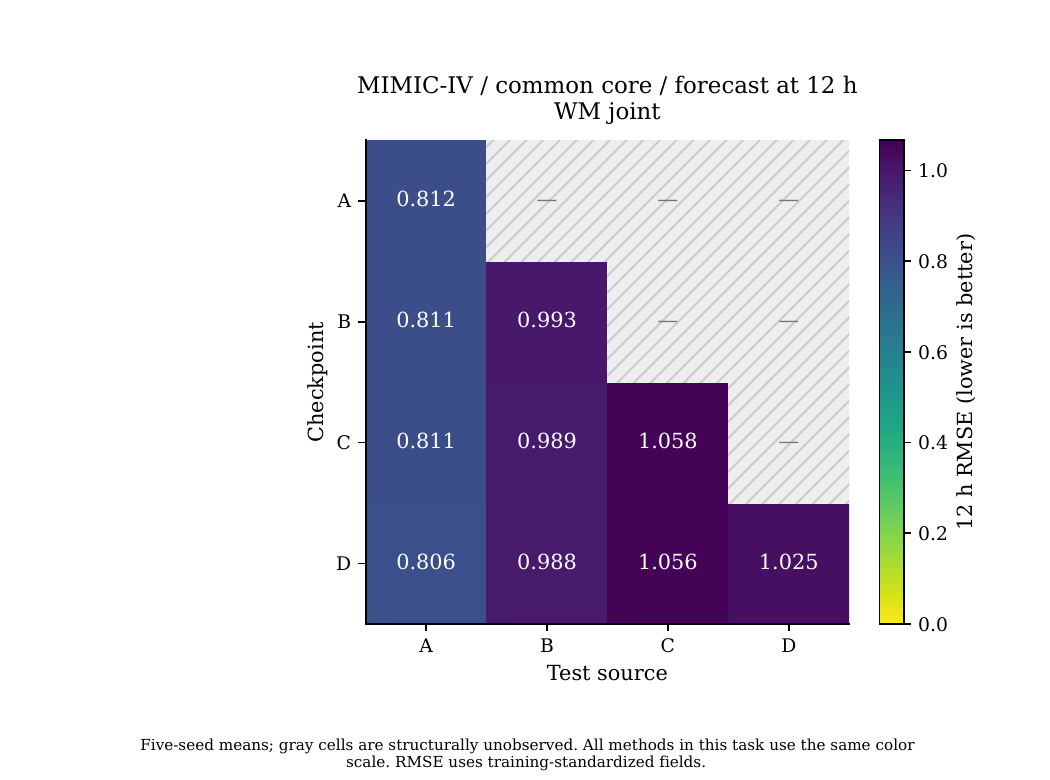}

\caption{MIMIC-IV / common core / forecast at 12 h; MIMIC-IV / common core / forecast at 12 h. Uncertainty definitions appear within each panel.}

\end{figure}

\clearpage

\begin{figure}[!ht]\centering

\includegraphics[width=0.49\textwidth]{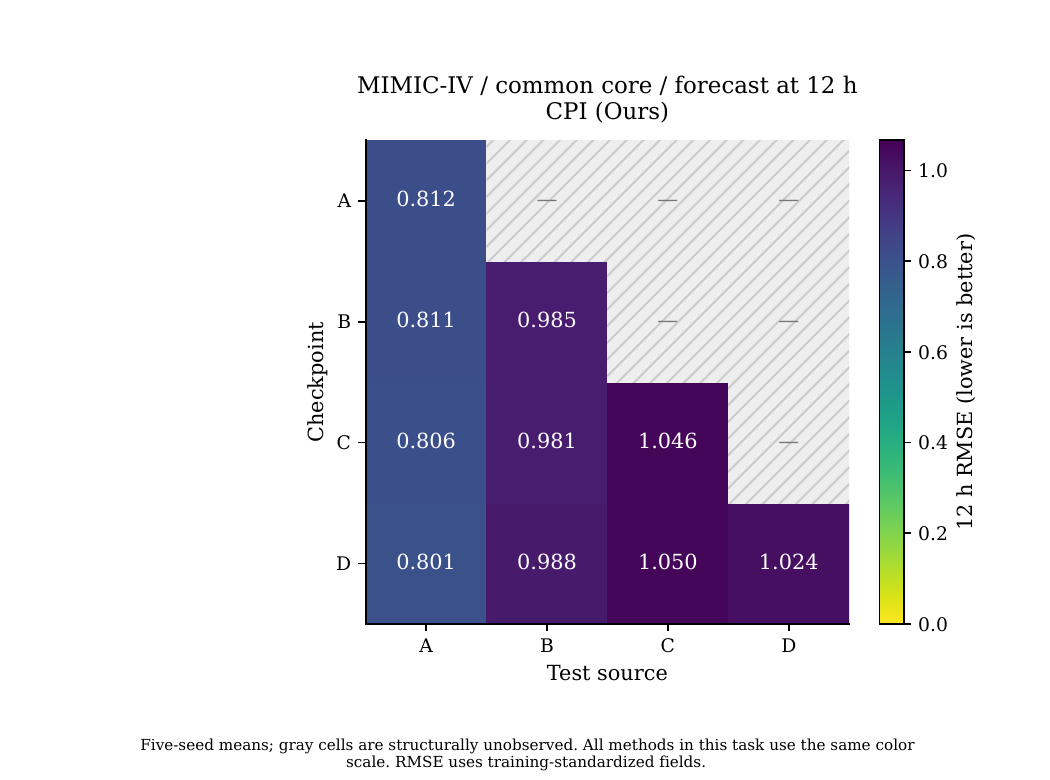}\hfill\includegraphics[width=0.49\textwidth]{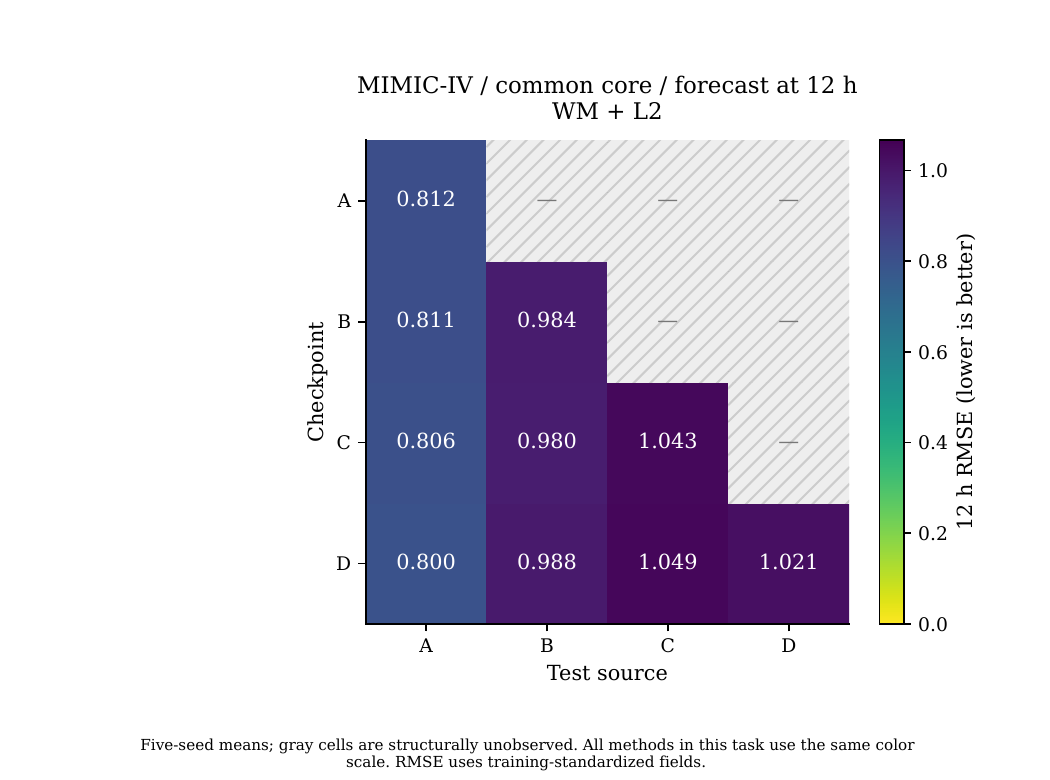}

\caption{MIMIC-IV / common core / forecast at 12 h; MIMIC-IV / common core / forecast at 12 h. Uncertainty definitions appear within each panel.}

\end{figure}

\begin{figure}[!ht]\centering

\includegraphics[width=0.49\textwidth]{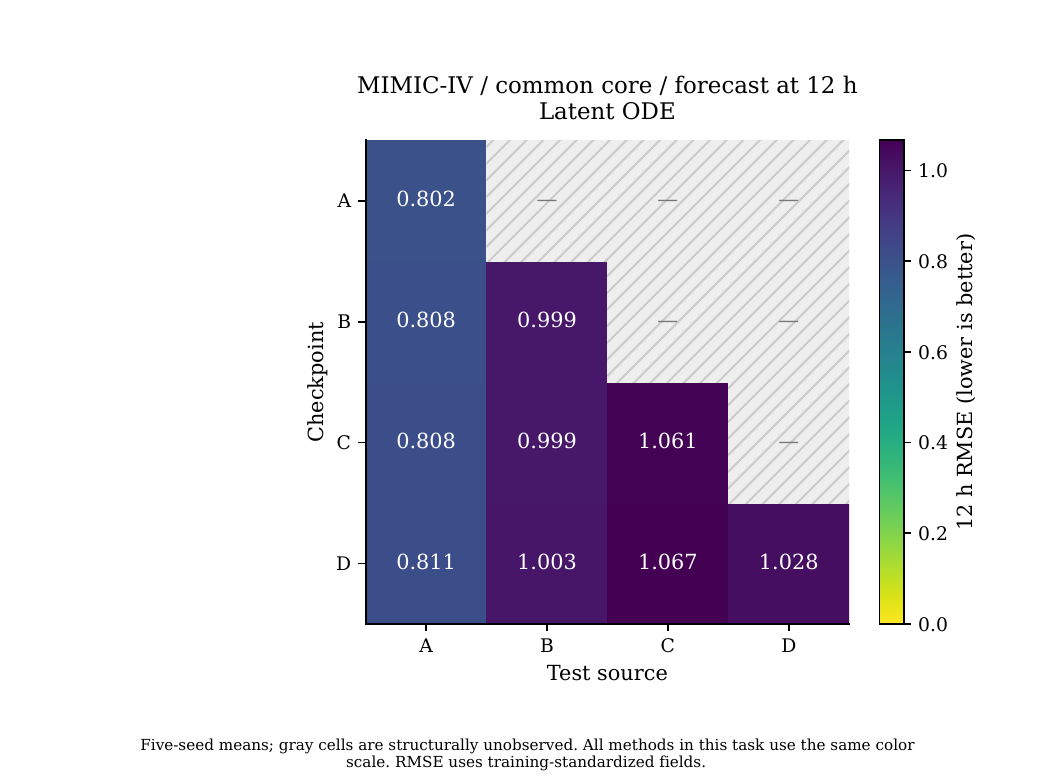}\hfill\includegraphics[width=0.49\textwidth]{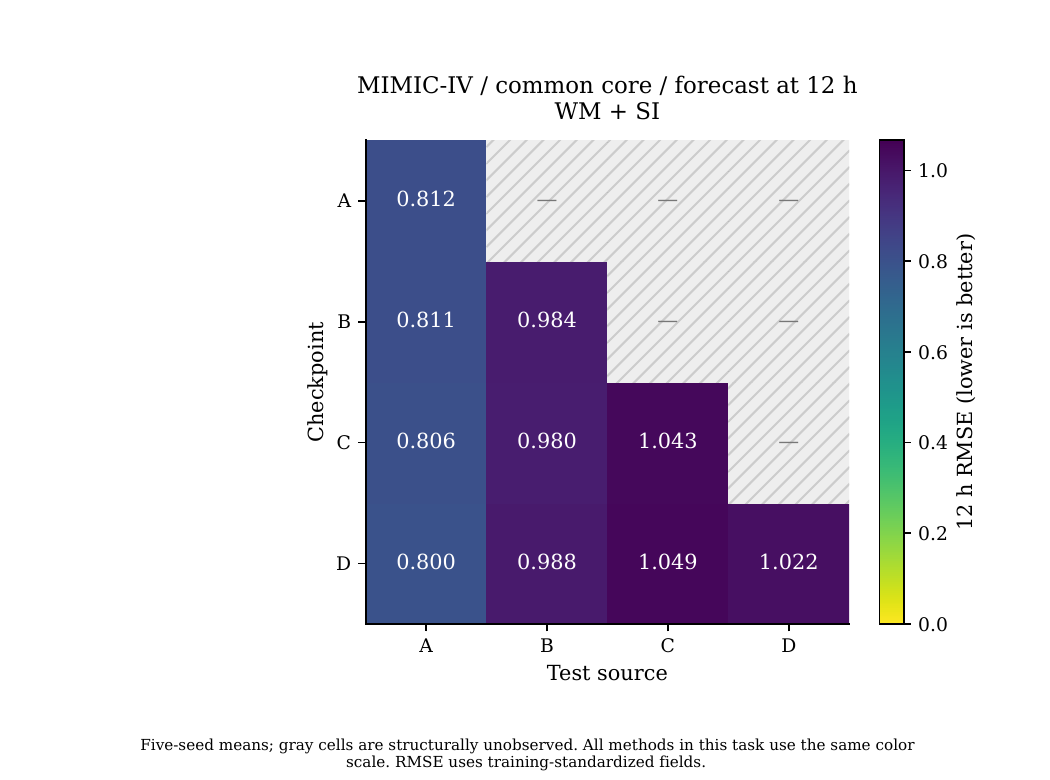}

\caption{MIMIC-IV / common core / forecast at 12 h; MIMIC-IV / common core / forecast at 12 h. Uncertainty definitions appear within each panel.}

\end{figure}

\clearpage

\begin{figure}[!ht]\centering

\includegraphics[width=0.49\textwidth]{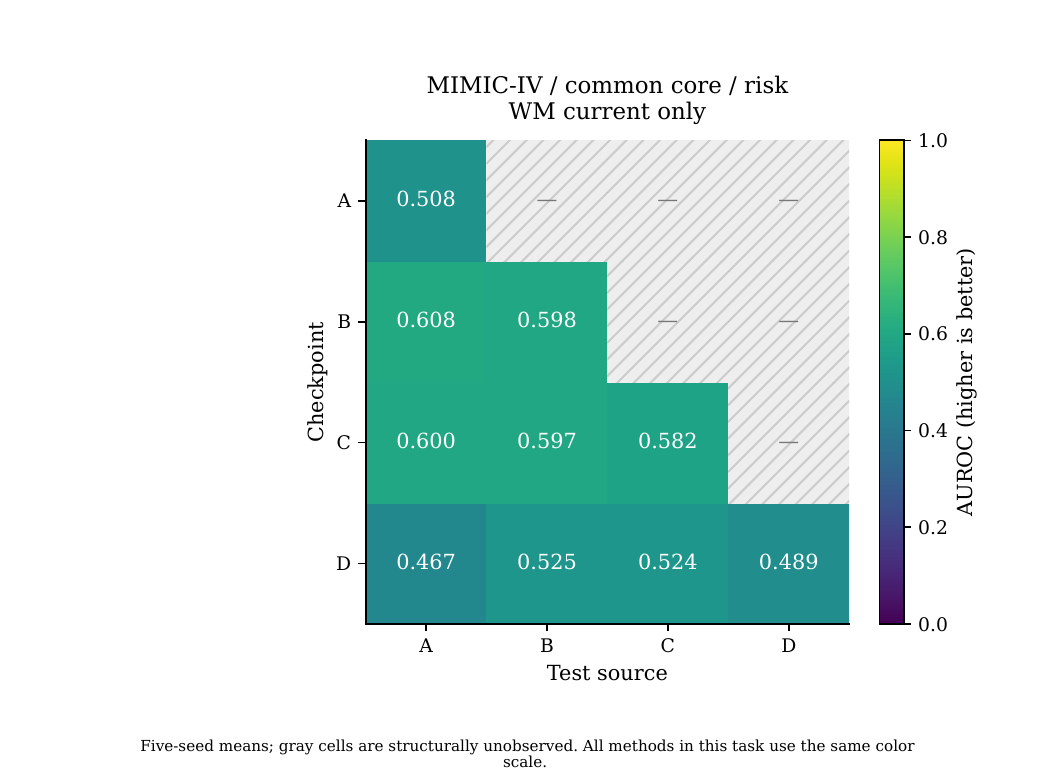}\hfill\includegraphics[width=0.49\textwidth]{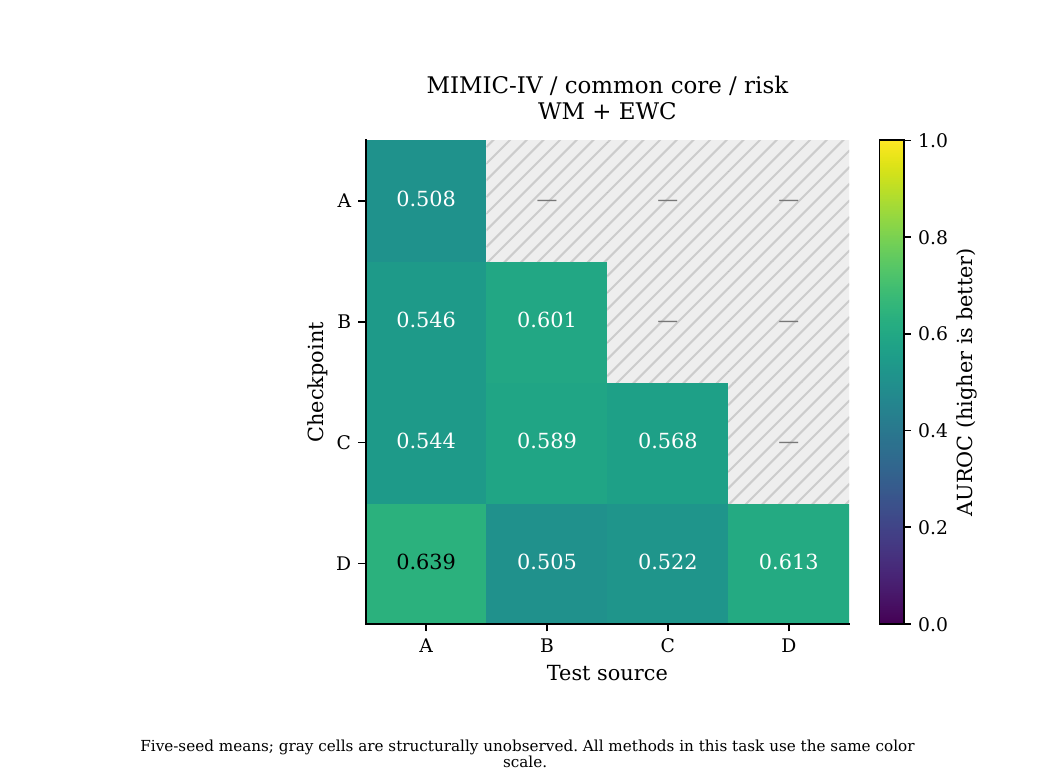}

\caption{MIMIC-IV / common core / risk; MIMIC-IV / common core / risk. Uncertainty definitions appear within each panel.}

\end{figure}

\begin{figure}[!ht]\centering

\includegraphics[width=0.49\textwidth]{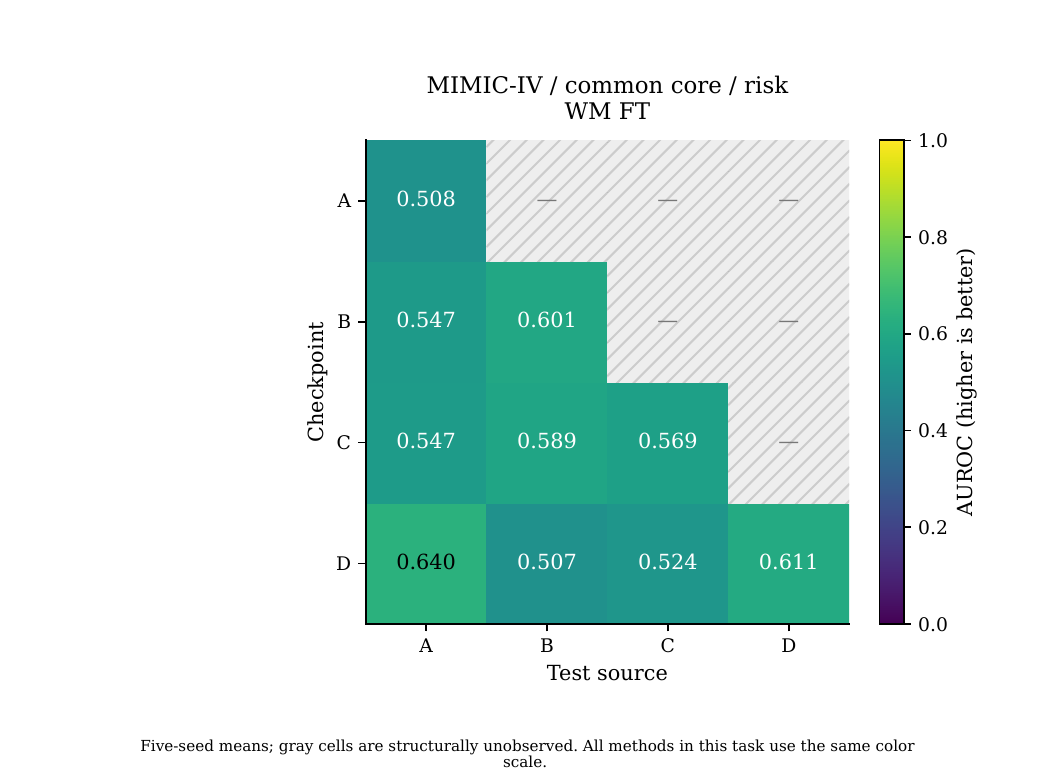}\hfill\includegraphics[width=0.49\textwidth]{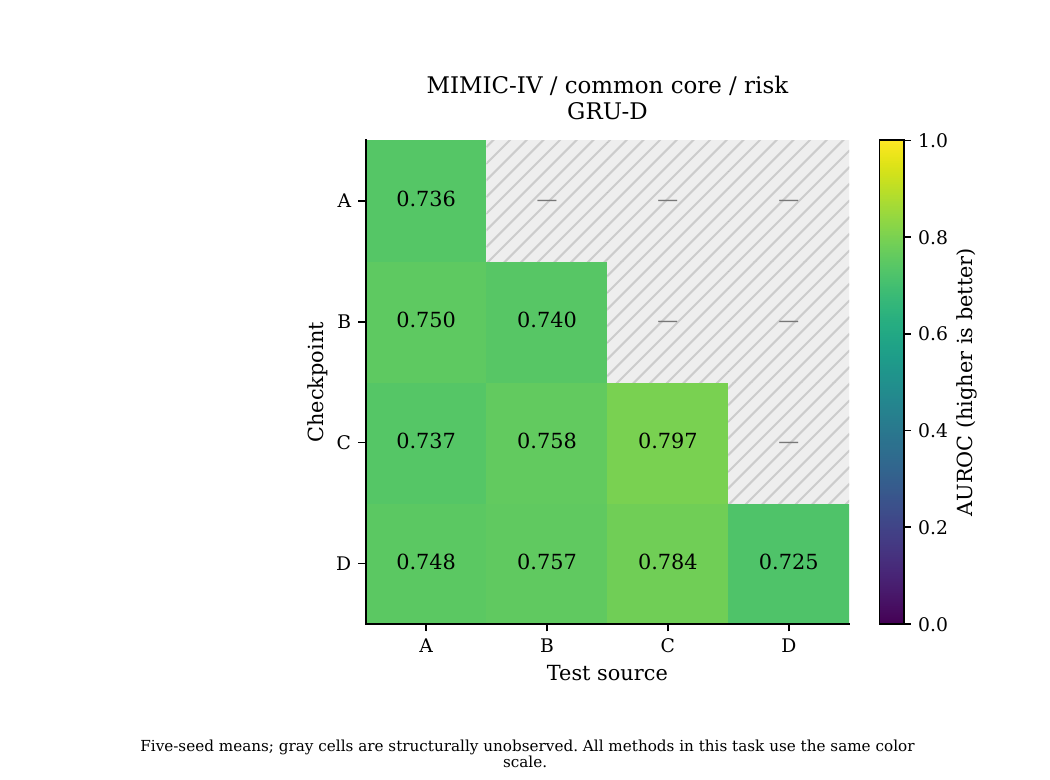}

\caption{MIMIC-IV / common core / risk; MIMIC-IV / common core / risk. Uncertainty definitions appear within each panel.}

\end{figure}

\clearpage

\begin{figure}[!ht]\centering

\includegraphics[width=0.49\textwidth]{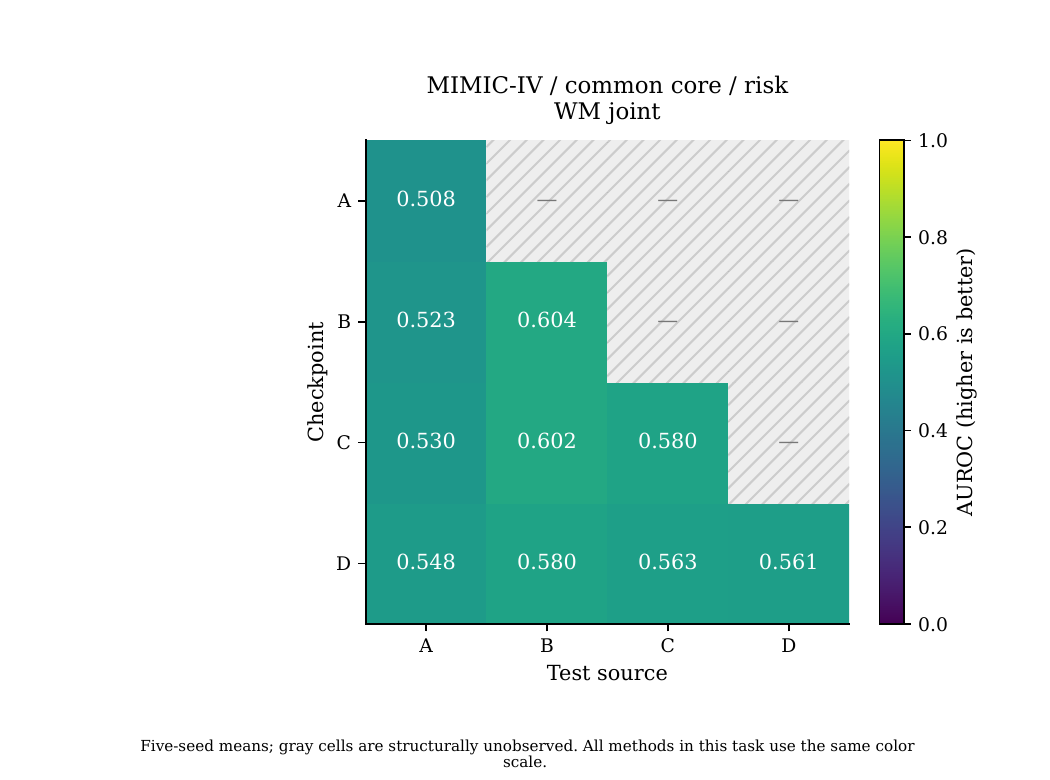}\hfill\includegraphics[width=0.49\textwidth]{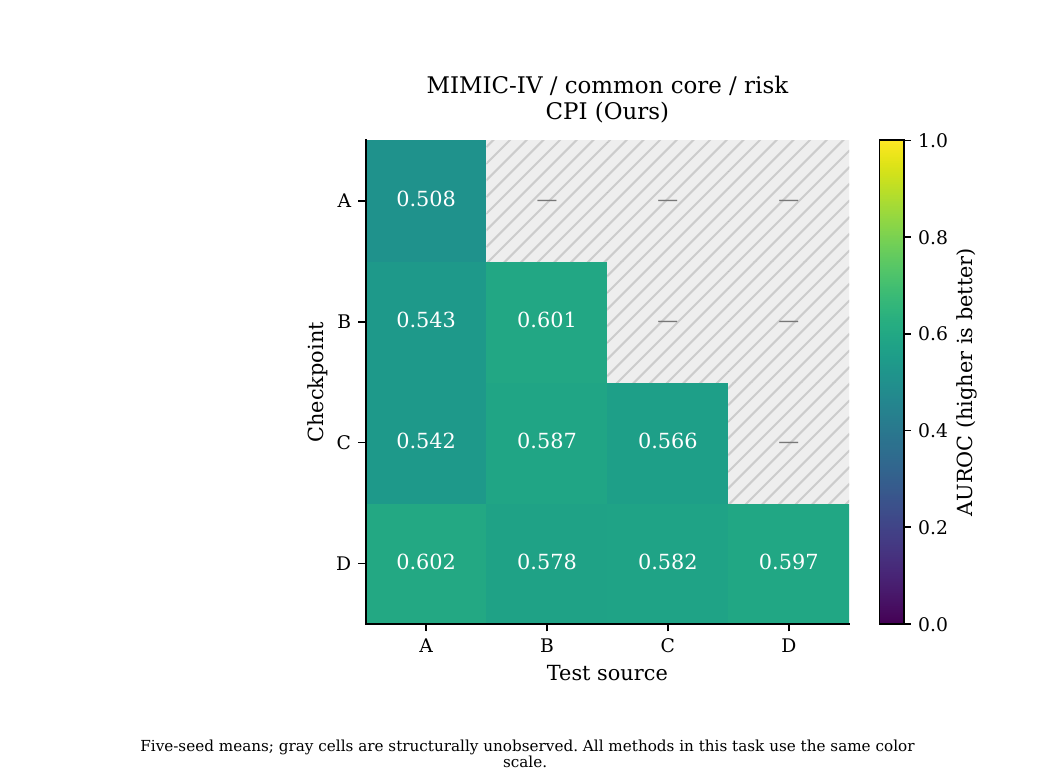}

\caption{MIMIC-IV / common core / risk; MIMIC-IV / common core / risk. Uncertainty definitions appear within each panel.}

\end{figure}

\begin{figure}[!ht]\centering

\includegraphics[width=0.49\textwidth]{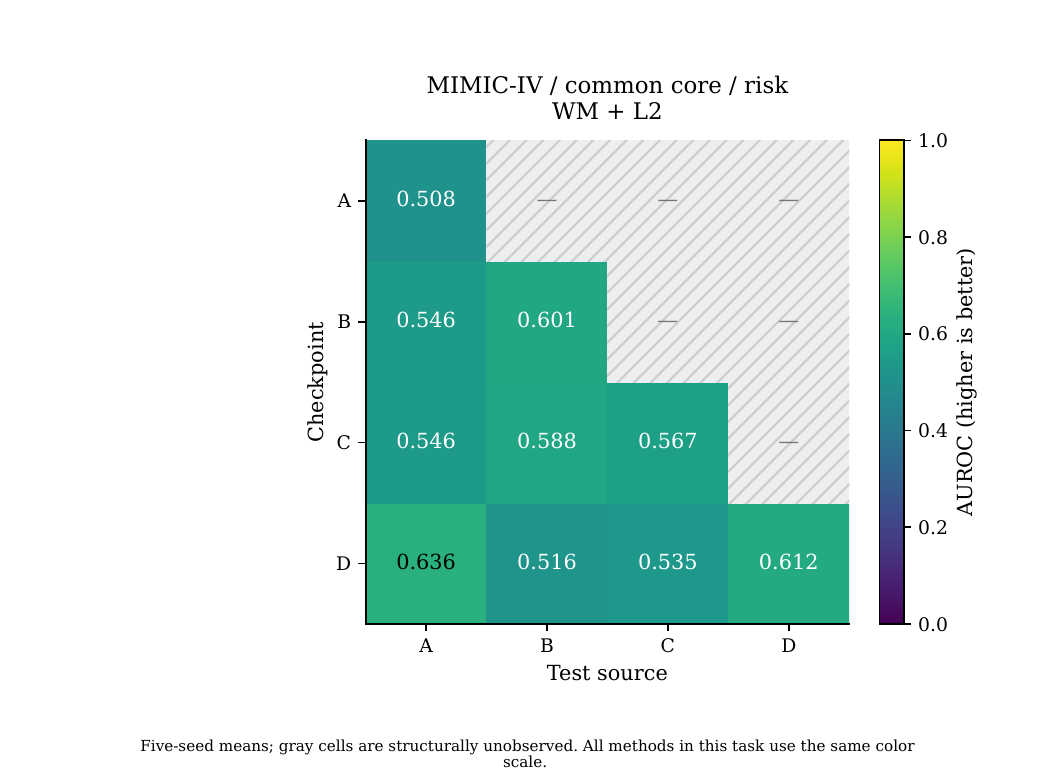}\hfill\includegraphics[width=0.49\textwidth]{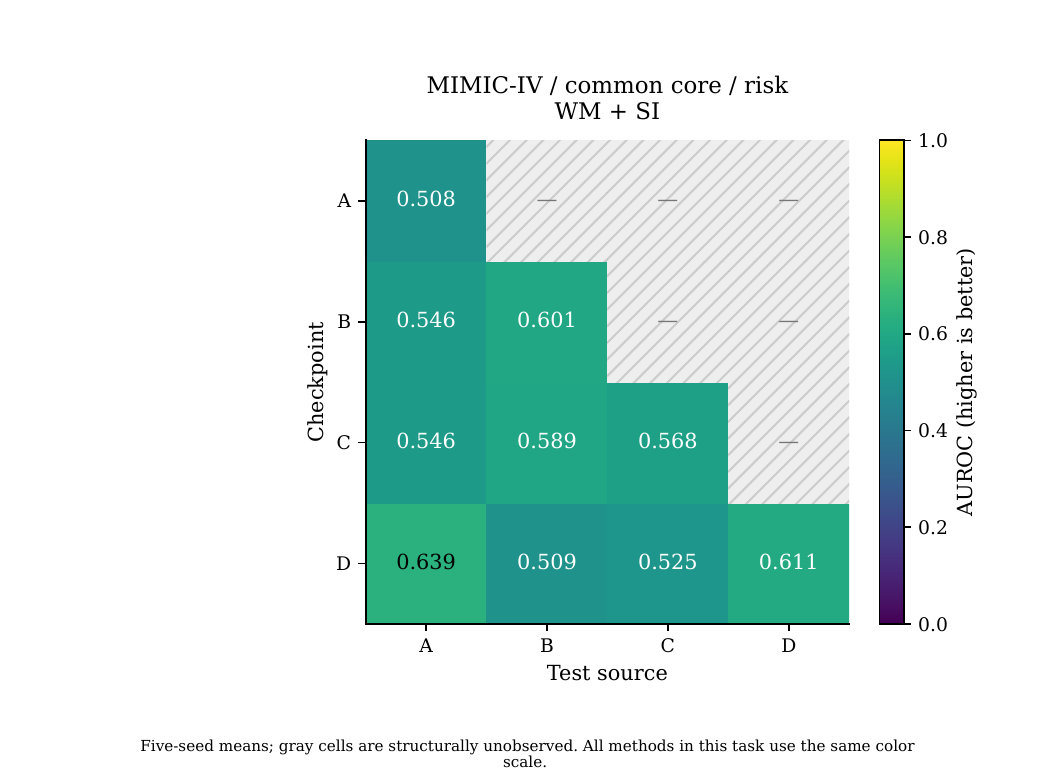}

\caption{MIMIC-IV / common core / risk; MIMIC-IV / common core / risk. Uncertainty definitions appear within each panel.}

\end{figure}

\clearpage

\begin{figure}[!ht]\centering

\includegraphics[width=0.49\textwidth]{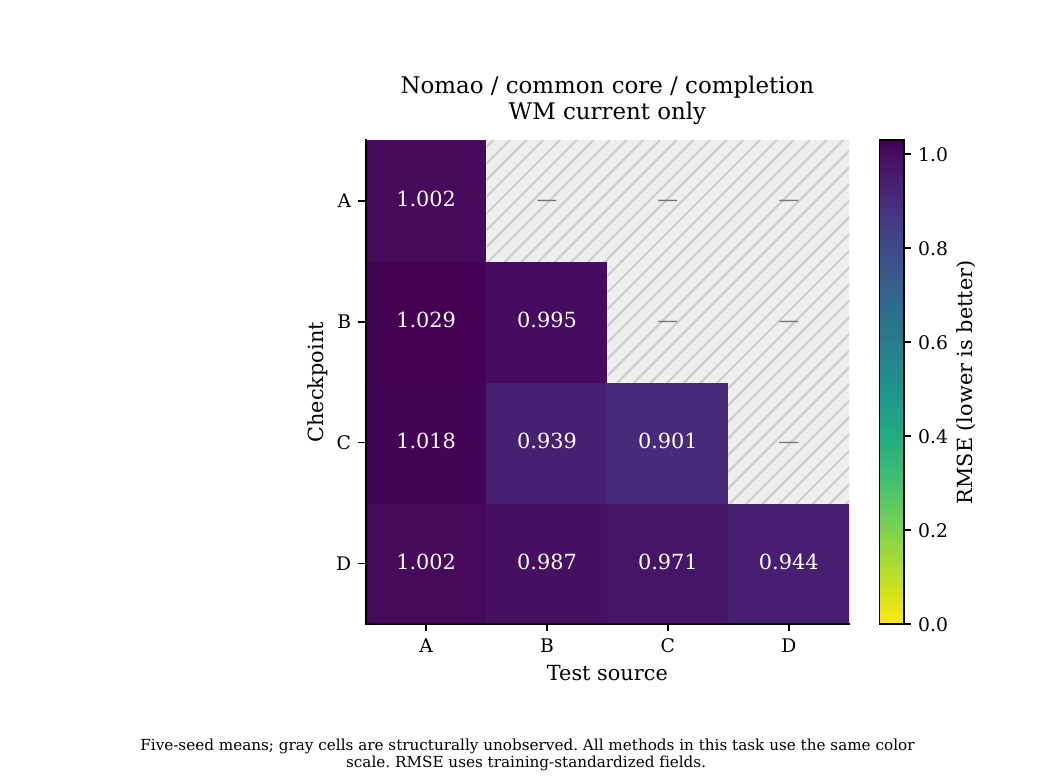}\hfill\includegraphics[width=0.49\textwidth]{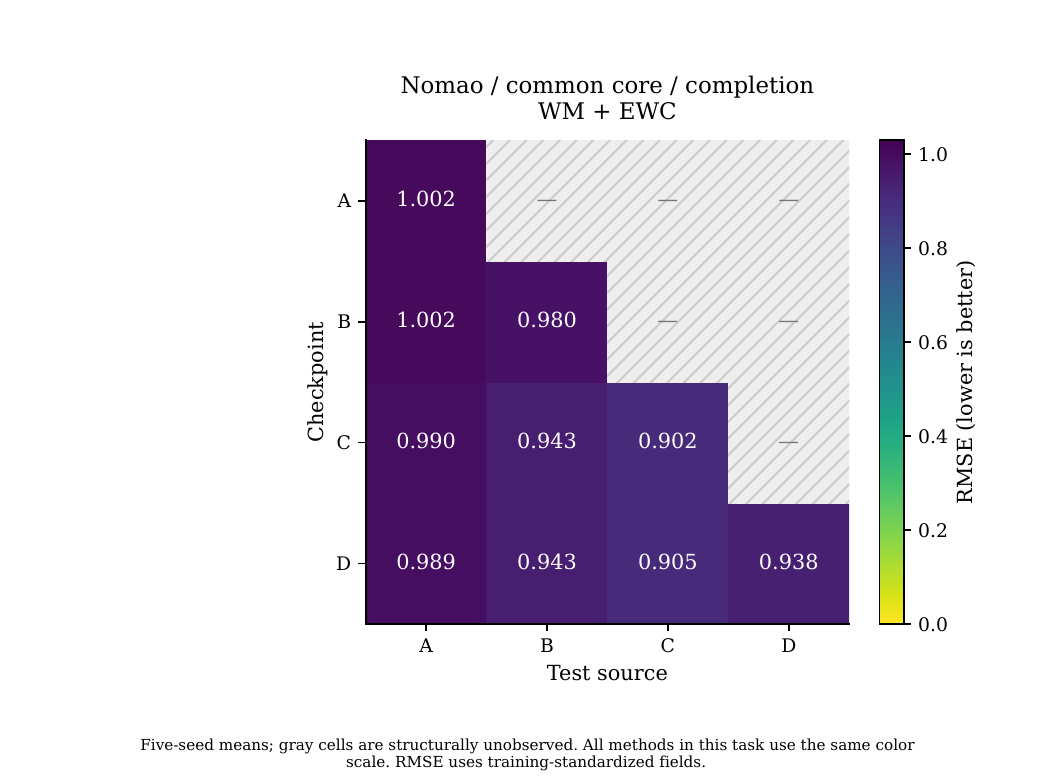}

\caption{Nomao / common core / completion; Nomao / common core / completion. Uncertainty definitions appear within each panel.}

\end{figure}

\begin{figure}[!ht]\centering

\includegraphics[width=0.49\textwidth]{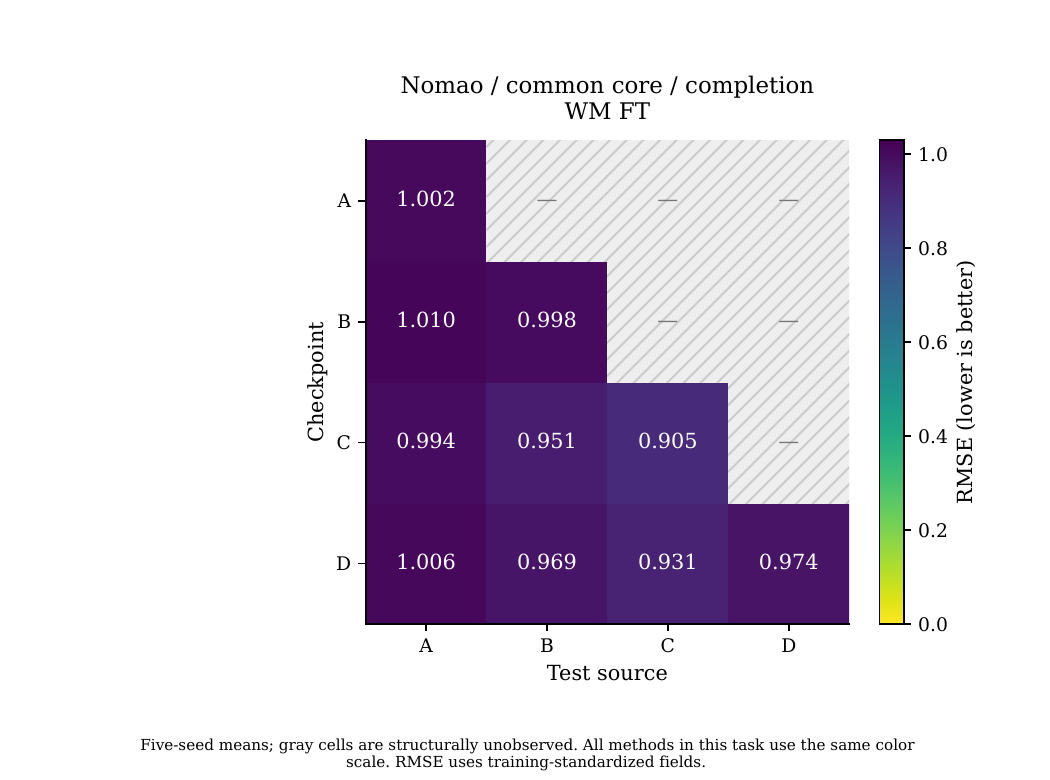}\hfill\includegraphics[width=0.49\textwidth]{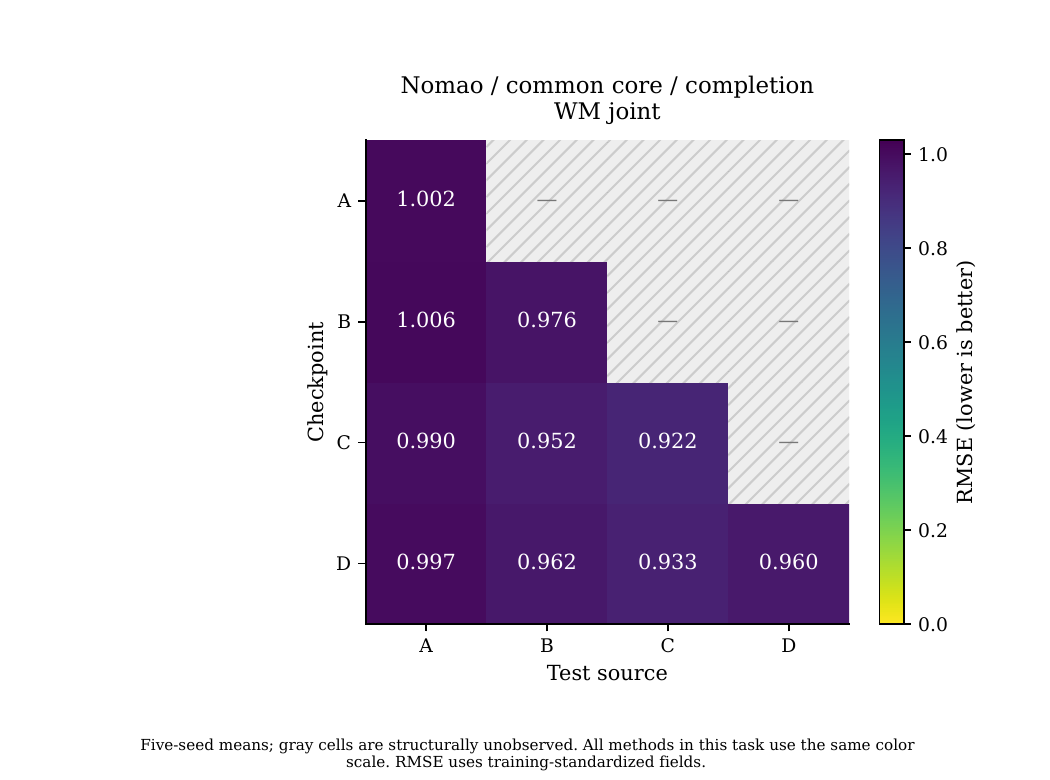}

\caption{Nomao / common core / completion; Nomao / common core / completion. Uncertainty definitions appear within each panel.}

\end{figure}

\clearpage

\begin{figure}[!ht]\centering

\includegraphics[width=0.49\textwidth]{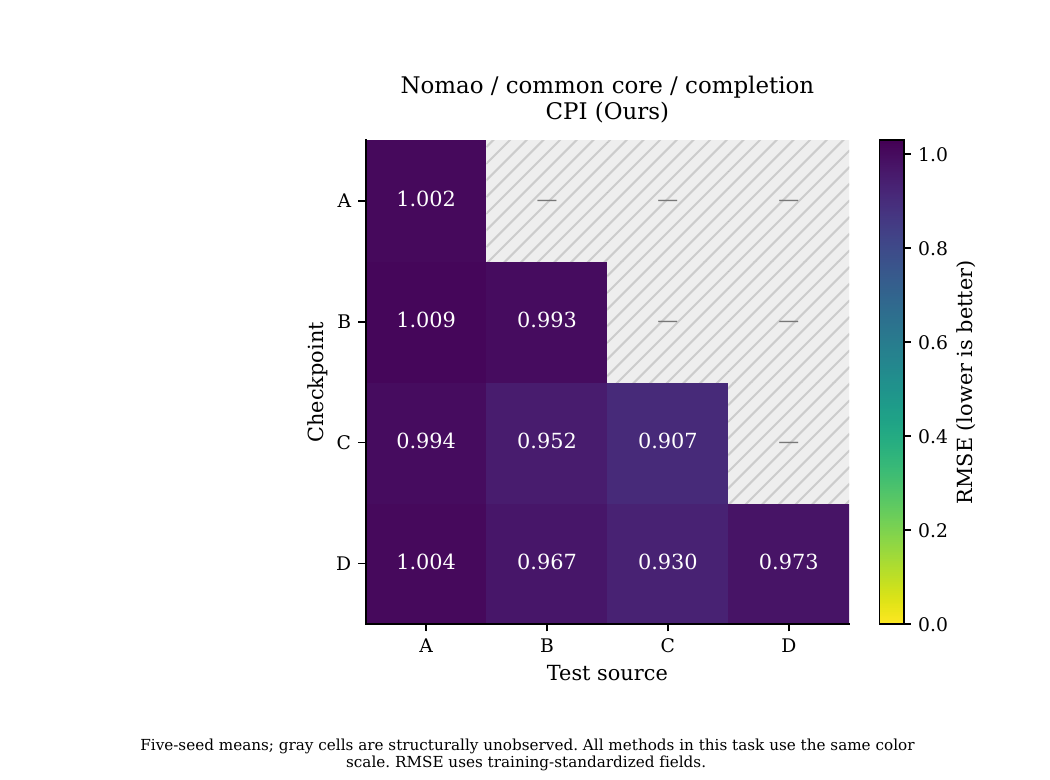}\hfill\includegraphics[width=0.49\textwidth]{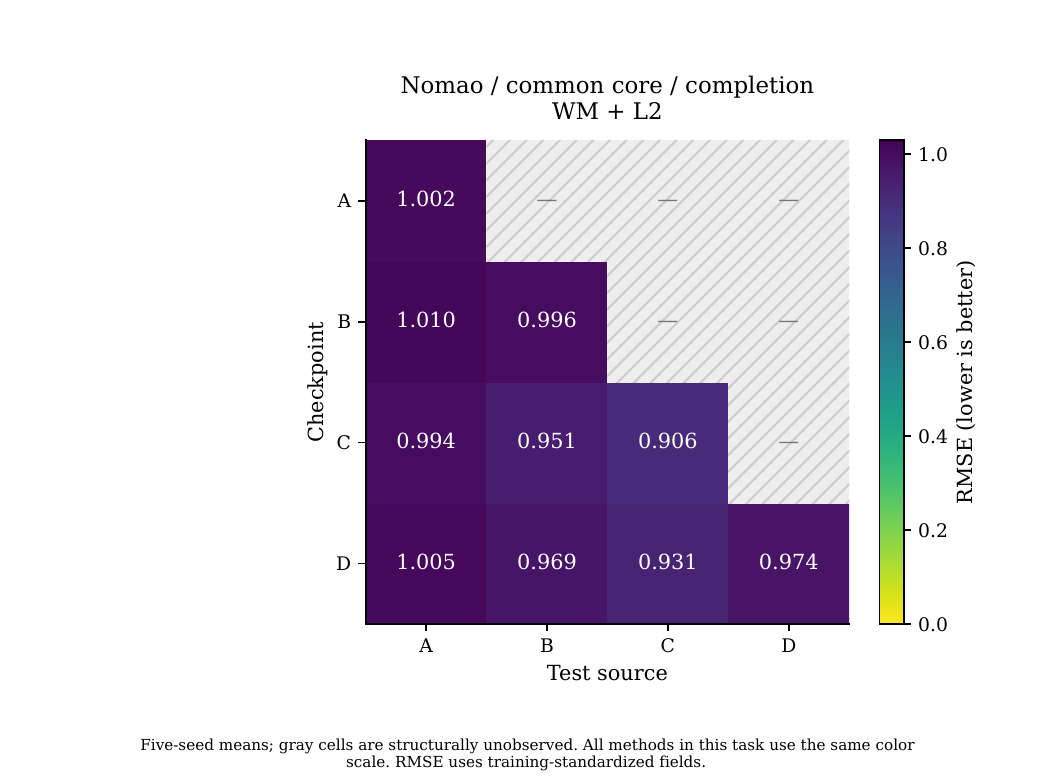}

\caption{Nomao / common core / completion; Nomao / common core / completion. Uncertainty definitions appear within each panel.}

\end{figure}

\begin{figure}[!ht]\centering

\includegraphics[width=0.49\textwidth]{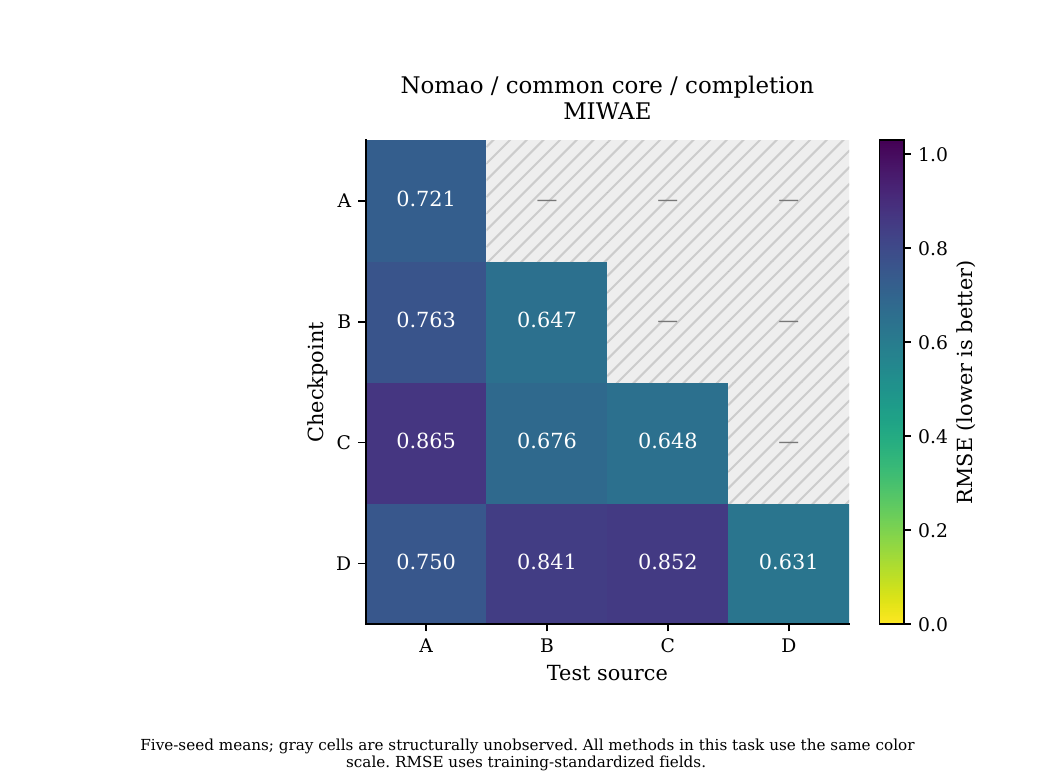}\hfill\includegraphics[width=0.49\textwidth]{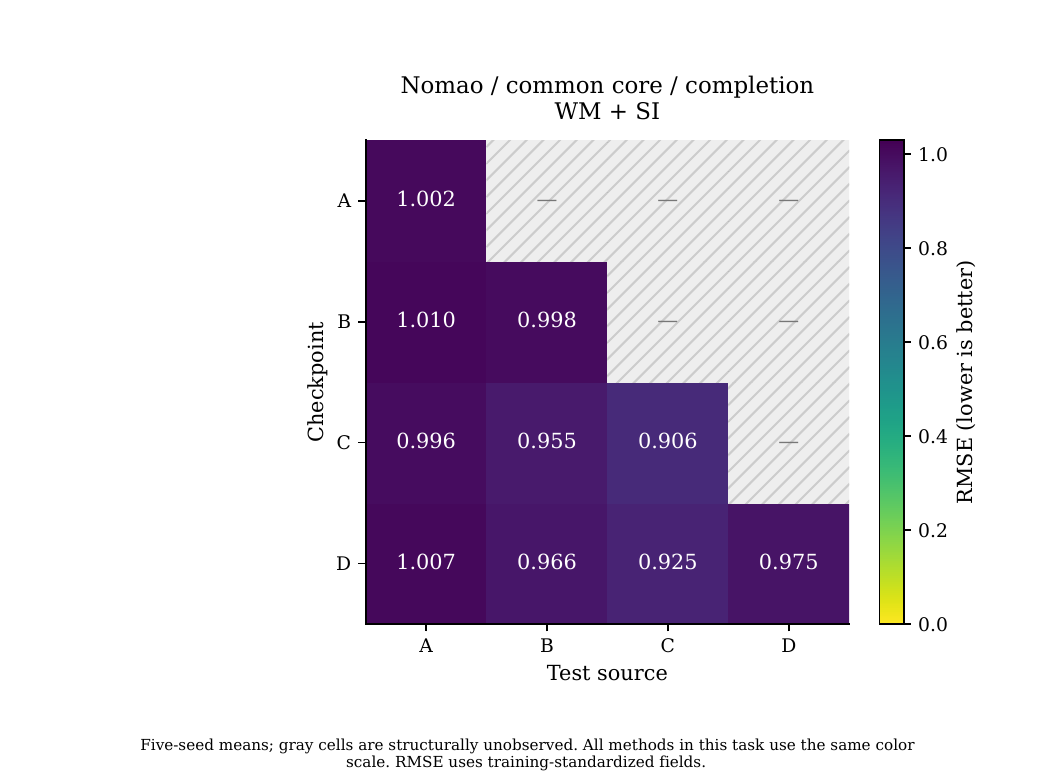}

\caption{Nomao / common core / completion; Nomao / common core / completion. Uncertainty definitions appear within each panel.}

\end{figure}

\clearpage

\begin{figure}[!ht]\centering

\includegraphics[width=0.49\textwidth]{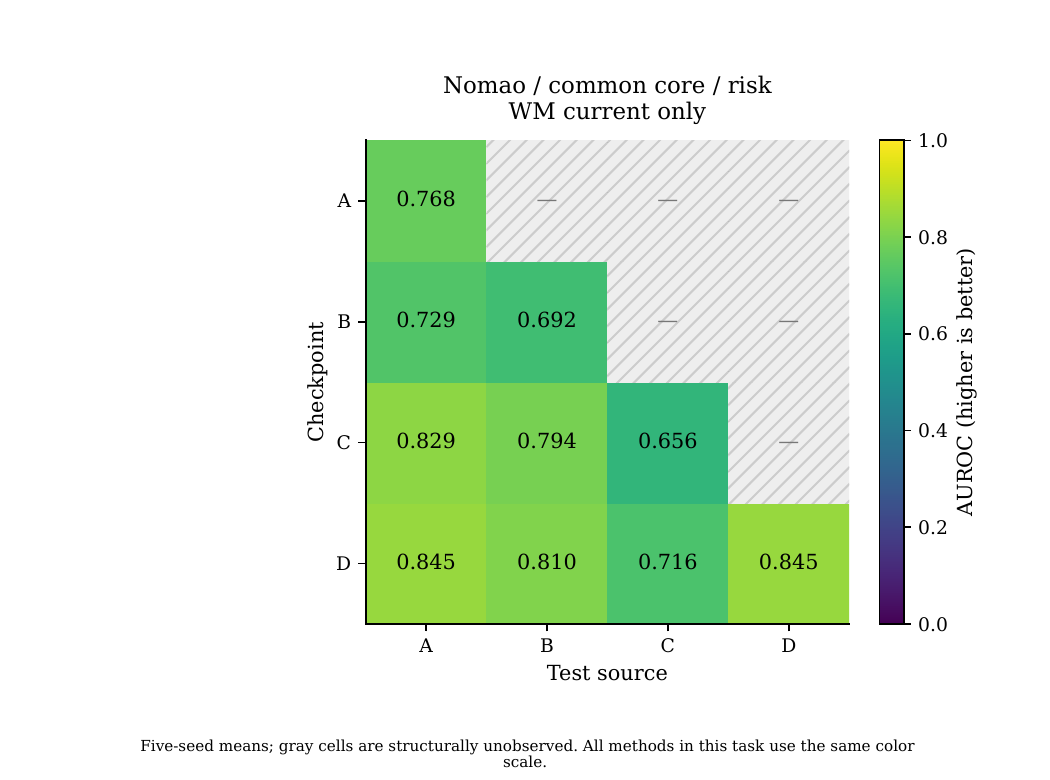}\hfill\includegraphics[width=0.49\textwidth]{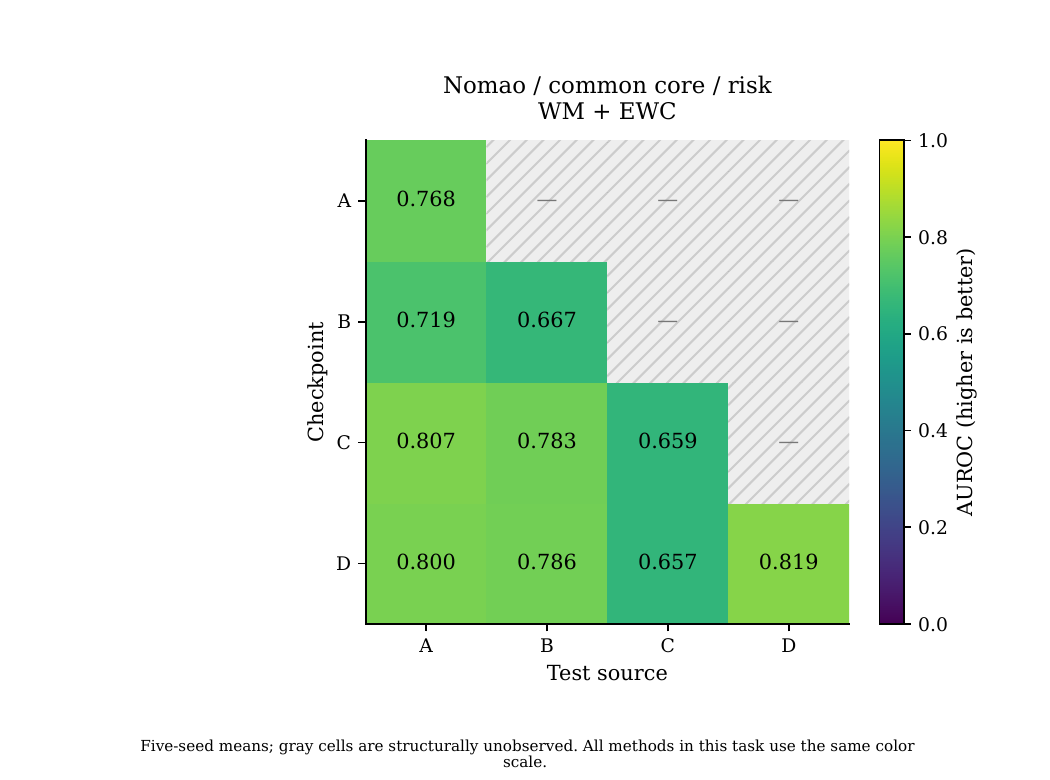}

\caption{Nomao / common core / risk; Nomao / common core / risk. Uncertainty definitions appear within each panel.}

\end{figure}

\begin{figure}[!ht]\centering

\includegraphics[width=0.49\textwidth]{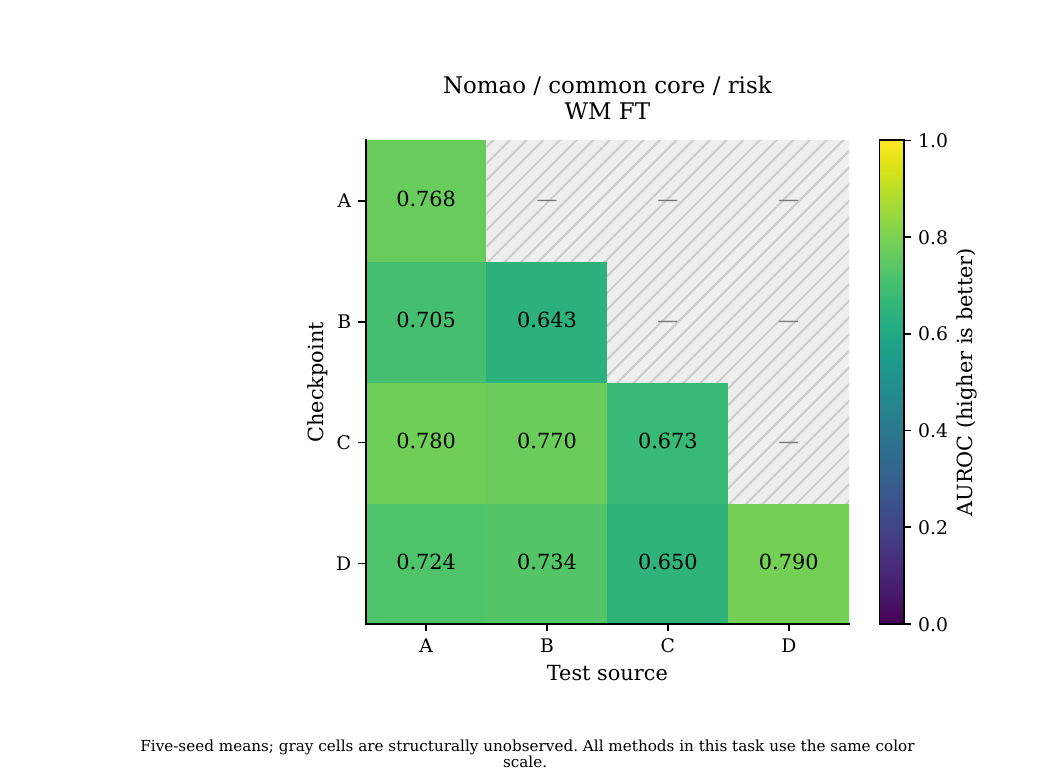}\hfill\includegraphics[width=0.49\textwidth]{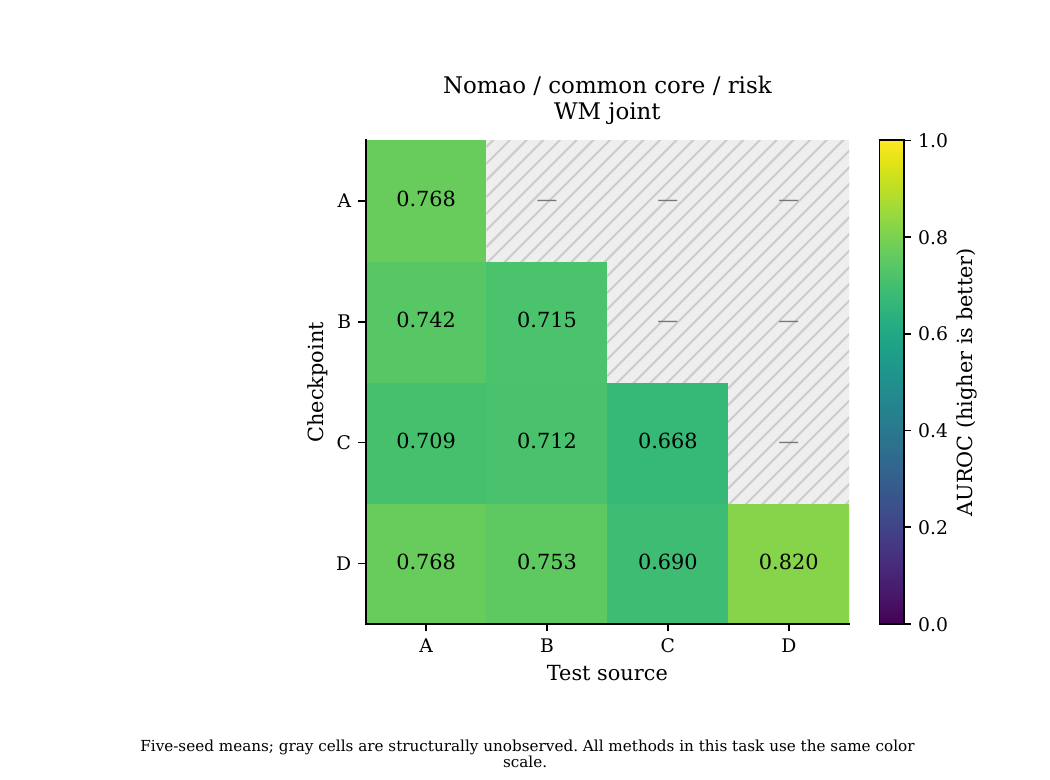}

\caption{Nomao / common core / risk; Nomao / common core / risk. Uncertainty definitions appear within each panel.}

\end{figure}

\clearpage

\begin{figure}[!ht]\centering

\includegraphics[width=0.49\textwidth]{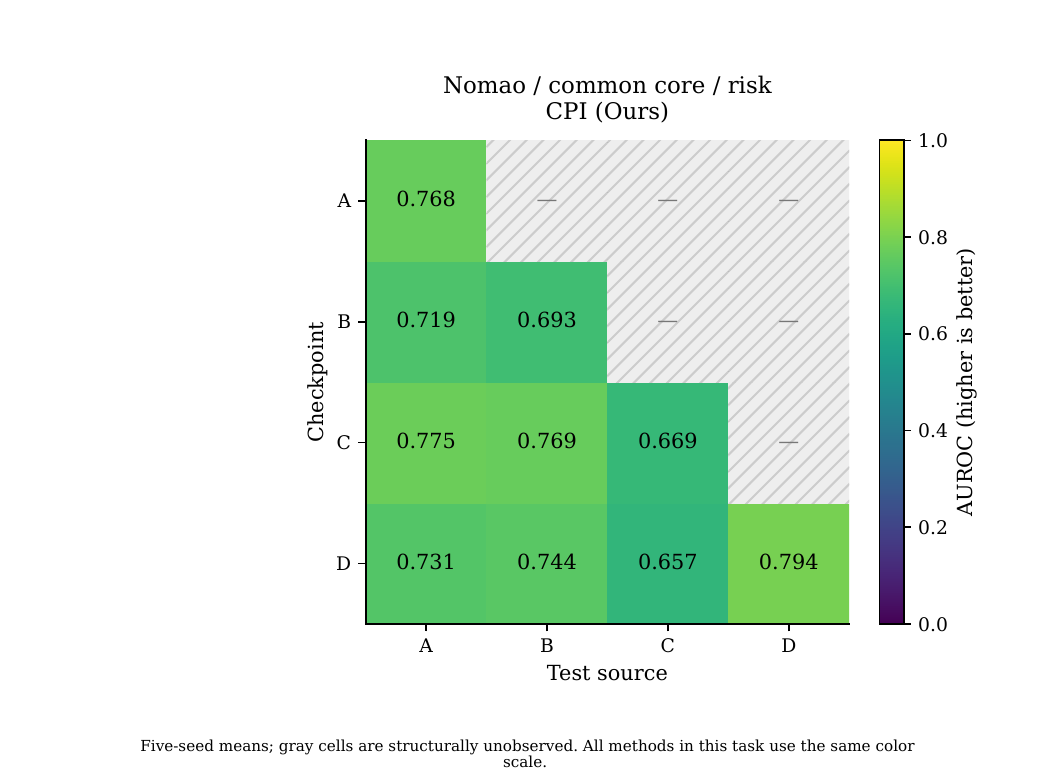}\hfill\includegraphics[width=0.49\textwidth]{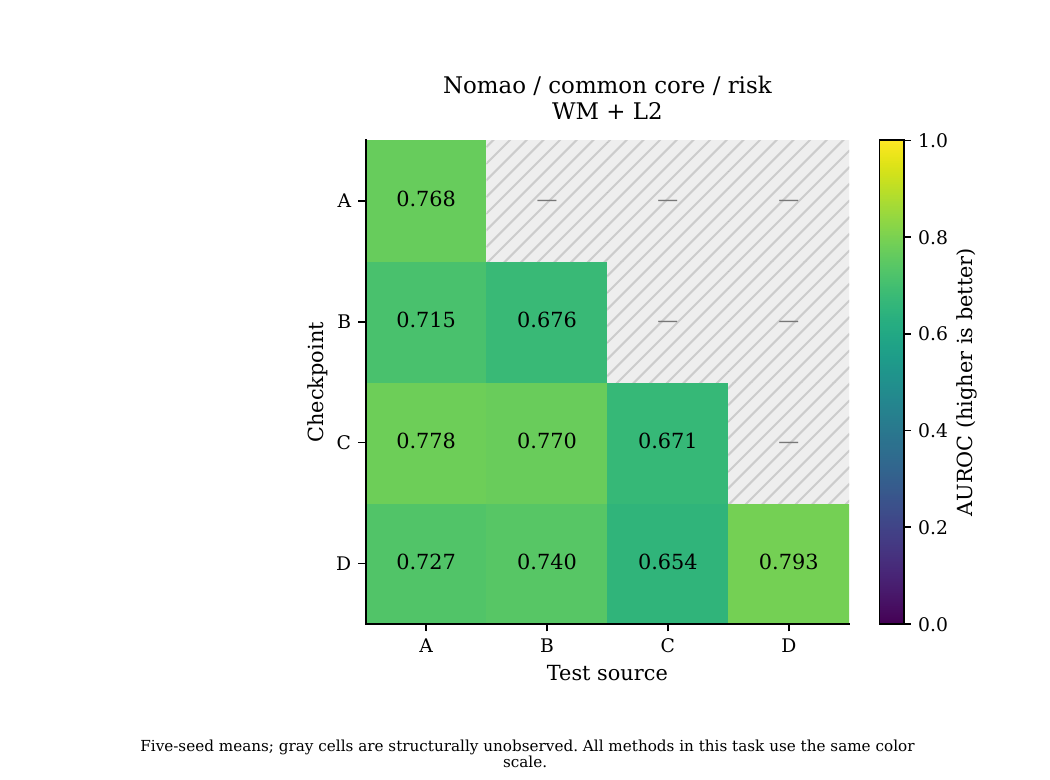}

\caption{Nomao / common core / risk; Nomao / common core / risk. Uncertainty definitions appear within each panel.}

\end{figure}

\begin{figure}[!ht]\centering

\includegraphics[width=0.49\textwidth]{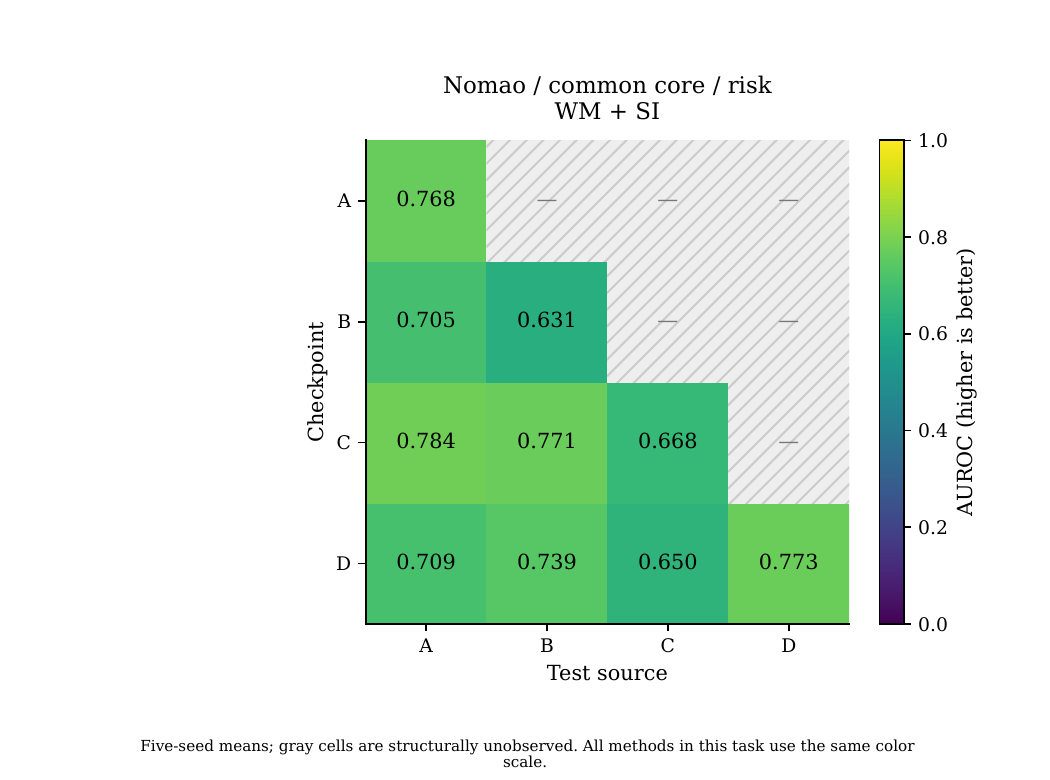}\hfill\includegraphics[width=0.49\textwidth]{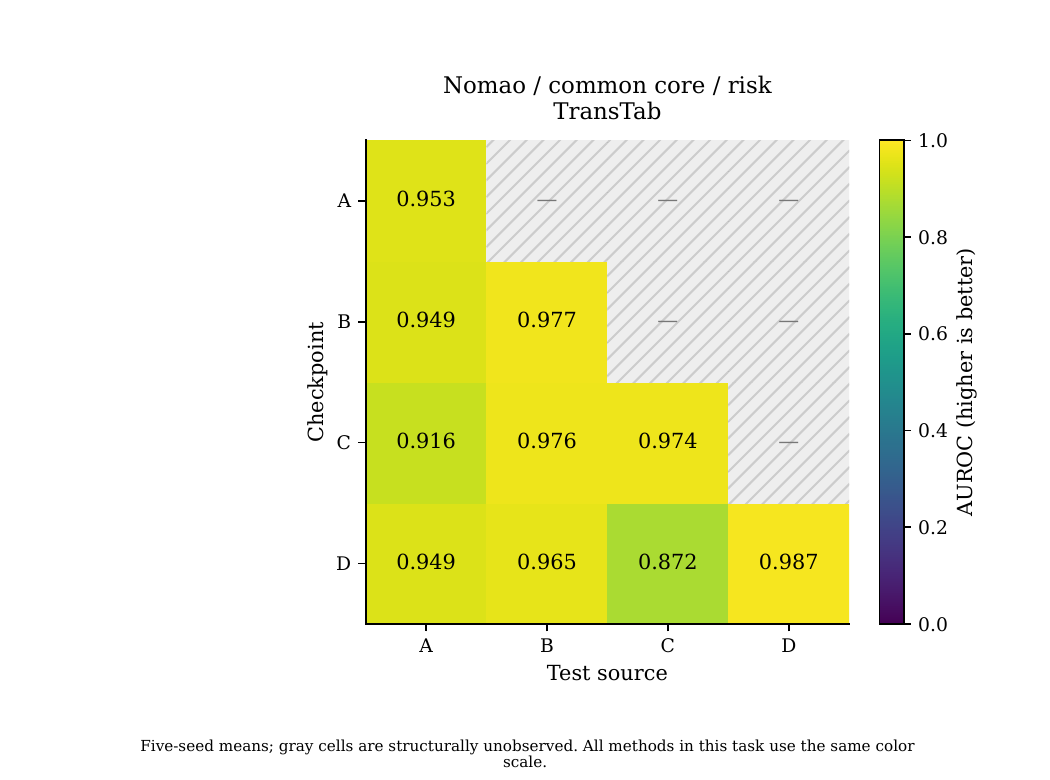}

\caption{Nomao / common core / risk; Nomao / common core / risk. Uncertainty definitions appear within each panel.}

\end{figure}

\clearpage

\begin{figure}[!ht]\centering

\includegraphics[width=0.49\textwidth]{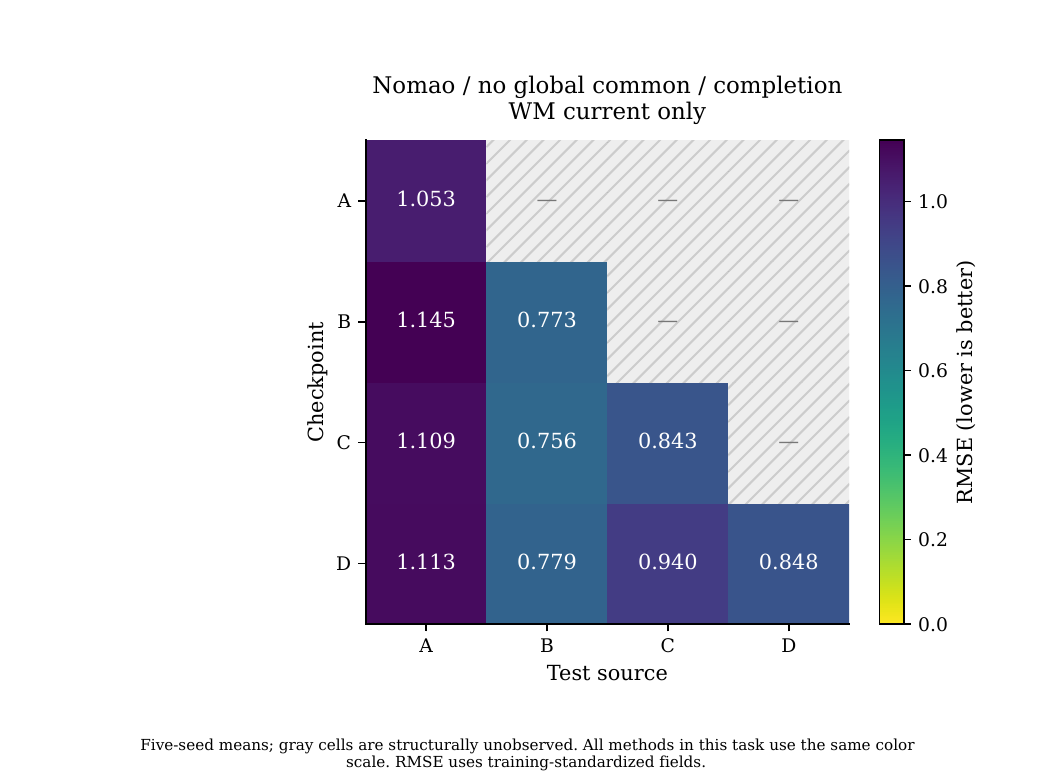}\hfill\includegraphics[width=0.49\textwidth]{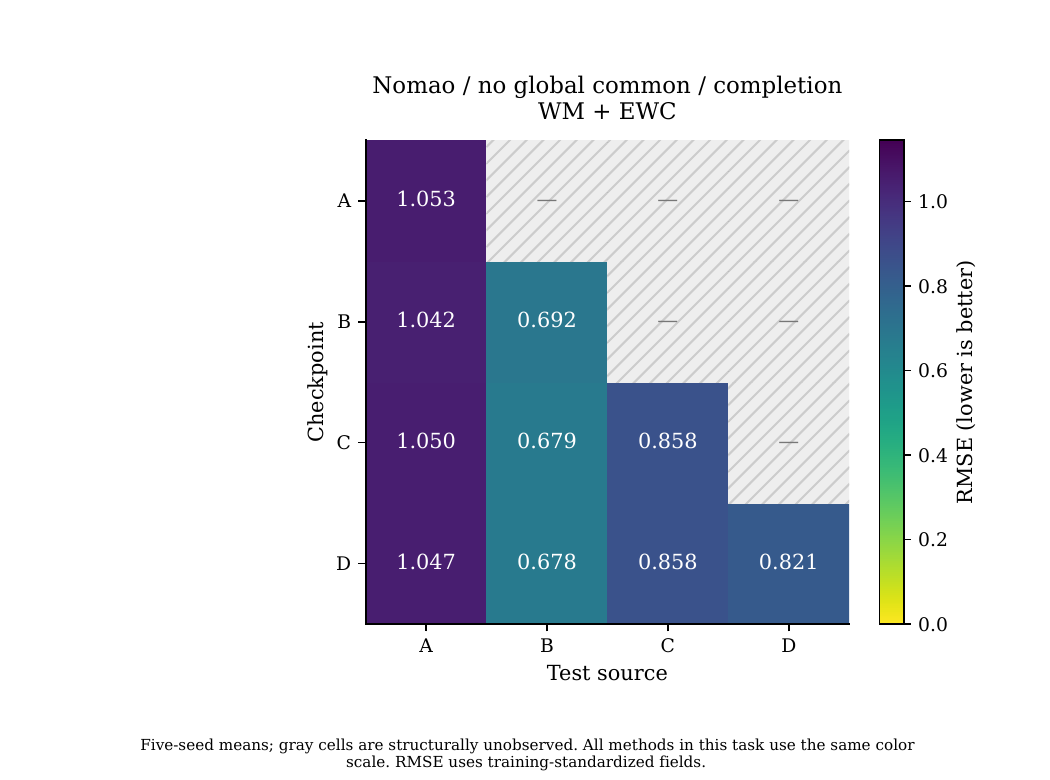}

\caption{Nomao / no global common / completion; Nomao / no global common / completion. Uncertainty definitions appear within each panel.}

\end{figure}

\begin{figure}[!ht]\centering

\includegraphics[width=0.49\textwidth]{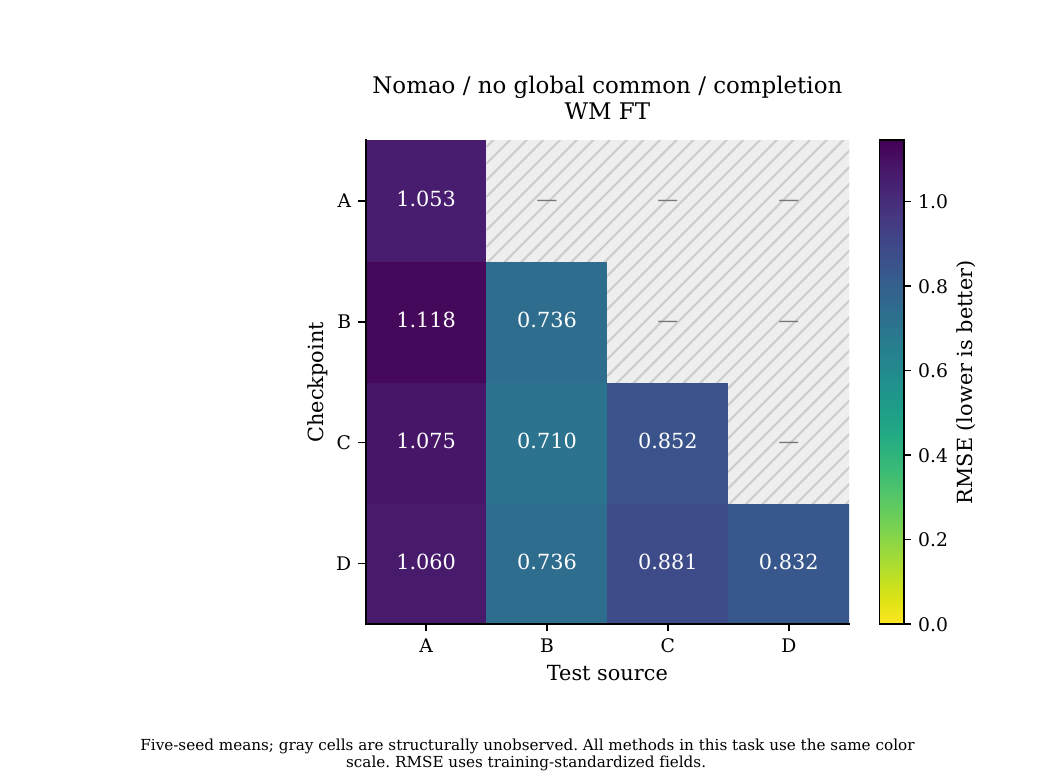}\hfill\includegraphics[width=0.49\textwidth]{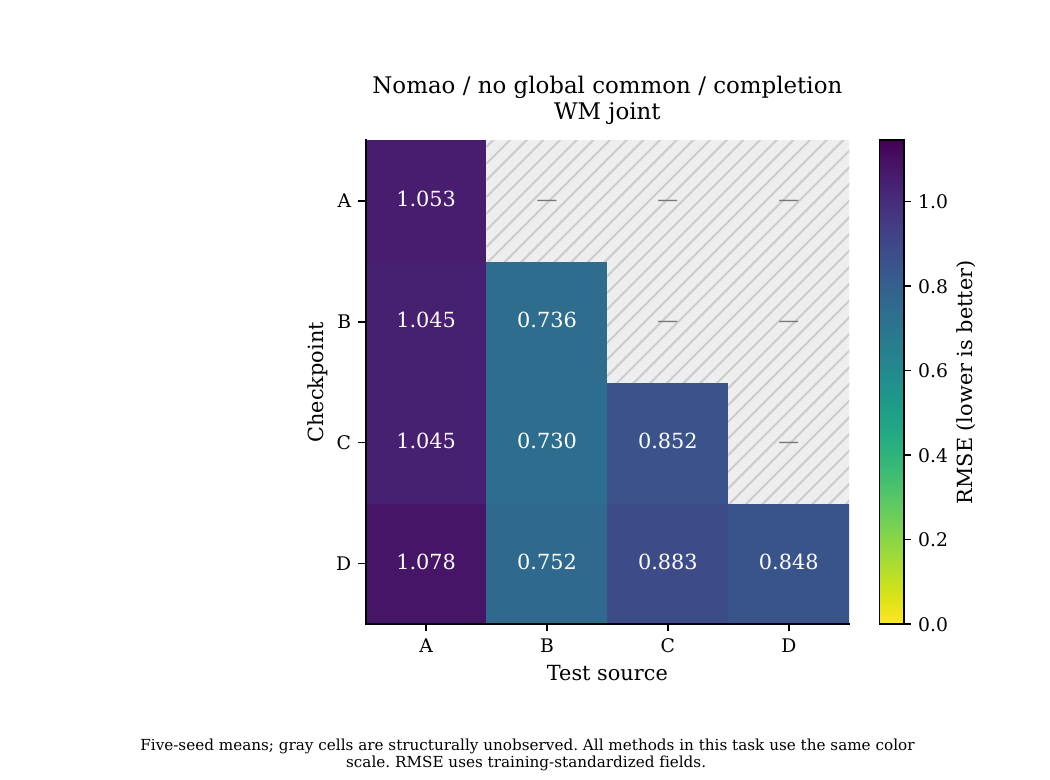}

\caption{Nomao / no global common / completion; Nomao / no global common / completion. Uncertainty definitions appear within each panel.}

\end{figure}

\clearpage

\begin{figure}[!ht]\centering

\includegraphics[width=0.49\textwidth]{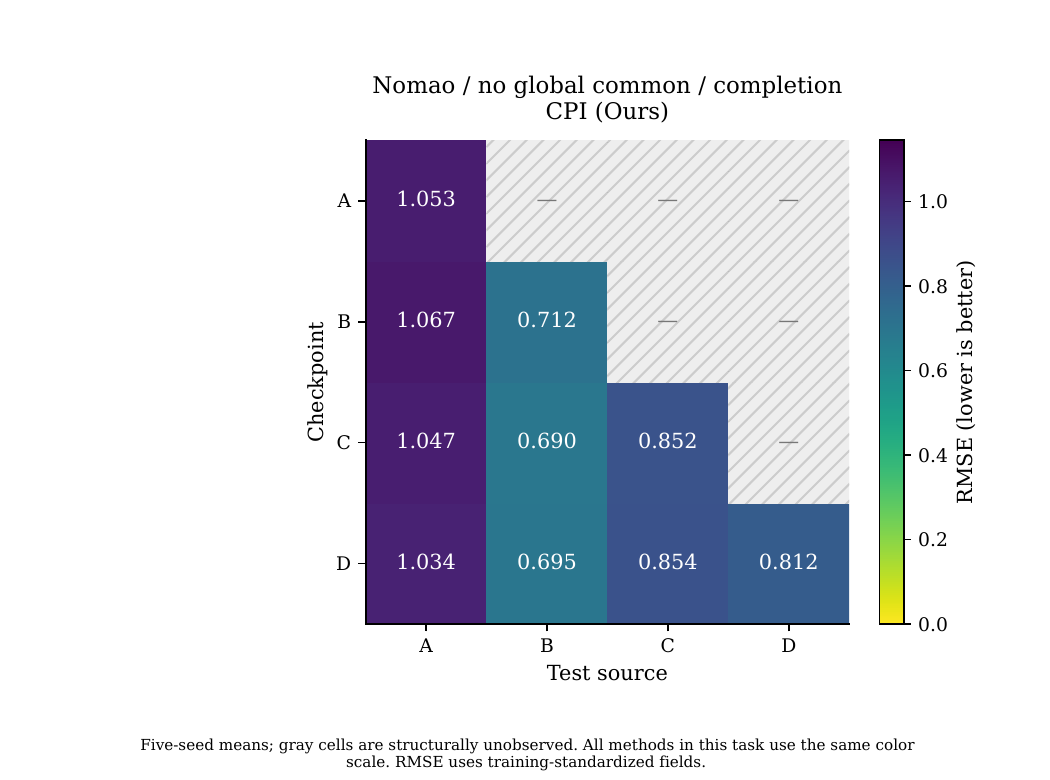}\hfill\includegraphics[width=0.49\textwidth]{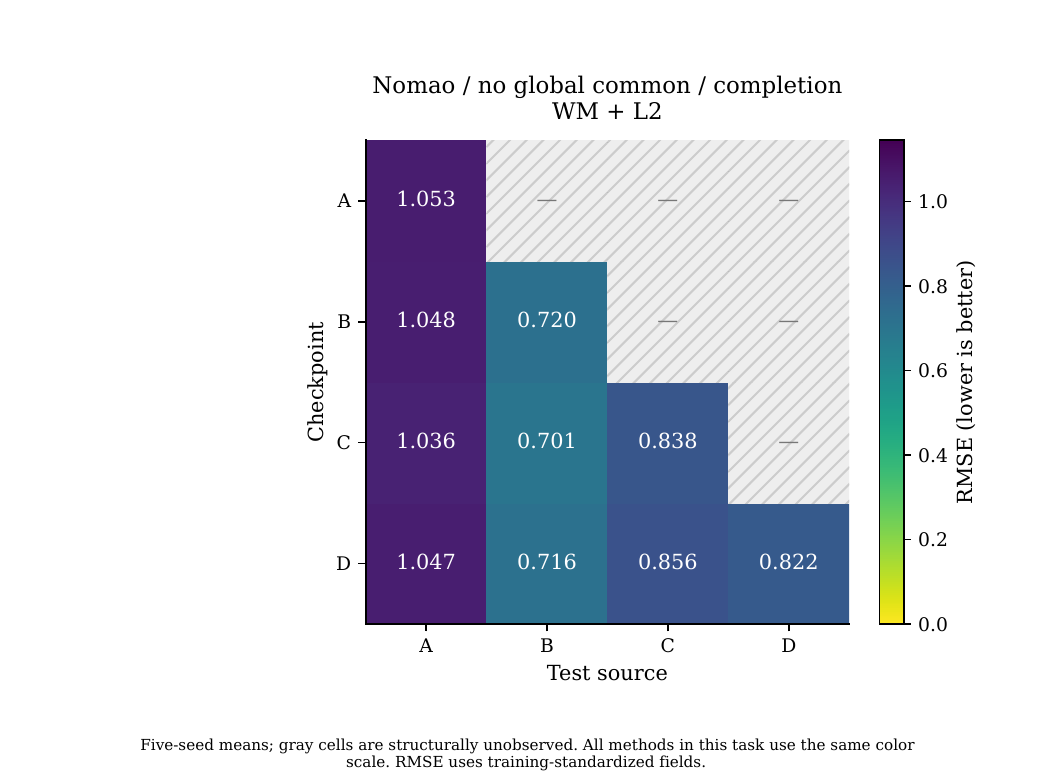}

\caption{Nomao / no global common / completion; Nomao / no global common / completion. Uncertainty definitions appear within each panel.}

\end{figure}

\begin{figure}[!ht]\centering

\includegraphics[width=0.49\textwidth]{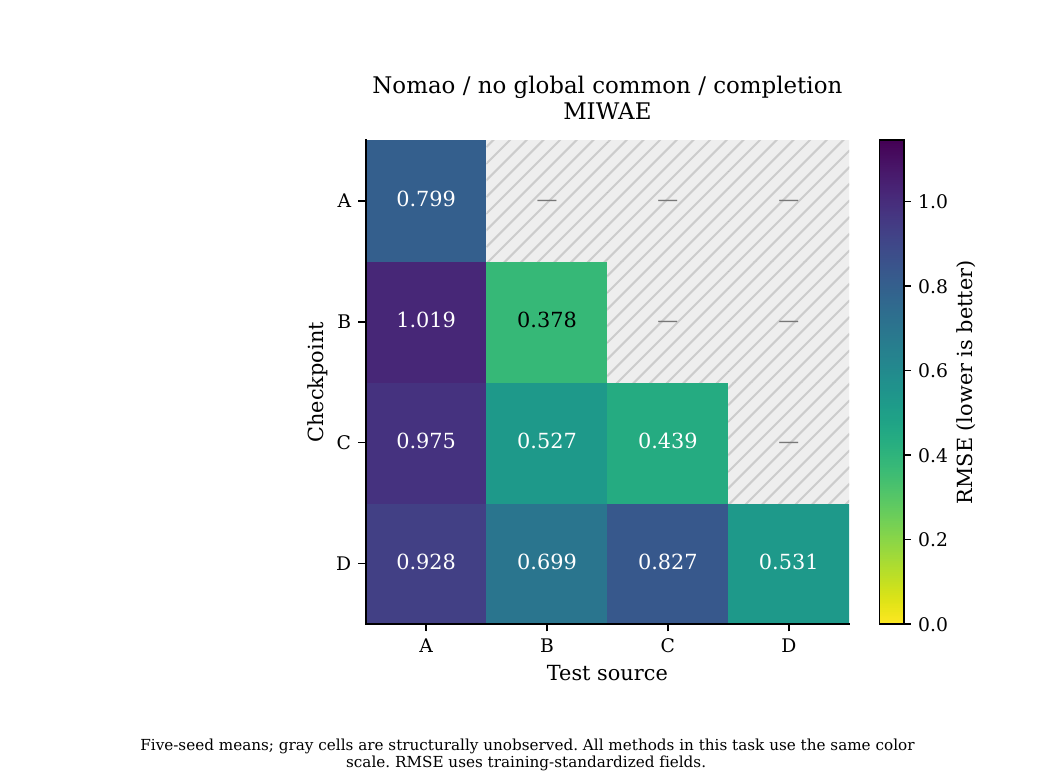}\hfill\includegraphics[width=0.49\textwidth]{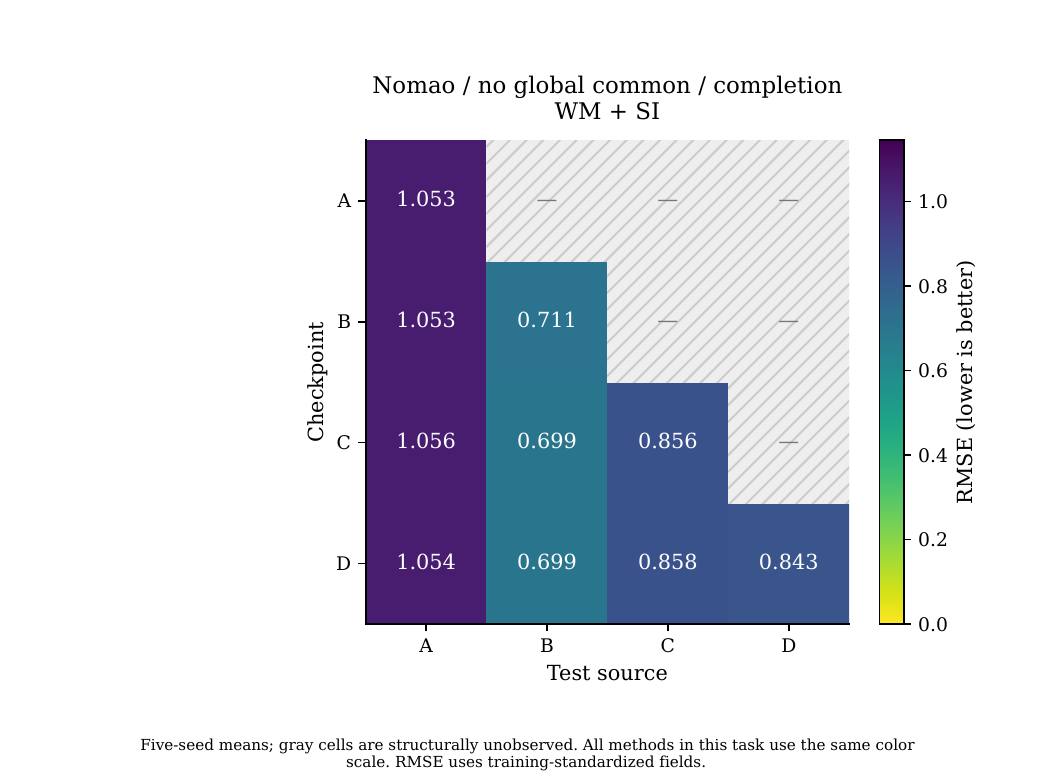}

\caption{Nomao / no global common / completion; Nomao / no global common / completion. Uncertainty definitions appear within each panel.}

\end{figure}

\clearpage

\begin{figure}[!ht]\centering

\includegraphics[width=0.49\textwidth]{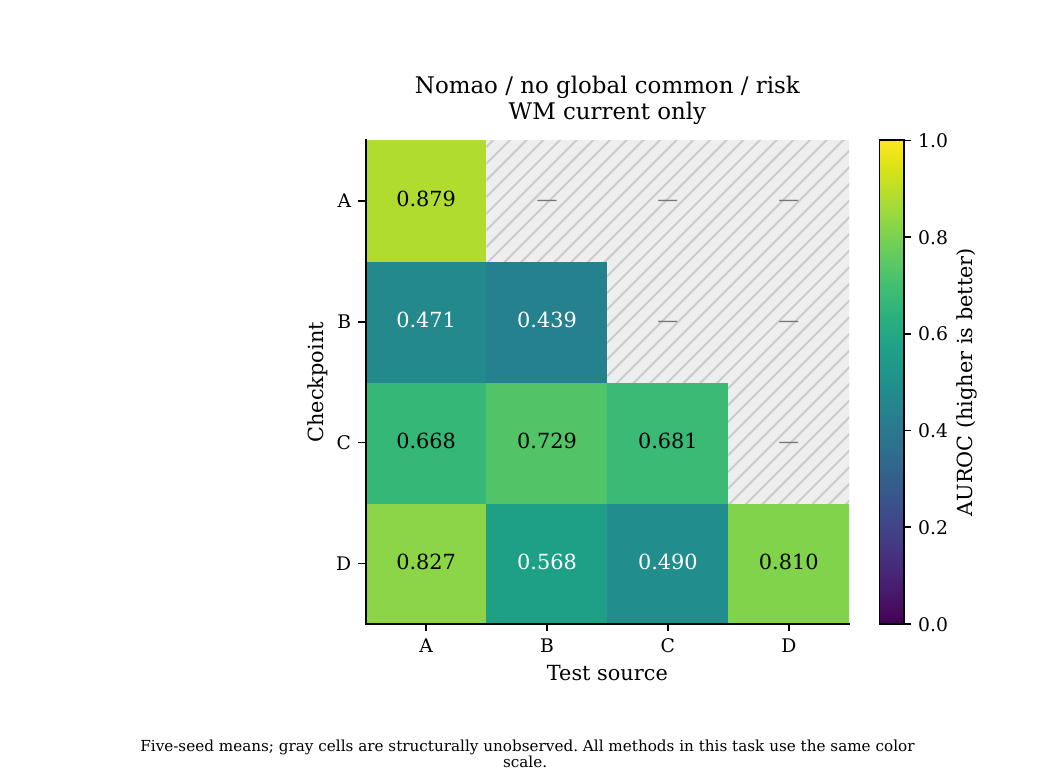}\hfill\includegraphics[width=0.49\textwidth]{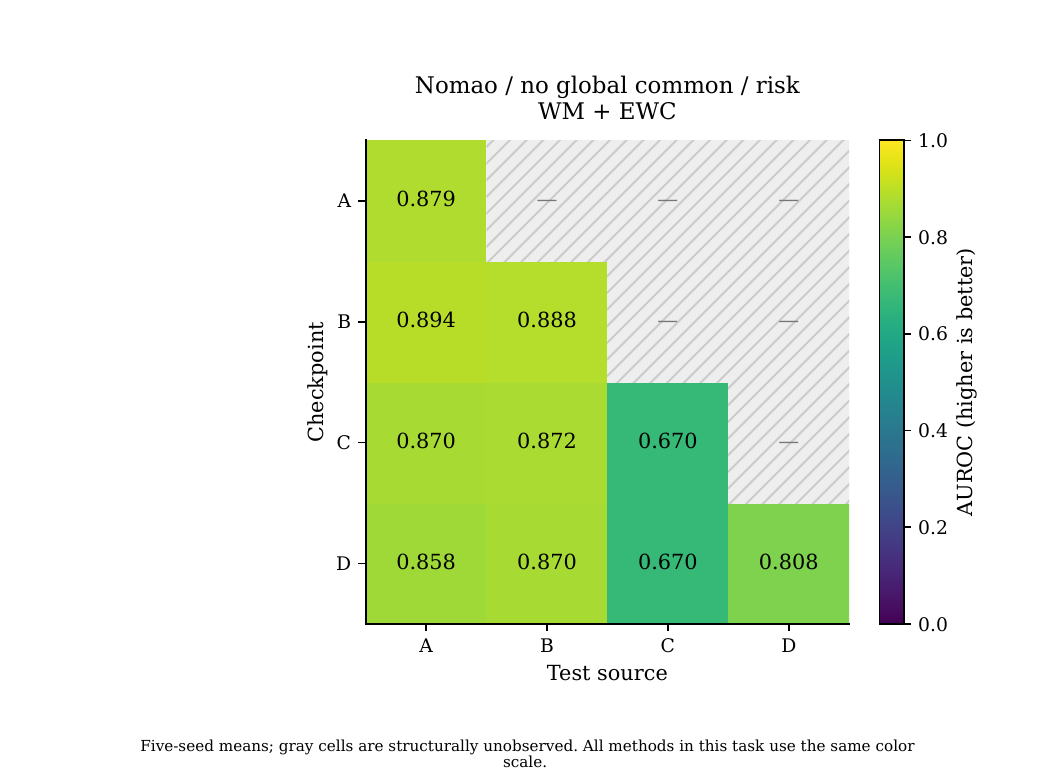}

\caption{Nomao / no global common / risk; Nomao / no global common / risk. Uncertainty definitions appear within each panel.}

\end{figure}

\begin{figure}[!ht]\centering

\includegraphics[width=0.49\textwidth]{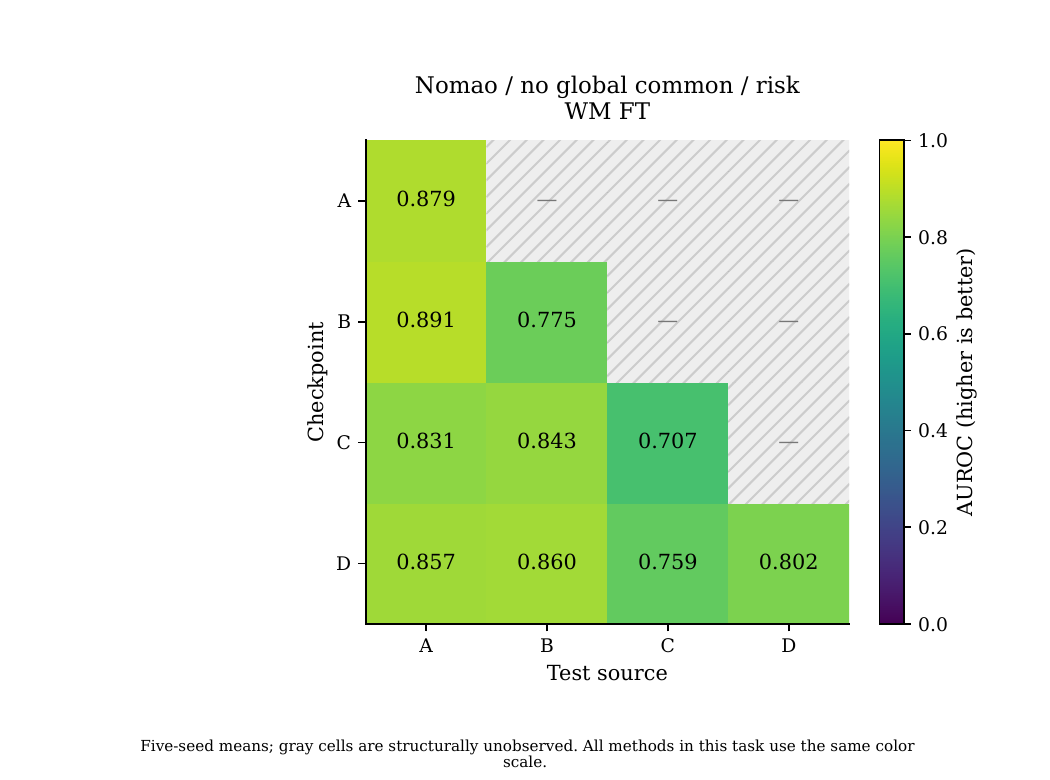}\hfill\includegraphics[width=0.49\textwidth]{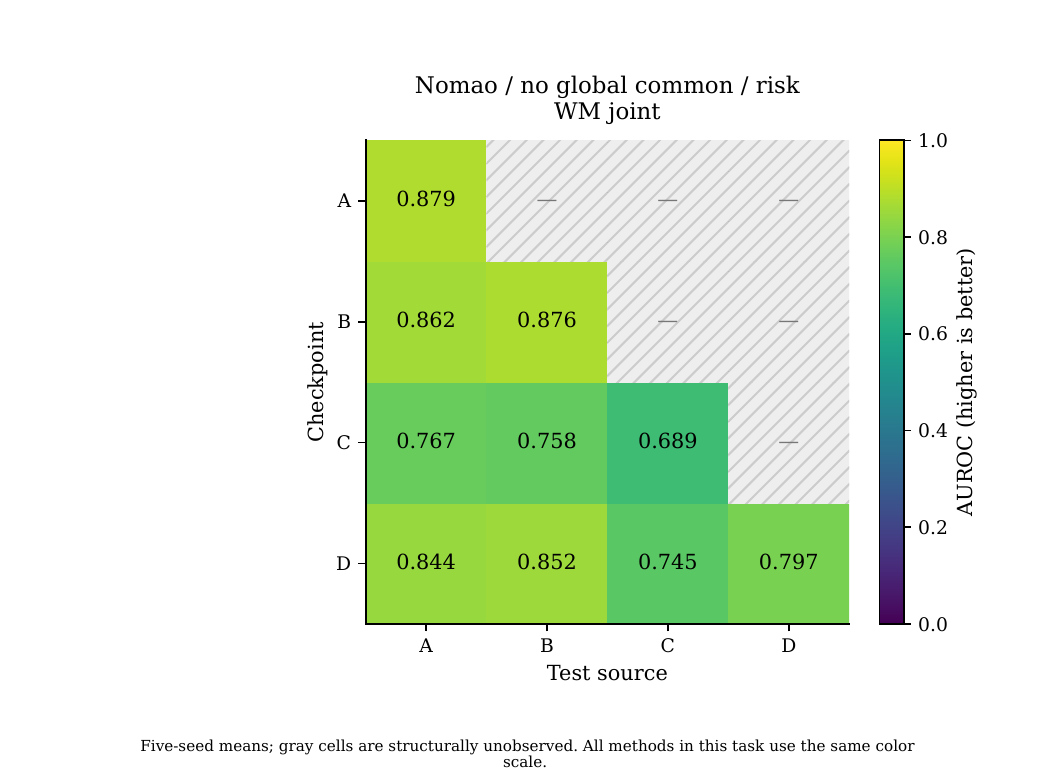}

\caption{Nomao / no global common / risk; Nomao / no global common / risk. Uncertainty definitions appear within each panel.}

\end{figure}

\clearpage

\begin{figure}[!ht]\centering

\includegraphics[width=0.49\textwidth]{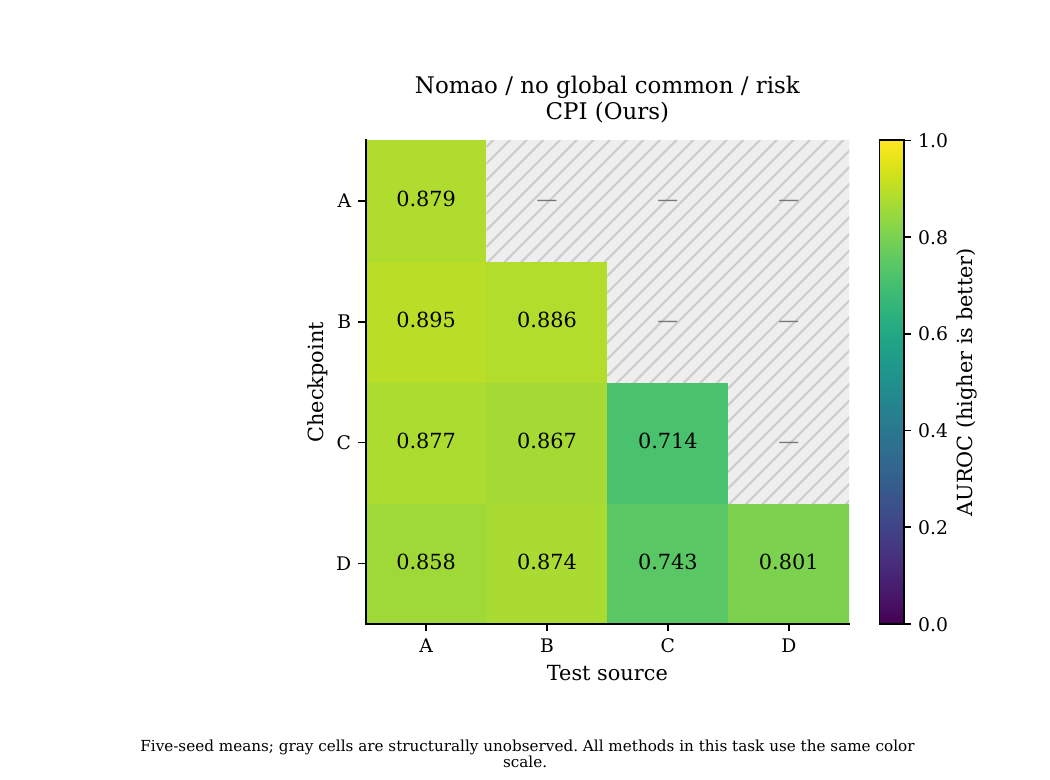}\hfill\includegraphics[width=0.49\textwidth]{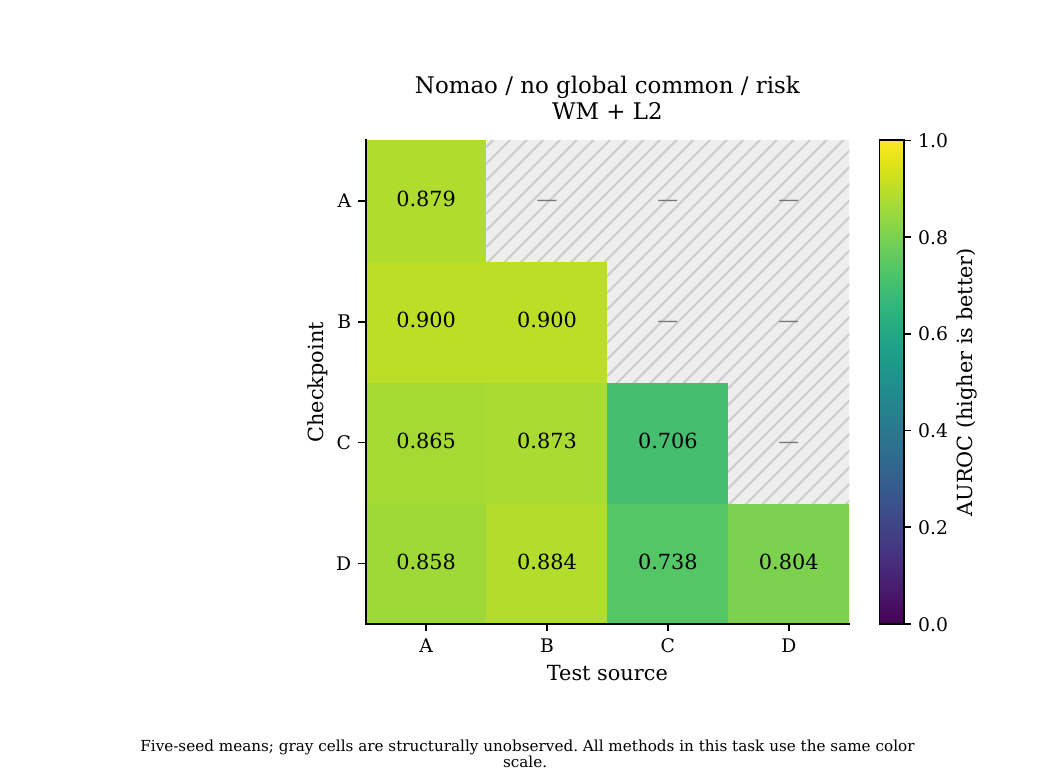}

\caption{Nomao / no global common / risk; Nomao / no global common / risk. Uncertainty definitions appear within each panel.}

\end{figure}

\begin{figure}[!ht]\centering

\includegraphics[width=0.49\textwidth]{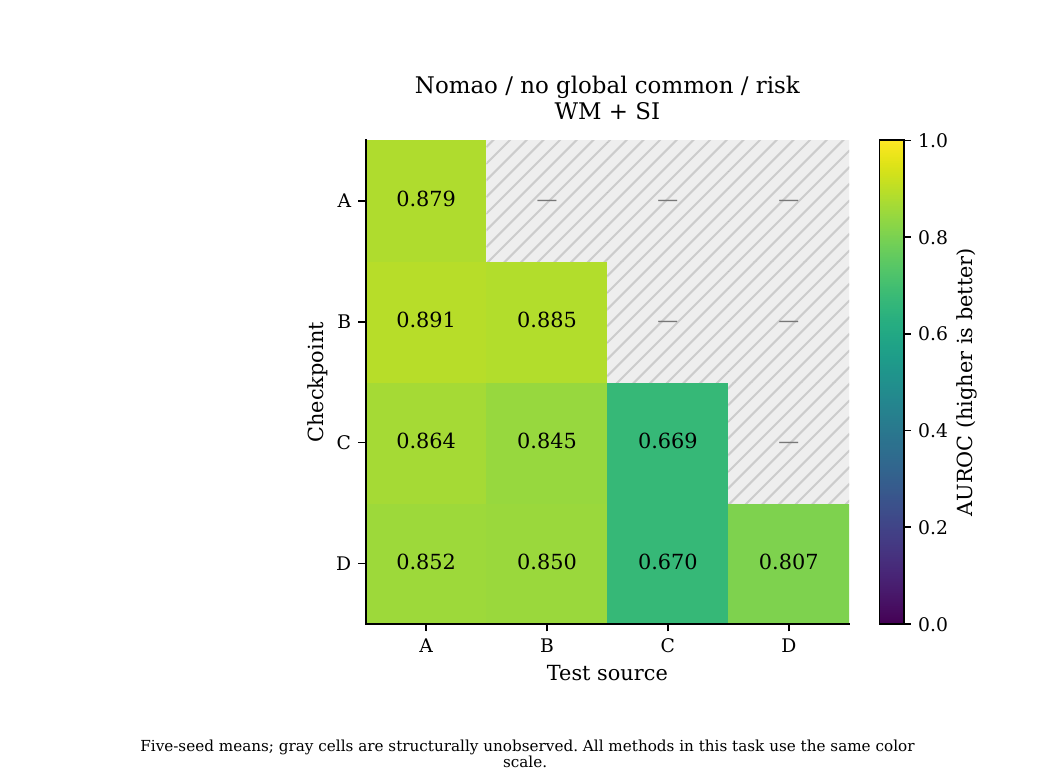}\hfill\includegraphics[width=0.49\textwidth]{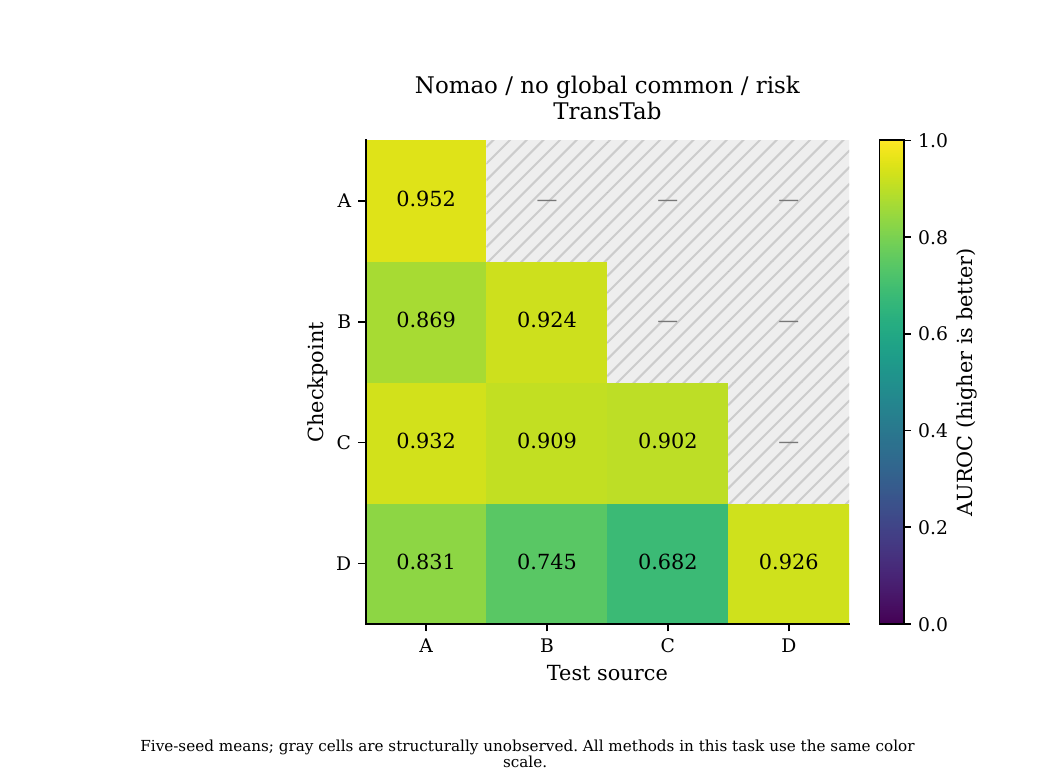}

\caption{Nomao / no global common / risk; Nomao / no global common / risk. Uncertainty definitions appear within each panel.}

\end{figure}

\clearpage

\clearpage

\subsection{Backward Transfer}

\begin{figure}[!ht]\centering

\includegraphics[width=0.49\textwidth]{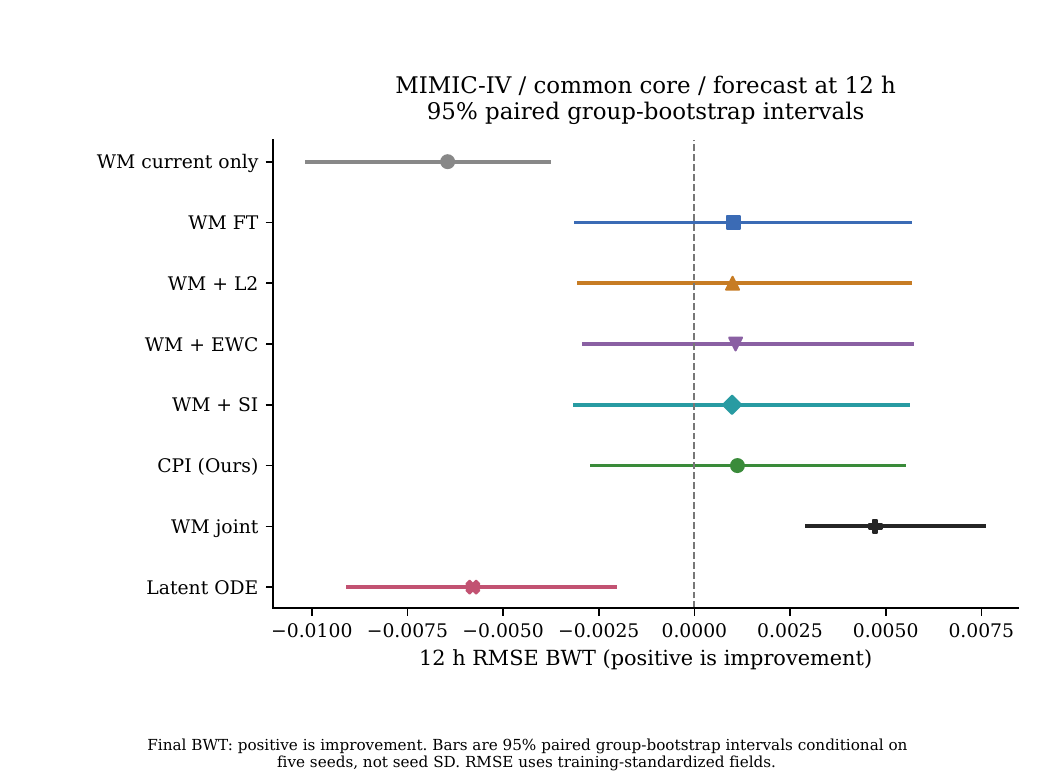}\hfill\includegraphics[width=0.49\textwidth]{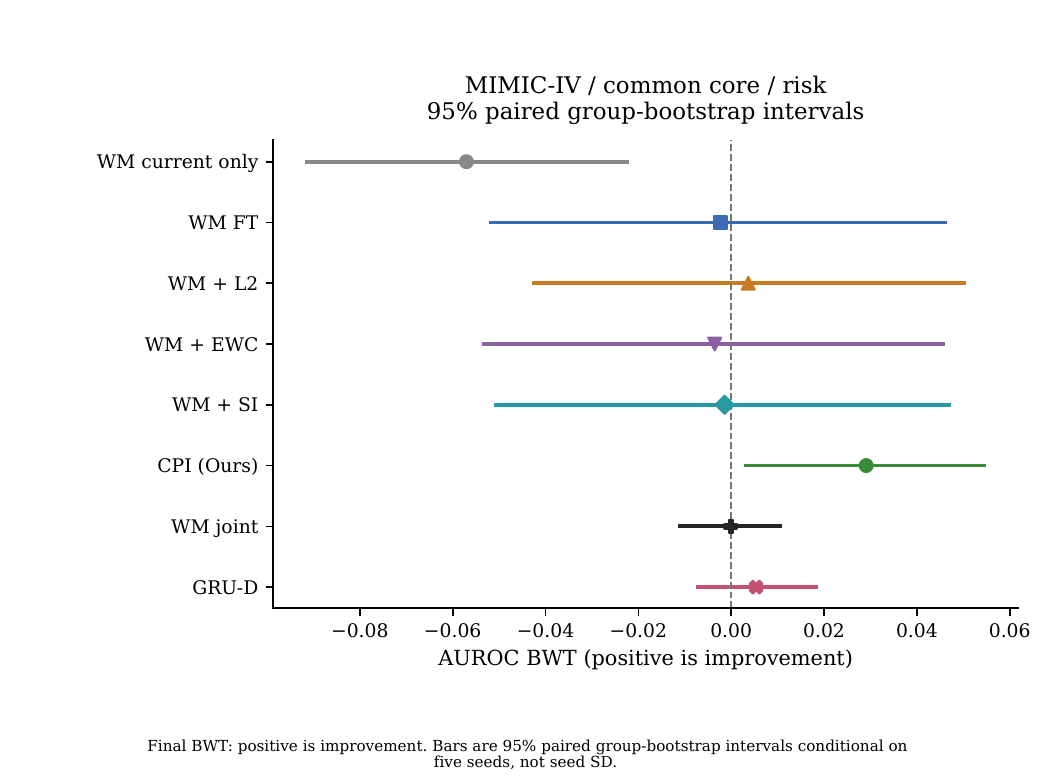}

\caption{MIMIC-IV / common core / forecast at 12 h; MIMIC-IV / common core / risk. Uncertainty definitions appear within each panel.}

\end{figure}

\begin{figure}[!ht]\centering

\includegraphics[width=0.49\textwidth]{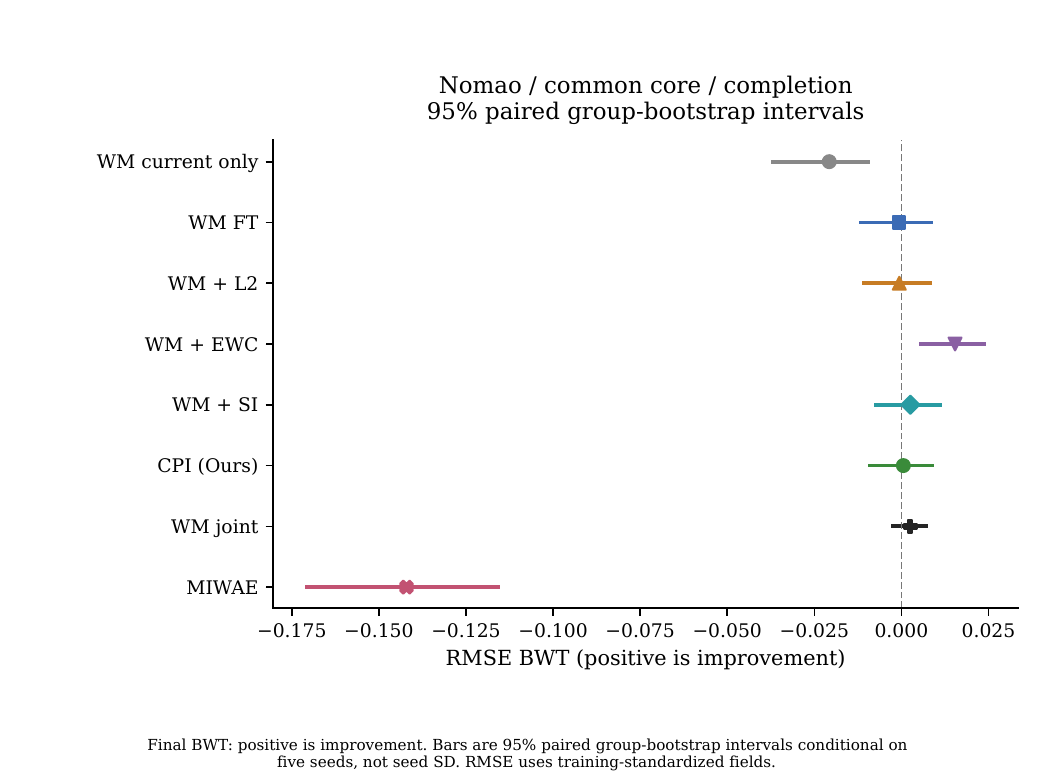}\hfill\includegraphics[width=0.49\textwidth]{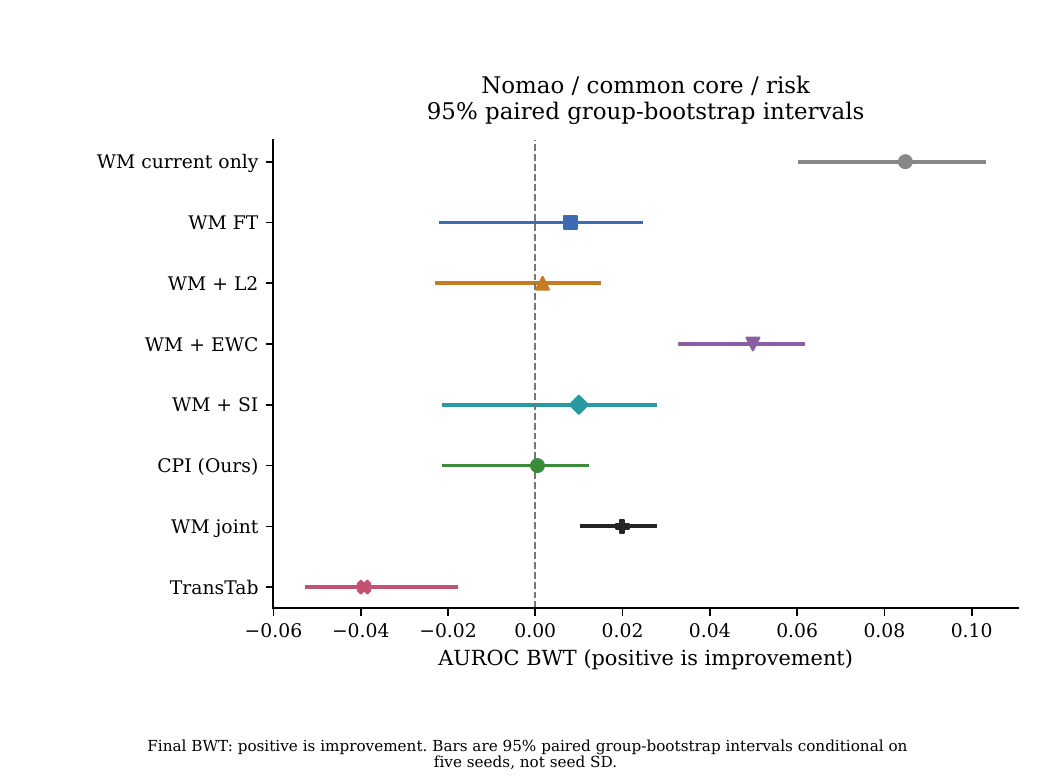}

\caption{Nomao / common core / completion; Nomao / common core / risk. Uncertainty definitions appear within each panel.}

\end{figure}

\clearpage

\begin{figure}[!ht]\centering

\includegraphics[width=0.49\textwidth]{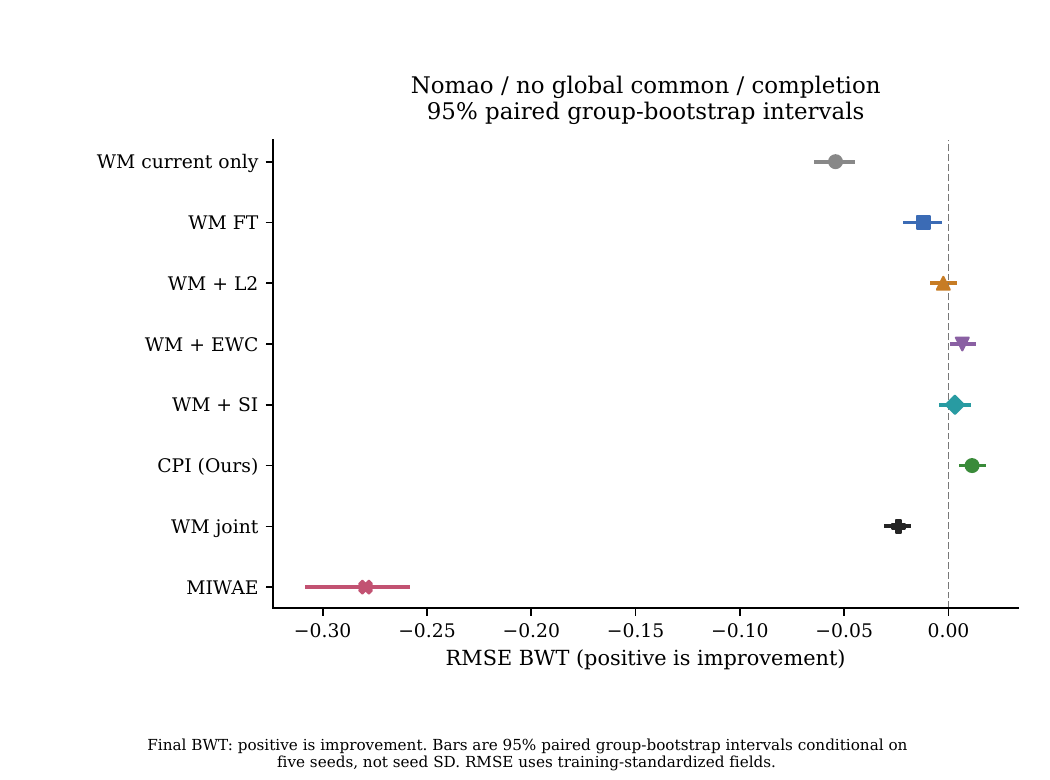}\hfill\includegraphics[width=0.49\textwidth]{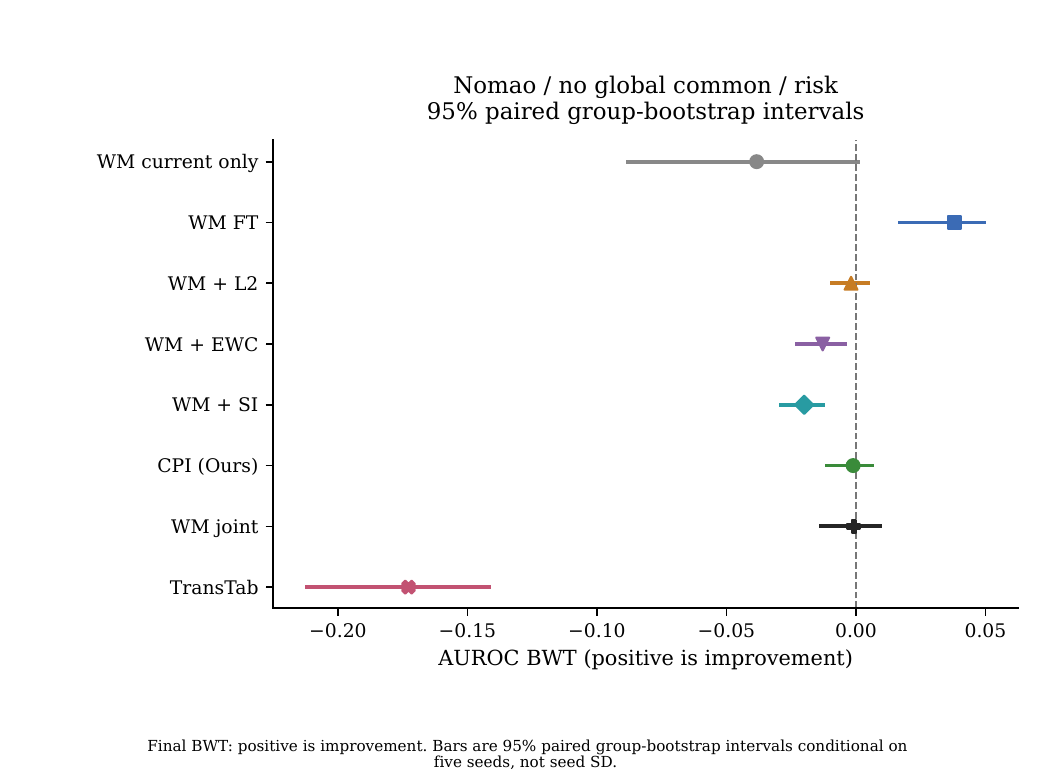}

\caption{Nomao / no global common / completion; Nomao / no global common / risk. Uncertainty definitions appear within each panel.}

\end{figure}

\clearpage

\subsection{Risk Reliability}

\begin{figure}[!ht]\centering

\includegraphics[width=0.98\textwidth]{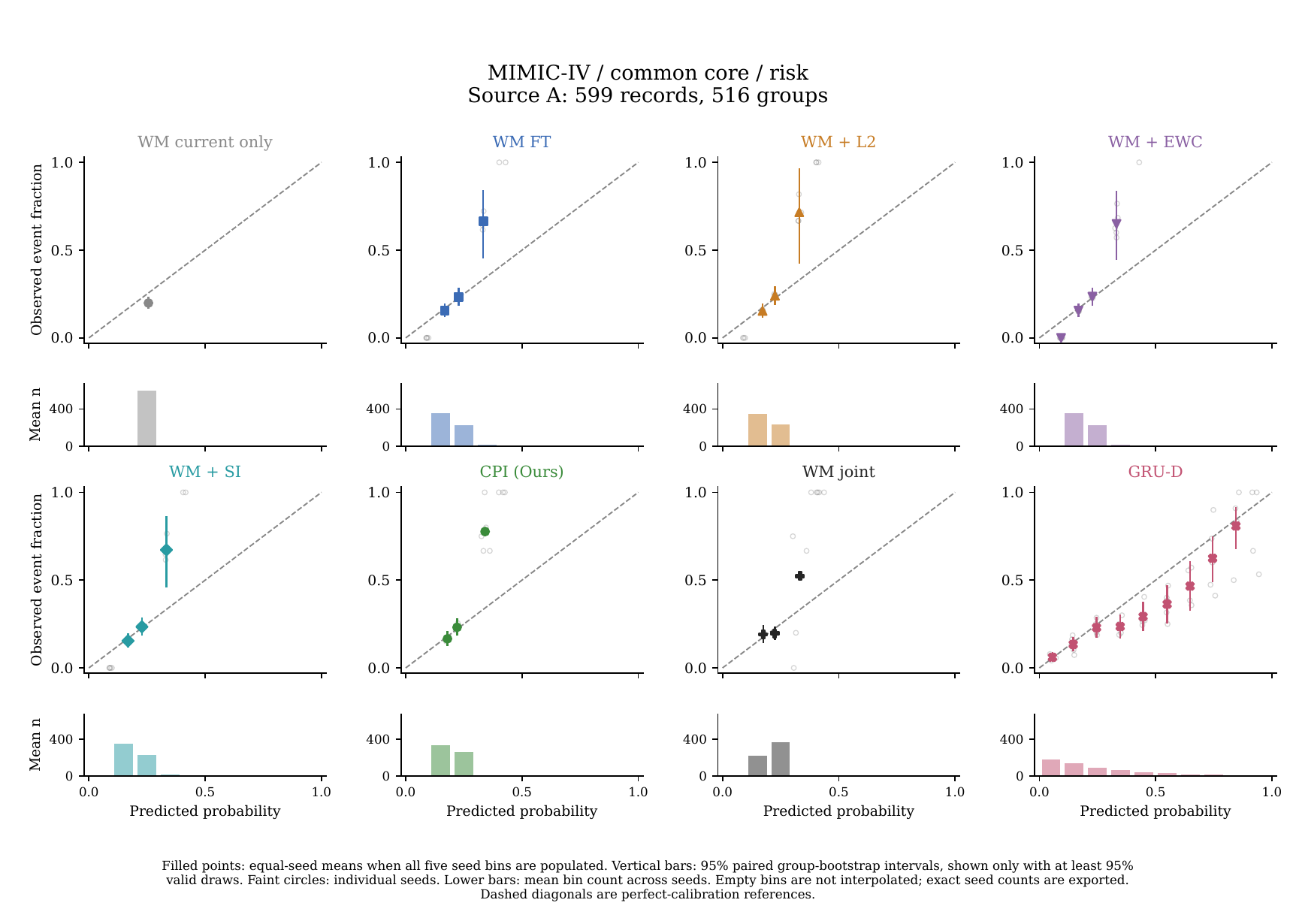}

\caption{MIMIC-IV / common core / risk. Reliability bins retain sample counts and omit empty-bin interpolations.}

\end{figure}

\clearpage

\begin{figure}[!ht]\centering

\includegraphics[width=0.98\textwidth]{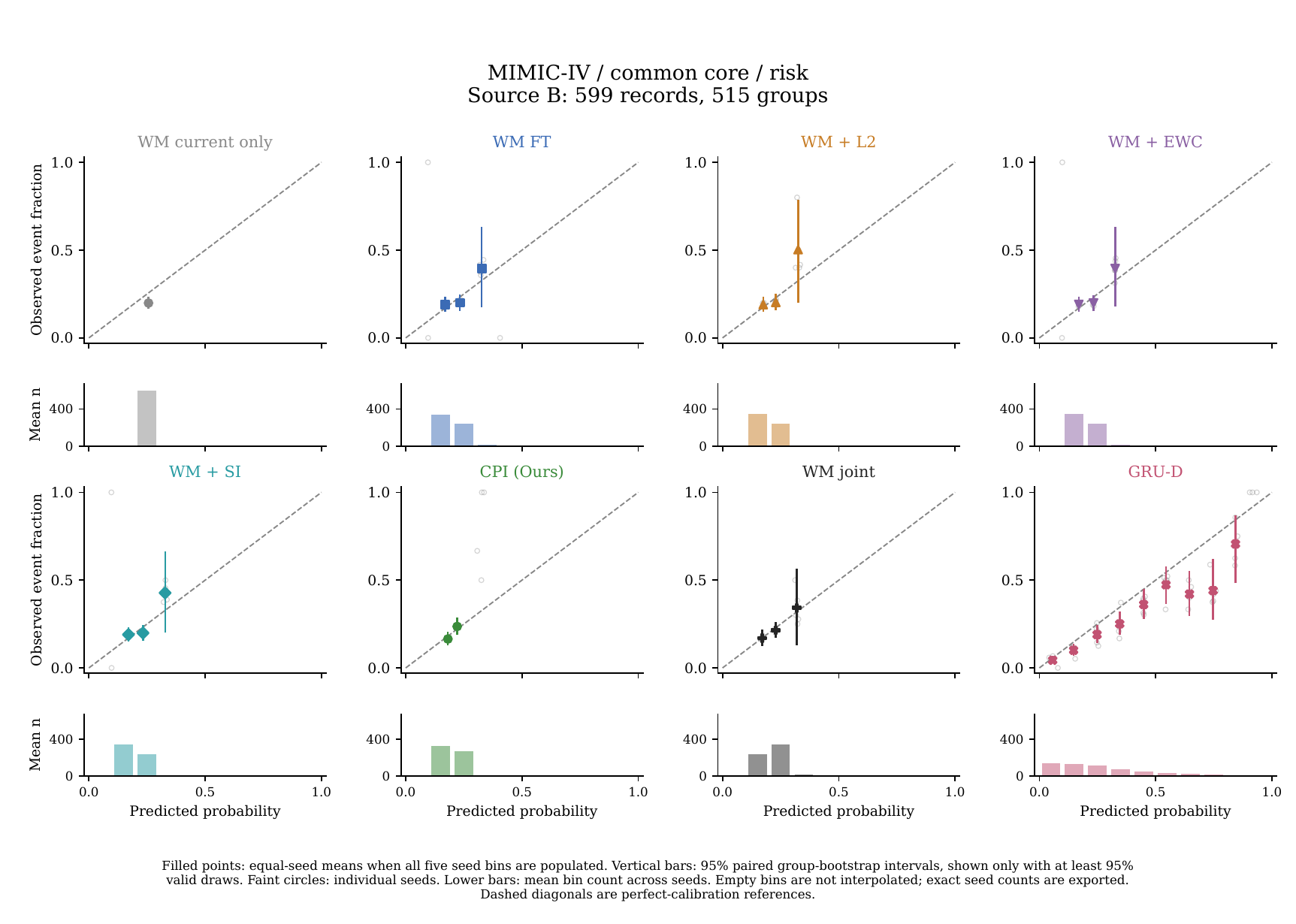}

\caption{MIMIC-IV / common core / risk. Reliability bins retain sample counts and omit empty-bin interpolations.}

\end{figure}

\clearpage

\begin{figure}[!ht]\centering

\includegraphics[width=0.98\textwidth]{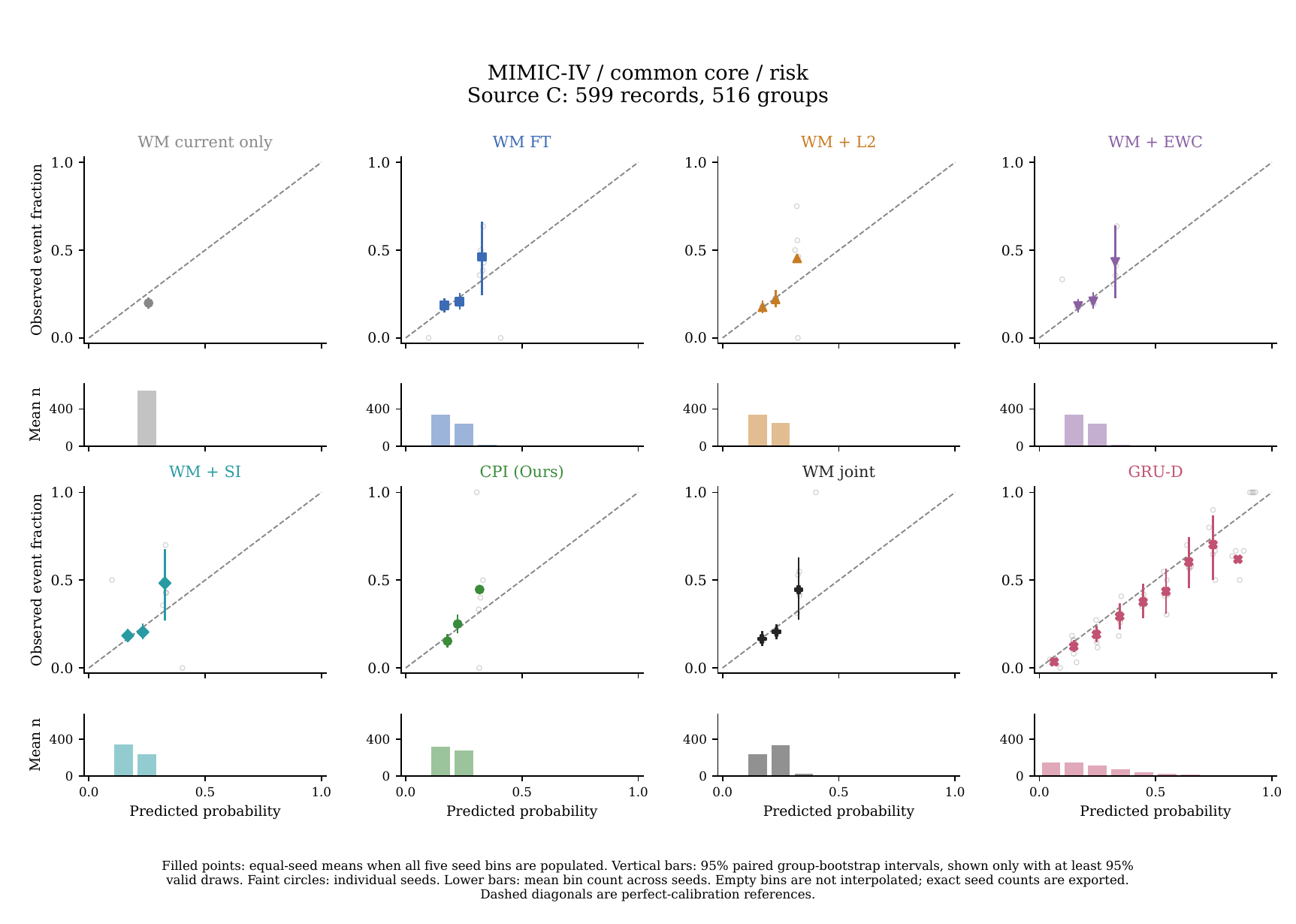}

\caption{MIMIC-IV / common core / risk. Reliability bins retain sample counts and omit empty-bin interpolations.}

\end{figure}

\clearpage

\begin{figure}[!ht]\centering

\includegraphics[width=0.98\textwidth]{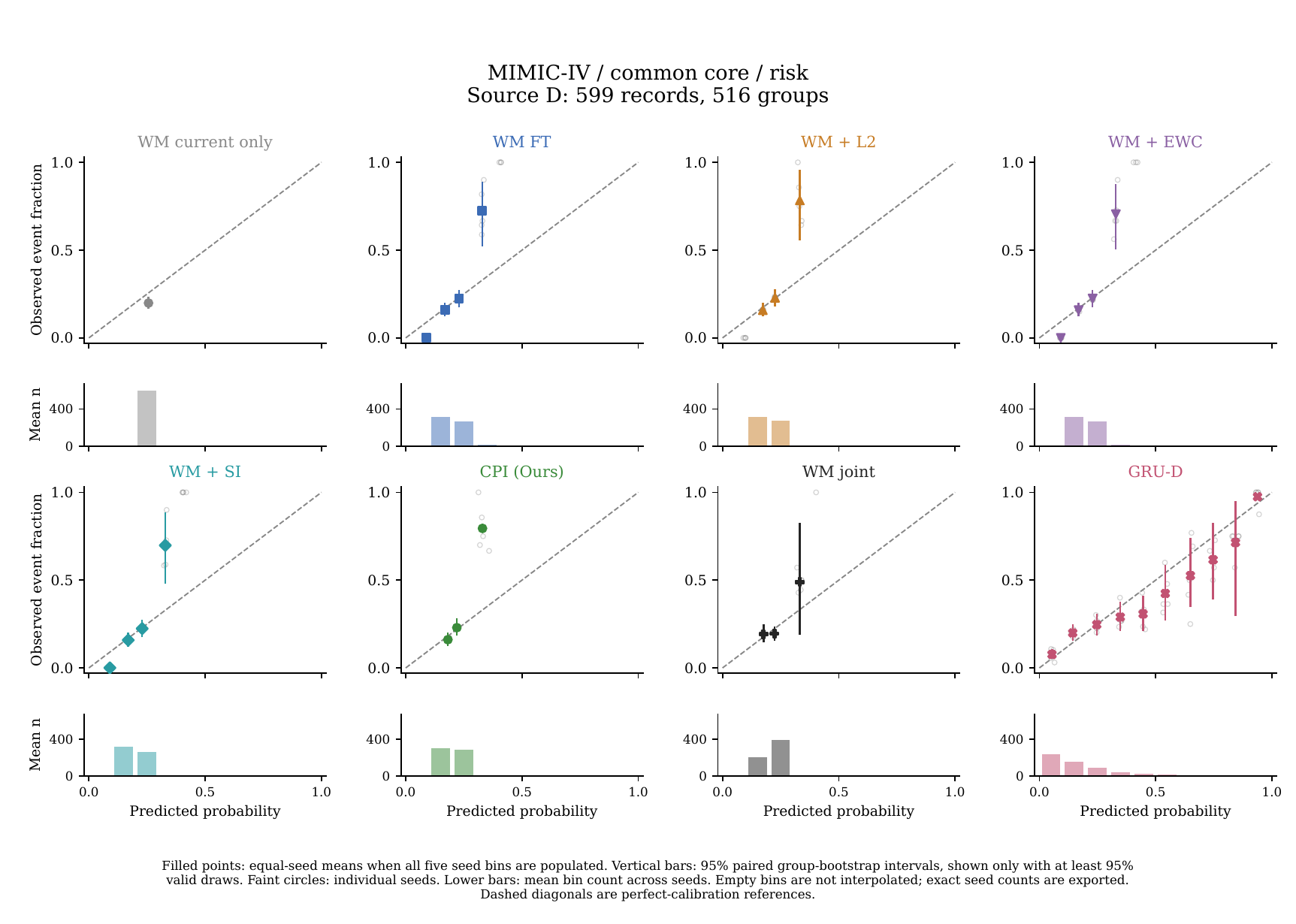}

\caption{MIMIC-IV / common core / risk. Reliability bins retain sample counts and omit empty-bin interpolations.}

\end{figure}

\clearpage

\begin{figure}[!ht]\centering

\includegraphics[width=0.98\textwidth]{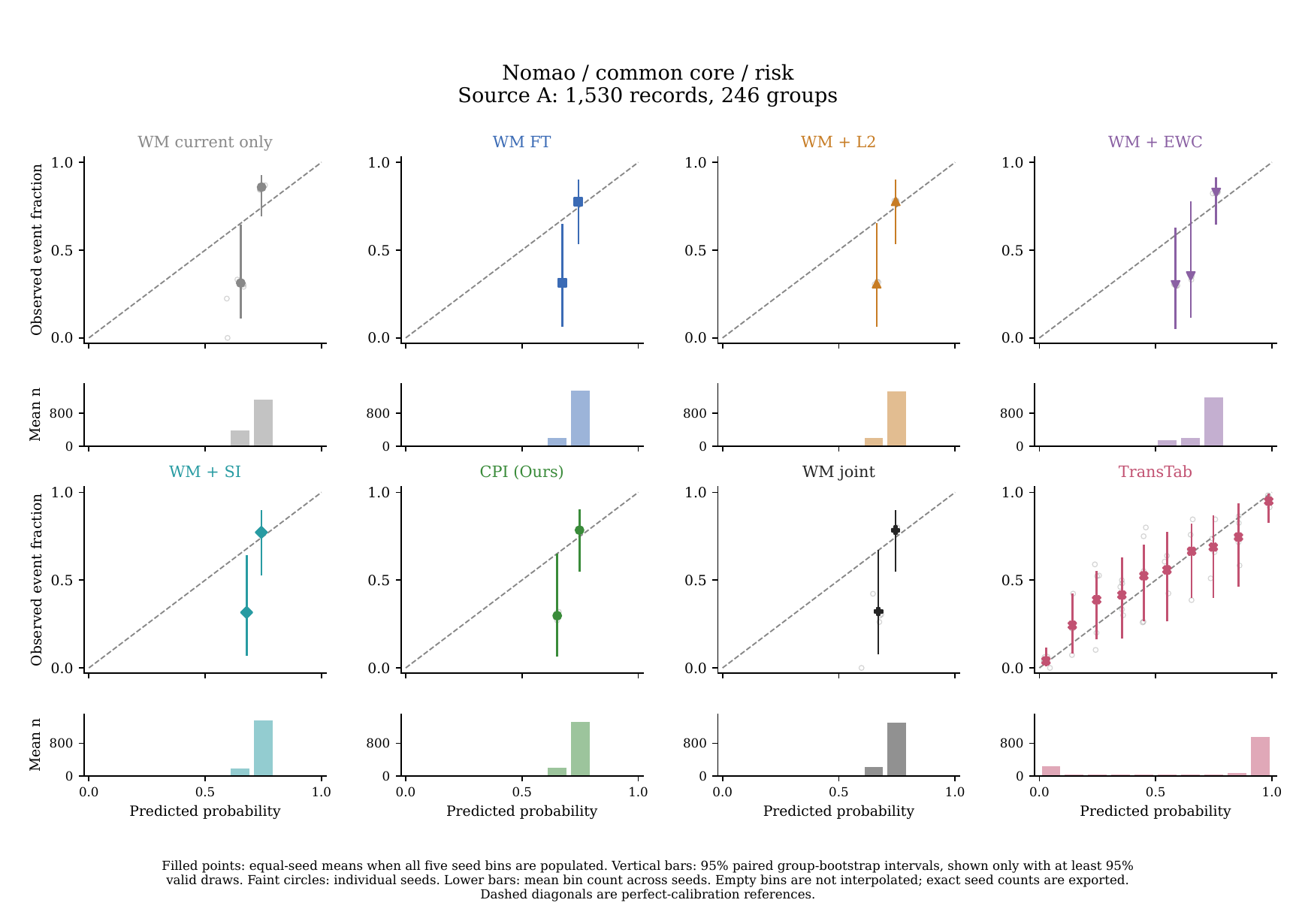}

\caption{Nomao / common core / risk. Reliability bins retain sample counts and omit empty-bin interpolations.}

\end{figure}

\clearpage

\begin{figure}[!ht]\centering

\includegraphics[width=0.98\textwidth]{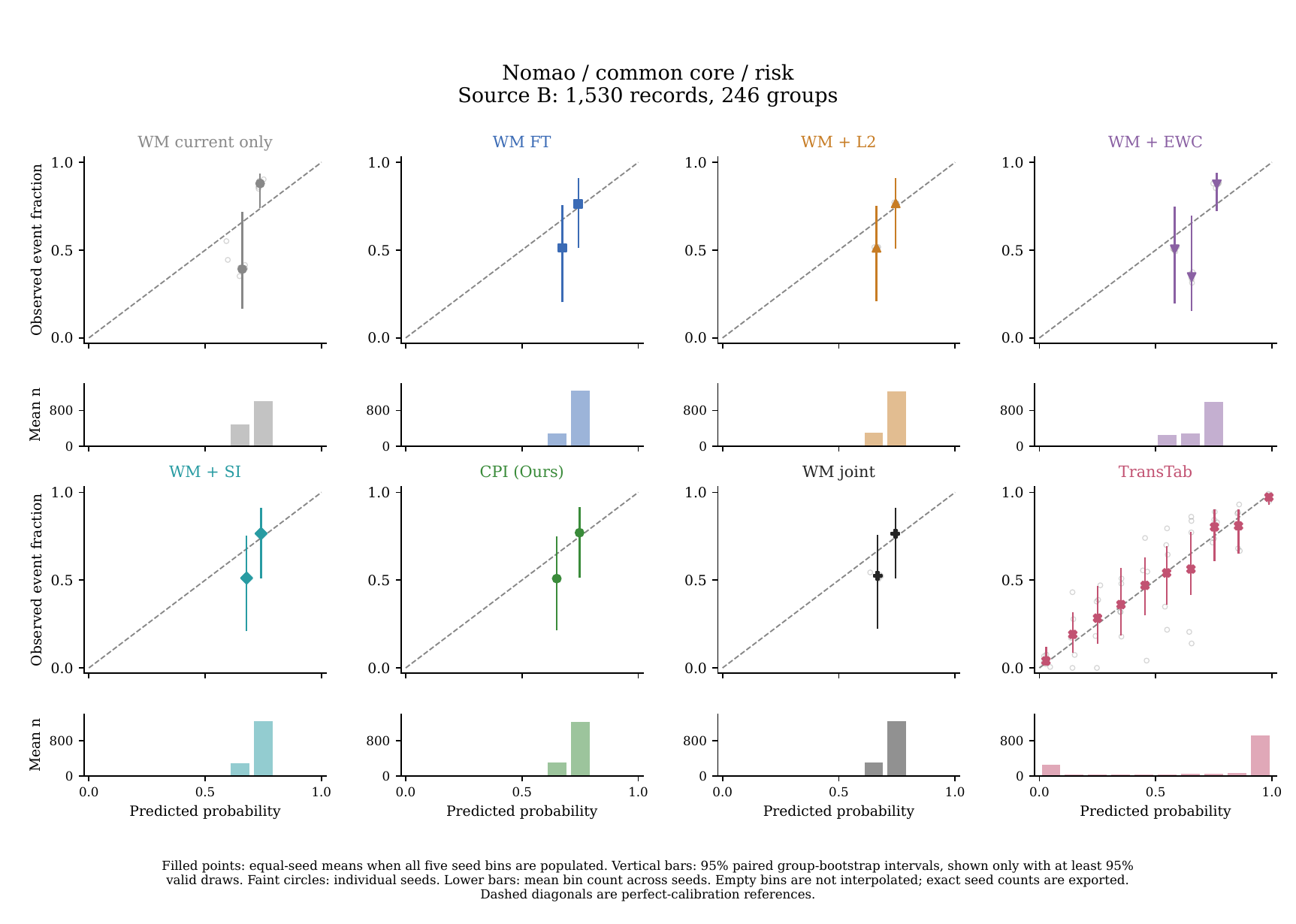}

\caption{Nomao / common core / risk. Reliability bins retain sample counts and omit empty-bin interpolations.}

\end{figure}

\clearpage

\begin{figure}[!ht]\centering

\includegraphics[width=0.98\textwidth]{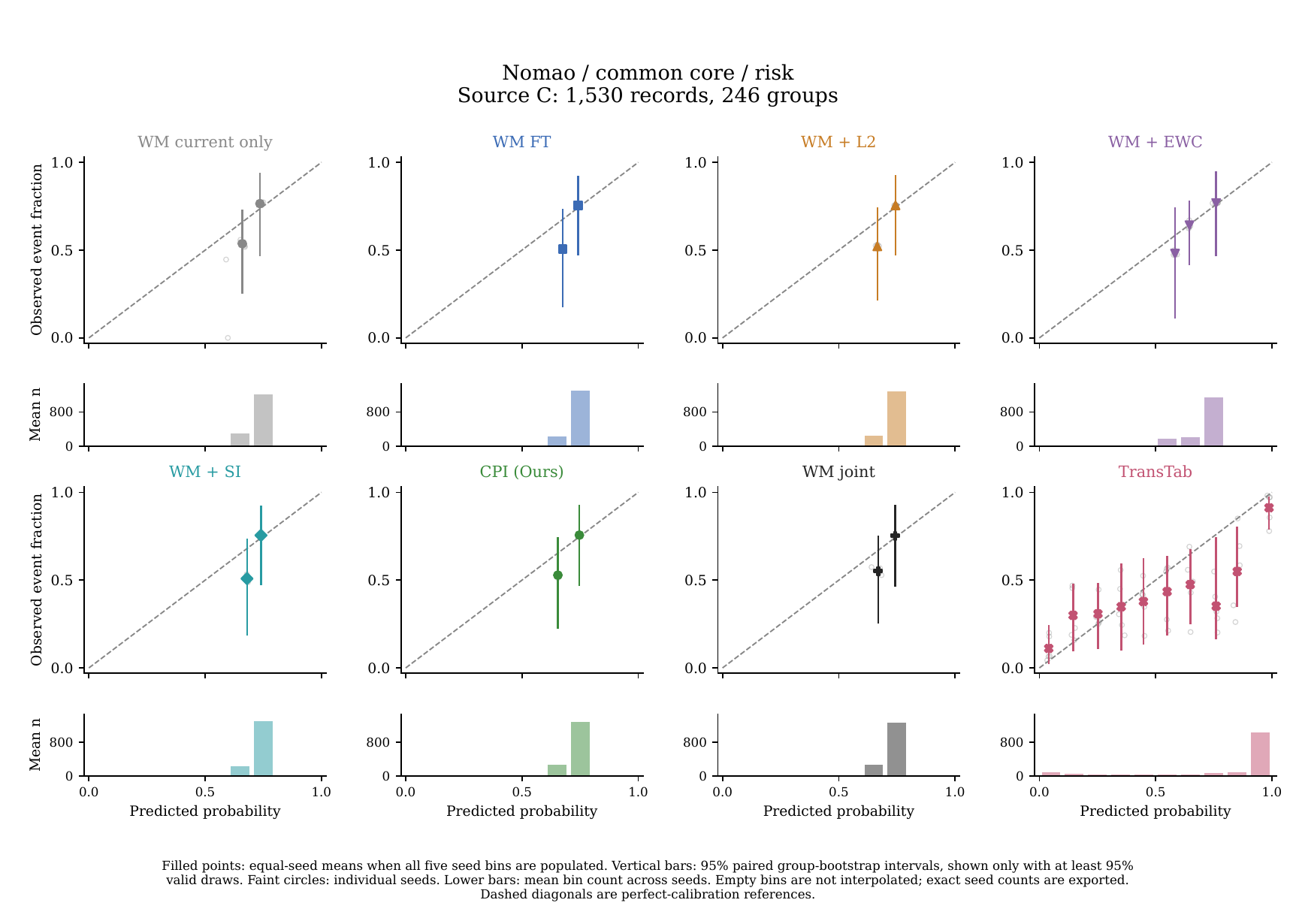}

\caption{Nomao / common core / risk. Reliability bins retain sample counts and omit empty-bin interpolations.}

\end{figure}

\clearpage

\begin{figure}[!ht]\centering

\includegraphics[width=0.98\textwidth]{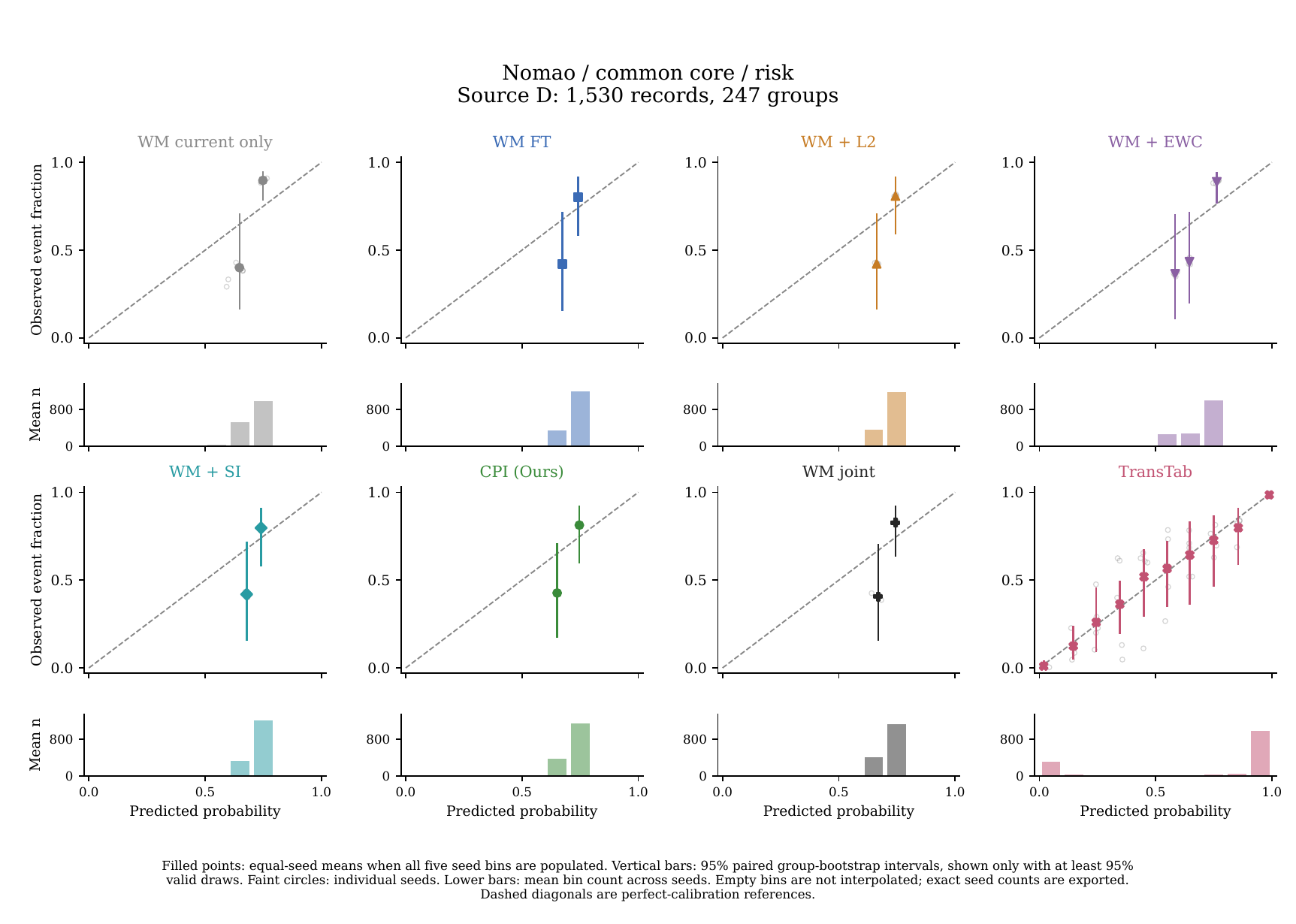}

\caption{Nomao / common core / risk. Reliability bins retain sample counts and omit empty-bin interpolations.}

\end{figure}

\clearpage

\begin{figure}[!ht]\centering

\includegraphics[width=0.98\textwidth]{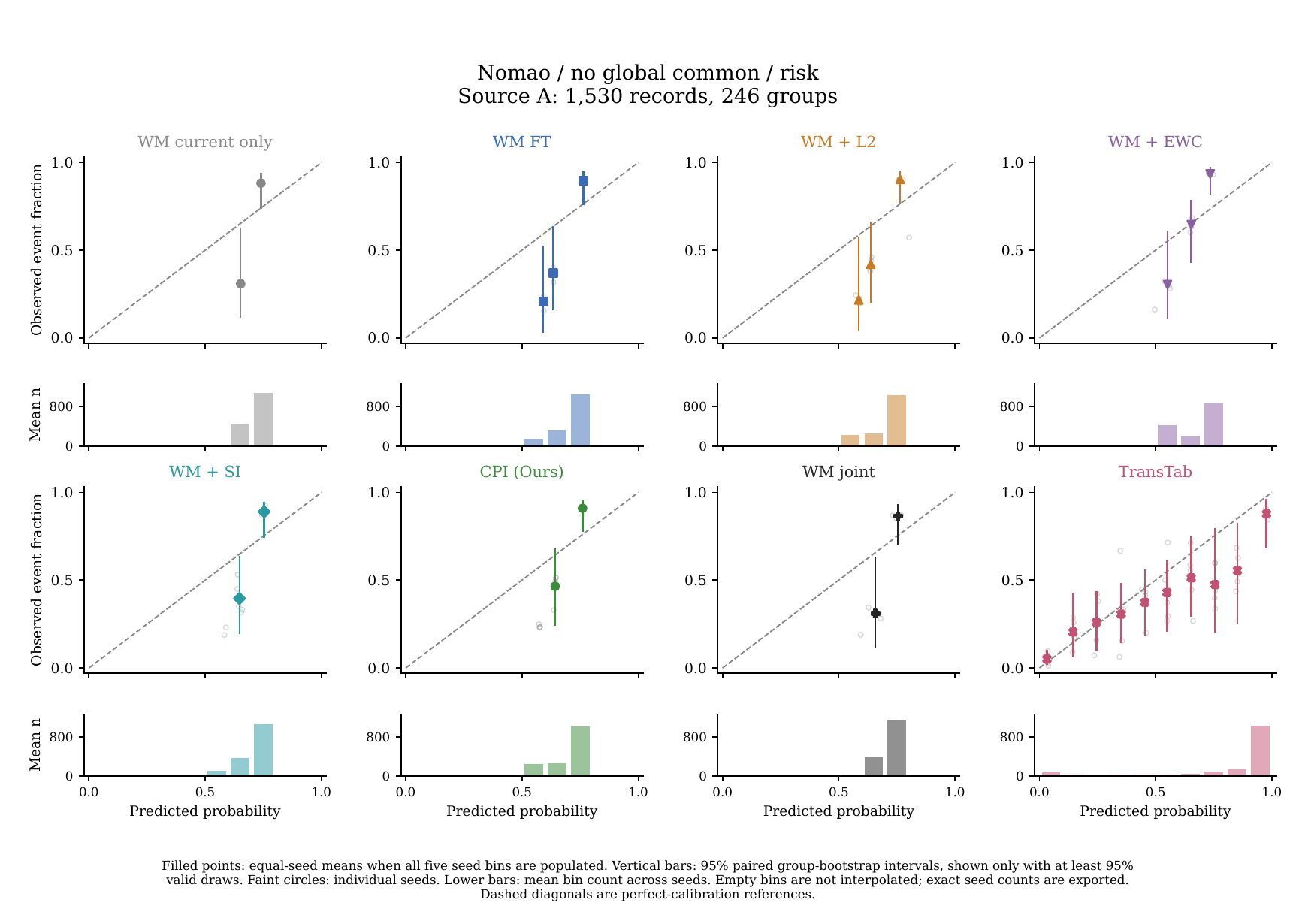}

\caption{Nomao / no global common / risk. Reliability bins retain sample counts and omit empty-bin interpolations.}

\end{figure}

\clearpage

\begin{figure}[!ht]\centering

\includegraphics[width=0.98\textwidth]{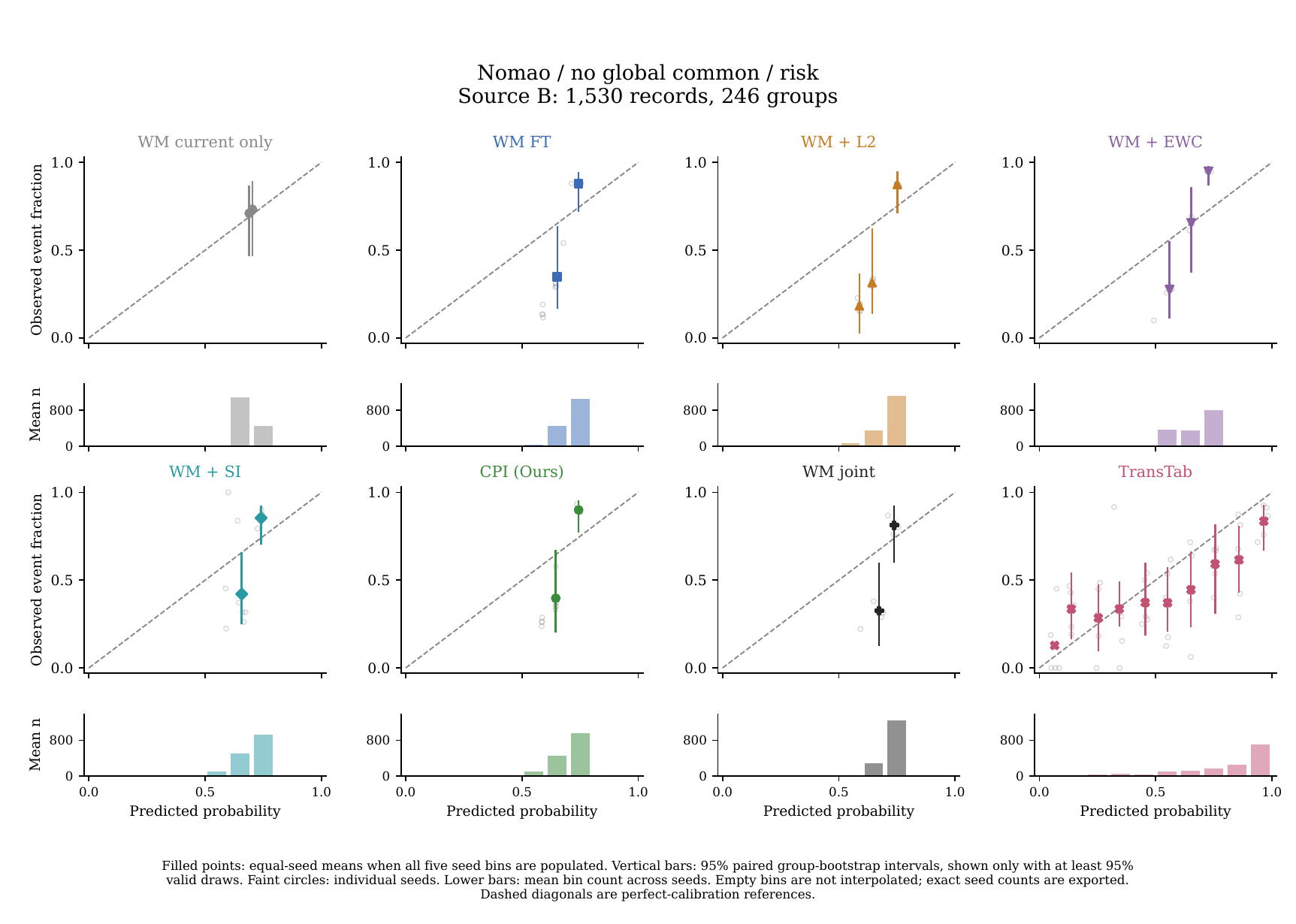}

\caption{Nomao / no global common / risk. Reliability bins retain sample counts and omit empty-bin interpolations.}

\end{figure}

\clearpage

\begin{figure}[!ht]\centering

\includegraphics[width=0.98\textwidth]{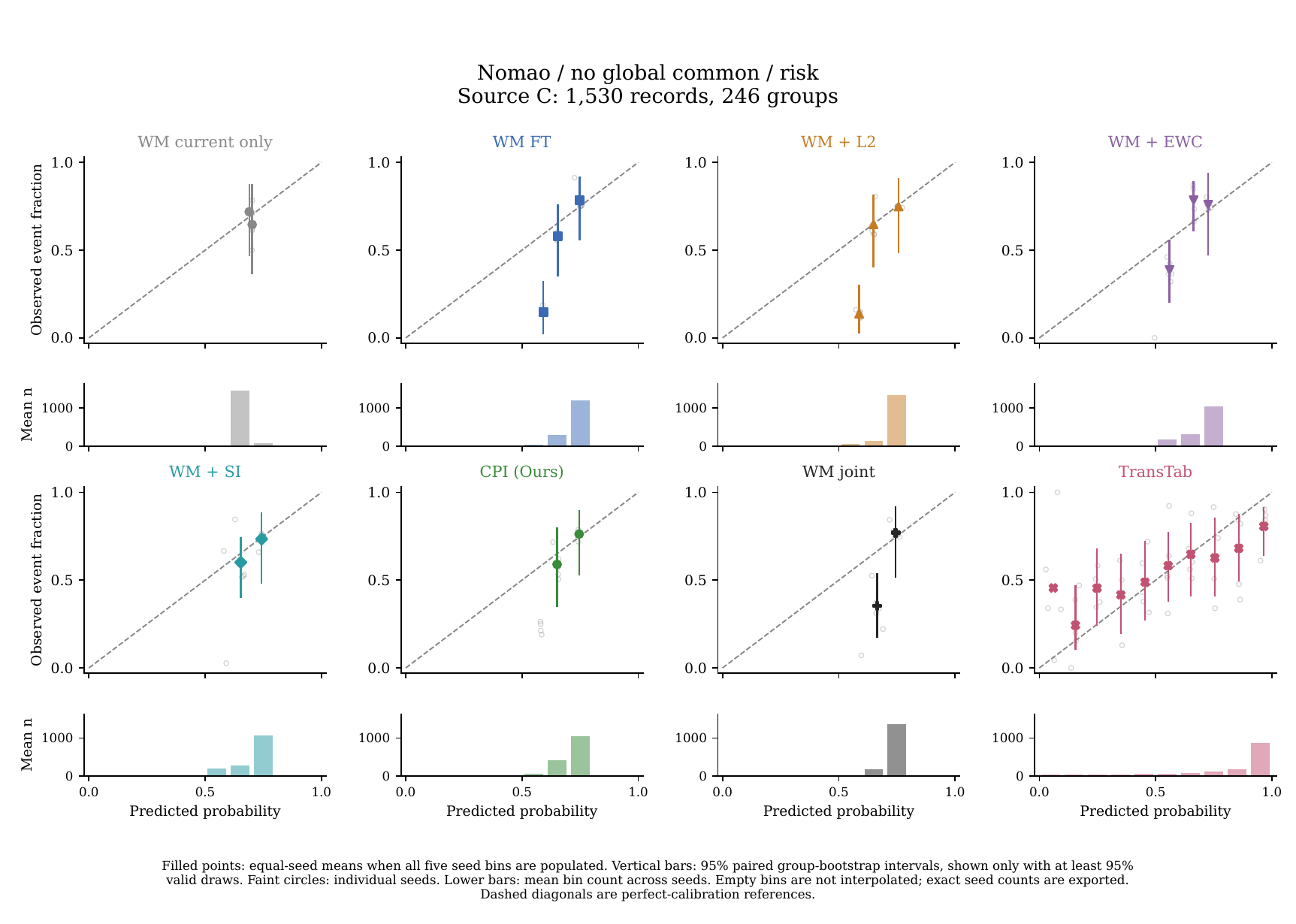}

\caption{Nomao / no global common / risk. Reliability bins retain sample counts and omit empty-bin interpolations.}

\end{figure}

\clearpage

\begin{figure}[!ht]\centering

\includegraphics[width=0.98\textwidth]{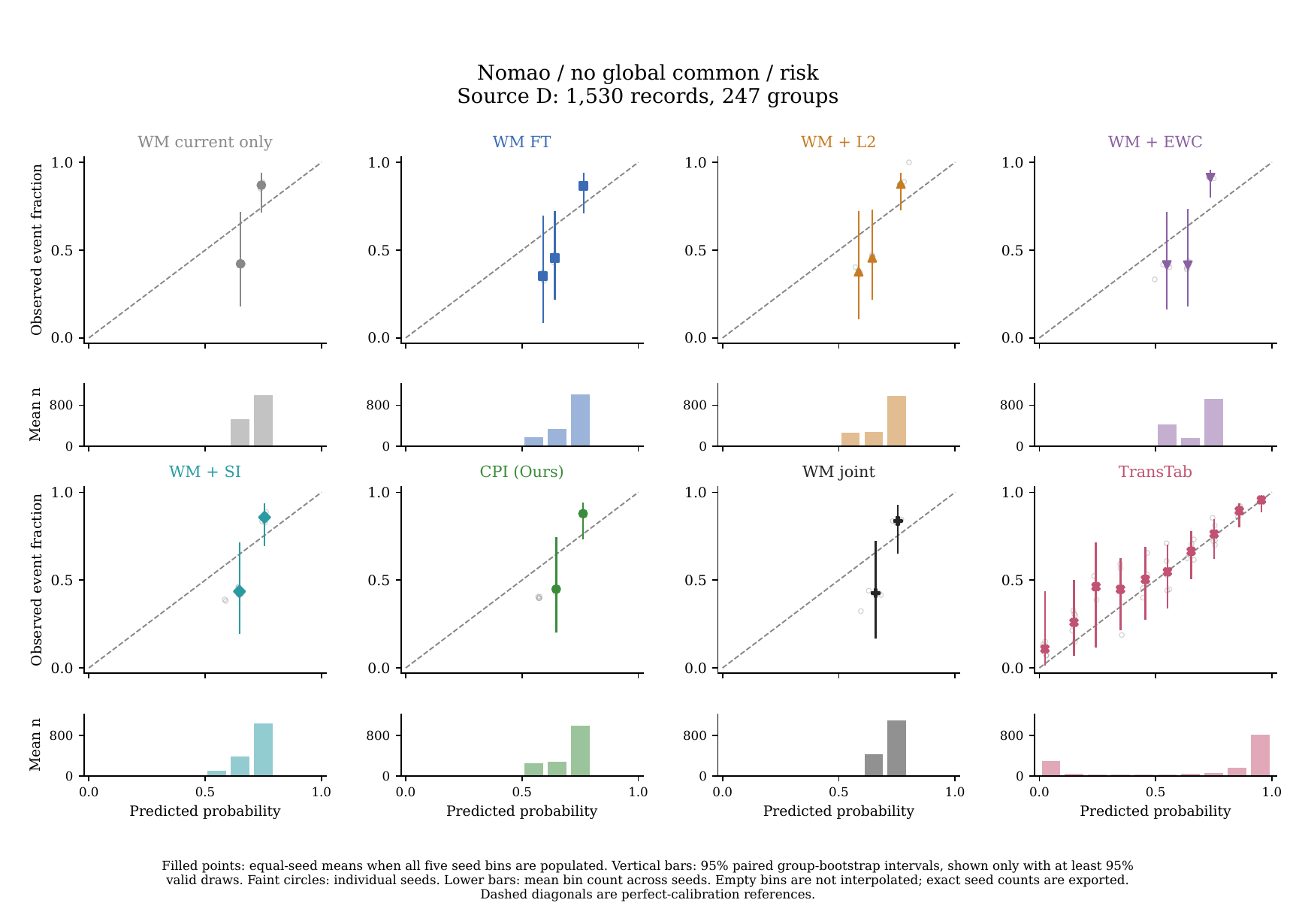}

\caption{Nomao / no global common / risk. Reliability bins retain sample counts and omit empty-bin interpolations.}

\end{figure}

\clearpage

\clearpage

\subsection{KL Sensitivity}

\begin{figure}[!ht]\centering

\includegraphics[width=0.49\textwidth]{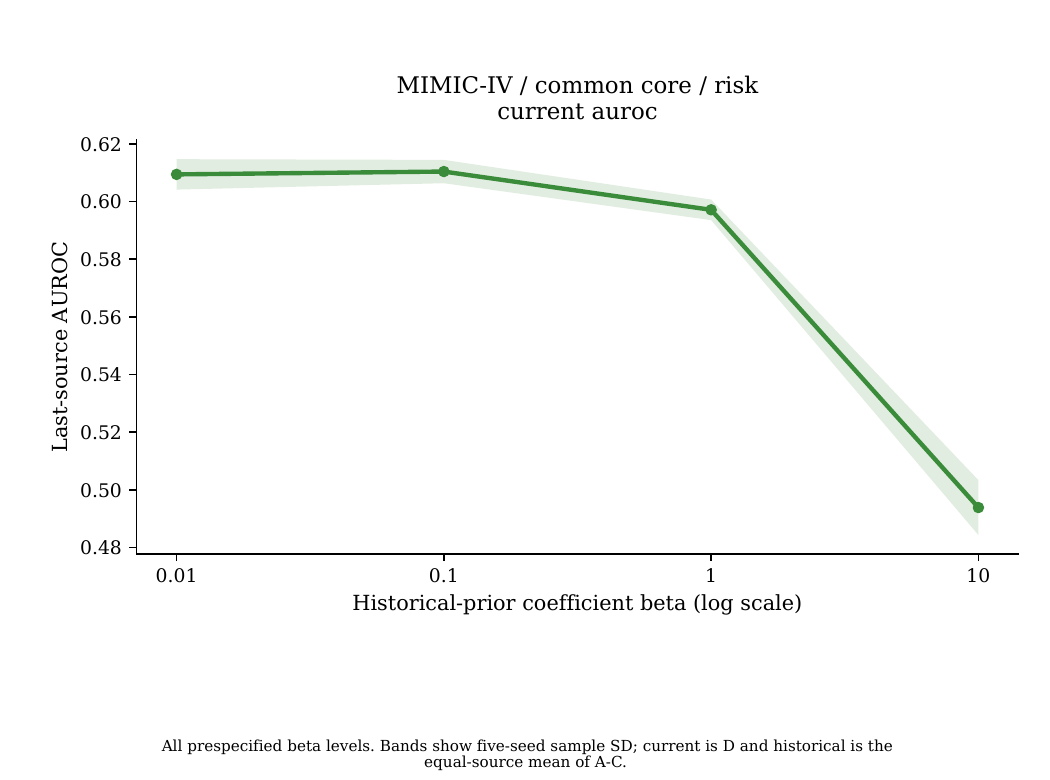}\hfill\includegraphics[width=0.49\textwidth]{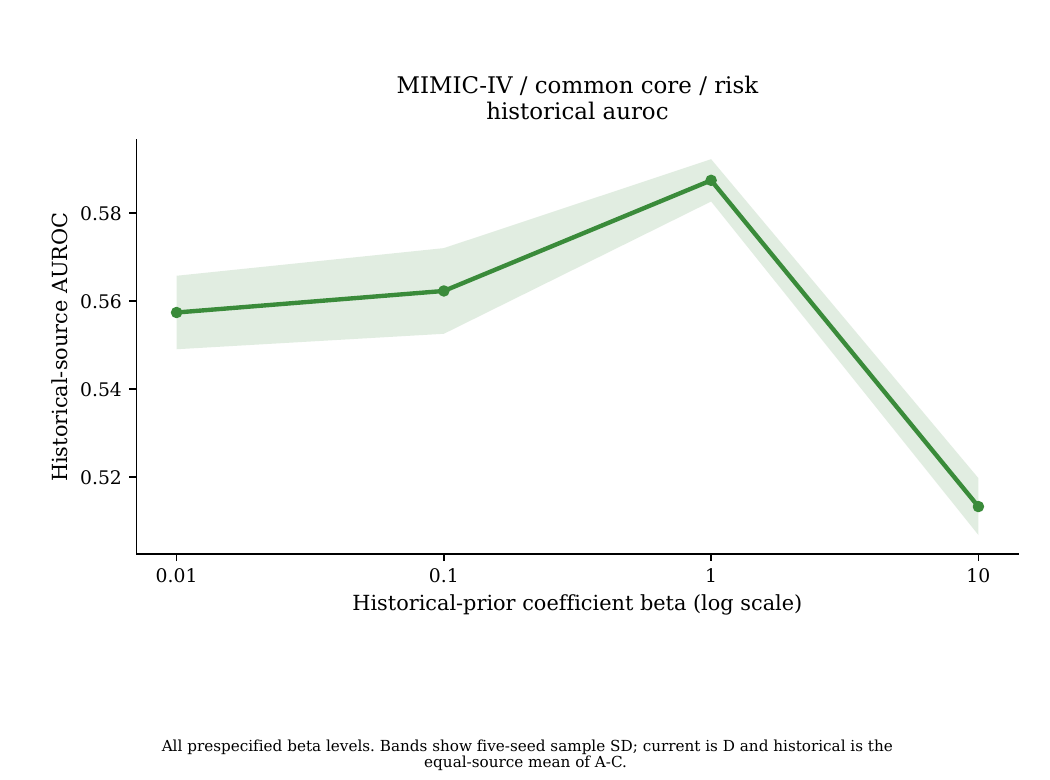}

\caption{MIMIC-IV / common core / risk; MIMIC-IV / common core / risk. Uncertainty definitions appear within each panel.}

\end{figure}

\begin{figure}[!ht]\centering

\includegraphics[width=0.49\textwidth]{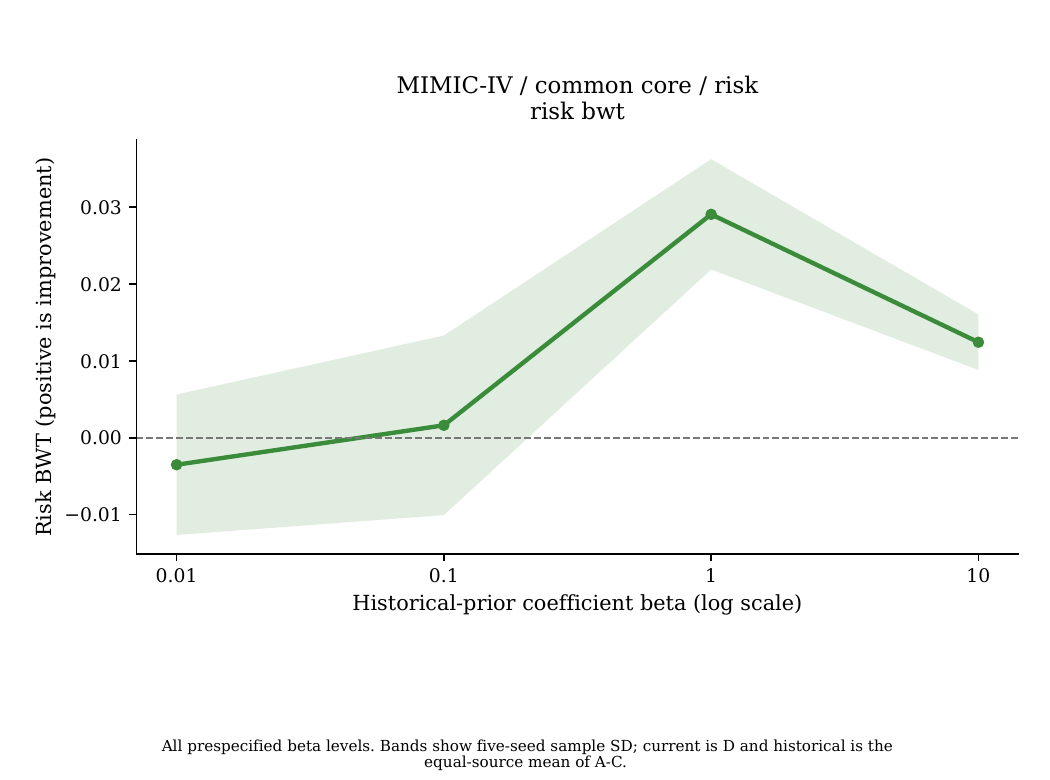}\hfill\includegraphics[width=0.49\textwidth]{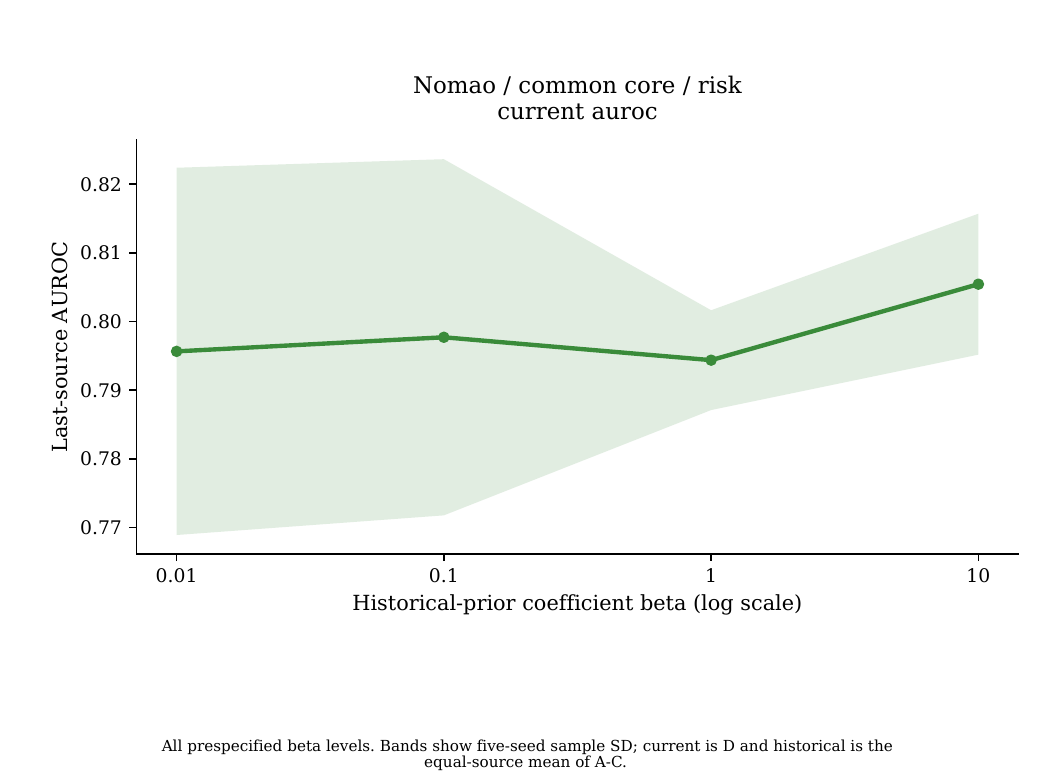}

\caption{MIMIC-IV / common core / risk; Nomao / common core / risk. Uncertainty definitions appear within each panel.}

\end{figure}

\clearpage

\begin{figure}[!ht]\centering

\includegraphics[width=0.49\textwidth]{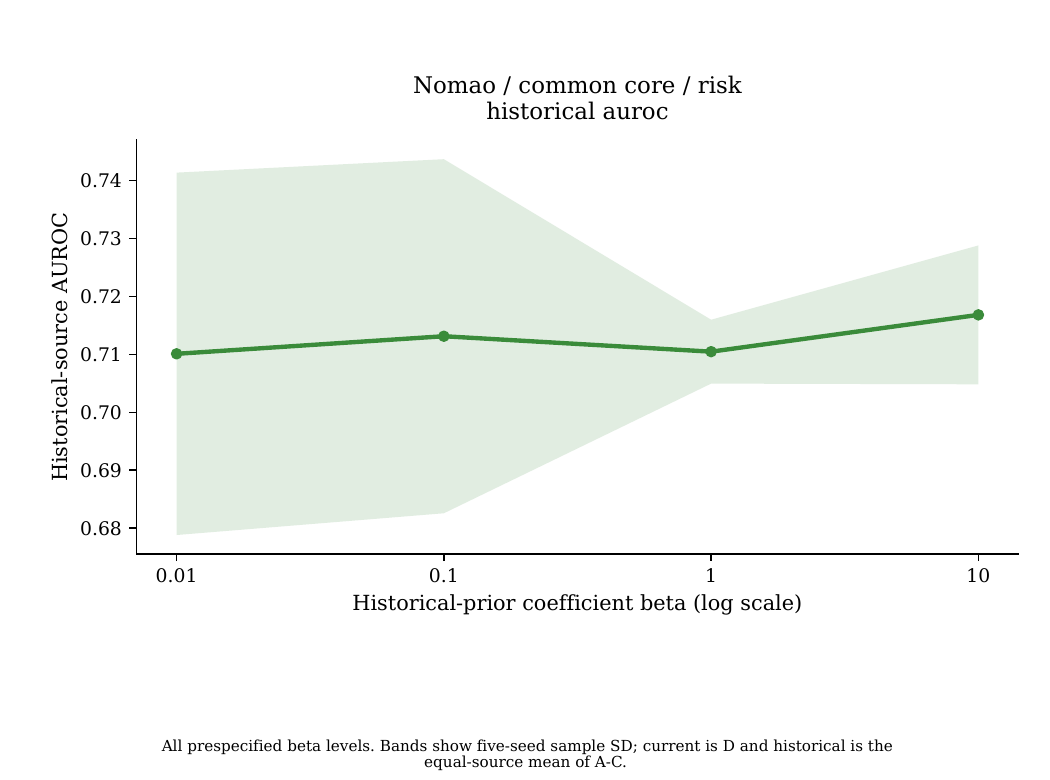}\hfill\includegraphics[width=0.49\textwidth]{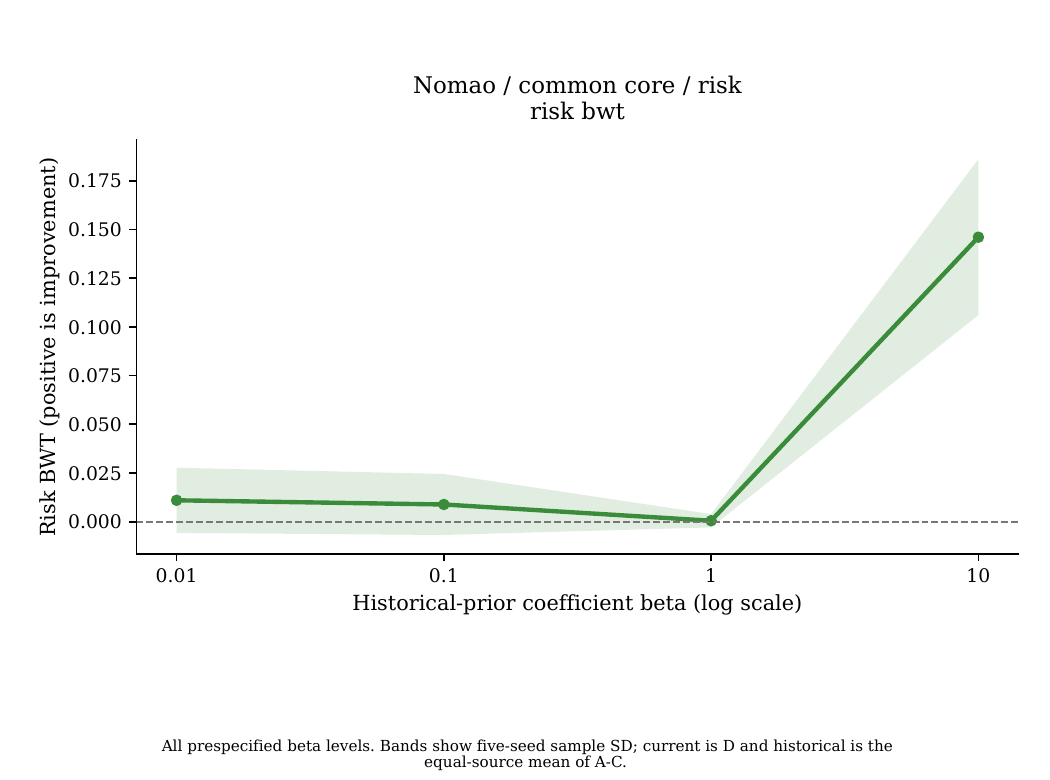}

\caption{Nomao / common core / risk; Nomao / common core / risk. Uncertainty definitions appear within each panel.}

\end{figure}

\clearpage

\subsection{Cost and Retention}

\begin{figure}[!ht]\centering

\includegraphics[width=0.49\textwidth]{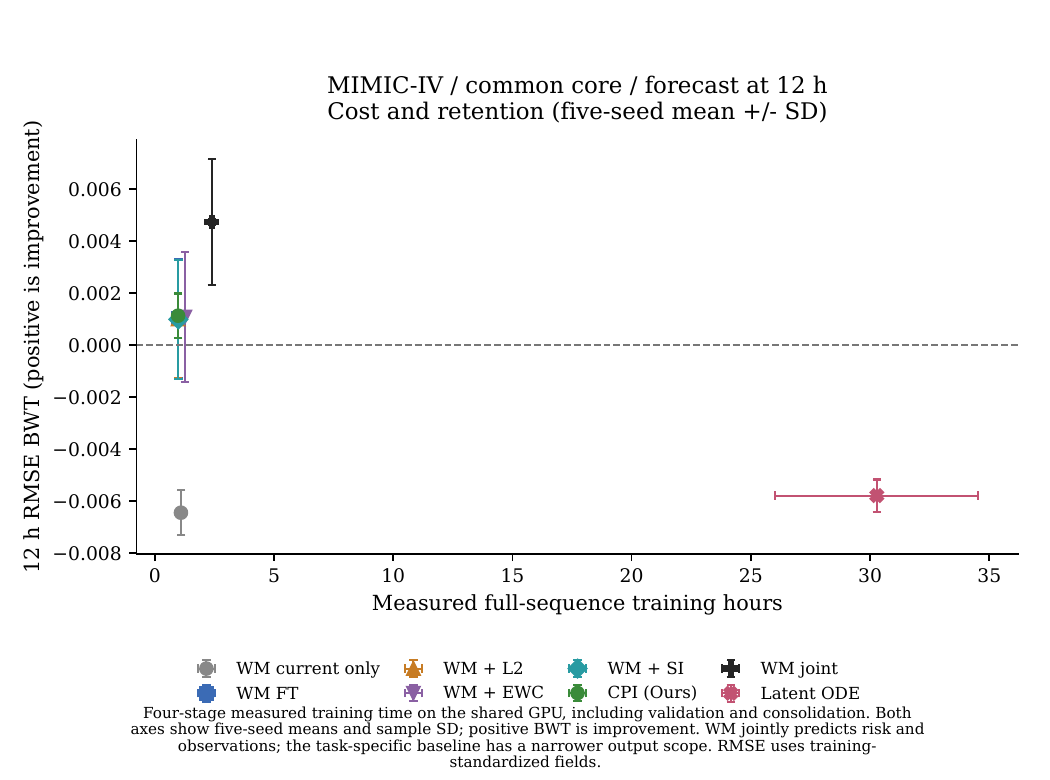}\hfill\includegraphics[width=0.49\textwidth]{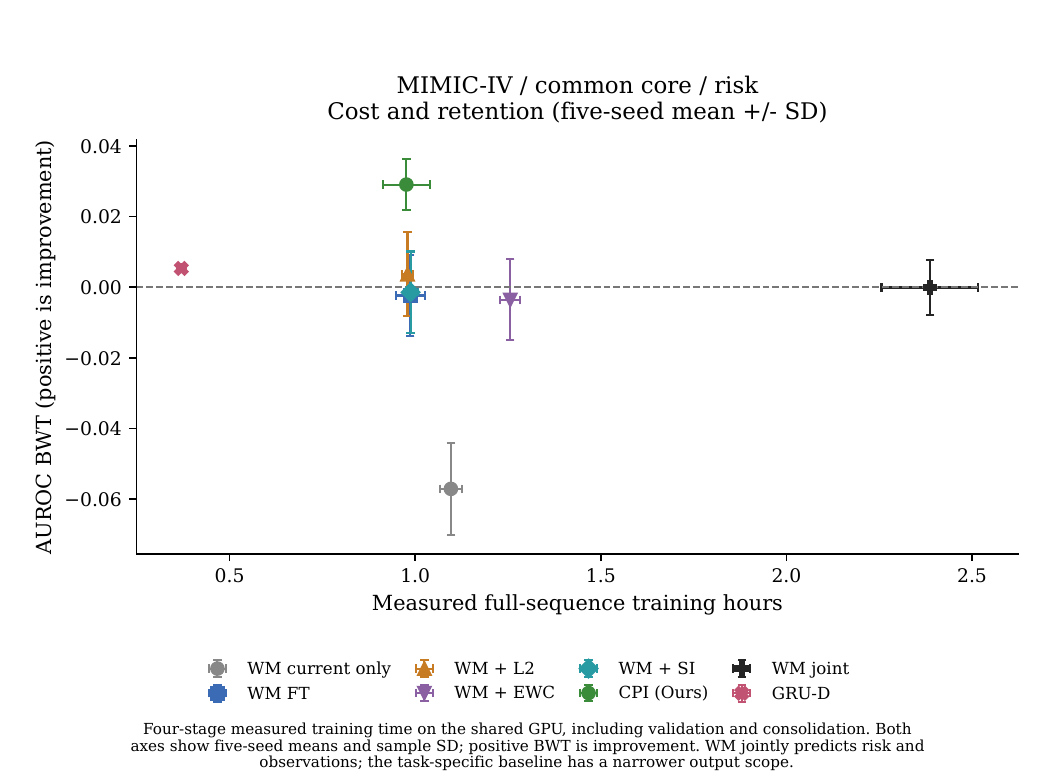}

\caption{MIMIC-IV / common core / forecast at 12 h; MIMIC-IV / common core / risk. Uncertainty definitions appear within each panel.}

\end{figure}

\begin{figure}[!ht]\centering

\includegraphics[width=0.49\textwidth]{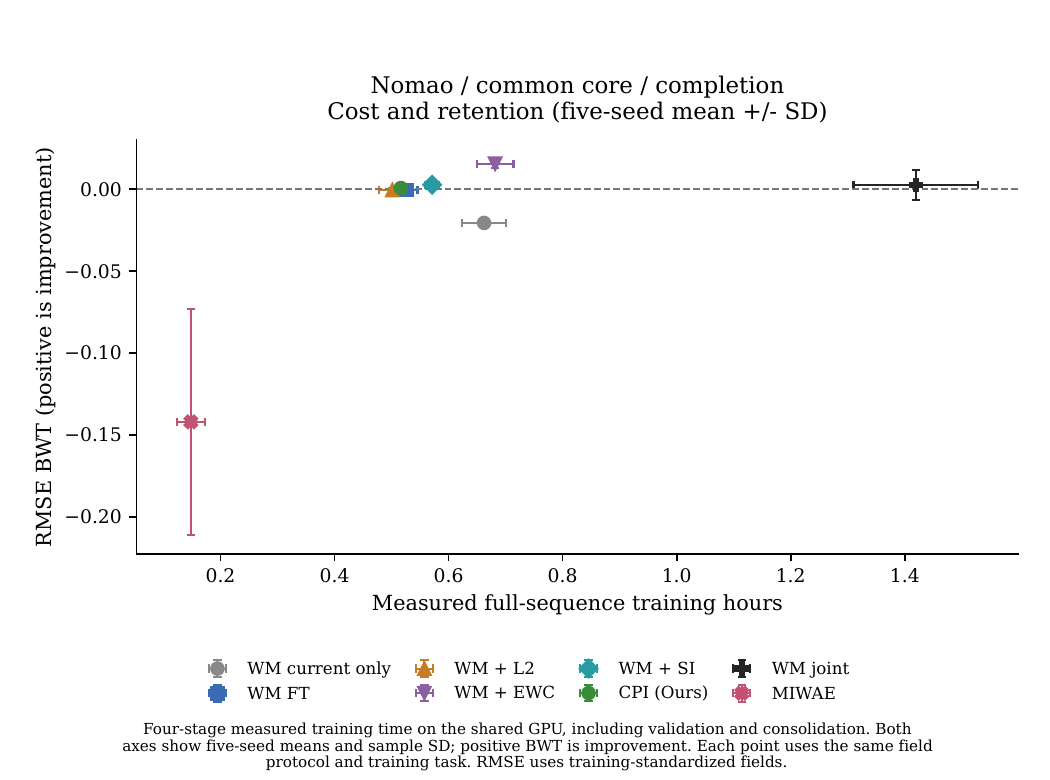}\hfill\includegraphics[width=0.49\textwidth]{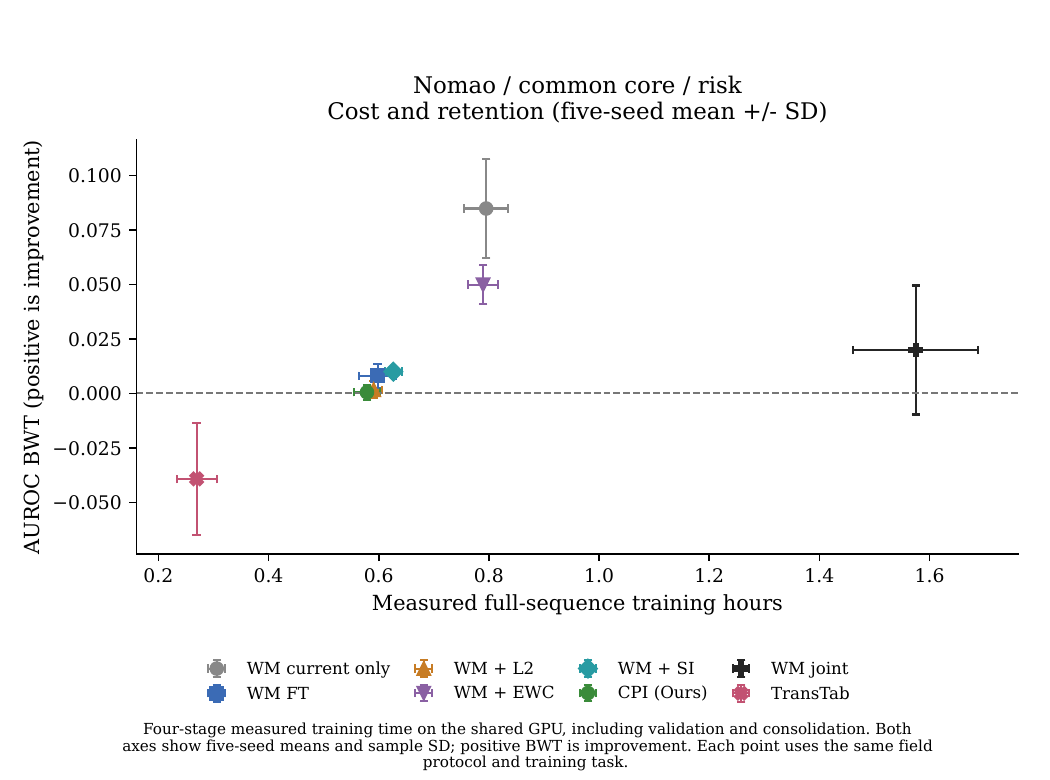}

\caption{Nomao / common core / completion; Nomao / common core / risk. Uncertainty definitions appear within each panel.}

\end{figure}

\clearpage

\begin{figure}[!ht]\centering

\includegraphics[width=0.49\textwidth]{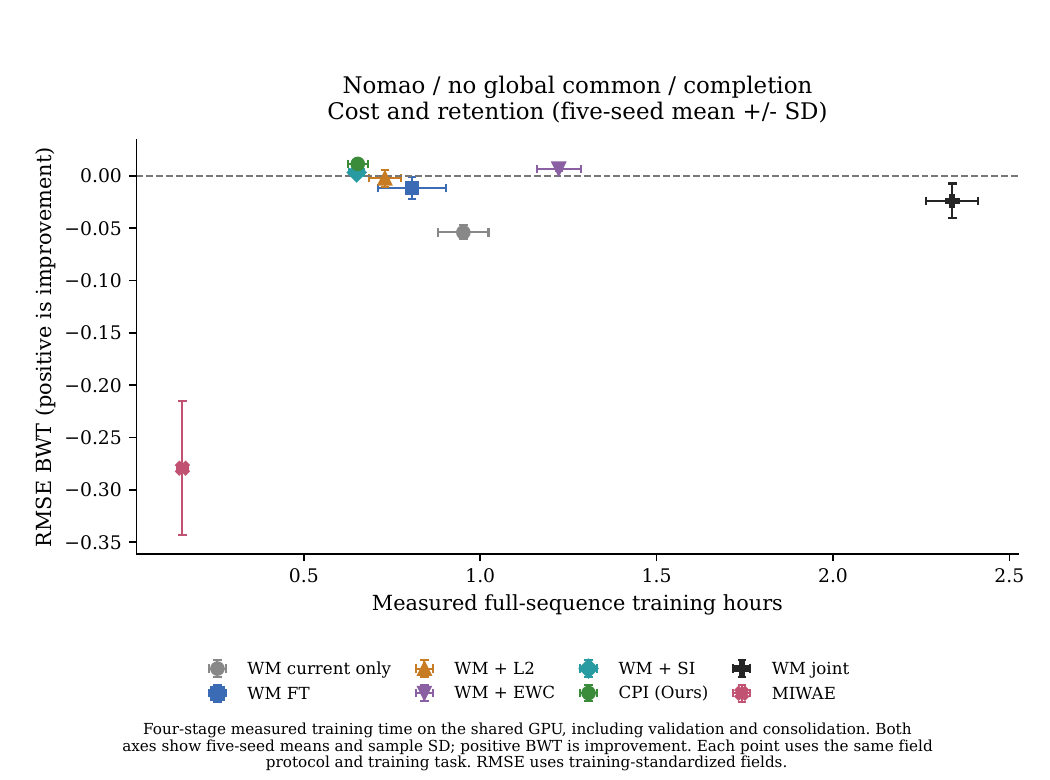}\hfill\includegraphics[width=0.49\textwidth]{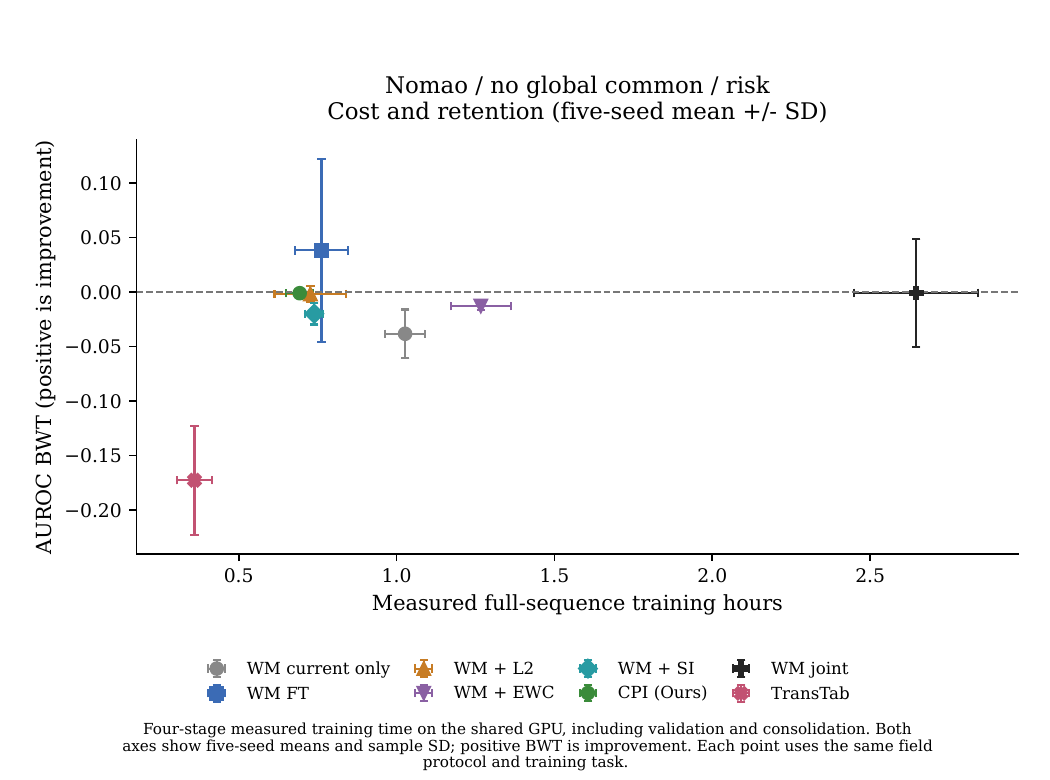}

\caption{Nomao / no global common / completion; Nomao / no global common / risk. Uncertainty definitions appear within each panel.}

\end{figure}

\clearpage

\section{Observed-Target Forecast Examples}

These panels use archived final-checkpoint predictions at measured target cells. Twelve cases and their prefix fields were selected before inspecting prediction quality, stratified by prefix missingness. Four additional failure cases are selected post hoc by largest CPI error within each source; their displayed fields are the highest-error measured fields. All cases use seed 0. Clinical identifiers and absolute dates are omitted.

Vertical intervals are 90\% posterior-predictive intervals, not seed standard deviations. Future truth is an evaluation overlay and was excluded from inference. The plots show predictions only where the original evaluation stored an observed target. Missing future targets remain blank, so these panels do not claim dense trajectories or predictions at unmeasured cells. Cases without observed targets in their prespecified fields are retained to show the limits of sparse follow-up.

\begin{figure}[!ht]\centering

\includegraphics[width=0.96\textwidth]{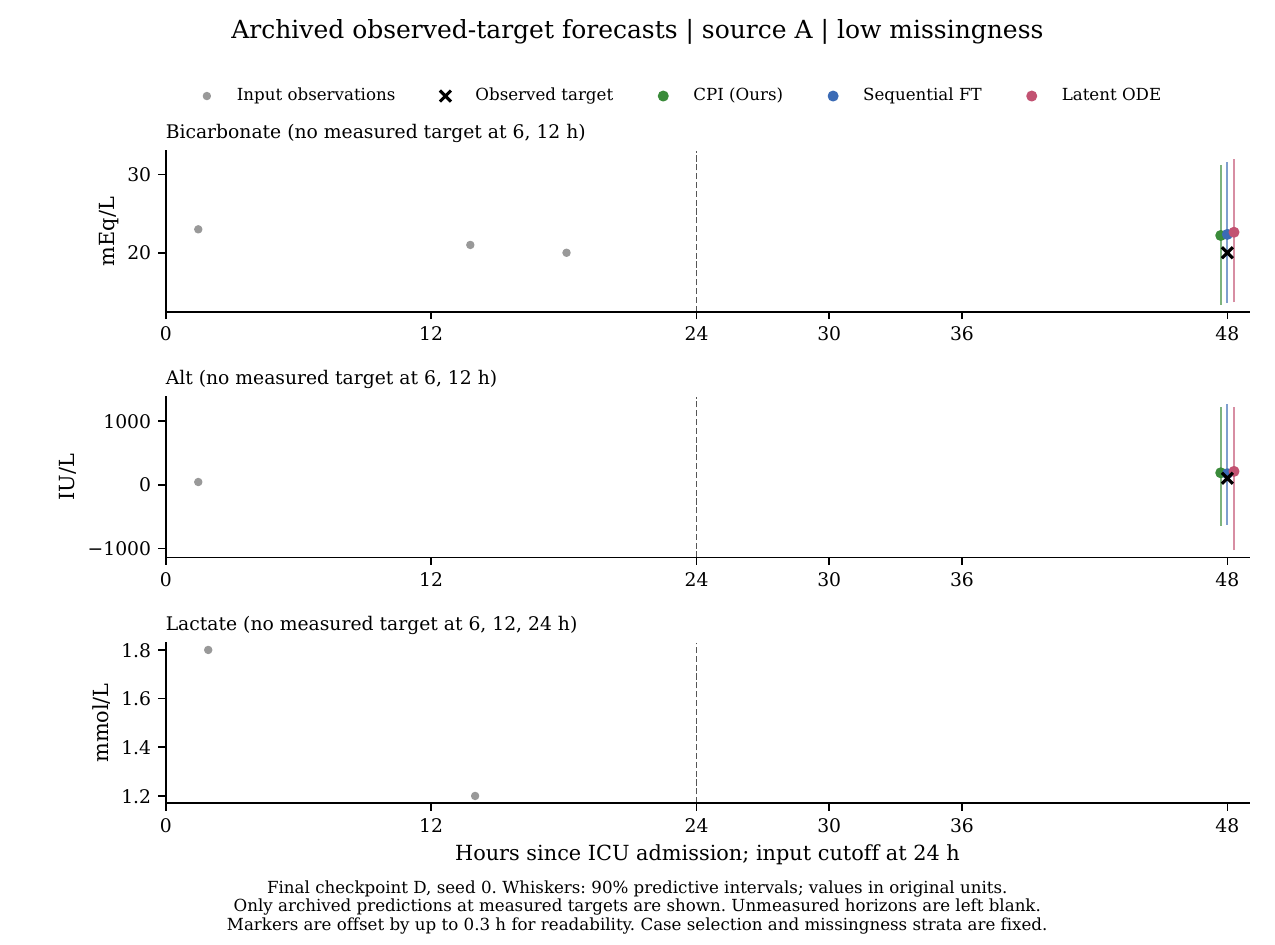}

\caption{MIMIC-IV / source A / low missingness. 2 measured target cells in the displayed fields.}

\end{figure}

\clearpage

\begin{figure}[!ht]\centering

\includegraphics[width=0.96\textwidth]{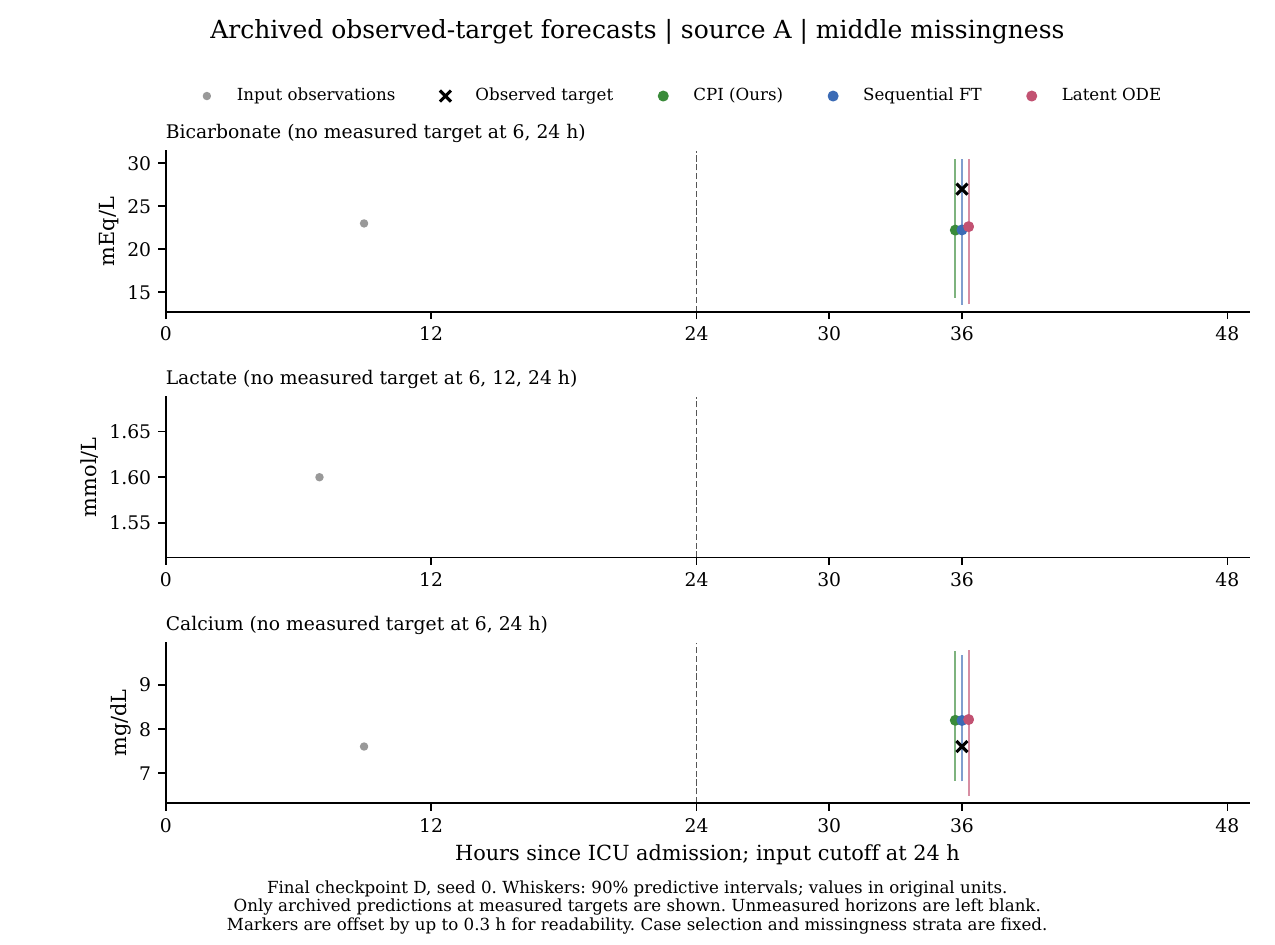}

\caption{MIMIC-IV / source A / middle missingness. 2 measured target cells in the displayed fields.}

\end{figure}

\clearpage

\begin{figure}[!ht]\centering

\includegraphics[width=0.96\textwidth]{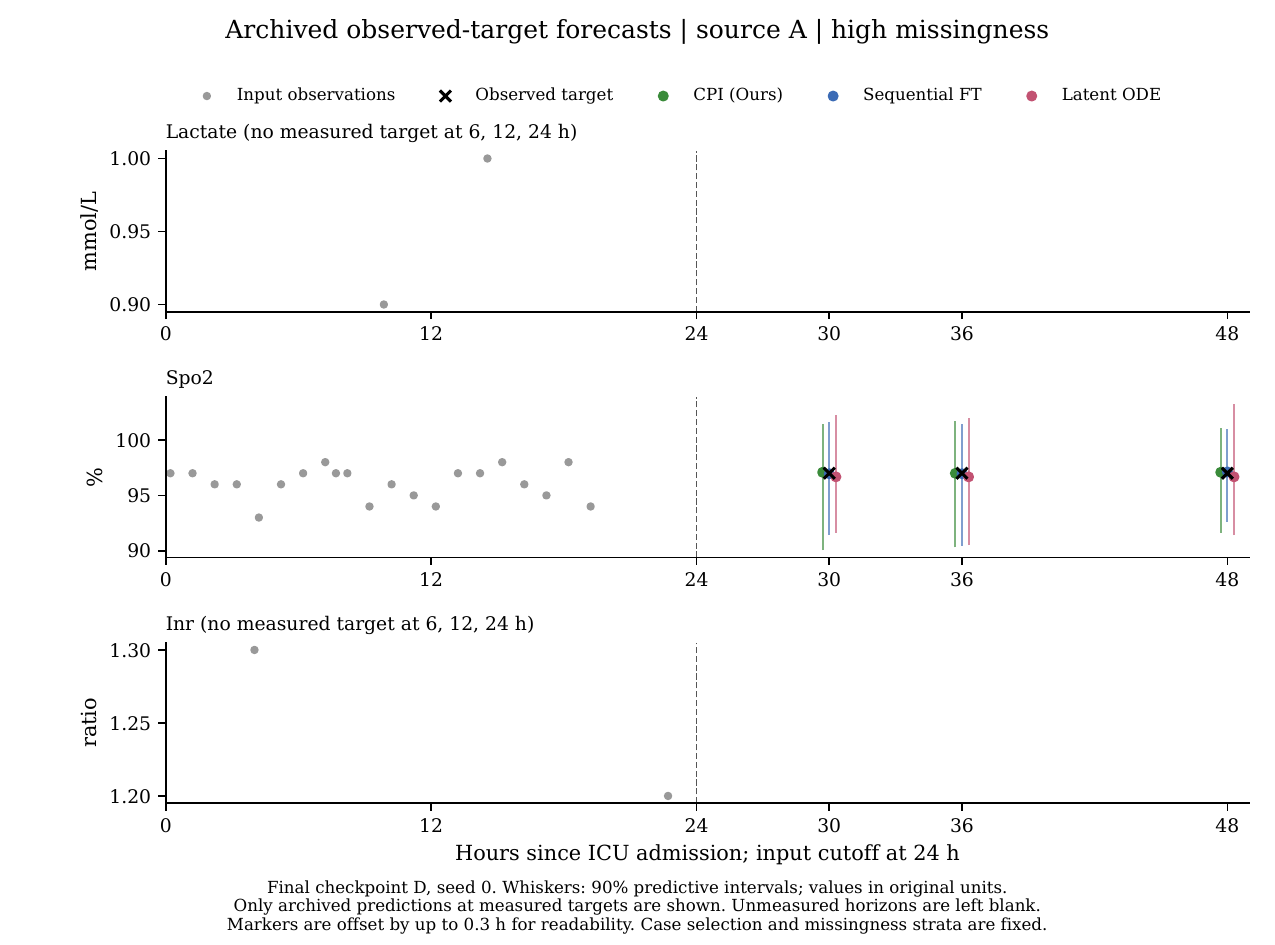}

\caption{MIMIC-IV / source A / high missingness. 3 measured target cells in the displayed fields.}

\end{figure}

\clearpage

\begin{figure}[!ht]\centering

\includegraphics[width=0.96\textwidth]{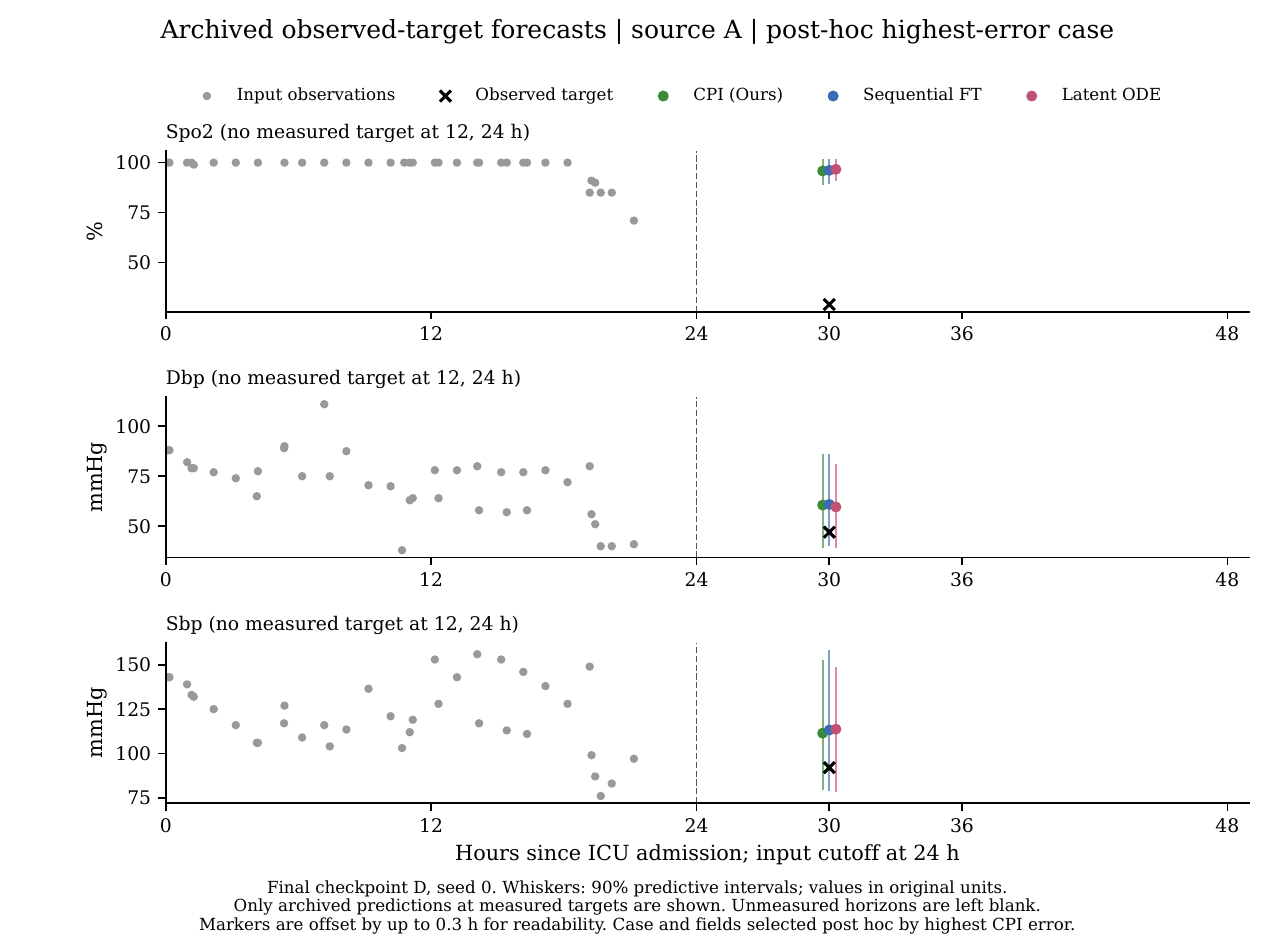}

\caption{MIMIC-IV / source A / post-hoc highest-error case. 3 measured target cells in the displayed fields.}

\end{figure}

\clearpage

\begin{figure}[!ht]\centering

\includegraphics[width=0.96\textwidth]{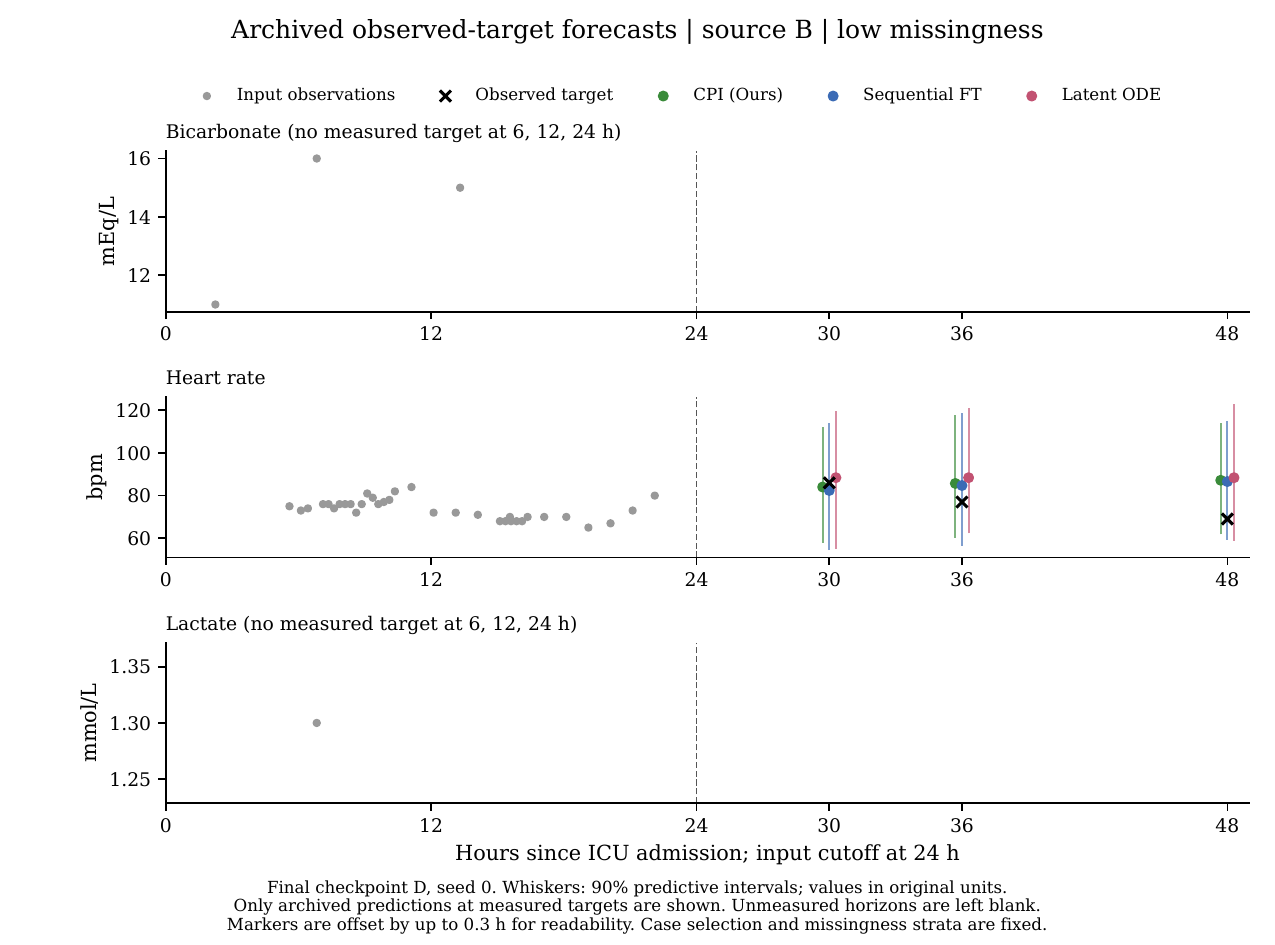}

\caption{MIMIC-IV / source B / low missingness. 3 measured target cells in the displayed fields.}

\end{figure}

\clearpage

\begin{figure}[!ht]\centering

\includegraphics[width=0.96\textwidth]{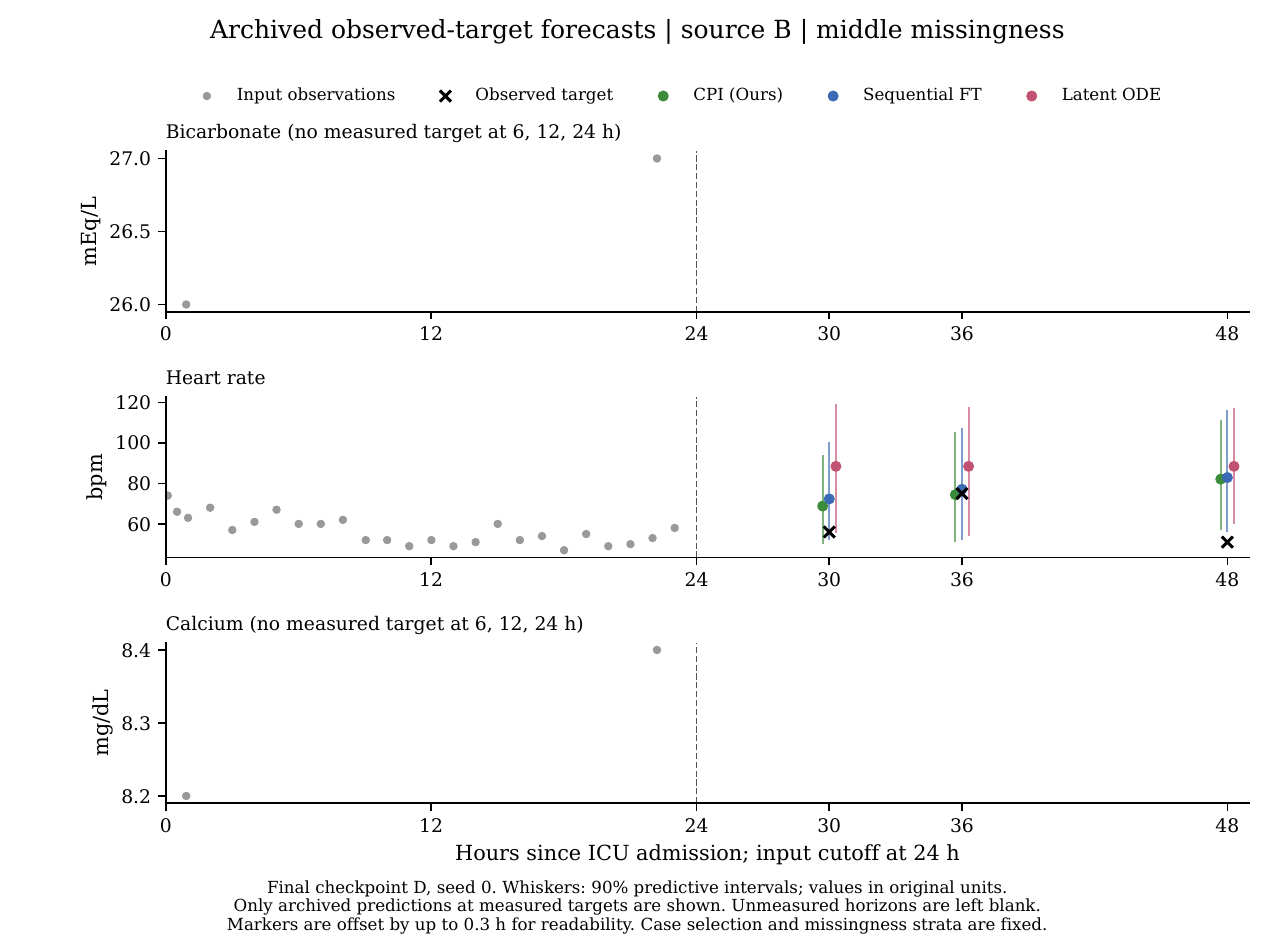}

\caption{MIMIC-IV / source B / middle missingness. 3 measured target cells in the displayed fields.}

\end{figure}

\clearpage

\begin{figure}[!ht]\centering

\includegraphics[width=0.96\textwidth]{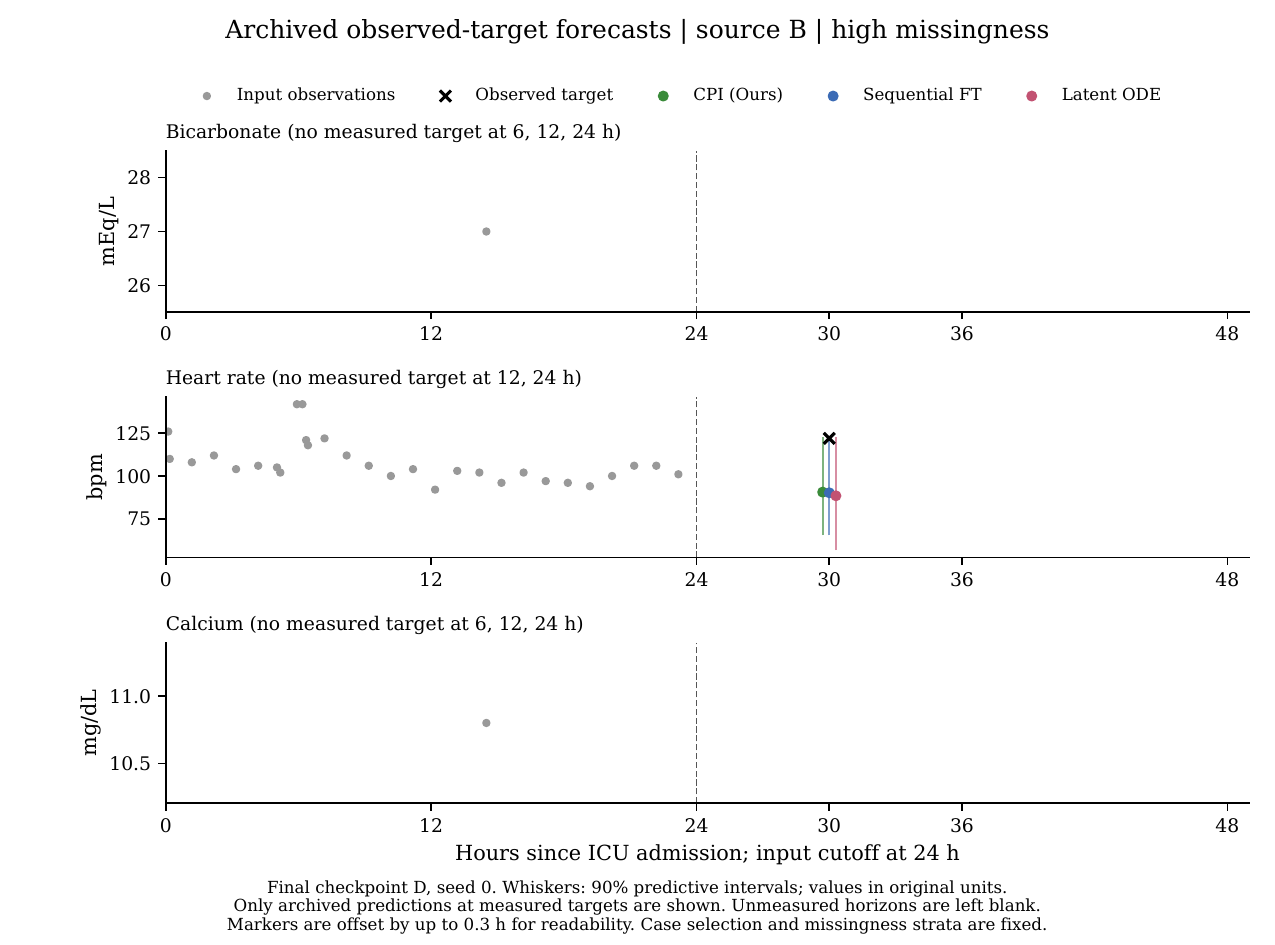}

\caption{MIMIC-IV / source B / high missingness. 1 measured target cells in the displayed fields.}

\end{figure}

\clearpage

\begin{figure}[!ht]\centering

\includegraphics[width=0.96\textwidth]{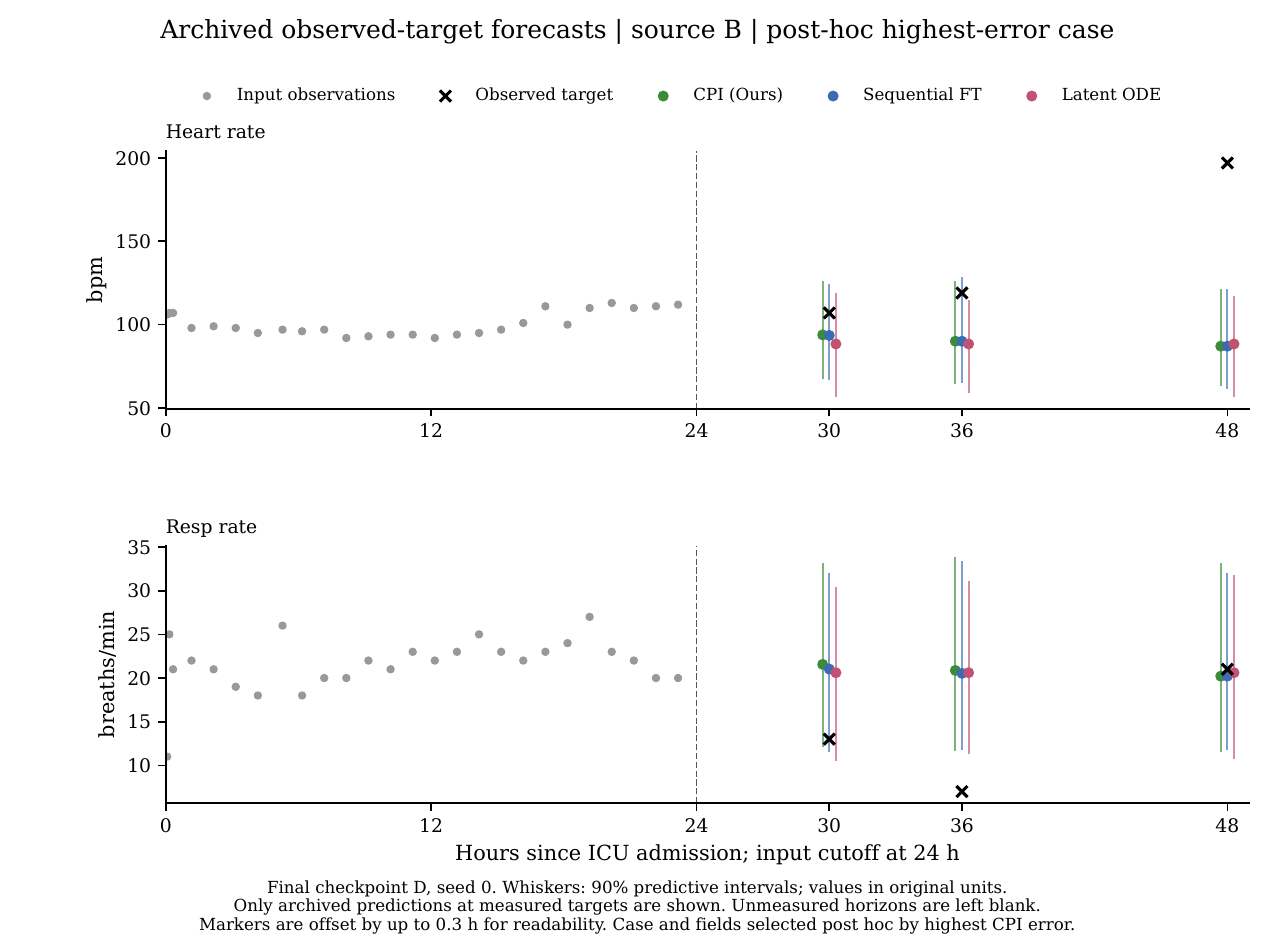}

\caption{MIMIC-IV / source B / post-hoc highest-error case. 6 measured target cells in the displayed fields.}

\end{figure}

\clearpage

\begin{figure}[!ht]\centering

\includegraphics[width=0.96\textwidth]{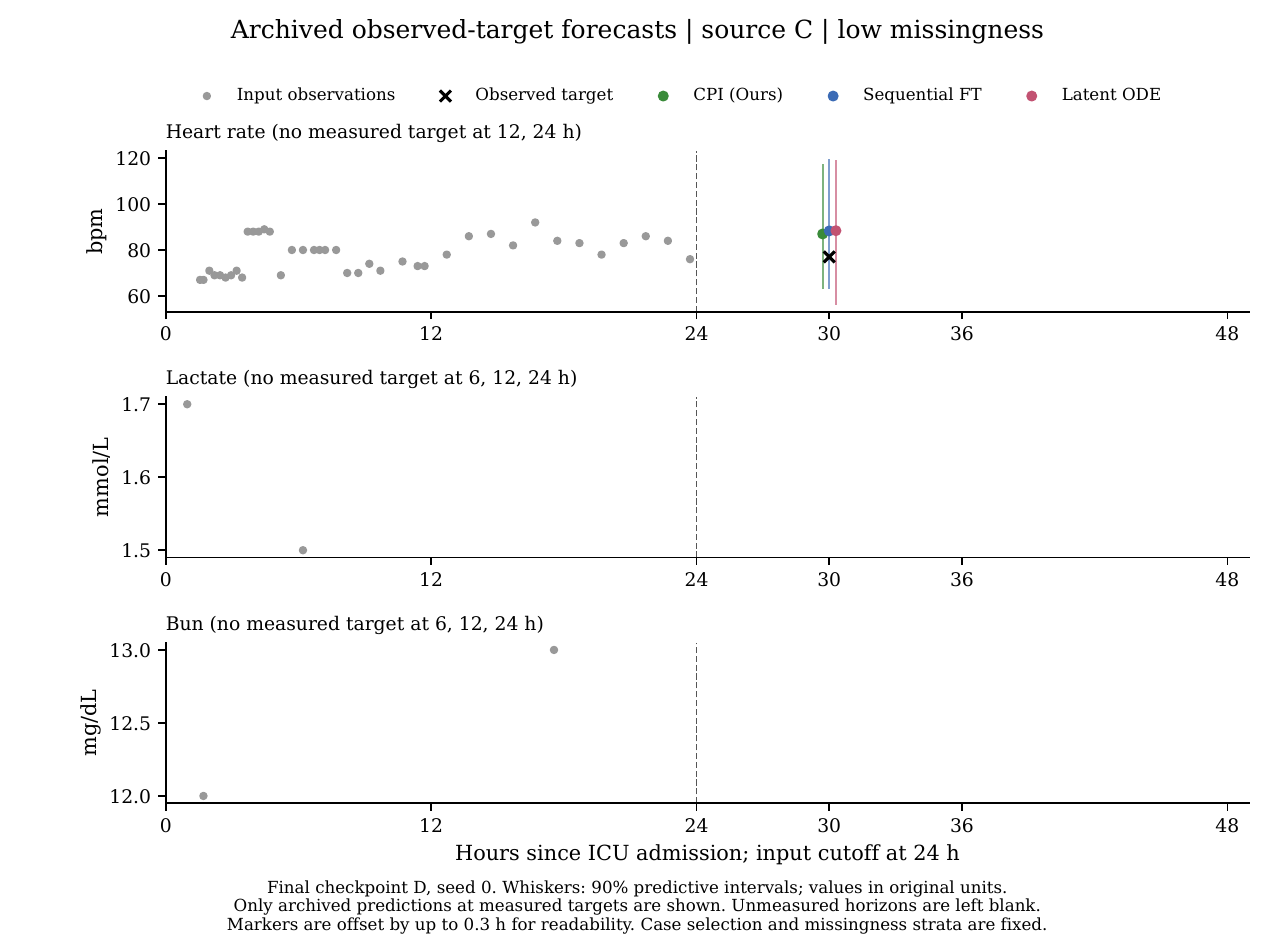}

\caption{MIMIC-IV / source C / low missingness. 1 measured target cells in the displayed fields.}

\end{figure}

\clearpage

\begin{figure}[!ht]\centering

\includegraphics[width=0.96\textwidth]{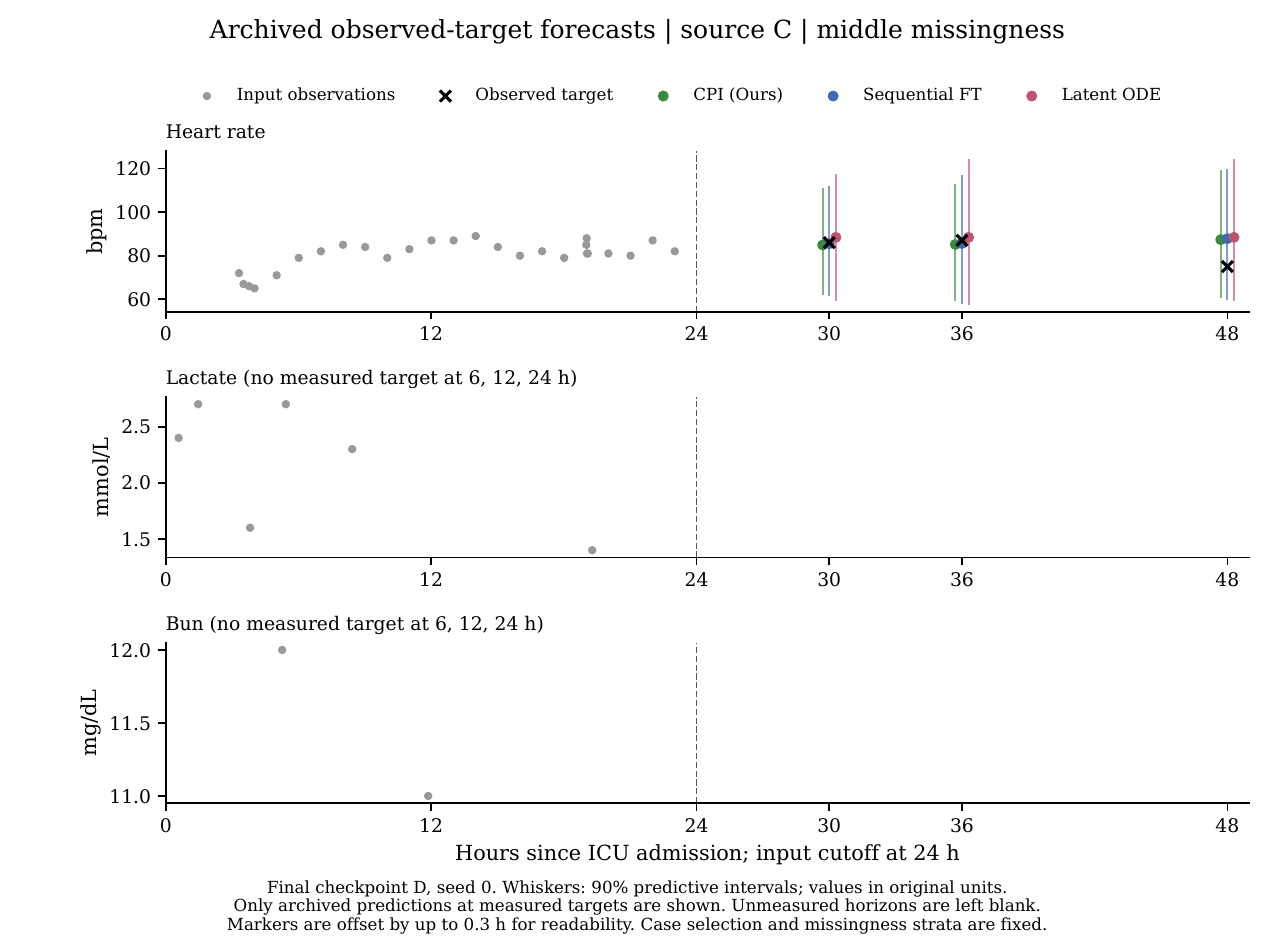}

\caption{MIMIC-IV / source C / middle missingness. 3 measured target cells in the displayed fields.}

\end{figure}

\clearpage

\begin{figure}[!ht]\centering

\includegraphics[width=0.96\textwidth]{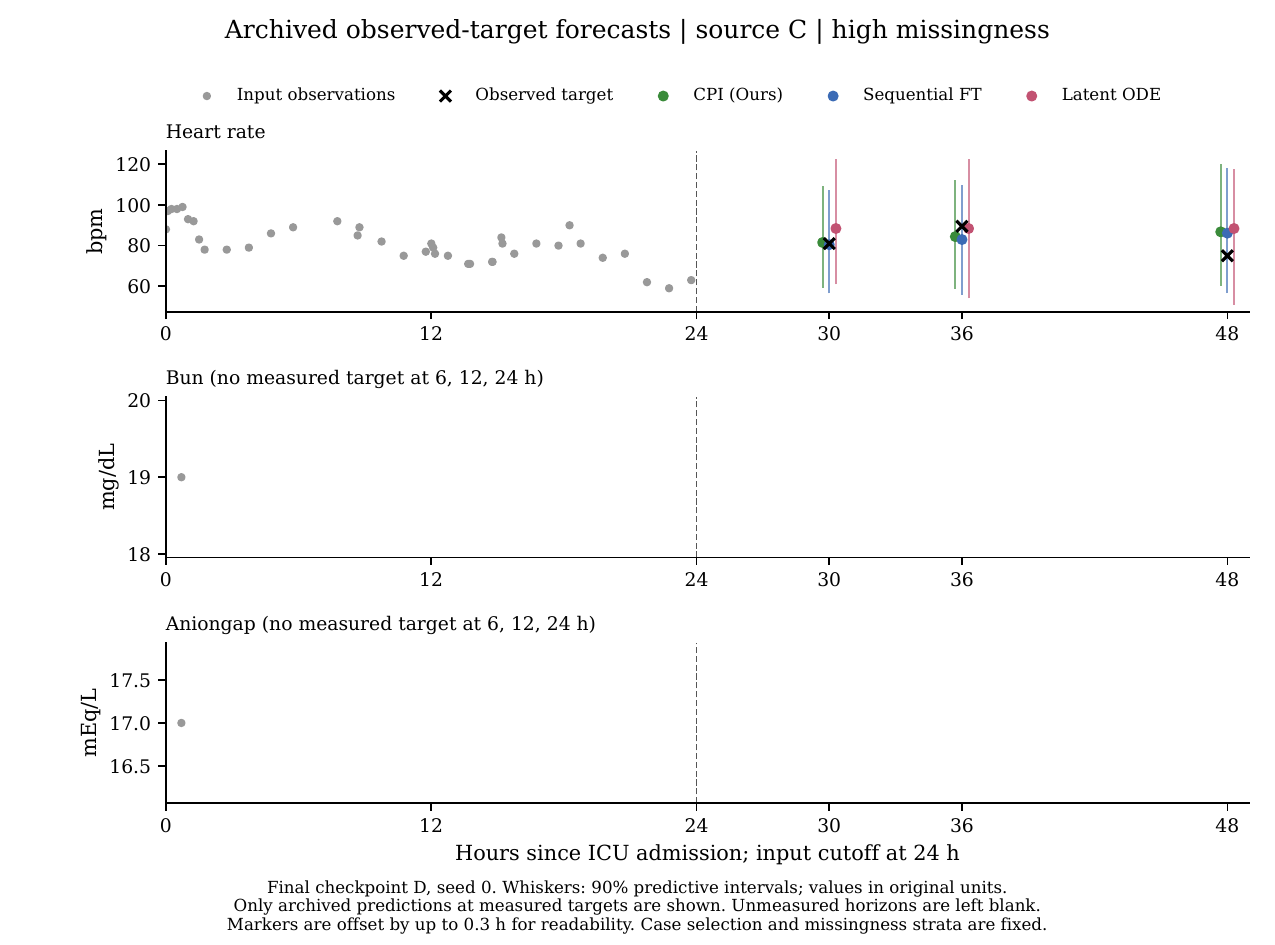}

\caption{MIMIC-IV / source C / high missingness. 3 measured target cells in the displayed fields.}

\end{figure}

\clearpage

\begin{figure}[!ht]\centering

\includegraphics[width=0.96\textwidth]{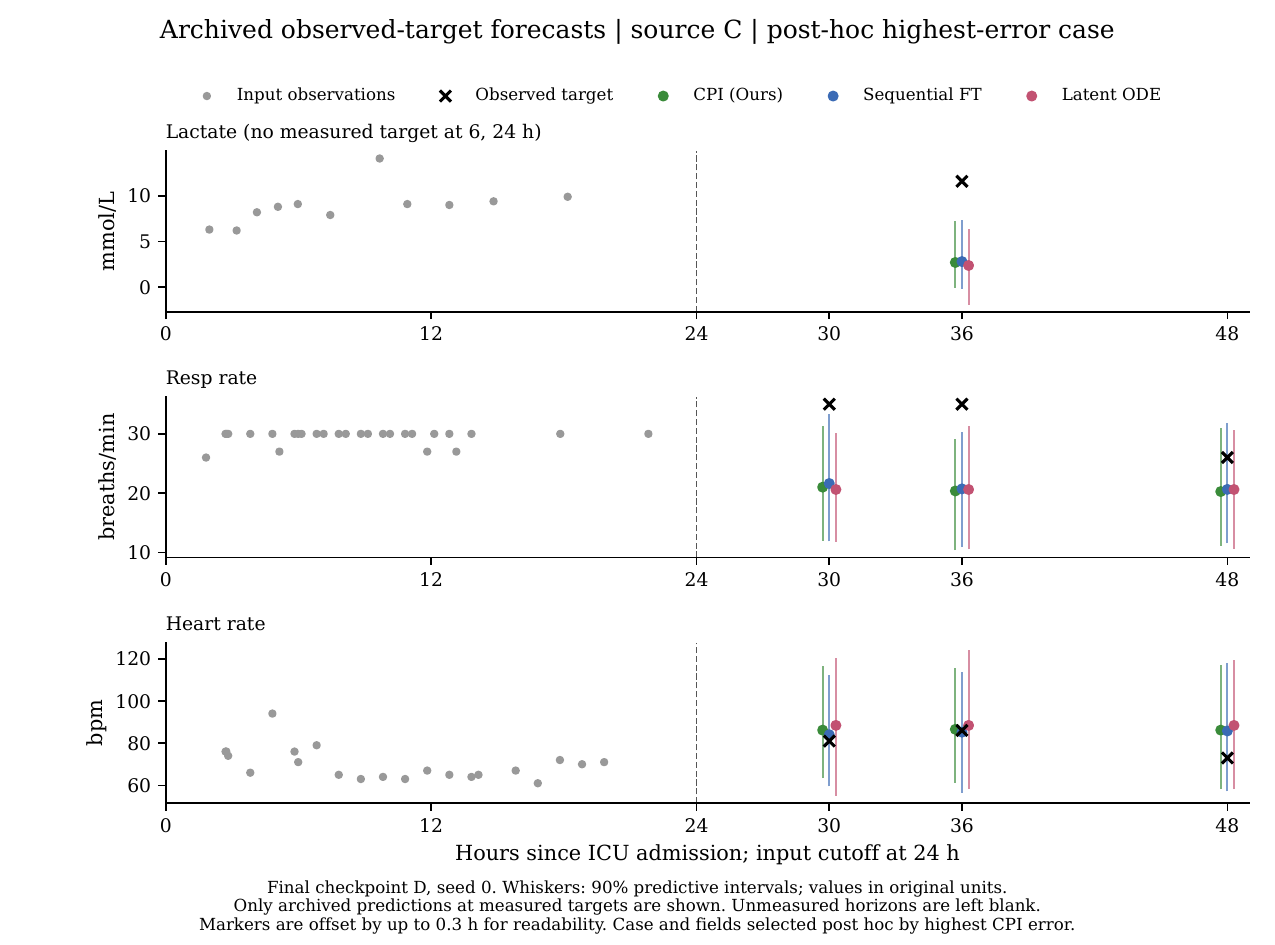}

\caption{MIMIC-IV / source C / post-hoc highest-error case. 7 measured target cells in the displayed fields.}

\end{figure}

\clearpage

\begin{figure}[!ht]\centering

\includegraphics[width=0.96\textwidth]{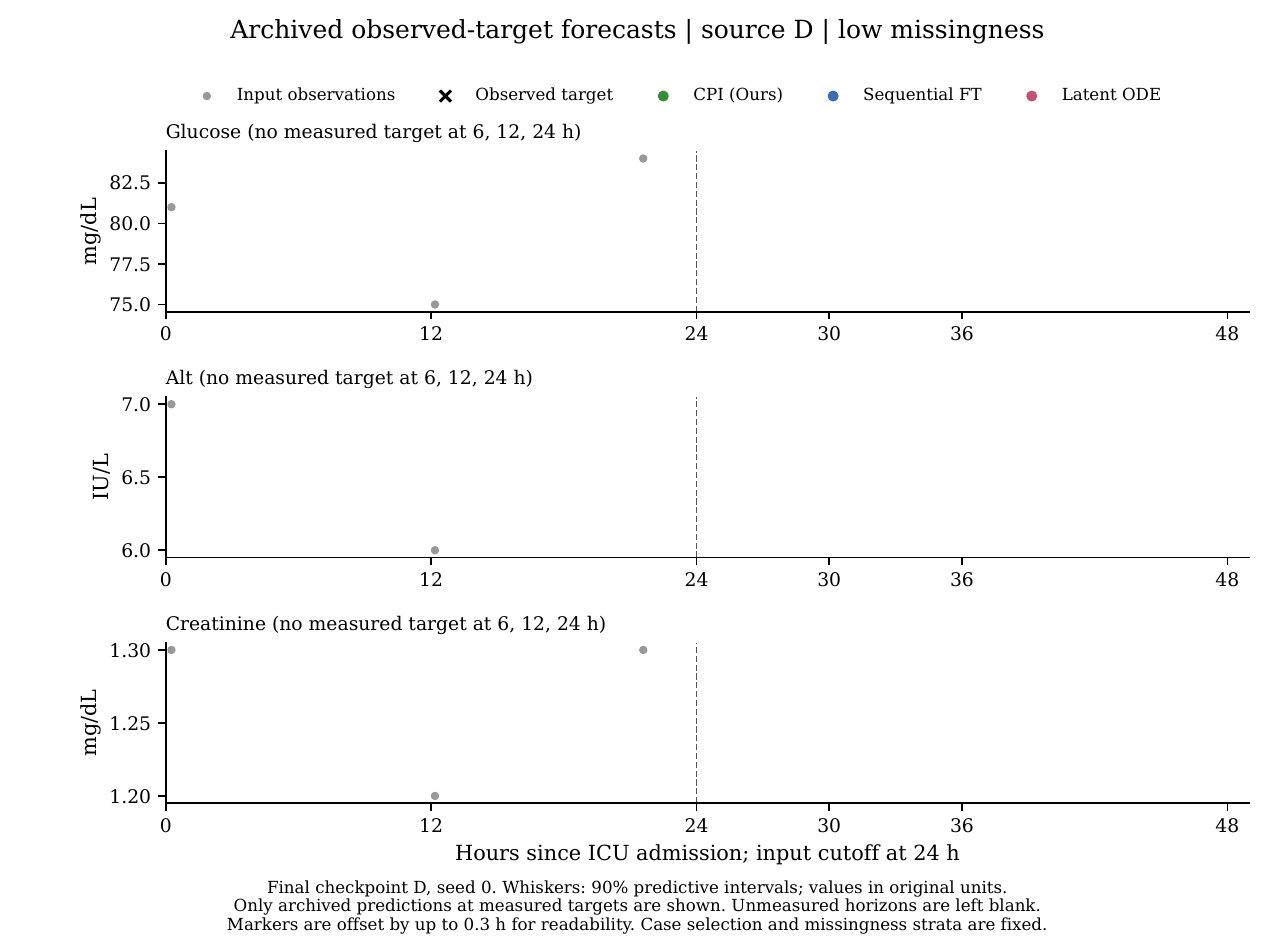}

\caption{MIMIC-IV / source D / low missingness. 0 measured target cells in the displayed fields.}

\end{figure}

\clearpage

\begin{figure}[!ht]\centering

\includegraphics[width=0.96\textwidth]{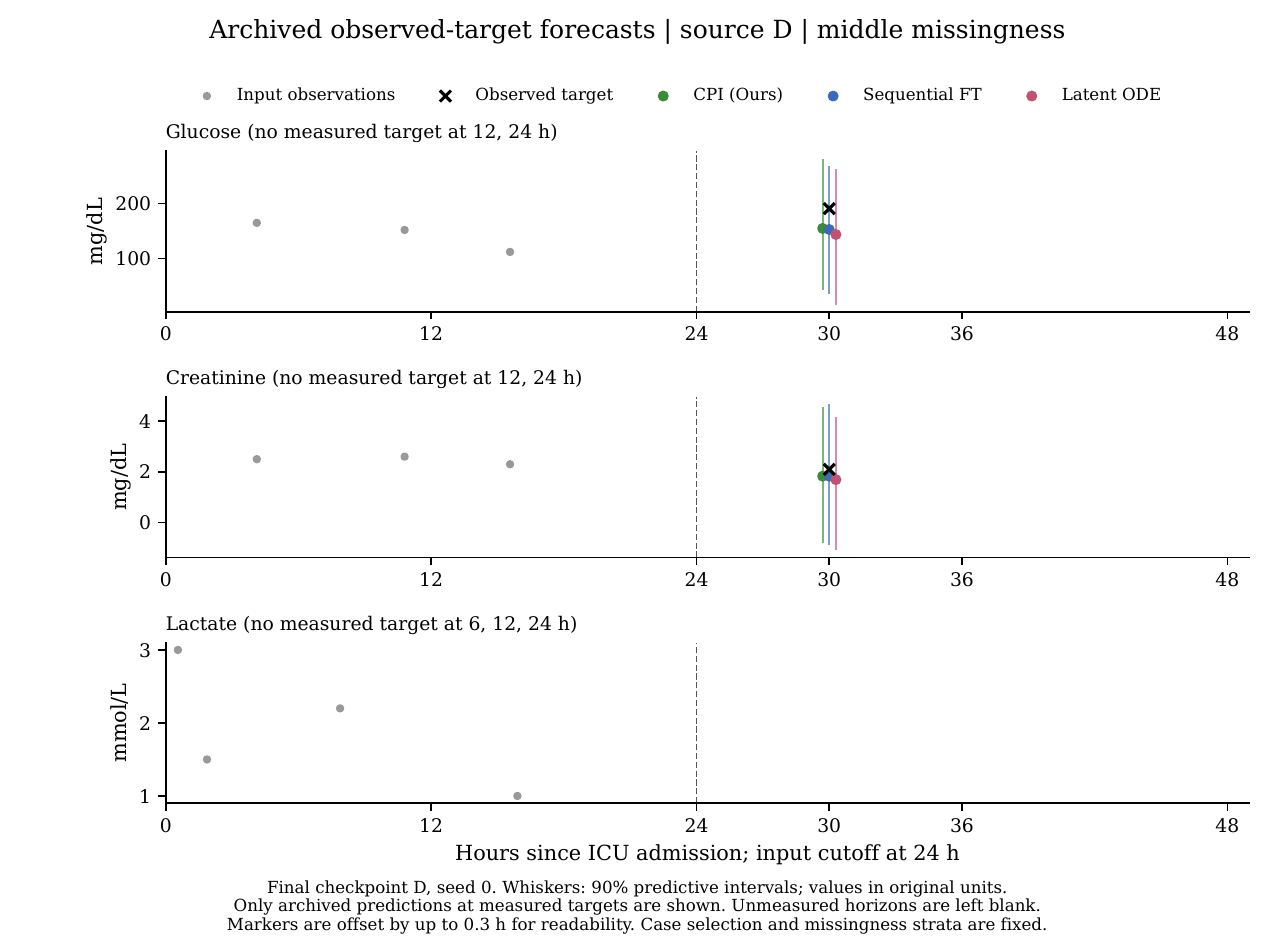}

\caption{MIMIC-IV / source D / middle missingness. 2 measured target cells in the displayed fields.}

\end{figure}

\clearpage

\begin{figure}[!ht]\centering

\includegraphics[width=0.96\textwidth]{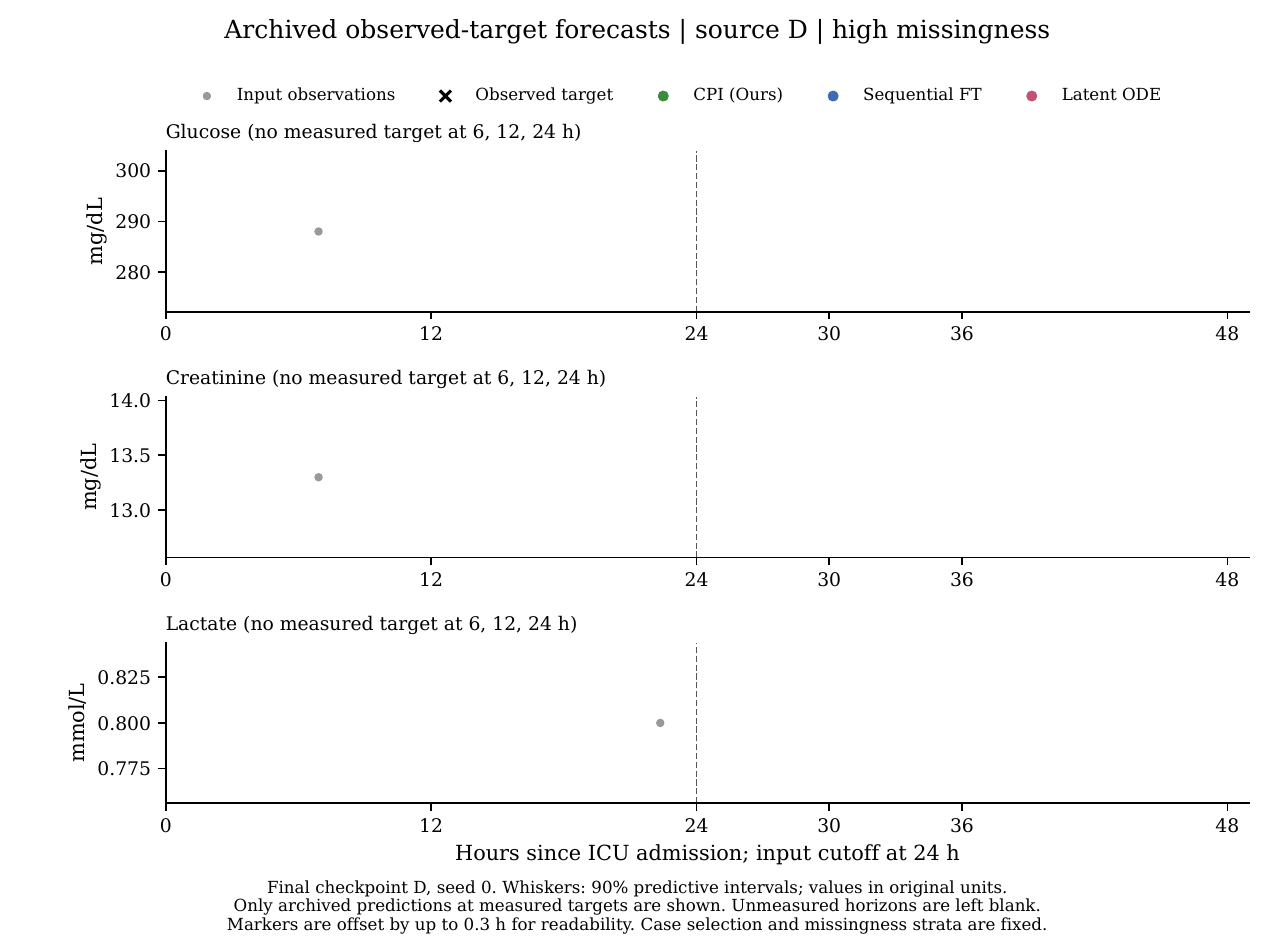}

\caption{MIMIC-IV / source D / high missingness. 0 measured target cells in the displayed fields.}

\end{figure}

\clearpage

\begin{figure}[!ht]\centering

\includegraphics[width=0.96\textwidth]{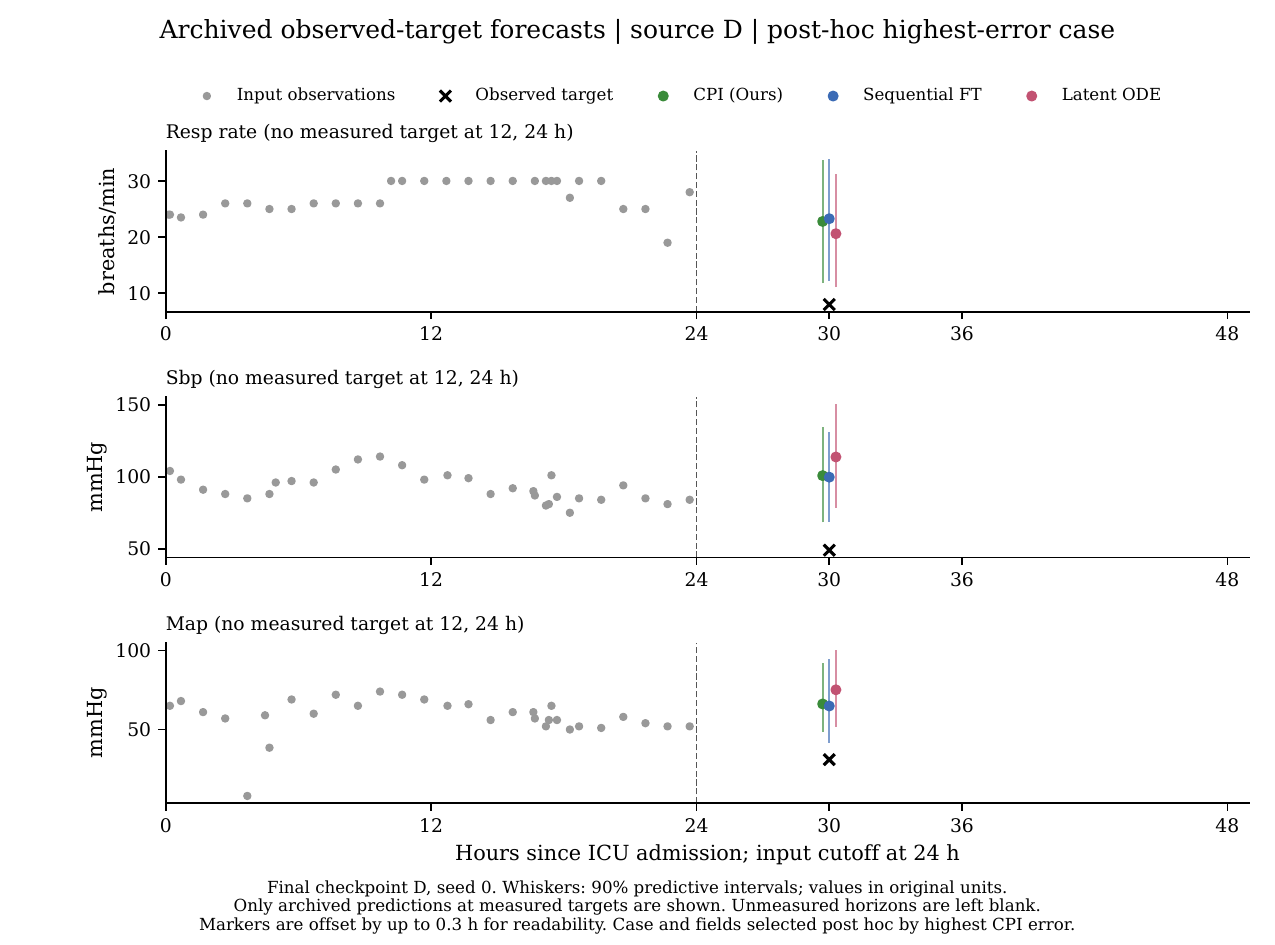}

\caption{MIMIC-IV / source D / post-hoc highest-error case. 3 measured target cells in the displayed fields.}

\end{figure}

\clearpage

%% file: method.tex
\section{Detailed Model and Training Procedure}
\label{sec:method}

Batches arrive in sequence and may expose different subsets of fields. Within each record, a latent trajectory links the observations, state evolution, and outcome risk. Across batches, the previous global parameter distribution constrains the current update. Record-level trajectories do not persist between stages.

\subsection{Problem Formulation}
\label{sec:problem}

Let $\mathcal D_1,\ldots,\mathcal D_T$ be a sequence of data batches, where $\mathcal D_t$ contains $n_t$ records. Each batch has an available feature set $S_t\subseteq\mathcal F$, with $\mathcal F$ denoting a fixed dictionary of feature names, units, and types. Feature sets can overlap, disappear, and reappear across batches. The dictionary defines the model's input and output coordinates; it does not provide sample values from future batches.

For a record $i\in\mathcal D_t$, let $\tau_{i1}<\cdots<\tau_{iK_i}$ denote the latent time grid. This grid contains time zero, all observation times, the prediction cutoff, and any intermediate integration steps defined below. Let $O_{ik}\subseteq S_t$ contain the features actually measured at $\tau_{ik}$; it is empty at grid points with no measurements. The observed record is
\begin{equation}
 X_i^{\mathrm{obs}}=\{(\tau_{ik},\{x_{ikj}\}_{j\in O_{ik}})\}_{k=1}^{K_i}.
\end{equation}
Here $x_{ikj}$ is the value of feature $j$, and $y_i\in\{0,1\}$ is an outcome occurring after a predefined prediction cutoff. All input observations end at or before that cutoff. We distinguish batch-level feature availability from record-level missing measurements. Both determine $O_{ik}$, and missing entries contribute no observation likelihood.

At stage $t$, training accesses only $\mathcal D_t$, the preceding global parameter distribution, and the retained feature and preprocessing definitions. Records are processed as newly received observations without cross-batch identity matching or trajectory linkage. A record may contain a longitudinal sequence, but its latent variables are local to that record and are discarded after the stage. The persistent object updated across batches is the global model. Feature transformations remain fixed after calibration from the first available training data for each feature, keeping parameter meanings consistent across stages.

\subsection{A Shared Patient World Model}
\label{sec:world-model}

We associate each grid point with a latent state $z_{ik}\in\mathbb R^r$ and denote the full latent trajectory by $Z_i$. The shared parameters $\Theta=(\Theta_F,\Theta_G,\Theta_H)$ govern state transitions, observation generation, and risk prediction, respectively. Feature-specific outputs are connected to the same latent state, allowing each batch to train the model through its available measurements.

\paragraph{State evolution.}
The initial state follows $p(z_{i1})=\mathcal N(0,I)$. To model the elapsed time $\Delta\tau_{ik}=\tau_{i,k+1}-\tau_{ik}$ between adjacent grid points, we apply elementary transitions. Gaps between observation times may therefore contain multiple transitions. For an interval $\delta$, an elementary transition from $z$ to $z'$ is
\begin{equation}
 p_{\Theta_F}(z'\mid z,\delta)
 =\mathcal N\!\left(\mu_F(z,\delta),\Sigma_F(z,\delta)\right).
 \label{eq:transition}
\end{equation}
Accounting for elapsed time is important when measurements are irregularly sampled, as explored in latent dynamics models~\cite{rubanova2019latent}. We use a stochastic residual transition. For a short interval $\delta>0$, its mean and covariance are
\begin{equation}
 \begin{aligned}
 \mu_F(z,\delta)&=z+\delta f_{\Theta_F}(z),\\
 \Sigma_F(z,\delta)&=\delta\,\operatorname{diag}
 \left(\operatorname{softplus}(g_{\Theta_F}(z))+\epsilon_{\mathrm{var}}\right),
 \end{aligned}
 \label{eq:residual-transition}
\end{equation}
where $f_{\Theta_F}$ and $g_{\Theta_F}$ are neural networks, $\operatorname{softplus}(u)=\log(1+e^u)$, and $\epsilon_{\mathrm{var}}=10^{-5}$ ensures positive variances. Time is expressed in a fixed unit. Long gaps are divided into intervals no larger than a chosen step size, and the resulting Gaussian transitions are composed. Intermediate states are included in $Z_i$ and have no observation likelihood. The composed transition is generally non-Gaussian; Equation~\eqref{eq:residual-transition} defines each elementary step. Simultaneous measurements share one state.

\paragraph{Observation generation.}
A shared decoder maps a state to the distribution parameters of each registered feature. Its observed-data likelihood is
\begin{equation}
 p_{\Theta_G}(X_i^{\mathrm{obs}}\mid Z_i)
 =\prod_{k=1}^{K_i}\prod_{j\in O_{ik}}
 p_{\Theta_G,j}(x_{ikj}\mid z_{ik}).
 \label{eq:observation}
\end{equation}
Continuous features use Gaussian outputs with learned positive variances, binary features use Bernoulli outputs, and categorical features use categorical outputs. This factorization assumes conditional independence of measurements given the latent state. The observation times and availability masks are conditioned upon rather than generated. Consequently, a feature absent from the current batch supplies no direct observation term, while observed features still update the shared representation. Generated values are predictions, not additional training observations.

\paragraph{Outcome prediction.}
Let $z_{i\star}$ be the state at the prediction cutoff. If the cutoff follows the last measurement, the transition model propagates the trajectory to that time. A risk head maps this state to
\begin{equation}
 \pi_i=\sigma(H_{\Theta_H}(z_{i\star})),\qquad
 p_{\Theta_H}(y_i\mid z_{i\star})
 =\pi_i^{y_i}(1-\pi_i)^{1-y_i},
 \label{eq:risk}
\end{equation}
where $\sigma$ is the sigmoid function. The outcome definition is shared across batches. For the medical task, $y_i$ denotes in-hospital mortality after the cutoff. Let $\tau_i$ denote the time grid containing observation times, intermediate steps, and the cutoff. The latent trajectory prior $p_{\Theta_F}(Z_i\mid\tau_i)$ includes the initial state and all transitions on this grid. The joint model is
\begin{equation}
 \begin{split}
 &p_\Theta(X_i^{\mathrm{obs}},y_i,Z_i\mid\tau_i)\\
 &\quad=p_{\Theta_F}(Z_i\mid\tau_i)\,
 p_{\Theta_G}(X_i^{\mathrm{obs}}\mid Z_i)\,
 p_{\Theta_H}(y_i\mid z_{i\star}).
 \end{split}
 \label{eq:joint}
\end{equation}
This factorization provides the model's predictive structure: observations inform a latent trajectory, transitions propagate it forward, and the decoder and risk head produce clinically relevant outputs.

\subsection{Learning from the Current Batch}
\label{sec:current-batch}

We maintain a diagonal Gaussian distribution over the global parameters,
\begin{equation}
 Q_t(\Theta)=\mathcal N\!\left(\mu_t,\operatorname{diag}(s_t^2)\right),
 \qquad s_t=\operatorname{softplus}(\rho_t)+\epsilon_{\mathrm{scale}}.
 \label{eq:global-posterior}
\end{equation}
Here $\epsilon_{\mathrm{scale}}=10^{-6}$ is the parameter-standard-deviation floor. The initial prior has zero mean and standard deviation 0.1 in every coordinate. The vectors $\mu_t$ and $\rho_t$ are optimized using reparameterized samples $\Theta=\mu_t+s_t\odot\varepsilon$, with $\varepsilon\sim\mathcal N(0,I)$, following variational neural-network training~\cite{blundell2015weight}.

For each current record, $r_{\phi_i}(Z_i)$ approximates its latent trajectory distribution. We use a Gaussian Markov variational family, with a Gaussian initial factor and affine conditional means with positive diagonal conditional covariances at subsequent states. Its parameters $\phi_i$ are optimized locally during training. They support likelihood evaluation and are not retained as cross-batch patient memory. Writing $r_i=r_{\phi_i}$, the current-batch objective consists of three terms:
\begin{align}
 \mathcal L_{\mathrm{obs},t}
 &=-\sum_{i\in\mathcal D_t}\mathbb E_{Q_t r_i}
   \left[\sum_{k=1}^{K_i}\sum_{j\in O_{ik}}
   \log p_{\Theta_G,j}(x_{ikj}\mid z_{ik})\right],
   \label{eq:obs-loss}\\
 \mathcal L_{\mathrm{dyn},t}
 &=\sum_{i\in\mathcal D_t}\mathbb E_{Q_t}
   \left[\operatorname{KL}\!\left(r_i(Z_i)\,\|\,
   p_{\Theta_F}(Z_i\mid\tau_i)\right)\right],
   \label{eq:dyn-loss}\\
 \mathcal L_{\mathrm{risk},t}
 &=-\sum_{i\in\mathcal D_t}\mathbb E_{Q_t r_i}
   \left[\log p_{\Theta_H}(y_i\mid z_{i\star})\right].
   \label{eq:risk-loss}
\end{align}
The observation loss fits the measurements actually available in the batch. The dynamics term couples inferred states through the transition model and includes the trajectory entropy. The risk loss connects those states to the supervised outcome. Together they define
\begin{equation}
 \mathcal L_{\mathrm{current},t}
 =\mathcal L_{\mathrm{obs},t}
 +\mathcal L_{\mathrm{dyn},t}
 +\mathcal L_{\mathrm{risk},t}.
 \label{eq:current-loss}
\end{equation}
This is a negative variational bound on the current records' joint observation and outcome likelihood, averaged over $Q_t$. Observation terms are summed within each record, preserving their likelihood interpretation. The Gaussian observation likelihood includes both the residual and log-variance terms.

\subsection{Cross-Batch Distributional Regularization}
\label{sec:distributional-regularization}

Optimizing the current-batch objective alone can change parameters supporting earlier predictions. This issue is particularly relevant when features disappear: the current batch supplies no direct supervision for their observation outputs, although the shared dynamics and decoder can still change. We therefore retain the preceding parameter distribution as a compact representation of historical model knowledge.

The complete stage objective is
\begin{equation}
 \boxed{\mathcal J_t
 =\underbrace{\mathcal L_{\mathrm{current},t}}_{\text{current-batch learning}}
 +\beta\underbrace{\operatorname{KL}\!\left(
 Q_t(\Theta)\,\|\,Q_{t-1}(\Theta)\right)}_{\text{historical distribution constraint}}.}
 \label{eq:stage-objective}
\end{equation}
The first term allows the current observations and outcomes to reshape the model. The second penalizes deviations from the preceding parameter distribution, providing a soft constraint on that adaptation. Both distributions are defined over the same global parameter space, even when the two batches expose different numbers of features. This update follows the sequential variational formulation used in variational continual learning~\cite{nguyen2018variational} and applies it to the joint latent dynamics, observation, and risk model.

The coefficient $\beta$ controls the regularization strength. With $\beta=1$, Equation~\eqref{eq:stage-objective} is the negative evidence lower bound for the current batch under the approximate prior $Q_{t-1}$. Other values define a weighted variational objective. At the first stage, $Q_0$ is the initial parameter prior. At every later stage, $Q_{t-1}$ is frozen throughout optimization, while $Q_t$ is initialized from it.

For the diagonal Gaussian family, the constraint has a closed form:
\begin{equation}
 \begin{aligned}
 &\operatorname{KL}(Q_t\|Q_{t-1})\\
 &\quad=\frac12\sum_{d=1}^{P}\left[
 \log\frac{s_{t-1,d}^2}{s_{t,d}^2}-1\right.\\
 &\hspace{53pt}\left.+\frac{s_{t,d}^2+(\mu_{t,d}-\mu_{t-1,d})^2}{s_{t-1,d}^2}\right],
 \end{aligned}
 \label{eq:gaussian-kl}
\end{equation}
where $P$ is the number of global parameters. The mean-shift penalty is weighted by the preceding precision $s_{t-1,d}^{-2}$. Thus, a concentrated preceding distribution imposes a larger cost on changing the corresponding mean, while a broader distribution permits more movement. The variance terms also constrain changes in uncertainty. This weighting is a property of the distributional constraint, not a separate update module. The objective encourages historical knowledge retention without imposing a hard guarantee on earlier prediction accuracy.

\subsection{Stagewise Optimization}
\label{sec:optimization}

At the beginning of stage $t$, we copy the previous distribution into a frozen prior and initialize the trainable distribution with the same mean and scale. We then alternate local trajectory inference for current records with updates to the global variational parameters. Training labels enter the local training objective through Equation~\eqref{eq:risk-loss}. Global and local expectations are estimated with reparameterized samples. For nonlinear transitions, the trajectory KL is estimated from $\log r_i(Z_i)-\log p_{\Theta_F}(Z_i\mid\tau_i)$, retaining both terms.

Let $\ell_i$ denote the sum of the three per-record contributions in Equations~\eqref{eq:obs-loss}--\eqref{eq:risk-loss}. For a uniformly sampled minibatch $\mathcal B\subseteq\mathcal D_t$, a record-averaged stochastic objective is
\begin{equation}
 \widehat{\mathcal J}_t
 =\frac{1}{|\mathcal B|}\sum_{i\in\mathcal B}\widehat\ell_i
 +\frac{\beta}{n_t}\operatorname{KL}(Q_t\|Q_{t-1}).
 \label{eq:minibatch}
\end{equation}
Its expectation equals $\mathcal J_t/n_t$. This scaling keeps the regularization strength consistent when training uses record averages. Repeated passes over $\mathcal D_t$ optimize the same stage objective; the prior is not replaced after each epoch.

After training, we retain $Q_t$ and release the current records and their local variational variables. The next batch is trained against this retained distribution. Checkpoint selection uses a prespecified current-stage validation rule; earlier test records and scores remain outside the training procedure. The distribution checkpoint stores $2P$ scalars for its mean and scale. Frozen-prior copies, optimizer states, and current-record variables contribute additional training memory.

Algorithm~\ref{alg:continual} summarizes training and the separate evaluation loop. The frozen prior is held constant for the entire stage; only current records have local variational variables.
\input{algorithm}

\subsection{Prediction and the Static Special Case}
\label{sec:prediction}

For a held-out record, we freeze $Q_t$ and infer a fresh trajectory distribution using only observations available by its prediction cutoff. Inference minimizes the observation and trajectory terms with no outcome label. Let $r_i^{\mathrm{pred}}$ be the resulting variational distribution. The predicted risk is
\begin{equation}
 \widehat p_i
 =\mathbb E_{Q_t(\Theta)r_i^{\mathrm{pred}}(Z_i)}
   \left[\sigma(H_{\Theta_H}(z_{i\star}))\right],
 \label{eq:predictive-risk}
\end{equation}
estimated by Monte Carlo sampling. Local inference for this prediction does not update the global model or establish a persistent patient state.

To forecast a future observation, we infer a state from a historical prefix, sample global parameters and that state, and propagate it to the target time using the transition model. The decoder then generates the target feature distribution. A global parameter sample is held fixed within each rollout. Future observed values are withheld throughout the rollout, so the forecast measures state propagation rather than reconstruction with future inputs.

For static records, each record has one latent state and no temporal transition. The same formulation becomes
\begin{equation}
 \begin{split}
 \mathcal J_t^{\mathrm{static}}={}&
 \mathcal L_{\mathrm{obs},t}+\mathcal L_{\mathrm{risk},t}
 +\sum_{i\in\mathcal D_t}\operatorname{KL}(r_i(z_i)\|\mathcal N(0,I))\\
 &+\beta\operatorname{KL}(Q_t\|Q_{t-1}).
 \end{split}
 \label{eq:static}
\end{equation}
This special case retains feature-dependent observation likelihoods and the same global distributional update. Nomao uses the Bernoulli head for its binary matching label. Numerical completion is fitted separately using only continuous observation fields, while retaining this supervised training term. At prediction time, held-out numerical entries are excluded from local inference and evaluated through the decoder.

%% file: algorithm.tex
\begin{algorithm}[t]
\caption{Global distributional learning across batches}
\label{alg:continual}
\small
\begin{algorithmic}[1]
\Require Batches $\mathcal D_{1:T}$; initial prior $Q_0$; coefficient $\beta$; fixed feature dictionary; local/global step budgets
\Ensure Global checkpoints $Q_1,\ldots,Q_T$
\For{$t=1,\ldots,T$}
  \State $Q^-\gets\operatorname{stopgrad}(Q_{t-1})$
  \State Initialize $Q_t$ with the mean and scale of $Q^-$
  \State Construct time grids and observed masks for $\mathcal D_t$
  \State Initialize temporary $r_{\phi_i}(Z_i)$ for current records
  \For{each scheduled optimization iteration}
    \State Sample a uniform minibatch $\mathcal B\subseteq\mathcal D_t$
    \State Hold $Q_t$ fixed; update $\phi_i$, $i\in\mathcal B$, using the per-record observation, dynamics, and risk losses
    \State Hold $\phi_i$ fixed; draw reparameterized samples from $Q_t$ and $r_{\phi_i}$
    \State Estimate $\widehat\ell_i$ using Eqs.~\eqref{eq:obs-loss}--\eqref{eq:risk-loss}
    \State $\widehat J\gets |\mathcal B|^{-1}\sum_{i\in\mathcal B}\widehat\ell_i$
    \State $\widehat J\gets\widehat J+(\beta/n_t)\operatorname{KL}(Q_t\|Q^-)$
    \State Update the mean and scale parameters of $Q_t$
  \EndFor
  \State Select $Q_t$ using the fixed current-stage validation rule
  \State Save $Q_t$; discard $\mathcal D_t$ and its local variables
  \State \textit{External evaluation only:} for each $s\leq t$, freeze $Q_t$ and infer fresh states from the fixed test set of source $s$, using input observations only
  \State Record risk, observation, and state-diagnostic metrics; never feed test scores back to training
\EndFor
\end{algorithmic}
\end{algorithm}

%% file: experimental_setup.tex
\section{Data, Protocol, and Implementation Details}
\label{sec:cpi_experimental_setup}

\paragraph{Data and source construction.}
The clinical cohort is constructed from MIMIC-IV version 3.1
\cite{johnson2024mimic31,johnson2023mimic}, distributed through PhysioNet
\cite{pollard2026physionet}, using a 24-hour ICU landmark.
It contains 13,321 adult ICU stays from 11,471 patients, including 2,649
in-hospital deaths after the landmark (19.89\%). Eligibility uses a
landmark-censored adaptation of the pinned MIT-LCP Sepsis-3 implementation
\cite{mimiccode2026}: qualifying organ dysfunction and culture--antimicrobial
order evidence must be available by the landmark. Antimicrobial prescriptions
provide order evidence, not verified administration. The zero-baseline SOFA
rule does not establish an increase from a measured pre-ICU baseline.
This cohort therefore represents a documented-by-landmark subset rather than
an exact reproduction of an unrestricted retrospective sepsis cohort.

The Nomao entity-matching dataset \cite{candillier2012nomao} contains 34,465
original rows. Quarantining 424 rows from entity pairs with conflicting labels
and removing 42 duplicate rows leaves 33,999 rows with 118 comparison fields
(89 numerical and 29 categorical). Positive and negative matching labels are
mapped to one and zero. Distinct entity pairs with identical feature vectors
remain in the dataset. The audit identifies 66 such vector groups spanning
partitions, involving 541 rows, although no location entity crosses partitions.

Both datasets use a fixed grouped split with seed 20260919. A development
partition is reserved before constructing sources A--D, each with approximately
70\% training, 10\% validation, and 20\% test records. Patients are indivisible
groups in MIMIC. Connected entity components are indivisible groups in Nomao.
Labels guide class stratification only, and feature values do not guide
allocation. Each clinical source has 2,098 training, 300 validation, and 599
test stays. Its 1,333-stay development partition contains 673 stays for model
development and 660 for probe calibration, separated by patient. Nomao reserves
3,400 development rows. Each source has 765 validation and 1,530 test rows,
with 5,355 training rows in A--C and 5,354 in D. These sources are controlled
partitions, not independent hospitals or independently collected databases.

\paragraph{Partially overlapping schemas.}
The common-core protocol uses a seeded feature permutation to define a common
set $G_0$ containing $\lfloor 0.2p\rfloor$ of the $p$ fields. The remaining
fields form four disjoint groups of approximately equal size. Source schemas
are $G_0\cup G_1\cup G_2$, $G_0\cup G_2\cup G_3$,
$G_0\cup G_3$, and $G_0\cup G_1\cup G_4$, respectively.
The clinical schema has 26 continuous fields, five common fields, and
16/15/10/16 visible fields across A--D. Nomao has 23 common fields and
71/71/47/70 visible fields. Its additional no-global-common protocol uses
100/40/48/58 fields with an empty four-source intersection. These feature
lists are locally instantiated from the specified schema sizes. They are not
claimed as an exact reproduction of another study's lists.
Each numerical field's preprocessing statistics are fitted using only training
records from the first stage at which it becomes visible and then frozen.
Reversed source orders recompute this first-appearance preprocessing.

\paragraph{Prediction tasks and information boundaries.}
Clinical inputs retain raw observation timestamps during the first 24 hours.
Both event and storage times must fall at or before the landmark. Unknown
storage times are excluded. The hourly grid used to audit missingness does
not replace these events with hourly averages. Additional latent integration
steps have a maximum spacing of one hour and do not create observations.
The risk target is in-hospital death strictly after the landmark.
Forecast horizons are 6, 12, and 24 hours after the landmark. A field's target
at horizon $h$ is the median of its observed values in $(24+h-1,24+h]$ hours
after ICU admission. Targets are neither interpolated nor imputed.
Observation ends at the earliest of ICU exit, hospital discharge, death, or
48 hours after ICU admission. Evaluation distinguishes all test stays,
stays still under observation, and stays with a measured target.
The 143 stays with same-day death/discharge timestamp discrepancies retain
the official mortality label and use the earlier observation boundary.
Their audit flags remain available.

Nomao classification uses the mixed-type input schema. Completion uses a
separate continuous-only fit and a frozen holdout of 20\% of originally
observed, source-visible numerical cells. Held-out cells are excluded from
inference inputs. Common-field completion intersects this original mask with
$G_0$ and compares against the full model on exactly those target cells.
Full-schema errors are reported separately. Test-time local inference uses
neither outcomes nor future observations nor completion targets. Historical
test sets are reserved for evaluation and do not select checkpoints or
hyperparameters.

\paragraph{Comparisons and ablations.}
The comparisons include current-source-only fitting, sequential fine-tuning,
L2 protection, EWC \cite{kirkpatrick2017overcoming}, SI
\cite{zenke2017continual}, posterior KL protection, and joint fitting over
the sources observed so far. Joint fitting has access to accumulated training
data, so its access budget differs from sequential methods. Specialist
comparisons use GRU-D for clinical risk \cite{che2018recurrent}, Latent ODE
for clinical forecasts and state probes \cite{rubanova2019latent}, TransTab
for Nomao classification \cite{wang2022transtab}, and MIWAE for numerical
completion \cite{mattei2019miwae}. Task-specific methods contribute only
outputs they implement.
World-model fitting retains training outcome labels in both clinical
forecasting and numerical completion. Latent ODE and MIWAE retain their
unlabeled generative objectives. Although their evaluation inputs and targets
are aligned, these comparisons do not isolate architectural differences
under equal training supervision.

The GRU-D port retains the author implementation's decay and recurrence
equations, with small positive decay-weight initialization to avoid a
zero-derivative initialization under PyTorch ReLU. Latent ODE retains the
author's ODE-RNN recognition model and generative ODE, uses raw event times
expressed in days, and adds no risk head. Its fixed observation standard
deviation is 1.0, selected on development data from $\{0.1,0.3,1.0\}$ with
20 epochs per candidate. MIWAE retains its Student-$t$ observation likelihood
and importance-weighted predictions. Its comparison uses the same numerical
input and target masks as the continuous-only world model. TransTab loads
the BERT uncased tokenizer vocabulary but initializes all model weights,
including token embeddings, from scratch. Source-unavailable columns are
omitted. Missing numerical values use zero after training-only normalization,
and missing categorical values use an explicit missing token.

Ablations restrict inputs to common fields, fix posterior scales, remove
transitions, or replace the generative model with a supervised risk-only
GRU or static MLP. The risk-only hidden width approximately matches the
world model's mean-network parameter count. Posterior-scale parameters are
accounted for separately. The fixed one-factor analyses vary overlap over
$\{0.25,0.5,0.75\}$, additional missingness over $\{0.2,0.4\}$,
source order over ABCD, BADC, and DCBA, and KL weight over
$\{0.01,0.1,1,10\}$ within their registered task contexts. These analyses
do not form a full factorial experiment.

\paragraph{Optimization and compute.}
The primary world model uses an eight-dimensional latent state, hidden width
64, initial prior standard deviation 0.1, and default KL weight $\beta=1$.
Adam learning rates are $10^{-3}$ for global parameters and $10^{-2}$ for
local variational parameters, with batches of 32 and gradient clipping at
norm 10. Training performs five local optimization steps per visit and uses
two Monte Carlo samples. Evaluation performs 50 label-free local steps with
four samples per step, followed by 256 predictive samples. Current-source
validation uses eight scoring samples after local inference and selects the
lowest mean negative joint evidence lower bound for the world model.
The epoch ceiling is 100, validation occurs every five epochs, and stopping
requires at least 20 epochs and 20 epochs without validation improvement.
These finite budgets do not establish convergence. Specialist objectives and
sampling budgets remain method-specific: MIWAE uses hidden width 128 and
20 training importance samples, while Latent ODE uses one training sample.

Protection strengths are selected separately by dataset, task, and primary
schema on development data from $\{0.01,1,100\}$ with 20 epochs per candidate.
Historical test outcomes are excluded.
Execution shared one supplied GPU among at most three workers,
each using four CPU threads. Consequently, wall-clock comparisons describe
this shared execution regime. Timing separates training, validation,
consolidation, and prediction, includes local inference and predictive
sampling, and reports memory and record-access costs alongside accuracy.

\paragraph{State evaluation and statistical reporting.}
A checkpoint-specific affine ridge probe with penalty one is fitted on
current states of the independent clinical probe-calibration partition.
That same map evaluates current and 6/12/24-hour future states. Future SOFA
scores are retrospective evaluation targets and never train the probe or
enter the world model. Missing SOFA components contribute zero under the
adopted scoring rule. Component coverage is therefore reported separately.
SOFA measures clinical-score predictability rather than recovery of known
latent physiology.
The complementary known-state simulator has a three-dimensional state,
12 observed fields, and 512/128/256 train/validation/test subjects per source.
A separate 256-subject calibration split fits the same type of state
alignment at cutoff 12. The map is then held fixed at horizons 1, 2, and 4.

The experiments use five training seeds, 0--4, and evaluate each
checkpoint on every source already encountered. Classification metrics
include AUROC, AUPRC, negative log likelihood, and Brier score. Nomao also
reports accuracy using a threshold selected on current-source validation data.
Observation
metrics include MAE, RMSE, negative log likelihood, and 90\% predictive
interval coverage and width. Aggregate observation errors and likelihoods use
the frozen standardized coordinates, while case plots recover original units.
Observation summaries give equal weight to
fields and, where aggregated, horizons. Source-level metrics are averaged
with equal source weights within each seed before reporting the five-seed
mean and sample standard deviation. Backward transfer compares final and
arrival-checkpoint performance on identical historical test sets, reversing
the sign of error metrics so that larger transfer values indicate improvement.
Paired 95\% percentile intervals use 2,000 within-source patient or entity-group
bootstrap resamples, conditional on the five fixed training seeds. These
intervals are distinct from variation across training seeds. Risk reliability
uses ten equal-width probability bins and retains bin counts. Empty bins
are not interpolated into calibration estimates.

%% file: implementation_details.tex
\section{Implementation Details}
\label{sec:cpi_implementation_details}

\paragraph{Global and local variational families.}
Every weight and bias in the world model has a diagonal Gaussian variational
factor. The initial global mean is zero and the initial standard deviation is
0.1. Trainable scales are parameterized as
$s=\operatorname{softplus}(\rho)+10^{-6}$. The decoder, risk head, drift,
and diffusion networks each use one hidden layer of width 64 with a hyperbolic
tangent activation. Gaussian observation and transition variance parameters
use a positivity floor of $10^{-5}$. A transition of duration $\delta$ has
variance $\delta(\operatorname{softplus}(g(z))+10^{-5})$, so the floor is
scaled by elapsed time together with the learned diffusion.

For a record with $K$ latent grid points, the local approximation is
\begin{equation}
 r_\phi(Z)=\mathcal N(z_1;a_1,\operatorname{diag}(b_1^2))
 \prod_{k=2}^{K}\mathcal N(z_k;a_k+A_kz_{k-1},\operatorname{diag}(b_k^2)).
\end{equation}
Here $a_k\in\mathbb R^8$, $A_k\in\mathbb R^{8\times8}$ is a full affine
matrix, and $b_k$ is a positive conditional standard deviation. Thus, diagonal
conditional covariances do not imply independent latent states. Locations
start at zero and affine matrices at the identity. The initial factor has
unit standard deviation. For dynamic records, later factors start with
standard deviation $\sqrt{\delta_k\log 2}$ in each coordinate, where
$\delta_k$ is the corresponding time increment. The local scale floor is
$10^{-6}$. Samples follow the affine Markov recurrence, implemented with an
associative prefix computation. Padded grid positions contribute neither
observation nor trajectory-density terms.

\paragraph{Alternating optimization and normalization.}
Let $\ell_i$ be the Monte Carlo estimate of the negative local variational
bound for record $i$. It sums the observation negative log likelihood over
all measured fields and times, the trajectory term
$\log r_{\phi_i}(Z_i)-\log p_\Theta(Z_i)$, and the training outcome
negative log likelihood. For a minibatch $\mathcal B$ from a stage containing
$n_t$ training records, the optimized global objective is
\begin{equation}
 \widehat J_t=\frac{1}{|\mathcal B|}\sum_{i\in\mathcal B}\ell_i
 +\frac{\beta}{n_t}\operatorname{KL}(Q_t\Vert Q^-).
\end{equation}
The historical KL is evaluated analytically over all global factors.
Its divisor is the stage's training-record count, not the minibatch size or
the number of observed cells. Within-record likelihood terms are summed,
so records with more observed measurements can contribute larger observation
losses. The model conditions on measurement times and masks rather than
learning a generative likelihood for the observation process.

Each minibatch visit performs five local Adam steps with global parameter
samples detached, followed by one global Adam step with local parameters
detached. Both updates use two Monte Carlo samples. Local variational values
persist across visits within the stage, but local Adam moments restart on
each visit. The local bank is discarded at the stage boundary. Current-stage
recovery checkpoints preserve the local values, global optimizer and random
number states solely to resume interrupted optimization.

The preceding selected posterior supplies $Q^-$ and remains frozen throughout
the stage. Its buffers are updated only after the current validation-selected
posterior is restored. The selected checkpoint carries the new global
posterior forward. Sequential fine-tuning retains initial-prior regularization
in the first stage and removes historical regularization in later stages.
Current-source-only and joint references restart from the initial prior at
each stage. Joint fitting uses all training sources seen so far and uses
that combined record count in its prior term.

\paragraph{Prediction and static variants.}
Evaluation initializes fresh local factors and minimizes only observation
and trajectory terms, holding global parameters fixed. No outcome or future
target participates in local inference. Each predictive sample then draws
global parameters and a terminal state. The same parameter sample governs
every transition and decoder call along that rollout, and successive forecast
horizons extend the same path. Continuous predictive distributions include
both latent/parameter uncertainty and observation noise. Their log likelihood
uses the sampled mixture rather than a Gaussian fitted only to its moments.

Nomao uses one local state and the standard normal state prior, with no
transition network. Its numerical-completion fit restricts observation inputs
to continuous fields while retaining the training risk term. MIWAE has no
corresponding supervised risk objective, a difference that must accompany
the completion comparison. The clinical no-transition ablation likewise
uses a single latent state shared by all prefix observations. It forecasts
with that unchanged state and decoder, providing a persistence distribution
rather than independently inferred future states.

\paragraph{Limits of the implementation evidence.}
The frozen configuration specifies finite optimization and Monte Carlo
budgets. Source inspection and diagnostic checks establish the implemented
calculation and information boundaries, but they do not establish convergence,
predictive superiority, calibrated clinical uncertainty, or unique recovery
of latent physiology. These questions require the registered empirical
evaluations and their stated comparison conditions.

%% file: statistical_definitions.tex
\section{Metric Definitions and Statistical Aggregation}
\label{sec:cpi_statistical_definitions}

\paragraph{Binary prediction.}
For binary labels $y_i$ and predicted probabilities $p_i$, AUROC is the
fraction of positive--negative pairs ranked correctly, with half credit for
equal probabilities. AUPRC uses average precision: precision at each distinct
score threshold is weighted by its increase in recall. It is not the
trapezoidal area of an interpolated precision--recall curve. Both classes must
be represented in a reported evaluation unit. The probability scores are
\begin{equation}
 \mathrm{Brier}=\frac1n\sum_{i=1}^n(p_i-y_i)^2,\qquad
 \mathrm{NLL}_{\mathrm{risk}}=-\frac1n\sum_{i=1}^n
 \bigl[y_i\log\widetilde p_i+(1-y_i)\log(1-\widetilde p_i)\bigr],
 \label{eq:cpi_stat_binary}
\end{equation}
where $\widetilde p_i$ clips $p_i$ to $[10^{-12},1-10^{-12}]$ for numerical
evaluation of the logarithms. Nomao accuracy uses the checkpoint's threshold
selected on its current-source validation set. That threshold remains fixed
when the checkpoint is tested on earlier sources.

\paragraph{Observation and state errors.}
Let $I_{s,h,j}$ contain the records from source $s$ with an observed target for
field $j$ at horizon $h$. For standardized targets $x_{ihj}$ and predictive
means $\widehat x_{ihj}$, the field-level errors are
\begin{equation}
 \mathrm{MAE}_{s,h,j}=\frac{\sum_{i\in I_{s,h,j}}|\widehat x_{ihj}-x_{ihj}|}
 {|I_{s,h,j}|},\qquad
 \mathrm{RMSE}_{s,h,j}=\sqrt{\frac{\sum_{i\in I_{s,h,j}}(\widehat x_{ihj}-x_{ihj})^2}
 {|I_{s,h,j}|}}.
 \label{eq:cpi_stat_observation}
\end{equation}
The horizon summary averages these field-level scores with equal weight over
fields having observed targets. A combined-horizon score then averages the
horizon summaries equally. Thus, observation RMSE is the mean of field-level
RMSE values, not the square root of a pooled error across all observed cells.
The target masks and preprocessing are identical across compared methods.
Unobserved targets contribute neither an error nor an imputed value.

Predictive NLL evaluates the predictive mixture. With component densities
$f_m$ and normalized weights $w_m$, the per-target score is
$-\log[\sum_{m=1}^{M}w_m f_m(x)]$, evaluated with log-sum-exp arithmetic.
The world model uses $w_m=1/M$ for its posterior samples, whereas MIWAE
uses normalized importance weights and Student-$t$ component densities.
It is not the NLL of a Gaussian fitted to the mixture's first two moments.
The empirical 5th and 95th percentiles of predictive draws define the 90\%
interval. Coverage counts targets inside its closed endpoints, and width is
the upper endpoint minus the lower endpoint. These scores use the same
field/horizon averaging as the error scores. Clinical observation scores use
training-standardized units, while trajectory displays use original units.
State-probe MAE and RMSE instead pool the evaluated record--coordinate pairs
within each horizon. Clinical SOFA has one coordinate, and the known-state
simulator has three. Clinical state-sample quantiles omit probe residual
error and are not reported as calibrated clinical prediction intervals.

\paragraph{Source and seed summaries.}
Let $m_{t,s}^{(b)}$ be a metric from checkpoint $t$, test source $s$, and training
seed $b\in\{0,1,2,3,4\}$. Source indices refer to their positions in the
specified arrival order, including reversed orders. For a set $S$ of
evaluated sources, define
\begin{equation}
 a_b=\frac1{|S|}\sum_{s\in S}m_{t,s}^{(b)},\qquad
 \overline a=\frac15\sum_{b=0}^4 a_b,\qquad
 s_a=\sqrt{\frac14\sum_{b=0}^4(a_b-\overline a)^2}.
 \label{eq:cpi_stat_seeds}
\end{equation}
The reported mean and standard deviation are $\overline a$ and $s_a$.
Predictions are scored separately within each source and seed before this
aggregation. Neither a larger test source nor an ensemble formed by averaging
the five models replaces this equal-source, five-seed summary.

\paragraph{Historical transfer and forgetting.}
Set $u_{t,s}^{(b)}=m_{t,s}^{(b)}$ for AUROC, AUPRC, and accuracy, and
$u_{t,s}^{(b)}=-m_{t,s}^{(b)}$ for error and NLL scores. For $t>1$,
\begin{align}
 \mathrm{BWT}_{t}^{(b)}
 &=\frac1{t-1}\sum_{s<t}\bigl(u_{t,s}^{(b)}-u_{s,s}^{(b)}\bigr),
 \label{eq:cpi_stat_bwt}\\
 F_{t}^{(b)}
 &=\frac1{t-1}\sum_{s<t}\max\!\left\{0,
       \max_{s\leq k<t}u_{k,s}^{(b)}-u_{t,s}^{(b)}\right\},
 \label{eq:cpi_stat_forgetting}\\
 \delta_{t,s}^{(b)}&=u_{t,s}^{(b)}-u_{t-1,s}^{(b)},\qquad s<t.
 \label{eq:cpi_stat_adjacent}
\end{align}
BWT compares each historical source with its own arrival checkpoint.
Forgetting compares with its best earlier checkpoint and is nonnegative.
An adjacent change compares two consecutive checkpoints on the same old
source. The final forgetting score uses $t=4$. Negative transfer values remain
negative. Interval coverage and width are reported separately, since neither
has an unconditional higher-is-better utility for these transfer summaries.

\paragraph{Paired group intervals.}
Each of 2,000 bootstrap replicates samples, with replacement, the original
number of evaluable groups within each source. Groups are patients for MIMIC,
entity components for Nomao, and subjects for the simulator. All records and
targets from a sampled group move together. The same replicate is used for
both checkpoints and all five trained seeds. Horizon-specific contrasts use
only groups with targets at that horizon. Metrics are recomputed within each
seed and source, and the paired differences are then averaged using the
weights above. The 2.5th and 97.5th percentiles form the reported interval.
More than 5\% invalid replicates prevents reporting that interval.
These are per-contrast intervals conditional on the five trained models,
without multiplicity adjustment. They quantify test-group sampling variation
and are distinct from $s_a$. Record and group counts are not multiplied by
the number of training seeds.

\paragraph{Reliability diagrams.}
Each source uses ten equal-width probability bins. Bins are left-closed and
right-open, except that the last bin includes probability one. Predicted
probability and event frequency are first averaged within each seed's bin.
An equal-seed bin average requires that bin to be populated in every seed.
Group-bootstrap intervals for event frequency require at least 95\% valid
replicates. Empty bins and insufficiently supported intervals remain explicit,
and all five bin counts are retained. No curve interpolation supplies missing
bin values.

%% file: tables/configuration_penalties.tex
\begin{table}[!ht]
\centering
\caption{Development-selected strengths for parameter-mean penalties.}
\label{tab:configuration_penalties}
\small
\setlength{\tabcolsep}{4pt}
\renewcommand{\arraystretch}{1.16}
\begin{tabularx}{\linewidth}{@{}>{\raggedright\arraybackslash}X>{\raggedright\arraybackslash}X>{\raggedright\arraybackslash}Xrrr@{}}
\toprule
Dataset & Field protocol & Task & L2 & EWC & SI \\
\midrule
MIMIC-IV & common core & multitask & 0.01 & 0.01 & 0.01 \\
Nomao & common core & classification & 0.01 & 0.01 & 0.01 \\
Nomao & common core & completion & 0.01 & 0.01 & 0.01 \\
Nomao & no global common & classification & 0.01 & 1.0 & 0.01 \\
Nomao & no global common & completion & 1.0 & 1.0 & 0.01 \\
\bottomrule
\end{tabularx}
\par\smallskip{\footnotesize Each penalty search evaluates 3 candidates (0.01, 1, 100), with at most 20 epochs, at least 10, patience 10, and validation every 5 epochs. Selection uses independent development groups. The selected value for each primary task is shared by its ablations and stress conditions. The simulator uses the prespecified EWC strength 1.0. The historical KL weight is fixed at 1 for primary comparisons; its sensitivity grid is 0.01, 0.1, 1 and 10.}
\end{table}

%% file: tables/completion_nomao.tex
\begin{table}[!ht]
\centering
\caption{Nomao numeric completion under common core, final checkpoint over sources A-D.}
\label{tab:completion_nomao}
\small
\setlength{\tabcolsep}{4pt}
\renewcommand{\arraystretch}{1.16}
\begin{tabularx}{\linewidth}{@{}>{\raggedright\arraybackslash}Xrrrr@{}}
\toprule
Method & MAE & RMSE & NLL & Targets \\
\midrule
WM: current source only & $0.6714 \pm 0.0030$ & $0.9758 \pm 0.0035$ & $2.0053 \pm 0.2288$ & 36,623 \\
WM: sequential fine-tuning & $0.6731 \pm 0.0039$ & $0.9701 \pm 0.0018$ & $3.5845 \pm 0.4305$ & 36,623 \\
WM + L2 & $0.6729 \pm 0.0038$ & $0.9698 \pm 0.0019$ & $3.5551 \pm 0.4623$ & 36,623 \\
WM + EWC & $0.6522 \pm 0.0041$ & $0.9437 \pm 0.0020$ & $2.0737 \pm 0.3212$ & 36,623 \\
WM + SI & $0.6674 \pm 0.0043$ & $0.9682 \pm 0.0025$ & $3.4300 \pm 0.8173$ & 36,623 \\
CPI (Ours) & $0.6717 \pm 0.0037$ & $0.9683 \pm 0.0022$ & $3.4867 \pm 0.4968$ & 36,623 \\
MIWAE (FT) & $0.4105 \pm 0.0520$ & $0.7684 \pm 0.0722$ & $-0.2536 \pm 0.4285$ & 36,623 \\
WM: cumulative joint & $0.6570 \pm 0.0048$ & $0.9627 \pm 0.0089$ & $65.1629 \pm 90.3378$ & 36,623 \\
\bottomrule
\end{tabularx}
\par\smallskip{\footnotesize Cells report mean and sample standard deviation across five training seeds. Metrics are first computed within each source and then averaged with equal source weights within each seed. Seed standard deviations are not confidence intervals. Errors use training-standardized fields and equal field weights. Counts sum distinct held-out cells across the four sources, without multiplying by seeds.}
\end{table}

%% file: tables/completion_nomao_no_global_common.tex
\begin{table}[!ht]
\centering
\caption{Nomao numeric completion under no global common, final checkpoint over sources A-D.}
\label{tab:completion_nomao_no_global_common}
\small
\setlength{\tabcolsep}{4pt}
\renewcommand{\arraystretch}{1.16}
\begin{tabularx}{\linewidth}{@{}>{\raggedright\arraybackslash}Xrrrr@{}}
\toprule
Method & MAE & RMSE & NLL & Targets \\
\midrule
WM: current source only & $0.6529 \pm 0.0044$ & $0.9198 \pm 0.0036$ & $2.8067 \pm 0.6858$ & 34,388 \\
WM: sequential fine-tuning & $0.6082 \pm 0.0165$ & $0.8774 \pm 0.0168$ & $585.6703 \pm 761.7853$ & 34,388 \\
WM + L2 & $0.5937 \pm 0.0114$ & $0.8604 \pm 0.0075$ & $19.0026 \pm 15.3493$ & 34,388 \\
WM + EWC & $0.5709 \pm 0.0048$ & $0.8512 \pm 0.0076$ & $5.4878 \pm 1.3975$ & 34,388 \\
WM + SI & $0.5866 \pm 0.0045$ & $0.8635 \pm 0.0051$ & $27.7720 \pm 6.5474$ & 34,388 \\
CPI (Ours) & $0.5760 \pm 0.0083$ & $0.8488 \pm 0.0094$ & $95.4706 \pm 59.3439$ & 34,388 \\
MIWAE (FT) & $0.4187 \pm 0.0323$ & $0.7464 \pm 0.0345$ & $-0.0041 \pm 0.5553$ & 34,388 \\
WM: cumulative joint & $0.6206 \pm 0.0137$ & $0.8901 \pm 0.0103$ & $437.1913 \pm 243.9866$ & 34,388 \\
\bottomrule
\end{tabularx}
\par\smallskip{\footnotesize Cells report mean and sample standard deviation across five training seeds. Metrics are first computed within each source and then averaged with equal source weights within each seed. Seed standard deviations are not confidence intervals. Errors use training-standardized fields and equal field weights. Counts sum distinct held-out cells across the four sources, without multiplying by seeds.}
\end{table}

%% file: tables/state.tex
\begin{table}[!ht]
\centering
\caption{MIMIC-IV SOFA probe error at the final checkpoint, averaged over sources A-D.}
\label{tab:state}
\small
\setlength{\tabcolsep}{4pt}
\renewcommand{\arraystretch}{1.16}
\begin{tabularx}{\linewidth}{@{}>{\raggedright\arraybackslash}Xrrrr@{}}
\toprule
Method & Current MAE & 6 h MAE & 12 h MAE & 24 h MAE \\
\midrule
WM: sequential fine-tuning & $2.5912 \pm 0.0100$ & $2.7792 \pm 0.0050$ & $2.9328 \pm 0.0069$ & $3.0363 \pm 0.0084$ \\
WM + EWC & $2.5900 \pm 0.0118$ & $2.7804 \pm 0.0037$ & $2.9345 \pm 0.0073$ & $3.0377 \pm 0.0094$ \\
WM + SI & $2.5924 \pm 0.0099$ & $2.7791 \pm 0.0054$ & $2.9333 \pm 0.0077$ & $3.0372 \pm 0.0099$ \\
CPI (Ours) & $2.5940 \pm 0.0090$ & $2.7818 \pm 0.0068$ & $2.9341 \pm 0.0083$ & $3.0397 \pm 0.0092$ \\
Latent ODE (FT) & $2.5639 \pm 0.0055$ & $5.0472 \pm 2.1991$ & $6.1744 \pm 3.0150$ & $6.8987 \pm 3.3416$ \\
WM: cumulative joint & $2.5733 \pm 0.0063$ & $2.7779 \pm 0.0088$ & $2.9229 \pm 0.0134$ & $3.0182 \pm 0.0150$ \\
\bottomrule
\end{tabularx}
\par\smallskip{\footnotesize Cells report mean and sample standard deviation across five training seeds. Metrics are first computed within each source and then averaged with equal source weights within each seed. Seed standard deviations are not confidence intervals. A calibration-only ridge probe maps latent states to SOFA. Values measure SOFA predictive utility, not unique physiological-state recovery.}
\end{table}

%% file: tables/simulation.tex
\begin{table}[!ht]
\centering
\caption{Known-state simulation at the final checkpoint, averaged over sources A-D.}
\label{tab:simulation}
\small
\setlength{\tabcolsep}{4pt}
\renewcommand{\arraystretch}{1.16}
\begin{tabularx}{\linewidth}{@{}>{\raggedright\arraybackslash}Xrrrr@{}}
\toprule
Method & State RMSE & Obs. RMSE & State coverage & Risk Brier \\
\midrule
WM: sequential fine-tuning & $0.2609 \pm 0.0100$ & $0.4298 \pm 0.0042$ & $0.9699 \pm 0.0051$ & $0.2407 \pm 0.0006$ \\
WM + EWC & $0.2407 \pm 0.0065$ & $0.4215 \pm 0.0079$ & $0.9915 \pm 0.0028$ & $0.2392 \pm 0.0006$ \\
CPI (Ours) & $0.2686 \pm 0.0092$ & $0.4354 \pm 0.0123$ & $0.9739 \pm 0.0072$ & $0.2413 \pm 0.0010$ \\
WM: cumulative joint & $0.1734 \pm 0.0037$ & $0.3800 \pm 0.0016$ & $0.9767 \pm 0.0051$ & $0.2365 \pm 0.0009$ \\
\bottomrule
\end{tabularx}
\par\smallskip{\footnotesize Cells report mean and sample standard deviation across five training seeds. Metrics are first computed within each source and then averaged with equal source weights within each seed. Seed standard deviations are not confidence intervals. State RMSE and 90\% coverage refer to the current state after calibration-only alignment. Observation RMSE averages the 1, 2 and 4 h horizons.}
\end{table}

%% file: tables/retention_summary_mimic_common_core_forecast.tex
\begin{table}[!ht]
\centering
\caption{Final historical retention: mimic, common core, forecast rmse h12.}
\label{tab:retention_summary_mimic_common_core_forecast}
\small
\setlength{\tabcolsep}{4pt}
\renewcommand{\arraystretch}{1.16}
\begin{tabularx}{\linewidth}{@{}>{\raggedright\arraybackslash}Xrrrr@{}}
\toprule
Method & BWT & BWT 95\% interval & Forgetting & Groups \\
\midrule
WM: current source only & $-0.0065 \pm 0.0009$ & [-0.0101, -0.0038] & $0.0066 \pm 0.0009$ & 1,340 \\
WM: sequential fine-tuning & $0.0010 \pm 0.0023$ & [-0.0031, 0.0056] & $0.0046 \pm 0.0022$ & 1,340 \\
WM + L2 & $0.0010 \pm 0.0023$ & [-0.0030, 0.0056] & $0.0046 \pm 0.0022$ & 1,340 \\
WM + EWC & $0.0011 \pm 0.0025$ & [-0.0029, 0.0057] & $0.0045 \pm 0.0024$ & 1,340 \\
WM + SI & $0.0010 \pm 0.0023$ & [-0.0031, 0.0056] & $0.0047 \pm 0.0022$ & 1,340 \\
CPI (Ours) & $0.0011 \pm 0.0009$ & [-0.0027, 0.0055] & $0.0040 \pm 0.0013$ & 1,340 \\
Latent ODE (FT) & $-0.0058 \pm 0.0006$ & [-0.0091, -0.0021] & $0.0060 \pm 0.0006$ & 1,340 \\
WM: cumulative joint & $0.0047 \pm 0.0024$ & [0.0029, 0.0076] & $0.0004 \pm 0.0007$ & 1,340 \\
\bottomrule
\end{tabularx}
\par\smallskip{\footnotesize Mean and sample SD describe five seeds. Positive BWT means improvement, with reversed error differences. The paired 95\% interval uses 2,000 patient/entity-group resamples conditional on these five trained seeds; it is not a between-method significance test. Forgetting uses the best preceding checkpoint, truncated at zero.}
\end{table}

%% file: tables/retention_summary_mimic_common_core_state.tex
\begin{table}[!ht]
\centering
\caption{Final historical retention: mimic, common core, state mae h12.}
\label{tab:retention_summary_mimic_common_core_state}
\small
\setlength{\tabcolsep}{4pt}
\renewcommand{\arraystretch}{1.16}
\begin{tabularx}{\linewidth}{@{}>{\raggedright\arraybackslash}Xrrrr@{}}
\toprule
Method & BWT & BWT 95\% interval & Forgetting & Groups \\
\midrule
WM: sequential fine-tuning & $-0.0263 \pm 0.0115$ & [-0.0409, -0.0115] & $0.0318 \pm 0.0085$ & 1,360 \\
WM + EWC & $-0.0277 \pm 0.0109$ & [-0.0425, -0.0129] & $0.0332 \pm 0.0068$ & 1,360 \\
WM + SI & $-0.0270 \pm 0.0120$ & [-0.0419, -0.0121] & $0.0327 \pm 0.0090$ & 1,360 \\
CPI (Ours) & $-0.0265 \pm 0.0110$ & [-0.0407, -0.0122] & $0.0319 \pm 0.0074$ & 1,360 \\
Latent ODE (FT) & $-1.7062 \pm 2.1526$ & [-1.7954, -1.6144] & $2.2595 \pm 1.7532$ & 1,360 \\
WM: cumulative joint & $-0.0131 \pm 0.0159$ & [-0.0236, -0.0020] & $0.0230 \pm 0.0155$ & 1,360 \\
\bottomrule
\end{tabularx}
\par\smallskip{\footnotesize Mean and sample SD describe five seeds. Positive BWT means improvement, with reversed error differences. The paired 95\% interval uses 2,000 patient/entity-group resamples conditional on these five trained seeds; it is not a between-method significance test. Forgetting uses the best preceding checkpoint, truncated at zero.}
\end{table}

%% file: tables/retention_summary_nomao_common_core_completion.tex
\begin{table}[!ht]
\centering
\caption{Final historical retention: nomao, common core, completion rmse.}
\label{tab:retention_summary_nomao_common_core_completion}
\small
\setlength{\tabcolsep}{4pt}
\renewcommand{\arraystretch}{1.16}
\begin{tabularx}{\linewidth}{@{}>{\raggedright\arraybackslash}Xrrrr@{}}
\toprule
Method & BWT & BWT 95\% interval & Forgetting & Groups \\
\midrule
WM: current source only & $-0.0207 \pm 0.0022$ & [-0.0368, -0.0097] & $0.0397 \pm 0.0027$ & 738 \\
WM: sequential fine-tuning & $-0.0007 \pm 0.0013$ & [-0.0117, 0.0086] & $0.0186 \pm 0.0012$ & 738 \\
WM + L2 & $-0.0006 \pm 0.0014$ & [-0.0109, 0.0084] & $0.0181 \pm 0.0013$ & 738 \\
WM + EWC & $0.0154 \pm 0.0028$ & [0.0055, 0.0239] & $0.0016 \pm 0.0010$ & 738 \\
WM + SI & $0.0026 \pm 0.0017$ & [-0.0073, 0.0110] & $0.0139 \pm 0.0018$ & 738 \\
CPI (Ours) & $0.0005 \pm 0.0014$ & [-0.0090, 0.0089] & $0.0160 \pm 0.0013$ & 738 \\
MIWAE (FT) & $-0.1421 \pm 0.0691$ & [-0.1707, -0.1157] & $0.1449 \pm 0.0676$ & 738 \\
WM: cumulative joint & $0.0025 \pm 0.0091$ & [-0.0025, 0.0071] & $0.0095 \pm 0.0090$ & 738 \\
\bottomrule
\end{tabularx}
\par\smallskip{\footnotesize Mean and sample SD describe five seeds. Positive BWT means improvement, with reversed error differences. The paired 95\% interval uses 2,000 patient/entity-group resamples conditional on these five trained seeds; it is not a between-method significance test. Forgetting uses the best preceding checkpoint, truncated at zero.}
\end{table}

%% file: tables/retention_summary_nomao_common_core_risk.tex
\begin{table}[!ht]
\centering
\caption{Final historical retention: nomao, common core, risk auroc.}
\label{tab:retention_summary_nomao_common_core_risk}
\small
\setlength{\tabcolsep}{4pt}
\renewcommand{\arraystretch}{1.16}
\begin{tabularx}{\linewidth}{@{}>{\raggedright\arraybackslash}Xrrrr@{}}
\toprule
Method & BWT & BWT 95\% interval & Forgetting & Groups \\
\midrule
WM: current source only & $0.0848 \pm 0.0226$ & [0.0607, 0.1030] & $0.0000 \pm 0.0000$ & 738 \\
WM: sequential fine-tuning & $0.0081 \pm 0.0055$ & [-0.0215, 0.0242] & $0.0384 \pm 0.0077$ & 738 \\
WM + L2 & $0.0017 \pm 0.0040$ & [-0.0227, 0.0146] & $0.0334 \pm 0.0040$ & 738 \\
WM + EWC & $0.0499 \pm 0.0090$ & [0.0332, 0.0613] & $0.0034 \pm 0.0038$ & 738 \\
WM + SI & $0.0100 \pm 0.0013$ & [-0.0209, 0.0275] & $0.0416 \pm 0.0028$ & 738 \\
CPI (Ours) & $0.0005 \pm 0.0034$ & [-0.0209, 0.0119] & $0.0278 \pm 0.0017$ & 738 \\
TransTab (FT) & $-0.0392 \pm 0.0257$ & [-0.0523, -0.0183] & $0.0418 \pm 0.0252$ & 738 \\
WM: cumulative joint & $0.0199 \pm 0.0296$ & [0.0108, 0.0274] & $0.0053 \pm 0.0068$ & 738 \\
\bottomrule
\end{tabularx}
\par\smallskip{\footnotesize Mean and sample SD describe five seeds. Positive BWT means improvement, with reversed error differences. The paired 95\% interval uses 2,000 patient/entity-group resamples conditional on these five trained seeds; it is not a between-method significance test. Forgetting uses the best preceding checkpoint, truncated at zero.}
\end{table}

%% file: tables/retention_summary_nomao_no_global_common_completion.tex
\begin{table}[!ht]
\centering
\caption{Final historical retention: nomao, no global common, completion rmse.}
\label{tab:retention_summary_nomao_no_global_common_completion}
\small
\setlength{\tabcolsep}{4pt}
\renewcommand{\arraystretch}{1.16}
\begin{tabularx}{\linewidth}{@{}>{\raggedright\arraybackslash}Xrrrr@{}}
\toprule
Method & BWT & BWT 95\% interval & Forgetting & Groups \\
\midrule
WM: current source only & $-0.0542 \pm 0.0066$ & [-0.0634, -0.0458] & $0.0598 \pm 0.0072$ & 738 \\
WM: sequential fine-tuning & $-0.0119 \pm 0.0107$ & [-0.0210, -0.0039] & $0.0216 \pm 0.0093$ & 738 \\
WM + L2 & $-0.0025 \pm 0.0080$ & [-0.0081, 0.0031] & $0.0149 \pm 0.0065$ & 738 \\
WM + EWC & $0.0066 \pm 0.0020$ & [0.0014, 0.0123] & $0.0014 \pm 0.0012$ & 738 \\
WM + SI & $0.0031 \pm 0.0025$ & [-0.0038, 0.0100] & $0.0026 \pm 0.0021$ & 738 \\
CPI (Ours) & $0.0113 \pm 0.0045$ & [0.0058, 0.0173] & $0.0027 \pm 0.0026$ & 738 \\
MIWAE (FT) & $-0.2795 \pm 0.0638$ & [-0.3076, -0.2591] & $0.2795 \pm 0.0638$ & 738 \\
WM: cumulative joint & $-0.0240 \pm 0.0165$ & [-0.0299, -0.0188] & $0.0315 \pm 0.0199$ & 738 \\
\bottomrule
\end{tabularx}
\par\smallskip{\footnotesize Mean and sample SD describe five seeds. Positive BWT means improvement, with reversed error differences. The paired 95\% interval uses 2,000 patient/entity-group resamples conditional on these five trained seeds; it is not a between-method significance test. Forgetting uses the best preceding checkpoint, truncated at zero.}
\end{table}

%% file: tables/retention_summary_nomao_no_global_common_risk.tex
\begin{table}[!ht]
\centering
\caption{Final historical retention: nomao, no global common, risk auroc.}
\label{tab:retention_summary_nomao_no_global_common_risk}
\small
\setlength{\tabcolsep}{4pt}
\renewcommand{\arraystretch}{1.16}
\begin{tabularx}{\linewidth}{@{}>{\raggedright\arraybackslash}Xrrrr@{}}
\toprule
Method & BWT & BWT 95\% interval & Forgetting & Groups \\
\midrule
WM: current source only & $-0.0383 \pm 0.0223$ & [-0.0880, 0.0009] & $0.1351 \pm 0.0051$ & 738 \\
WM: sequential fine-tuning & $0.0382 \pm 0.0836$ & [0.0171, 0.0497] & $0.0169 \pm 0.0032$ & 738 \\
WM + L2 & $-0.0019 \pm 0.0073$ & [-0.0094, 0.0047] & $0.0194 \pm 0.0026$ & 738 \\
WM + EWC & $-0.0129 \pm 0.0035$ & [-0.0227, -0.0040] & $0.0180 \pm 0.0037$ & 738 \\
WM + SI & $-0.0200 \pm 0.0099$ & [-0.0291, -0.0128] & $0.0278 \pm 0.0121$ & 738 \\
CPI (Ours) & $-0.0011 \pm 0.0033$ & [-0.0114, 0.0062] & $0.0169 \pm 0.0029$ & 738 \\
TransTab (FT) & $-0.1728 \pm 0.0502$ & [-0.2120, -0.1418] & $0.1745 \pm 0.0480$ & 738 \\
WM: cumulative joint & $-0.0008 \pm 0.0493$ & [-0.0134, 0.0092] & $0.0269 \pm 0.0166$ & 738 \\
\bottomrule
\end{tabularx}
\par\smallskip{\footnotesize Mean and sample SD describe five seeds. Positive BWT means improvement, with reversed error differences. The paired 95\% interval uses 2,000 patient/entity-group resamples conditional on these five trained seeds; it is not a between-method significance test. Forgetting uses the best preceding checkpoint, truncated at zero.}
\end{table}

%% file: tables/ablation_mimic_common_core.tex
\begin{table}[!ht]
\centering
\caption{Mechanism ablations: mimic, common core, final checkpoint over sources A-D.}
\label{tab:ablation_mimic_common_core}
\small
\setlength{\tabcolsep}{4pt}
\renewcommand{\arraystretch}{1.16}
\begin{tabularx}{\linewidth}{@{}>{\raggedright\arraybackslash}Xrrr@{}}
\toprule
Variant & Risk AUROC & 12 h RMSE & Risk BWT \\
\midrule
Full model & $0.5898 \pm 0.0036$ & $0.9659 \pm 0.0008$ & $0.0291 \pm 0.0072$ \\
No historical KL & $0.5704 \pm 0.0072$ & $0.9645 \pm 0.0021$ & $-0.0023 \pm 0.0115$ \\
Uniform L2 & $0.5748 \pm 0.0072$ & $0.9646 \pm 0.0021$ & $0.0037 \pm 0.0119$ \\
Fixed parameter scales & $0.5439 \pm 0.0033$ & $0.9756 \pm 0.0011$ & $-0.0013 \pm 0.0067$ \\
No temporal transition & $0.6423 \pm 0.0089$ & $0.9601 \pm 0.0021$ & $-0.0037 \pm 0.0083$ \\
Risk-only model & $0.7577 \pm 0.0044$ & -- & $0.0160 \pm 0.0070$ \\
\bottomrule
\end{tabularx}
\par\smallskip{\footnotesize Cells report mean and sample standard deviation across five training seeds. Metrics are first computed within each source and then averaged with equal source weights within each seed. Seed standard deviations are not confidence intervals. Observation scores in this table use the full visible target schema. The risk-only model has no observation output. Common-field ablations are reported separately with matched G0 targets. }
\end{table}

%% file: tables/ablation_nomao_common_core.tex
\begin{table}[!ht]
\centering
\caption{Mechanism ablations: nomao, common core, final checkpoint over sources A-D.}
\label{tab:ablation_nomao_common_core}
\small
\setlength{\tabcolsep}{4pt}
\renewcommand{\arraystretch}{1.16}
\begin{tabularx}{\linewidth}{@{}>{\raggedright\arraybackslash}Xrrr@{}}
\toprule
Variant & Risk AUROC & Completion RMSE & Risk BWT \\
\midrule
Full model & $0.7314 \pm 0.0051$ & $0.9683 \pm 0.0022$ & $0.0005 \pm 0.0034$ \\
No historical KL & $0.7246 \pm 0.0087$ & $0.9701 \pm 0.0018$ & $0.0081 \pm 0.0055$ \\
Uniform L2 & $0.7283 \pm 0.0066$ & $0.9698 \pm 0.0019$ & $0.0017 \pm 0.0040$ \\
Fixed parameter scales & $0.7790 \pm 0.0038$ & $0.9335 \pm 0.0012$ & $0.0206 \pm 0.0042$ \\
Risk-only model & $0.9717 \pm 0.0036$ & -- & $-0.0110 \pm 0.0039$ \\
\bottomrule
\end{tabularx}
\par\smallskip{\footnotesize Cells report mean and sample standard deviation across five training seeds. Metrics are first computed within each source and then averaged with equal source weights within each seed. Seed standard deviations are not confidence intervals. Observation scores in this table use the full visible target schema. The risk-only model has no observation output. Common-field ablations are reported separately with matched G0 targets. Nomao is static, so no temporal-transition ablation is defined.}
\end{table}

%% file: tables/ablation_nomao_no_global_common.tex
\begin{table}[!ht]
\centering
\caption{Mechanism ablations: nomao, no global common, final checkpoint over sources A-D.}
\label{tab:ablation_nomao_no_global_common}
\small
\setlength{\tabcolsep}{4pt}
\renewcommand{\arraystretch}{1.16}
\begin{tabularx}{\linewidth}{@{}>{\raggedright\arraybackslash}Xrrr@{}}
\toprule
Variant & Risk AUROC & Completion RMSE & Risk BWT \\
\midrule
Full model & $0.8191 \pm 0.0107$ & $0.8488 \pm 0.0094$ & $-0.0011 \pm 0.0033$ \\
No historical KL & $0.8193 \pm 0.0055$ & $0.8774 \pm 0.0168$ & $0.0382 \pm 0.0836$ \\
Uniform L2 & $0.8209 \pm 0.0045$ & $0.8604 \pm 0.0075$ & $-0.0019 \pm 0.0073$ \\
Fixed parameter scales & $0.8297 \pm 0.0063$ & $0.8644 \pm 0.0197$ & $0.0085 \pm 0.0554$ \\
Risk-only model & $0.9335 \pm 0.0107$ & -- & $-0.0091 \pm 0.0124$ \\
\bottomrule
\end{tabularx}
\par\smallskip{\footnotesize Cells report mean and sample standard deviation across five training seeds. Metrics are first computed within each source and then averaged with equal source weights within each seed. Seed standard deviations are not confidence intervals. Observation scores in this table use the full visible target schema. The risk-only model has no observation output. The no-global-common protocol has no common-field subset. Nomao is static, so no temporal-transition ablation is defined.}
\end{table}

%% file: tables/ablation_g0_scores_mimic.tex
\begin{table}[!ht]
\centering
\caption{mimic: matched-target common-field observation ablation.}
\label{tab:ablation_g0_scores_mimic}
\small
\setlength{\tabcolsep}{4pt}
\renewcommand{\arraystretch}{1.16}
\begin{tabularx}{\linewidth}{@{}>{\raggedright\arraybackslash}Xrrr@{}}
\toprule
Learning rule & Full inputs & G0 inputs & Targets \\
\midrule
WM: current source only & $1.0274 \pm 0.0007$ & $1.0268 \pm 0.0018$ & 2,545 \\
WM: sequential fine-tuning & $1.0196 \pm 0.0025$ & $1.0091 \pm 0.0014$ & 2,545 \\
WM + L2 & $1.0199 \pm 0.0025$ & $1.0092 \pm 0.0017$ & 2,545 \\
WM + EWC & $1.0194 \pm 0.0027$ & $1.0092 \pm 0.0016$ & 2,545 \\
WM + SI & $1.0200 \pm 0.0025$ & $1.0092 \pm 0.0016$ & 2,545 \\
CPI (Ours) & $1.0204 \pm 0.0020$ & $1.0098 \pm 0.0019$ & 2,545 \\
WM: cumulative joint & $1.0211 \pm 0.0019$ & $1.0175 \pm 0.0019$ & 2,545 \\
\bottomrule
\end{tabularx}
\par\smallskip{\footnotesize Cells report mean and sample standard deviation across five training seeds. Metrics are first computed within each source and then averaged with equal source weights within each seed. Seed standard deviations are not confidence intervals. Both input variants are evaluated on exactly the same G0 target keys in the full model's training-standardized scale. The metric is 12 h RMSE. Positive benefit is G0-input error minus full-input error. Intervals are paired group-sampling uncertainty, distinct from seed SD. Counts are unique evaluable targets or records, not multiplied by training seeds.}
\end{table}

%% file: tables/ablation_g0_contrasts_mimic.tex
\begin{table}[!ht]
\centering
\caption{mimic: matched-target common-field observation ablation.}
\label{tab:ablation_g0_contrasts_mimic}
\small
\setlength{\tabcolsep}{4pt}
\renewcommand{\arraystretch}{1.16}
\begin{tabularx}{\linewidth}{@{}>{\raggedright\arraybackslash}Xr>{\raggedright\arraybackslash}Xrr@{}}
\toprule
Learning rule & Full-input benefit & 95\% paired CI & Groups & Records \\
\midrule
WM: current source only & $-0.0006 \pm 0.0020$ & [-0.0034, 0.0011] & 1,762 & 2,025 \\
WM: sequential fine-tuning & $-0.0105 \pm 0.0037$ & [-0.0157, -0.0049] & 1,762 & 2,025 \\
WM + L2 & $-0.0107 \pm 0.0040$ & [-0.0158, -0.0051] & 1,762 & 2,025 \\
WM + EWC & $-0.0102 \pm 0.0042$ & [-0.0151, -0.0046] & 1,762 & 2,025 \\
WM + SI & $-0.0107 \pm 0.0041$ & [-0.0158, -0.0052] & 1,762 & 2,025 \\
CPI (Ours) & $-0.0106 \pm 0.0032$ & [-0.0155, -0.0055] & 1,762 & 2,025 \\
WM: cumulative joint & $-0.0036 \pm 0.0026$ & [-0.0093, 0.0027] & 1,762 & 2,025 \\
\bottomrule
\end{tabularx}
\par\smallskip{\footnotesize Cells report mean and sample standard deviation across five training seeds. Metrics are first computed within each source and then averaged with equal source weights within each seed. Seed standard deviations are not confidence intervals. Both input variants are evaluated on exactly the same G0 target keys in the full model's training-standardized scale. The metric is 12 h RMSE. Positive benefit is G0-input error minus full-input error. Intervals are paired group-sampling uncertainty, distinct from seed SD. Counts are unique evaluable targets or records, not multiplied by training seeds.}
\end{table}

%% file: tables/ablation_g0_scores_nomao.tex
\begin{table}[!ht]
\centering
\caption{nomao: matched-target common-field observation ablation.}
\label{tab:ablation_g0_scores_nomao}
\small
\setlength{\tabcolsep}{4pt}
\renewcommand{\arraystretch}{1.16}
\begin{tabularx}{\linewidth}{@{}>{\raggedright\arraybackslash}Xrrr@{}}
\toprule
Learning rule & Full inputs & G0 inputs & Targets \\
\midrule
WM: current source only & $0.9740 \pm 0.0058$ & $1.0139 \pm 0.0027$ & 13,287 \\
WM: sequential fine-tuning & $0.9944 \pm 0.0011$ & $1.0126 \pm 0.0015$ & 13,287 \\
WM + L2 & $0.9937 \pm 0.0012$ & $1.0120 \pm 0.0015$ & 13,287 \\
WM + EWC & $0.9627 \pm 0.0045$ & $1.0125 \pm 0.0015$ & 13,287 \\
WM + SI & $0.9949 \pm 0.0022$ & $1.0125 \pm 0.0015$ & 13,287 \\
CPI (Ours) & $0.9913 \pm 0.0018$ & $1.0100 \pm 0.0018$ & 13,287 \\
WM: cumulative joint & $0.9871 \pm 0.0074$ & $1.0135 \pm 0.0019$ & 13,287 \\
\bottomrule
\end{tabularx}
\par\smallskip{\footnotesize Cells report mean and sample standard deviation across five training seeds. Metrics are first computed within each source and then averaged with equal source weights within each seed. Seed standard deviations are not confidence intervals. Both input variants are evaluated on exactly the same G0 target keys in the full model's training-standardized scale. The metric is numeric-completion RMSE. Positive benefit is G0-input error minus full-input error. Intervals are paired group-sampling uncertainty, distinct from seed SD. Counts are unique evaluable targets or records, not multiplied by training seeds.}
\end{table}

%% file: tables/ablation_g0_contrasts_nomao.tex
\begin{table}[!ht]
\centering
\caption{nomao: matched-target common-field observation ablation.}
\label{tab:ablation_g0_contrasts_nomao}
\small
\setlength{\tabcolsep}{4pt}
\renewcommand{\arraystretch}{1.16}
\begin{tabularx}{\linewidth}{@{}>{\raggedright\arraybackslash}Xr>{\raggedright\arraybackslash}Xrr@{}}
\toprule
Learning rule & Full-input benefit & 95\% paired CI & Groups & Records \\
\midrule
WM: current source only & $0.0399 \pm 0.0046$ & [0.0338, 0.0456] & 943 & 5,742 \\
WM: sequential fine-tuning & $0.0182 \pm 0.0025$ & [0.0152, 0.0219] & 943 & 5,742 \\
WM + L2 & $0.0183 \pm 0.0027$ & [0.0152, 0.0219] & 943 & 5,742 \\
WM + EWC & $0.0499 \pm 0.0058$ & [0.0434, 0.0569] & 943 & 5,742 \\
WM + SI & $0.0176 \pm 0.0037$ & [0.0147, 0.0211] & 943 & 5,742 \\
CPI (Ours) & $0.0187 \pm 0.0034$ & [0.0157, 0.0221] & 943 & 5,742 \\
WM: cumulative joint & $0.0263 \pm 0.0091$ & [0.0228, 0.0309] & 943 & 5,742 \\
\bottomrule
\end{tabularx}
\par\smallskip{\footnotesize Cells report mean and sample standard deviation across five training seeds. Metrics are first computed within each source and then averaged with equal source weights within each seed. Seed standard deviations are not confidence intervals. Both input variants are evaluated on exactly the same G0 target keys in the full model's training-standardized scale. The metric is numeric-completion RMSE. Positive benefit is G0-input error minus full-input error. Intervals are paired group-sampling uncertainty, distinct from seed SD. Counts are unique evaluable targets or records, not multiplied by training seeds.}
\end{table}

%% file: tables/robustness_mimic_beta.tex
\begin{table}[!ht]
\centering
\caption{mimic: prespecified beta sweep at the final checkpoint.}
\label{tab:robustness_mimic_beta}
\small
\setlength{\tabcolsep}{4pt}
\renewcommand{\arraystretch}{1.16}
\begin{tabularx}{\linewidth}{@{}>{\raggedright\arraybackslash}X>{\raggedright\arraybackslash}Xrrr@{}}
\toprule
Method & Level & Current AUROC & Historical AUROC & Risk BWT \\
\midrule
CPI (Ours) & 0.01 & $0.6095 \pm 0.0053$ & $0.5574 \pm 0.0083$ & $-0.0035 \pm 0.0091$ \\
CPI (Ours) & 0.1 & $0.6104 \pm 0.0041$ & $0.5623 \pm 0.0097$ & $0.0016 \pm 0.0117$ \\
CPI (Ours) & 1.0 & $0.5972 \pm 0.0036$ & $0.5874 \pm 0.0048$ & $0.0291 \pm 0.0072$ \\
CPI (Ours) & 10.0 & $0.4939 \pm 0.0095$ & $0.5133 \pm 0.0065$ & $0.0124 \pm 0.0036$ \\
\bottomrule
\end{tabularx}
\par\smallskip{\footnotesize Cells report mean and sample standard deviation across five training seeds. Metrics are first computed within each source and then averaged with equal source weights within each seed. Seed standard deviations are not confidence intervals. Current refers to the last arriving source; historical refers to the other three. Conditions vary one factor at a time.}
\end{table}

%% file: tables/robustness_nomao_beta.tex
\begin{table}[!ht]
\centering
\caption{nomao: prespecified beta sweep at the final checkpoint.}
\label{tab:robustness_nomao_beta}
\small
\setlength{\tabcolsep}{4pt}
\renewcommand{\arraystretch}{1.16}
\begin{tabularx}{\linewidth}{@{}>{\raggedright\arraybackslash}X>{\raggedright\arraybackslash}Xrrr@{}}
\toprule
Method & Level & Current AUROC & Historical AUROC & Risk BWT \\
\midrule
CPI (Ours) & 0.01 & $0.7956 \pm 0.0267$ & $0.7101 \pm 0.0313$ & $0.0110 \pm 0.0167$ \\
CPI (Ours) & 0.1 & $0.7977 \pm 0.0259$ & $0.7131 \pm 0.0305$ & $0.0088 \pm 0.0157$ \\
CPI (Ours) & 1.0 & $0.7944 \pm 0.0073$ & $0.7105 \pm 0.0055$ & $0.0005 \pm 0.0034$ \\
CPI (Ours) & 10.0 & $0.8054 \pm 0.0103$ & $0.7168 \pm 0.0120$ & $0.1461 \pm 0.0400$ \\
\bottomrule
\end{tabularx}
\par\smallskip{\footnotesize Cells report mean and sample standard deviation across five training seeds. Metrics are first computed within each source and then averaged with equal source weights within each seed. Seed standard deviations are not confidence intervals. Current refers to the last arriving source; historical refers to the other three. Conditions vary one factor at a time.}
\end{table}

%% file: tables/calibration_forecast_population.tex
\begin{table}[!ht]
\centering
\caption{MIMIC-IV forecast target availability by source and horizon.}
\label{tab:calibration_forecast_population}
\small
\setlength{\tabcolsep}{4pt}
\renewcommand{\arraystretch}{1.16}
\begin{tabularx}{\linewidth}{@{}>{\raggedright\arraybackslash}Xrrrrrr@{}}
\toprule
Source & h & Test & At risk & Evaluable & Targets & Fraction \\
\midrule
A & 6 & 599 & 563 & 546 & 2,519 & 0.2796 \\
B & 6 & 599 & 555 & 543 & 1,745 & 0.2096 \\
C & 6 & 599 & 560 & 555 & 1,527 & 0.2727 \\
D & 6 & 599 & 546 & 537 & 3,072 & 0.3516 \\
A & 12 & 599 & 529 & 521 & 2,483 & 0.2934 \\
B & 12 & 599 & 522 & 511 & 1,543 & 0.1971 \\
C & 12 & 599 & 521 & 517 & 1,386 & 0.2660 \\
D & 12 & 599 & 499 & 492 & 2,686 & 0.3364 \\
A & 24 & 599 & 459 & 447 & 2,039 & 0.2776 \\
B & 24 & 599 & 443 & 429 & 1,272 & 0.1914 \\
C & 24 & 599 & 458 & 447 & 1,200 & 0.2620 \\
D & 24 & 599 & 425 & 420 & 2,278 & 0.3350 \\
\bottomrule
\end{tabularx}
\par\smallskip{\footnotesize Counts come from the frozen test split and released target masks. All compared methods and seeds are required to have exactly these target identities. At risk excludes stays after death or discharge according to the frozen target policy. Fraction is observed target cells divided by at-risk stays times the number of visible source fields; it is a descriptive population fraction, not predictive interval coverage. Evaluable counts stays with at least one observed target.}
\end{table}

%% file: tables/calibration_mimic_common_core_risk.tex
\begin{table}[!ht]
\centering
\caption{mimic: final-checkpoint risk calibration under common core.}
\label{tab:calibration_mimic_common_core_risk}
\small
\setlength{\tabcolsep}{4pt}
\renewcommand{\arraystretch}{1.16}
\begin{tabularx}{\linewidth}{@{}>{\raggedright\arraybackslash}Xrrrr@{}}
\toprule
Method & NLL & Brier & Records & Groups \\
\midrule
WM: current source only & \shortstack[r]{$0.5077$\\$\pm 0.0003$} & \shortstack[r]{$0.1625$\\$\pm 0.0001$} & 2,396 & 2,063 \\
WM: sequential fine-tuning & \shortstack[r]{$0.4911$\\$\pm 0.0013$} & \shortstack[r]{$0.1564$\\$\pm 0.0004$} & 2,396 & 2,063 \\
WM + L2 & \shortstack[r]{$0.4906$\\$\pm 0.0011$} & \shortstack[r]{$0.1563$\\$\pm 0.0004$} & 2,396 & 2,063 \\
WM + EWC & \shortstack[r]{$0.4913$\\$\pm 0.0012$} & \shortstack[r]{$0.1565$\\$\pm 0.0004$} & 2,396 & 2,063 \\
WM + SI & \shortstack[r]{$0.4910$\\$\pm 0.0013$} & \shortstack[r]{$0.1564$\\$\pm 0.0004$} & 2,396 & 2,063 \\
CPI (Ours) & \shortstack[r]{$0.4903$\\$\pm 0.0011$} & \shortstack[r]{$0.1563$\\$\pm 0.0004$} & 2,396 & 2,063 \\
GRU-D (FT) & \shortstack[r]{$0.4448$\\$\pm 0.0088$} & \shortstack[r]{$0.1420$\\$\pm 0.0026$} & 2,396 & 2,063 \\
WM: cumulative joint & \shortstack[r]{$0.4937$\\$\pm 0.0008$} & \shortstack[r]{$0.1573$\\$\pm 0.0003$} & 2,396 & 2,063 \\
\bottomrule
\end{tabularx}
\par\smallskip{\footnotesize Cells report mean and sample standard deviation across five training seeds. Metrics are first computed within each source and then averaged with equal source weights within each seed. Seed standard deviations are not confidence intervals. Binary labels use NLL and Brier; no binary probability-interval coverage is claimed. Counts are distinct test records and groups or target cells at the specified horizon, shared across all five seeds, not sums over seed replicates.}
\end{table}

%% file: tables/calibration_nomao_common_core_risk.tex
\begin{table}[!ht]
\centering
\caption{nomao: final-checkpoint risk calibration under common core.}
\label{tab:calibration_nomao_common_core_risk}
\small
\setlength{\tabcolsep}{4pt}
\renewcommand{\arraystretch}{1.16}
\begin{tabularx}{\linewidth}{@{}>{\raggedright\arraybackslash}Xrrrr@{}}
\toprule
Method & NLL & Brier & Records & Groups \\
\midrule
WM: current source only & \shortstack[r]{$0.5552$\\$\pm 0.0111$} & \shortstack[r]{$0.1860$\\$\pm 0.0046$} & 6,120 & 985 \\
WM: sequential fine-tuning & \shortstack[r]{$0.5778$\\$\pm 0.0022$} & \shortstack[r]{$0.1956$\\$\pm 0.0009$} & 6,120 & 985 \\
WM + L2 & \shortstack[r]{$0.5744$\\$\pm 0.0025$} & \shortstack[r]{$0.1942$\\$\pm 0.0010$} & 6,120 & 985 \\
WM + EWC & \shortstack[r]{$0.5438$\\$\pm 0.0067$} & \shortstack[r]{$0.1812$\\$\pm 0.0027$} & 6,120 & 985 \\
WM + SI & \shortstack[r]{$0.5798$\\$\pm 0.0013$} & \shortstack[r]{$0.1964$\\$\pm 0.0006$} & 6,120 & 985 \\
CPI (Ours) & \shortstack[r]{$0.5705$\\$\pm 0.0025$} & \shortstack[r]{$0.1925$\\$\pm 0.0010$} & 6,120 & 985 \\
TransTab (FT) & \shortstack[r]{$0.3018$\\$\pm 0.0751$} & \shortstack[r]{$0.0871$\\$\pm 0.0145$} & 6,120 & 985 \\
WM: cumulative joint & \shortstack[r]{$0.5735$\\$\pm 0.0041$} & \shortstack[r]{$0.1938$\\$\pm 0.0017$} & 6,120 & 985 \\
\bottomrule
\end{tabularx}
\par\smallskip{\footnotesize Cells report mean and sample standard deviation across five training seeds. Metrics are first computed within each source and then averaged with equal source weights within each seed. Seed standard deviations are not confidence intervals. Binary labels use NLL and Brier; no binary probability-interval coverage is claimed. Counts are distinct test records and groups or target cells at the specified horizon, shared across all five seeds, not sums over seed replicates.}
\end{table}

%% file: tables/calibration_nomao_no_global_common_risk.tex
\begin{table}[!ht]
\centering
\caption{nomao: final-checkpoint risk calibration under no global common.}
\label{tab:calibration_nomao_no_global_common_risk}
\small
\setlength{\tabcolsep}{4pt}
\renewcommand{\arraystretch}{1.16}
\begin{tabularx}{\linewidth}{@{}>{\raggedright\arraybackslash}Xrrrr@{}}
\toprule
Method & NLL & Brier & Records & Groups \\
\midrule
WM: current source only & \shortstack[r]{$0.5727$\\$\pm 0.0026$} & \shortstack[r]{$0.1932$\\$\pm 0.0011$} & 6,120 & 985 \\
WM: sequential fine-tuning & \shortstack[r]{$0.5386$\\$\pm 0.0054$} & \shortstack[r]{$0.1789$\\$\pm 0.0022$} & 6,120 & 985 \\
WM + L2 & \shortstack[r]{$0.5335$\\$\pm 0.0039$} & \shortstack[r]{$0.1768$\\$\pm 0.0016$} & 6,120 & 985 \\
WM + EWC & \shortstack[r]{$0.5333$\\$\pm 0.0024$} & \shortstack[r]{$0.1750$\\$\pm 0.0009$} & 6,120 & 985 \\
WM + SI & \shortstack[r]{$0.5528$\\$\pm 0.0086$} & \shortstack[r]{$0.1850$\\$\pm 0.0037$} & 6,120 & 985 \\
CPI (Ours) & \shortstack[r]{$0.5355$\\$\pm 0.0097$} & \shortstack[r]{$0.1774$\\$\pm 0.0043$} & 6,120 & 985 \\
TransTab (FT) & \shortstack[r]{$0.5469$\\$\pm 0.0555$} & \shortstack[r]{$0.1621$\\$\pm 0.0156$} & 6,120 & 985 \\
WM: cumulative joint & \shortstack[r]{$0.5597$\\$\pm 0.0113$} & \shortstack[r]{$0.1881$\\$\pm 0.0046$} & 6,120 & 985 \\
\bottomrule
\end{tabularx}
\par\smallskip{\footnotesize Cells report mean and sample standard deviation across five training seeds. Metrics are first computed within each source and then averaged with equal source weights within each seed. Seed standard deviations are not confidence intervals. Binary labels use NLL and Brier; no binary probability-interval coverage is claimed. Counts are distinct test records and groups or target cells at the specified horizon, shared across all five seeds, not sums over seed replicates.}
\end{table}

%% file: tables/calibration_state_population.tex
\begin{table}[!ht]
\centering
\caption{MIMIC-IV state target availability by source and horizon.}
\label{tab:calibration_state_population}
\small
\setlength{\tabcolsep}{4pt}
\renewcommand{\arraystretch}{1.16}
\begin{tabularx}{\linewidth}{@{}>{\raggedright\arraybackslash}Xrrrrrr@{}}
\toprule
Source & h & Test & At risk & Evaluable & Targets & Fraction \\
\midrule
A & 0 & 599 & 599 & 599 & 599 & 1.0000 \\
B & 0 & 599 & 599 & 599 & 599 & 1.0000 \\
C & 0 & 599 & 599 & 599 & 599 & 1.0000 \\
D & 0 & 599 & 599 & 599 & 599 & 1.0000 \\
A & 6 & 599 & 563 & 563 & 563 & 1.0000 \\
B & 6 & 599 & 555 & 555 & 555 & 1.0000 \\
C & 6 & 599 & 560 & 560 & 560 & 1.0000 \\
D & 6 & 599 & 546 & 546 & 546 & 1.0000 \\
A & 12 & 599 & 529 & 529 & 529 & 1.0000 \\
B & 12 & 599 & 522 & 522 & 522 & 1.0000 \\
C & 12 & 599 & 521 & 521 & 521 & 1.0000 \\
D & 12 & 599 & 499 & 499 & 499 & 1.0000 \\
A & 24 & 599 & 459 & 459 & 459 & 1.0000 \\
B & 24 & 599 & 443 & 443 & 443 & 1.0000 \\
C & 24 & 599 & 458 & 458 & 458 & 1.0000 \\
D & 24 & 599 & 425 & 425 & 425 & 1.0000 \\
\bottomrule
\end{tabularx}
\par\smallskip{\footnotesize Counts come from the frozen test split and released target masks. All compared methods and seeds are required to have exactly these target identities. At risk excludes stays after death or discharge according to the frozen target policy. Fraction is finite released SOFA targets divided by at-risk stays. It is not the fraction with all six SOFA components observed; per-component availability counts are in the companion ledger.}
\end{table}

%% file: tables/calibration_state_population_by_method.tex
\begin{table}[!ht]
\centering
\caption{Evaluable MIMIC-IV SOFA probe records at the final checkpoint.}
\label{tab:calibration_state_population_by_method}
\small
\setlength{\tabcolsep}{4pt}
\renewcommand{\arraystretch}{1.16}
\begin{tabularx}{\linewidth}{@{}>{\raggedright\arraybackslash}Xrrrr@{}}
\toprule
Method & Current & 6 h & 12 h & 24 h \\
\midrule
WM: sequential fine-tuning & 2,396 & 2,224 & 2,071 & 1,785 \\
WM + EWC & 2,396 & 2,224 & 2,071 & 1,785 \\
WM + SI & 2,396 & 2,224 & 2,071 & 1,785 \\
CPI (Ours) & 2,396 & 2,224 & 2,071 & 1,785 \\
Latent ODE (FT) & 2,396 & 2,224 & 2,071 & 1,785 \\
WM: cumulative joint & 2,396 & 2,224 & 2,071 & 1,785 \\
\bottomrule
\end{tabularx}
\par\smallskip{\footnotesize Distinct stays with released at-risk, finite SOFA targets, summed across the four sources and not multiplied by five seeds. The companion population ledger reports the distribution of observed SOFA components. A released SOFA score does not imply all six components were measured. Clinical state-sample quantiles are not calibrated predictive intervals.}
\end{table}

%% file: tables/cost_nomao_common_core_classification_auxiliary.tex
\begin{table}[!ht]
\centering
\caption{Computational cost: nomao, common core, classification.}
\label{tab:cost_nomao_common_core_classification_auxiliary}
\small
\setlength{\tabcolsep}{4pt}
\renewcommand{\arraystretch}{1.16}
\begin{tabularx}{\linewidth}{@{}>{\raggedright\arraybackslash}Xrrrr@{}}
\toprule
Method & All test infer. h & Probe fit h & Probe eval. h & Saved MiB \\
\midrule
WM: current source only & \shortstack[r]{$0.1444$\\$\pm 0.0022$} & -- & -- & \shortstack[r]{$2.4232$\\$\pm 0.0001$} \\
WM: sequential fine-tuning & \shortstack[r]{$0.1478$\\$\pm 0.0057$} & -- & -- & \shortstack[r]{$2.4229$\\$\pm 0.0001$} \\
WM + L2 & \shortstack[r]{$0.1470$\\$\pm 0.0048$} & -- & -- & \shortstack[r]{$2.4232$\\$\pm 0.0001$} \\
WM + EWC & \shortstack[r]{$0.1399$\\$\pm 0.0035$} & -- & -- & \shortstack[r]{$2.4228$\\$\pm 0.0001$} \\
WM + SI & \shortstack[r]{$0.1523$\\$\pm 0.0049$} & -- & -- & \shortstack[r]{$2.4229$\\$\pm 0.0001$} \\
CPI (Ours) & \shortstack[r]{$0.1392$\\$\pm 0.0026$} & -- & -- & \shortstack[r]{$2.4229$\\$\pm 0.0001$} \\
TransTab (FT) & \shortstack[r]{$0.0036$\\$\pm 0.0002$} & -- & -- & \shortstack[r]{$31.0090$\\$\pm 0.0001$} \\
WM: cumulative joint & \shortstack[r]{$0.1438$\\$\pm 0.0019$} & -- & -- & \shortstack[r]{$2.4232$\\$\pm 0.0001$} \\
\bottomrule
\end{tabularx}
\par\smallskip{\footnotesize Measurements use the shared single-GPU schedule (three then two seeds), not isolated GPU trials. Values are mean and sample SD over five complete sequences. A sequence includes four training stages. Historical inference covers all ten checkpoint/source pairs. Probe fitting includes calibration inference. Probe evaluation is separate from prediction latency. Dashes indicate no probe task; saved size sums all four selected checkpoints. Attempt wall times and missing timing observations remain in the separate sequence ledger.}
\end{table}

%% file: tables/cost_nomao_common_core_completion_auxiliary.tex
\begin{table}[!ht]
\centering
\caption{Computational cost: nomao, common core, completion.}
\label{tab:cost_nomao_common_core_completion_auxiliary}
\small
\setlength{\tabcolsep}{4pt}
\renewcommand{\arraystretch}{1.16}
\begin{tabularx}{\linewidth}{@{}>{\raggedright\arraybackslash}Xrrrr@{}}
\toprule
Method & All test infer. h & Probe fit h & Probe eval. h & Saved MiB \\
\midrule
WM: current source only & \shortstack[r]{$0.1256$\\$\pm 0.0024$} & -- & -- & \shortstack[r]{$1.7208$\\$\pm 0.0001$} \\
WM: sequential fine-tuning & \shortstack[r]{$0.1314$\\$\pm 0.0020$} & -- & -- & \shortstack[r]{$1.7205$\\$\pm 0.0000$} \\
WM + L2 & \shortstack[r]{$0.1263$\\$\pm 0.0018$} & -- & -- & \shortstack[r]{$1.7208$\\$\pm 0.0001$} \\
WM + EWC & \shortstack[r]{$0.1254$\\$\pm 0.0013$} & -- & -- & \shortstack[r]{$1.7205$\\$\pm 0.0001$} \\
WM + SI & \shortstack[r]{$0.1405$\\$\pm 0.0024$} & -- & -- & \shortstack[r]{$1.7205$\\$\pm 0.0000$} \\
CPI (Ours) & \shortstack[r]{$0.1265$\\$\pm 0.0019$} & -- & -- & \shortstack[r]{$1.7205$\\$\pm 0.0000$} \\
MIWAE (FT) & \shortstack[r]{$0.0010$\\$\pm 0.0002$} & -- & -- & \shortstack[r]{$1.3273$\\$\pm 0.0001$} \\
WM: cumulative joint & \shortstack[r]{$0.1336$\\$\pm 0.0045$} & -- & -- & \shortstack[r]{$1.7208$\\$\pm 0.0001$} \\
\bottomrule
\end{tabularx}
\par\smallskip{\footnotesize Measurements use the shared single-GPU schedule (three then two seeds), not isolated GPU trials. Values are mean and sample SD over five complete sequences. A sequence includes four training stages. Historical inference covers all ten checkpoint/source pairs. Probe fitting includes calibration inference. Probe evaluation is separate from prediction latency. Dashes indicate no probe task; saved size sums all four selected checkpoints. Attempt wall times and missing timing observations remain in the separate sequence ledger.}
\end{table}

%% file: tables/cost_nomao_no_global_common_classification_auxiliary.tex
\begin{table}[!ht]
\centering
\caption{Computational cost: nomao, no global common, classification.}
\label{tab:cost_nomao_no_global_common_classification_auxiliary}
\small
\setlength{\tabcolsep}{4pt}
\renewcommand{\arraystretch}{1.16}
\begin{tabularx}{\linewidth}{@{}>{\raggedright\arraybackslash}Xrrrr@{}}
\toprule
Method & All test infer. h & Probe fit h & Probe eval. h & Saved MiB \\
\midrule
WM: current source only & \shortstack[r]{$0.1388$\\$\pm 0.0023$} & -- & -- & \shortstack[r]{$2.4232$\\$\pm 0.0000$} \\
WM: sequential fine-tuning & \shortstack[r]{$0.1510$\\$\pm 0.0045$} & -- & -- & \shortstack[r]{$2.4228$\\$\pm 0.0001$} \\
WM + L2 & \shortstack[r]{$0.1380$\\$\pm 0.0024$} & -- & -- & \shortstack[r]{$2.4232$\\$\pm 0.0001$} \\
WM + EWC & \shortstack[r]{$0.1348$\\$\pm 0.0014$} & -- & -- & \shortstack[r]{$2.4229$\\$\pm 0.0001$} \\
WM + SI & \shortstack[r]{$0.1522$\\$\pm 0.0022$} & -- & -- & \shortstack[r]{$2.4232$\\$\pm 0.0001$} \\
CPI (Ours) & \shortstack[r]{$0.1364$\\$\pm 0.0020$} & -- & -- & \shortstack[r]{$2.4228$\\$\pm 0.0001$} \\
TransTab (FT) & \shortstack[r]{$0.0040$\\$\pm 0.0000$} & -- & -- & \shortstack[r]{$31.0091$\\$\pm 0.0001$} \\
WM: cumulative joint & \shortstack[r]{$0.1431$\\$\pm 0.0038$} & -- & -- & \shortstack[r]{$2.4232$\\$\pm 0.0001$} \\
\bottomrule
\end{tabularx}
\par\smallskip{\footnotesize Measurements use the shared single-GPU schedule (three then two seeds), not isolated GPU trials. Values are mean and sample SD over five complete sequences. A sequence includes four training stages. Historical inference covers all ten checkpoint/source pairs. Probe fitting includes calibration inference. Probe evaluation is separate from prediction latency. Dashes indicate no probe task; saved size sums all four selected checkpoints. Attempt wall times and missing timing observations remain in the separate sequence ledger.}
\end{table}

%% file: tables/cost_nomao_no_global_common_completion_auxiliary.tex
\begin{table}[!ht]
\centering
\caption{Computational cost: nomao, no global common, completion.}
\label{tab:cost_nomao_no_global_common_completion_auxiliary}
\small
\setlength{\tabcolsep}{4pt}
\renewcommand{\arraystretch}{1.16}
\begin{tabularx}{\linewidth}{@{}>{\raggedright\arraybackslash}Xrrrr@{}}
\toprule
Method & All test infer. h & Probe fit h & Probe eval. h & Saved MiB \\
\midrule
WM: current source only & \shortstack[r]{$0.1321$\\$\pm 0.0017$} & -- & -- & \shortstack[r]{$1.7208$\\$\pm 0.0001$} \\
WM: sequential fine-tuning & \shortstack[r]{$0.1376$\\$\pm 0.0045$} & -- & -- & \shortstack[r]{$1.7205$\\$\pm 0.0001$} \\
WM + L2 & \shortstack[r]{$0.1333$\\$\pm 0.0021$} & -- & -- & \shortstack[r]{$1.7208$\\$\pm 0.0001$} \\
WM + EWC & \shortstack[r]{$0.1353$\\$\pm 0.0061$} & -- & -- & \shortstack[r]{$1.7205$\\$\pm 0.0001$} \\
WM + SI & \shortstack[r]{$0.1400$\\$\pm 0.0030$} & -- & -- & \shortstack[r]{$1.7208$\\$\pm 0.0001$} \\
CPI (Ours) & \shortstack[r]{$0.1293$\\$\pm 0.0035$} & -- & -- & \shortstack[r]{$1.7206$\\$\pm 0.0001$} \\
MIWAE (FT) & \shortstack[r]{$0.0010$\\$\pm 0.0002$} & -- & -- & \shortstack[r]{$1.3273$\\$\pm 0.0001$} \\
WM: cumulative joint & \shortstack[r]{$0.1329$\\$\pm 0.0039$} & -- & -- & \shortstack[r]{$1.7208$\\$\pm 0.0001$} \\
\bottomrule
\end{tabularx}
\par\smallskip{\footnotesize Measurements use the shared single-GPU schedule (three then two seeds), not isolated GPU trials. Values are mean and sample SD over five complete sequences. A sequence includes four training stages. Historical inference covers all ten checkpoint/source pairs. Probe fitting includes calibration inference. Probe evaluation is separate from prediction latency. Dashes indicate no probe task; saved size sums all four selected checkpoints. Attempt wall times and missing timing observations remain in the separate sequence ledger.}
\end{table}

%% file: additional_analysis.tex
\paragraph{Regularization strength and arrival order.}
The KL sweep shows how adaptation and retention change with the penalty strength. On MIMIC-IV, increasing $\beta$ from 0.01 to 1 increases historical-source AUROC from 0.5574 to 0.5874, while current-source AUROC changes from 0.6095 to 0.5972. At $\beta=10$, both historical and current discrimination deteriorate, to 0.5133 and 0.4939. A stronger historical constraint is therefore not uniformly preferable. On common-core Nomao, $\beta=10$ produces a large positive risk BWT of 0.1461, but historical AUROC is 0.7168, close to 0.7105 at $\beta=1$. BWT measures change from arrival-checkpoint performance and should not substitute for absolute predictive quality.

Arrival order also affects the result. CPI's MIMIC risk BWT is 0.0291 for ABCD, $-0.0041$ for BADC, and 0.0200 for DCBA. The corresponding historical-source AUROC values are 0.5874, 0.5571, and 0.5700. The protocols include first-appearance preprocessing under each order, so these experiments assess the entire sequential procedure rather than a permutation of updates under a single fixed preprocessing map. Overlap and additional-missingness sweeps are reported at every prespecified level without selecting the best condition afterward.

\paragraph{Point accuracy, uncertainty, and decision rules.}
The large completion-NLL variation under the no-global-common schema is not visible in RMSE alone. Predictive variance and outlying errors can strongly affect log scores even when average point error improves. We therefore report likelihood, coverage, and interval width alongside point errors. Similarly, the nearly constant clinical or Nomao decisions under the frozen thresholds show that ranking and usable operating points are different properties. No test-time threshold adjustment is used to repair these results.

\paragraph{Interpreting state probes.}
Clinical SOFA probes use a checkpoint-specific affine map fitted on independent calibration records. Changes in probe error therefore characterize the usefulness of the representation under a fixed probing procedure, not alignment of a unique physiological coordinate system across checkpoints. The future probe uses states propagated from the cutoff without future observations. Missing SOFA components contribute zero under the adopted rule, and the population tables expose component availability. In simulation, generating states are known and an independently fitted alignment supports direct recovery and interval diagnostics. The superior cumulative-joint simulation result uses additional access to historical training data.

\paragraph{Historical knowledge and joint learning.}
On MIMIC, CPI's lower mean forgetting than FT coexists with a lower source-A final AUROC and a higher average clinical-forecast RMSE. Its aggregate risk improvement thus reflects the distribution of gains and losses across sources. The checkpoint matrices and adjacent-update tables show where those gains and losses occur. The classification gains of the risk-only variants further suggest that optimizing one shared representation for observation likelihood, temporal consistency, and discrimination can impose competing demands. These ablations identify a problem for the joint objective without establishing which loss weighting or inference change would resolve it.

\paragraph{Do additional input fields help on matched targets?}
Restricting evaluation to identical globally shared target cells separates the effect of additional inputs from a change in target difficulty. For CPI on MIMIC-IV, full-input 12-hour RMSE is 1.0204, versus 1.0098 with common-field inputs alone. The full-input benefit, defined as restricted-input error minus full-input error, is $-0.0106$ with a paired 95\% interval of $[-0.0155,-0.0055]$. On Nomao, full inputs instead reduce matched-target completion RMSE from 1.0100 to 0.9913, a benefit of 0.0187 with interval $[0.0157,0.0221]$. These intervals condition on the five trained seeds. The observation interface can use additional fields, but the experiments do not establish that doing so is always beneficial.

%% file: references.bib
@inproceedings{nguyen2018variational,
  author = {Nguyen, Cuong V. and Li, Yingzhen and Bui, Thang D. and Turner, Richard E.},
  title = {Variational Continual Learning},
  booktitle = {International Conference on Learning Representations},
  year = {2018},
  url = {https://openreview.net/forum?id=BkQqq0gRb}
}

@inproceedings{blundell2015weight,
  author = {Blundell, Charles and Cornebise, Julien and Kavukcuoglu, Koray and Wierstra, Daan},
  title = {Weight Uncertainty in Neural Network},
  booktitle = {Proceedings of the 32nd International Conference on Machine Learning},
  pages = {1613--1622},
  year = {2015},
  volume = {37},
  series = {Proceedings of Machine Learning Research},
  publisher = {PMLR},
  url = {https://proceedings.mlr.press/v37/blundell15.html}
}

@inproceedings{rubanova2019latent,
  author = {Rubanova, Yulia and Chen, Ricky T. Q. and Duvenaud, David K.},
  title = {Latent Ordinary Differential Equations for Irregularly-Sampled Time Series},
  booktitle = {Advances in Neural Information Processing Systems},
  volume = {32},
  year = {2019},
  publisher = {Curran Associates, Inc.},
  url = {https://proceedings.neurips.cc/paper_files/paper/2019/file/42a6845a557bef704ad8ac9cb4461d43-Paper.pdf}
}

@article{kirkpatrick2017overcoming,
 title={Overcoming catastrophic forgetting in neural networks},
 author={Kirkpatrick, James and Pascanu, Razvan and Rabinowitz, Neil and Veness, Joel and Desjardins, Guillaume and Rusu, Andrei A. and Milan, Kieran and Quan, John and Ramalho, Tiago and Grabska-Barwinska, Agnieszka and Hassabis, Demis and Clopath, Claudia and Kumaran, Dharshan and Hadsell, Raia},
 journal={Proceedings of the National Academy of Sciences},
 volume={114}, number={13}, pages={3521--3526}, year={2017},
 doi={10.1073/pnas.1611835114}
}

@article{che2018recurrent,
 title={Recurrent Neural Networks for Multivariate Time Series with Missing Values},
 author={Che, Zhengping and Purushotham, Sanjay and Cho, Kyunghyun and Sontag, David and Liu, Yan},
 journal={Scientific Reports}, volume={8}, number={1}, pages={6085}, year={2018},
 doi={10.1038/s41598-018-24271-9}
}

@inproceedings{ipsen2021notmiwae,
 title={{not-MIWAE}: Deep Generative Modelling with Missing not at Random Data},
 author={Ipsen, Niels Bruun and Mattei, Pierre-Alexandre and Frellsen, Jes},
 booktitle={International Conference on Learning Representations},
 year={2021}, url={https://openreview.net/forum?id=tu29GQT0JFy}
}

@article{johnson2024mimic31,
 author={Johnson, Alistair and Bulgarelli, Lucas and Pollard, Tom and Gow, Brian and Moody, Benjamin and Horng, Steven and Celi, Leo Anthony and Mark, Roger},
 title={{MIMIC-IV}}, journal={PhysioNet}, year={2024},
 note={Version 3.1}, doi={10.13026/kpb9-mt58}
}

@misc{mimiccode2026,
 author={{MIT Laboratory for Computational Physiology}},
 title={{MIMIC Code Repository}: {Sepsis-3} Concept for {MIMIC-IV}},
 howpublished={Public SQL implementation, revision 303d26c},
 year={2026},
 url={https://github.com/MIT-LCP/mimic-code/blob/303d26c623dcc9c49cc0f204468d4acc2f063797/mimic-iv/concepts/sepsis/sepsis3.sql},
 note={Fixed commit 303d26c623dcc9c49cc0f204468d4acc2f063797; accessed September 20, 2026}
}

@article{pollard2026physionet,
 title={{PhysioNet} as a global platform for biomedical research},
 author={Pollard, Tom and Moody, Benjamin E. and Lehman, Li-wei H. and Gow, Brian J. and Fernandes, Chrystinne and Xie, Chen and Johnson, Alistair and Mark, Roger G. and Heldt, Thomas},
 journal={Nature Health}, volume={1}, number={8}, pages={792--795}, year={2026},
 doi={10.1038/s44360-026-00096-z}
}

@misc{candillier2012nomao,
  doi = {10.24432/C53G79},
  url = {https://archive.ics.uci.edu/dataset/227},
  author = {Candillier, Laurent and Lemaire, Vincent},
  title = {Nomao},
  publisher = {UCI Machine Learning Repository},
  year = {2012}
}

@inproceedings{chung2015recurrent,
 author = {Chung, Junyoung and Kastner, Kyle and Dinh, Laurent and Goel, Kratarth and Courville, Aaron and Bengio, Yoshua},
 booktitle = {Advances in Neural Information Processing Systems},
 editor = {C. Cortes and N. Lawrence and D. Lee and M. Sugiyama and R. Garnett},
 publisher = {Curran Associates, Inc.},
 title = {A Recurrent Latent Variable Model for Sequential Data},
 url = {https://proceedings.neurips.cc/paper_files/paper/2015/file/b618c3210e934362ac261db280128c22-Paper.pdf},
 volume = {28},
 year = {2015}
}

@inproceedings{debrouwer2019gru,
 author = {De Brouwer, Edward and Simm, Jaak and Arany, Adam and Moreau, Yves},
 booktitle = {Advances in Neural Information Processing Systems},
 editor = {H. Wallach and H. Larochelle and A. Beygelzimer and F. d\textquotesingle Alch\'{e}-Buc and E. Fox and R. Garnett},
 publisher = {Curran Associates, Inc.},
 title = {{GRU-ODE-Bayes}: Continuous Modeling of Sporadically-Observed Time Series},
 url = {https://proceedings.neurips.cc/paper_files/paper/2019/file/455cb2657aaa59e32fad80cb0b65b9dc-Paper.pdf},
 volume = {32},
 year = {2019}
}

@InProceedings{guo2017calibration,
  title = 	 {On Calibration of Modern Neural Networks},
  author =       {Chuan Guo and Geoff Pleiss and Yu Sun and Kilian Q. Weinberger},
  booktitle = 	 {Proceedings of the 34th International Conference on Machine Learning},
  pages = 	 {1321--1330},
  year = 	 {2017},
  editor = 	 {Precup, Doina and Teh, Yee Whye},
  volume = 	 {70},
  series = 	 {Proceedings of Machine Learning Research},
  month = 	 {06--11 Aug},
  publisher =    {PMLR},
  url = 	 {https://proceedings.mlr.press/v70/guo17a.html},
  }

@InProceedings{hafner2019learning,
  title = 	 {Learning Latent Dynamics for Planning from Pixels},
  author =       {Hafner, Danijar and Lillicrap, Timothy and Fischer, Ian and Villegas, Ruben and Ha, David and Lee, Honglak and Davidson, James},
  booktitle = 	 {Proceedings of the 36th International Conference on Machine Learning},
  pages = 	 {2555--2565},
  year = 	 {2019},
  editor = 	 {Chaudhuri, Kamalika and Salakhutdinov, Ruslan},
  volume = 	 {97},
  series = 	 {Proceedings of Machine Learning Research},
  month = 	 {09--15 Jun},
  publisher =    {PMLR},
  url = 	 {https://proceedings.mlr.press/v97/hafner19a.html},
  }

@article{johnson2023mimic, title={{MIMIC-IV}, a freely accessible electronic health record dataset}, volume={10}, ISSN={2052-4463}, url={http://dx.doi.org/10.1038/s41597-022-01899-x}, DOI={10.1038/s41597-022-01899-x}, number={1}, pages={1}, journal={Scientific Data}, publisher={Springer Science and Business Media LLC}, author={Johnson, Alistair E. W. and Bulgarelli, Lucas and Shen, Lu and Gayles, Alvin and Shammout, Ayad and Horng, Steven and Pollard, Tom J. and Hao, Sicheng and Moody, Benjamin and Gow, Brian and Lehman, Li-wei H. and Celi, Leo A. and Mark, Roger G.}, year={2023}, month=Jan }

@inproceedings{kidger2020neural,
 author = {Kidger, Patrick and Morrill, James and Foster, James and Lyons, Terry},
 booktitle = {Advances in Neural Information Processing Systems},
 editor = {H. Larochelle and M. Ranzato and R. Hadsell and M.F. Balcan and H. Lin},
 pages = {6696--6707},
 publisher = {Curran Associates, Inc.},
 title = {Neural Controlled Differential Equations for Irregular Time Series},
 url = {https://proceedings.neurips.cc/paper_files/paper/2020/file/4a5876b450b45371f6cfe5047ac8cd45-Paper.pdf},
 volume = {33},
 year = {2020}
}

@inproceedings{lopezpaz2017gradient,
 author = {Lopez-Paz, David and Ranzato, Marc{'}Aurelio},
 booktitle = {Advances in Neural Information Processing Systems},
 editor = {I. Guyon and U. Von Luxburg and S. Bengio and H. Wallach and R. Fergus and S. Vishwanathan and R. Garnett},
 publisher = {Curran Associates, Inc.},
 title = {Gradient Episodic Memory for Continual Learning},
 url = {https://proceedings.neurips.cc/paper_files/paper/2017/file/f87522788a2be2d171666752f97ddebb-Paper.pdf},
 volume = {30},
 year = {2017}
}

@InProceedings{mattei2019miwae,
  title = 	 {{MIWAE}: Deep Generative Modelling and Imputation of Incomplete Data Sets},
  author =       {Mattei, Pierre-Alexandre and Frellsen, Jes},
  booktitle = 	 {Proceedings of the 36th International Conference on Machine Learning},
  pages = 	 {4413--4423},
  year = 	 {2019},
  editor = 	 {Chaudhuri, Kamalika and Salakhutdinov, Ruslan},
  volume = 	 {97},
  series = 	 {Proceedings of Machine Learning Research},
  month = 	 {09--15 Jun},
  publisher =    {PMLR},
  url = 	 {https://proceedings.mlr.press/v97/mattei19a.html},
  }

@InProceedings{schirmer2022modeling,
  title = 	 {Modeling Irregular Time Series with Continuous Recurrent Units},
  author =       {Schirmer, Mona and Eltayeb, Mazin and Lessmann, Stefan and Rudolph, Maja},
  booktitle = 	 {Proceedings of the 39th International Conference on Machine Learning},
  pages = 	 {19388--19405},
  year = 	 {2022},
  editor = 	 {Chaudhuri, Kamalika and Jegelka, Stefanie and Song, Le and Szepesvari, Csaba and Niu, Gang and Sabato, Sivan},
  volume = 	 {162},
  series = 	 {Proceedings of Machine Learning Research},
  month = 	 {17--23 Jul},
  publisher =    {PMLR},
  url = 	 {https://proceedings.mlr.press/v162/schirmer22a.html},
  }

@article{singer2016third, title={The Third International Consensus Definitions for Sepsis and Septic Shock (Sepsis-3)}, volume={315}, ISSN={0098-7484}, url={http://dx.doi.org/10.1001/jama.2016.0287}, DOI={10.1001/jama.2016.0287}, number={8}, journal={JAMA}, publisher={American Medical Association (AMA)}, author={Singer, Mervyn and Deutschman, Clifford S. and Seymour, Christopher Warren and Shankar-Hari, Manu and Annane, Djillali and Bauer, Michael and Bellomo, Rinaldo and Bernard, Gordon R. and Chiche, Jean-Daniel and Coopersmith, Craig M. and Hotchkiss, Richard S. and Levy, Mitchell M. and Marshall, John C. and Martin, Greg S. and Opal, Steven M. and Rubenfeld, Gordon D. and van der Poll, Tom and Vincent, Jean-Louis and Angus, Derek C.}, year={2016}, month=Feb, pages={801--810} }

@inproceedings{wang2022transtab,
 author = {Wang, Zifeng and Sun, Jimeng},
 booktitle = {Advances in Neural Information Processing Systems},
 doi = {10.52202/068431-0210},
 editor = {S. Koyejo and S. Mohamed and A. Agarwal and D. Belgrave and K. Cho and A. Oh},
 pages = {2902--2915},
 publisher = {Curran Associates, Inc.},
 title = {{TransTab}: Learning Transferable Tabular Transformers Across Tables},
 url = {https://proceedings.neurips.cc/paper_files/paper/2022/file/1377f76686d56439a2bd7a91859972f5-Paper-Conference.pdf},
 volume = {35},
 year = {2022}
}

@InProceedings{xing2025one,
  title = 	 {One-Pass Feature Evolvable Learning with Theoretical Guarantees},
  author =       {Xing, Cun-Yuan and Qian, Meng-Zhang and Chen, Wu-Yang and Gao, Wei and Zhou, Zhi-Hua},
  booktitle = 	 {Proceedings of the 42nd International Conference on Machine Learning},
  pages = 	 {68928--68952},
  year = 	 {2025},
  editor = 	 {Singh, Aarti and Fazel, Maryam and Hsu, Daniel and Lacoste-Julien, Simon and Berkenkamp, Felix and Maharaj, Tegan and Wagstaff, Kiri and Zhu, Jerry},
  volume = 	 {267},
  series = 	 {Proceedings of Machine Learning Research},
  month = 	 {13--19 Jul},
  publisher =    {PMLR},
  url = 	 {https://proceedings.mlr.press/v267/xing25c.html},
  }

@inproceedings{zaheer2017deep,
 author = {Zaheer, Manzil and Kottur, Satwik and Ravanbakhsh, Siamak and Poczos, Barnabas and Salakhutdinov, Russ R and Smola, Alexander},
 booktitle = {Advances in Neural Information Processing Systems},
 editor = {I. Guyon and U. Von Luxburg and S. Bengio and H. Wallach and R. Fergus and S. Vishwanathan and R. Garnett},
 publisher = {Curran Associates, Inc.},
 title = {Deep Sets},
 url = {https://proceedings.neurips.cc/paper_files/paper/2017/file/f22e4747da1aa27e363d86d40ff442fe-Paper.pdf},
 volume = {30},
 year = {2017}
}

@InProceedings{zenke2017continual,
  title = 	 {Continual Learning Through Synaptic Intelligence},
  author =       {Friedemann Zenke and Ben Poole and Surya Ganguli},
  booktitle = 	 {Proceedings of the 34th International Conference on Machine Learning},
  pages = 	 {3987--3995},
  year = 	 {2017},
  editor = 	 {Precup, Doina and Teh, Yee Whye},
  volume = 	 {70},
  series = 	 {Proceedings of Machine Learning Research},
  month = 	 {06--11 Aug},
  publisher =    {PMLR},
  url = 	 {https://proceedings.mlr.press/v70/zenke17a.html},
  }

@article{nie2026aki,
  author = {Nie, Weizhi and Chen, Haolin and Hao, Huifang and Su, Yuting and Xie, Keliang and Yang, Bo},
  title = {Continuous-Time Transformer with Adaptive Mutation-Locking for Early Prediction of Acute Kidney Injury},
  journal = {IEEE Transactions on Biomedical Engineering},
  year = {2026},
  doi = {10.1109/tbme.2026.3735426},
  pages = {1--14}
}

@article{nie2024icu,
  author = {Nie, Weizhi and Yu, Yuhe and Zhang, Chen and Song, Dan and Zhao, Lina and Bai, Yunpeng},
  title = {Temporal-Spatial Correlation Attention Network for Clinical Data Analysis in Intensive Care Unit},
  journal = {IEEE Transactions on Biomedical Engineering},
  year = {2024},
  doi = {10.1109/tbme.2023.3309956},
  volume = {71},
  number = {2},
  pages = {583--595}
}

@article{li2024cisepsis,
  author = {Li, Qiang and Li, Dongchen and Jiao, He and Wu, Zhenhua and Nie, Weizhi},
  title = {CISepsis: a causal inference framework for early sepsis detection},
  journal = {Frontiers in Cellular and Infection Microbiology},
  year = {2024},
  doi = {10.3389/fcimb.2024.1488130},
  volume = {14},
  pages = {1488130}
}

@article{zhang2025cabg,
  author = {Zhang, Qiyi and Zhang, Wei and Li, Qiang and Bai, Yunpeng and Nie, Weizhi and Xie, Keliang},
  title = {Causal inference model for accurate medical diagnosis in Coronary Artery Bypass Graft operation},
  journal = {Artificial Intelligence in Medicine},
  year = {2025},
  doi = {10.1016/j.artmed.2025.103150},
  volume = {167},
  pages = {103150}
}

@article{liu2026cxr,
  author = {Liu, Mengdi and Li, Qiang and Chang, Rihao and Xu, Zibo and Zhou, Chunxia and Nie, Weizhi},
  title = {CausalCompNet: Causal intervention meets vision-language priors for robust CXR diagnosis},
  journal = {Biomedical Signal Processing and Control},
  year = {2026},
  doi = {10.1016/j.bspc.2026.110554},
  volume = {123},
  pages = {110554}
}

@article{li2025incremental,
  author = {Li, Qiang and Ma, Qiu-Yang and Zhang, Ning and Nie, Wei-Zhi},
  title = {Causal Intervention-Based Multimodal Class-Incremental Learning Network for 3D Model Classification and Retrieval},
  journal = {IEEE Access},
  year = {2025},
  doi = {10.1109/access.2025.3573041},
  volume = {13},
  pages = {91846--91859}
}

@article{li2025fundus,
  author = {Li, Qiang and Zhang, Qiyi and Zhang, Zheqi and Liu, Hengxin and Nie, Weizhi},
  title = {Causal Inference-Based Self-Supervised Cross-Domain Fundus Image Segmentation},
  journal = {Applied Sciences},
  year = {2025},
  doi = {10.3390/app15095074},
  volume = {15},
  number = {9},
  pages = {5074}
}

@article{li2023thoracic,
  author = {Li, Qiang and Lai, Yu and Adamu, Mohammed Jajere and Qu, Lei and Nie, Jie and Nie, Weizhi},
  title = {Multi-Level Residual Feature Fusion Network for Thoracic Disease Classification in Chest X-Ray Images},
  journal = {IEEE Access},
  year = {2023},
  doi = {10.1109/access.2023.3269068},
  volume = {11},
  pages = {40988--41002}
}

@article{li2023brain,
  author = {Li, Qiang and Liu, Hengxin and Nie, Weizhi and Wu, Ting},
  title = {Brain tumor image segmentation based on prior knowledge via transformer},
  journal = {International Journal of Imaging Systems and Technology},
  year = {2023},
  doi = {10.1002/ima.22931},
  volume = {33},
  number = {6},
  pages = {2073--2087}
}

@article{wang2024fault,
  author = {Wang, Chenglong and Nie, Jie and Nie, Weizhi and Yin, Peizhe and Niu, Di and Liang, Xinyue and Yu, Shusong},
  title = {Cross-domain correlation representation for new fault categories discovery in rolling bearings},
  journal = {Information Processing \& Management},
  year = {2024},
  doi = {10.1016/j.ipm.2024.103659},
  volume = {61},
  number = {3},
  pages = {103659}
}
